\documentclass[10pt,twocolumn,letterpaper]{article}

\usepackage[pagenumbers]{cvpr} 

\usepackage{microtype}   

\makeatletter
\renewcommand{\paragraph}[1]{\par\vspace{2pt}\noindent\phantomsection\textbf{#1}\hspace{0.65em}\ignorespaces}
\makeatother

\usepackage{multirow}
\usepackage{tabularx}
\usepackage{adjustbox}

\makeatletter
\gdef\factdef#1#2{\global\@namedef{fact@#1}{#2}}
\gdef\fact#1{\@ifundefined{fact@#1}{\PackageError{facts}{Undefined fact #1}{Add it to results.facts.json and re-run facts_tex.py}}{\@nameuse{fact@#1}}}
\makeatother
\factdef{C1.table1.few_shot_nano_banana_pro.aesthetic}{60.5}
\factdef{C1.table1.few_shot_nano_banana_pro.conciseness}{49.6}
\factdef{C1.table1.few_shot_nano_banana_pro.faithfulness}{41.6}
\factdef{C1.table1.few_shot_nano_banana_pro.overall}{41.8}
\factdef{C1.table1.few_shot_nano_banana_pro.readability}{37.6}
\factdef{C1.table1.human.aesthetic}{50.0}
\factdef{C1.table1.human.conciseness}{50.0}
\factdef{C1.table1.human.faithfulness}{50.0}
\factdef{C1.table1.human.overall}{50.0}
\factdef{C1.table1.human.readability}{50.0}
\factdef{C1.table1.ours.aesthetic}{74.6}
\factdef{C1.table1.ours.conciseness}{81.8}
\factdef{C1.table1.ours.faithfulness}{56.4}
\factdef{C1.table1.ours.overall}{65.8}
\factdef{C1.table1.ours.readability}{61.3}
\factdef{C1.table1.paper2any_nano_banana_pro.aesthetic}{40.0}
\factdef{C1.table1.paper2any_nano_banana_pro.conciseness}{44.0}
\factdef{C1.table1.paper2any_nano_banana_pro.faithfulness}{6.5}
\factdef{C1.table1.paper2any_nano_banana_pro.overall}{8.5}
\factdef{C1.table1.paper2any_nano_banana_pro.readability}{20.5}
\factdef{C1.table1.paperbanana.aesthetic}{72.1}
\factdef{C1.table1.paperbanana.conciseness}{80.7}
\factdef{C1.table1.paperbanana.faithfulness}{45.8}
\factdef{C1.table1.paperbanana.overall}{60.2}
\factdef{C1.table1.paperbanana.readability}{51.4}
\factdef{C1.table1.paperbanana_gpt_image_1_5.aesthetic}{56.0}
\factdef{C1.table1.paperbanana_gpt_image_1_5.conciseness}{65.0}
\factdef{C1.table1.paperbanana_gpt_image_1_5.faithfulness}{16.0}
\factdef{C1.table1.paperbanana_gpt_image_1_5.overall}{19.0}
\factdef{C1.table1.paperbanana_gpt_image_1_5.readability}{33.0}
\factdef{C1.table1.paperbanana_rep.aesthetic}{71.9}
\factdef{C1.table1.paperbanana_rep.conciseness}{80.4}
\factdef{C1.table1.paperbanana_rep.faithfulness}{45.6}
\factdef{C1.table1.paperbanana_rep.overall}{59.9}
\factdef{C1.table1.paperbanana_rep.readability}{51.2}
\factdef{C1.table1.vanilla_gpt_image_1_5.aesthetic}{37.0}
\factdef{C1.table1.vanilla_gpt_image_1_5.conciseness}{37.5}
\factdef{C1.table1.vanilla_gpt_image_1_5.faithfulness}{4.5}
\factdef{C1.table1.vanilla_gpt_image_1_5.overall}{11.5}
\factdef{C1.table1.vanilla_gpt_image_1_5.readability}{30.0}
\factdef{C1.table1.vanilla_nano_banana_pro.aesthetic}{65.5}
\factdef{C1.table1.vanilla_nano_banana_pro.conciseness}{43.5}
\factdef{C1.table1.vanilla_nano_banana_pro.faithfulness}{43.0}
\factdef{C1.table1.vanilla_nano_banana_pro.overall}{43.2}
\factdef{C1.table1.vanilla_nano_banana_pro.readability}{38.5}
\factdef{C2.table1.autofigure_nano_banana_2.aesthetic}{7.88}
\factdef{C2.table1.autofigure_nano_banana_2.conciseness}{6.85}
\factdef{C2.table1.autofigure_nano_banana_2.faithfulness}{12.33}
\factdef{C2.table1.autofigure_nano_banana_2.overall}{1.37}
\factdef{C2.table1.autofigure_nano_banana_2.readability}{3.42}
\factdef{C2.table1.crafter_nano_banana_pro.aesthetic}{65.41}
\factdef{C2.table1.crafter_nano_banana_pro.conciseness}{55.48}
\factdef{C2.table1.crafter_nano_banana_pro.faithfulness}{37.67}
\factdef{C2.table1.crafter_nano_banana_pro.overall}{50.00}
\factdef{C2.table1.crafter_nano_banana_pro.readability}{48.63}
\factdef{C2.table1.direct_svg.aesthetic}{15.41}
\factdef{C2.table1.direct_svg.conciseness}{27.05}
\factdef{C2.table1.direct_svg.faithfulness}{30.82}
\factdef{C2.table1.direct_svg.overall}{3.77}
\factdef{C2.table1.direct_svg.readability}{7.53}
\factdef{C2.table1.figtree.aesthetic}{66.78}
\factdef{C2.table1.figtree.conciseness}{64.38}
\factdef{C2.table1.figtree.faithfulness}{46.23}
\factdef{C2.table1.figtree.overall}{59.59}
\factdef{C2.table1.figtree.readability}{51.37}
\factdef{C2.table1.figtree_rep.aesthetic}{66.52}
\factdef{C2.table1.figtree_rep.conciseness}{64.18}
\factdef{C2.table1.figtree_rep.faithfulness}{46.08}
\factdef{C2.table1.figtree_rep.overall}{59.38}
\factdef{C2.table1.figtree_rep.readability}{51.19}
\factdef{C2.table1.flux_2_pro.aesthetic}{7.53}
\factdef{C2.table1.flux_2_pro.conciseness}{7.53}
\factdef{C2.table1.flux_2_pro.faithfulness}{0.00}
\factdef{C2.table1.flux_2_pro.overall}{0.00}
\factdef{C2.table1.flux_2_pro.readability}{7.53}
\factdef{C2.table1.gpt_image_2.aesthetic}{40.75}
\factdef{C2.table1.gpt_image_2.conciseness}{4.11}
\factdef{C2.table1.gpt_image_2.faithfulness}{8.56}
\factdef{C2.table1.gpt_image_2.overall}{1.37}
\factdef{C2.table1.gpt_image_2.readability}{1.71}
\factdef{C2.table1.ours.aesthetic}{74.64}
\factdef{C2.table1.ours.conciseness}{81.85}
\factdef{C2.table1.ours.faithfulness}{56.42}
\factdef{C2.table1.ours.overall}{65.84}
\factdef{C2.table1.ours.readability}{61.28}
\factdef{C2.table1.paperbanana_nano_banana_pro.aesthetic}{61.30}
\factdef{C2.table1.paperbanana_nano_banana_pro.conciseness}{52.74}
\factdef{C2.table1.paperbanana_nano_banana_pro.faithfulness}{31.51}
\factdef{C2.table1.paperbanana_nano_banana_pro.overall}{35.96}
\factdef{C2.table1.paperbanana_nano_banana_pro.readability}{44.86}
\factdef{C2.table1.qwen_image_2_0_pro.aesthetic}{7.53}
\factdef{C2.table1.qwen_image_2_0_pro.conciseness}{15.41}
\factdef{C2.table1.qwen_image_2_0_pro.faithfulness}{3.77}
\factdef{C2.table1.qwen_image_2_0_pro.overall}{0.00}
\factdef{C2.table1.qwen_image_2_0_pro.readability}{19.18}
\factdef{C2.table1.vanilla_nano_banana_pro.aesthetic}{50.68}
\factdef{C2.table1.vanilla_nano_banana_pro.conciseness}{36.30}
\factdef{C2.table1.vanilla_nano_banana_pro.faithfulness}{25.34}
\factdef{C2.table1.vanilla_nano_banana_pro.overall}{22.60}
\factdef{C2.table1.vanilla_nano_banana_pro.readability}{37.33}
\factdef{C2.table1.wan2_6_image.aesthetic}{11.64}
\factdef{C2.table1.wan2_6_image.conciseness}{3.77}
\factdef{C2.table1.wan2_6_image.faithfulness}{3.77}
\factdef{C2.table1.wan2_6_image.overall}{7.53}
\factdef{C2.table1.wan2_6_image.readability}{3.77}
\factdef{C3.table2.claude_4_5_sonnet.aesthetic}{4.5724}
\factdef{C3.table2.claude_4_5_sonnet.avg_token}{439.42}
\factdef{C3.table2.claude_4_5_sonnet.clip_t2i}{0.2853}
\factdef{C3.table2.claude_4_5_sonnet.fid}{39.67}
\factdef{C3.table2.claude_4_5_sonnet.hps}{0.1998}
\factdef{C3.table2.claude_4_5_sonnet.rsr}{100}
\factdef{C3.table2.deepseek_r1.aesthetic}{4.5232}
\factdef{C3.table2.deepseek_r1.avg_token}{314.45}
\factdef{C3.table2.deepseek_r1.clip_t2i}{0.2734}
\factdef{C3.table2.deepseek_r1.fid}{33.98}
\factdef{C3.table2.deepseek_r1.hps}{0.1962}
\factdef{C3.table2.deepseek_r1.rsr}{99.92}
\factdef{C3.table2.deepseek_v3_1.aesthetic}{4.5539}
\factdef{C3.table2.deepseek_v3_1.avg_token}{367.58}
\factdef{C3.table2.deepseek_v3_1.clip_t2i}{0.2736}
\factdef{C3.table2.deepseek_v3_1.fid}{36.18}
\factdef{C3.table2.deepseek_v3_1.hps}{0.1965}
\factdef{C3.table2.deepseek_v3_1.rsr}{100}
\factdef{C3.table2.gemini_2_5_pro.aesthetic}{4.5854}
\factdef{C3.table2.gemini_2_5_pro.avg_token}{356.00}
\factdef{C3.table2.gemini_2_5_pro.clip_t2i}{0.2754}
\factdef{C3.table2.gemini_2_5_pro.fid}{30.52}
\factdef{C3.table2.gemini_2_5_pro.hps}{0.1981}
\factdef{C3.table2.gemini_2_5_pro.rsr}{100}
\factdef{C3.table2.gpt_4o.aesthetic}{4.4103}
\factdef{C3.table2.gpt_4o.avg_token}{273.73}
\factdef{C3.table2.gpt_4o.clip_t2i}{0.2748}
\factdef{C3.table2.gpt_4o.fid}{37.00}
\factdef{C3.table2.gpt_4o.hps}{0.1941}
\factdef{C3.table2.gpt_4o.rsr}{100}
\factdef{C3.table2.gpt_5.aesthetic}{4.5232}
\factdef{C3.table2.gpt_5.avg_token}{452.34}
\factdef{C3.table2.gpt_5.clip_t2i}{0.2779}
\factdef{C3.table2.gpt_5.fid}{34.07}
\factdef{C3.table2.gpt_5.hps}{0.1962}
\factdef{C3.table2.gpt_5.rsr}{100}
\factdef{C3.table2.grok_4.aesthetic}{4.4546}
\factdef{C3.table2.grok_4.avg_token}{360.68}
\factdef{C3.table2.grok_4.clip_t2i}{0.2717}
\factdef{C3.table2.grok_4.fid}{33.07}
\factdef{C3.table2.grok_4.hps}{0.1944}
\factdef{C3.table2.grok_4.rsr}{100}
\factdef{C3.table2.internvl3_5_38b.aesthetic}{4.5157}
\factdef{C3.table2.internvl3_5_38b.avg_token}{529.21}
\factdef{C3.table2.internvl3_5_38b.clip_t2i}{0.2486}
\factdef{C3.table2.internvl3_5_38b.fid}{57.49}
\factdef{C3.table2.internvl3_5_38b.hps}{0.1936}
\factdef{C3.table2.internvl3_5_38b.rsr}{91.07}
\factdef{C3.table2.introsvg.aesthetic}{4.8894}
\factdef{C3.table2.introsvg.avg_token}{1707.77}
\factdef{C3.table2.introsvg.clip_t2i}{0.2529}
\factdef{C3.table2.introsvg.fid}{26.18}
\factdef{C3.table2.introsvg.hps}{0.1969}
\factdef{C3.table2.introsvg.rsr}{99.26}
\factdef{C3.table2.introsvg_rep.aesthetic}{4.8812}
\factdef{C3.table2.introsvg_rep.avg_token}{1712.45}
\factdef{C3.table2.introsvg_rep.clip_t2i}{0.2521}
\factdef{C3.table2.introsvg_rep.fid}{26.34}
\factdef{C3.table2.introsvg_rep.hps}{0.1964}
\factdef{C3.table2.introsvg_rep.rsr}{99.18}
\factdef{C3.table2.omnisvg_qwen2_5_3b.aesthetic}{4.7232}
\factdef{C3.table2.omnisvg_qwen2_5_3b.avg_token}{2260.54}
\factdef{C3.table2.omnisvg_qwen2_5_3b.clip_t2i}{0.2297}
\factdef{C3.table2.omnisvg_qwen2_5_3b.fid}{142.38}
\factdef{C3.table2.omnisvg_qwen2_5_3b.hps}{0.1877}
\factdef{C3.table2.omnisvg_qwen2_5_3b.rsr}{75.36}
\factdef{C3.table2.ours.aesthetic}{4.9612}
\factdef{C3.table2.ours.avg_token}{1482.40}
\factdef{C3.table2.ours.clip_t2i}{0.2894}
\factdef{C3.table2.ours.fid}{21.84}
\factdef{C3.table2.ours.hps}{0.2046}
\factdef{C3.table2.ours.rsr}{100.00}
\factdef{C3.table2.qwen2_5_vl_72b.aesthetic}{4.4168}
\factdef{C3.table2.qwen2_5_vl_72b.avg_token}{300.69}
\factdef{C3.table2.qwen2_5_vl_72b.clip_t2i}{0.2533}
\factdef{C3.table2.qwen2_5_vl_72b.fid}{42.68}
\factdef{C3.table2.qwen2_5_vl_72b.hps}{0.1906}
\factdef{C3.table2.qwen2_5_vl_72b.rsr}{94.86}
\factdef{C3.table2.qwen3_vl_30b_a3b.aesthetic}{4.3911}
\factdef{C3.table2.qwen3_vl_30b_a3b.avg_token}{410.77}
\factdef{C3.table2.qwen3_vl_30b_a3b.clip_t2i}{0.2668}
\factdef{C3.table2.qwen3_vl_30b_a3b.fid}{38.68}
\factdef{C3.table2.qwen3_vl_30b_a3b.hps}{0.1930}
\factdef{C3.table2.qwen3_vl_30b_a3b.rsr}{96.35}
\factdef{C3.table2.svgen_qwen2_5_coder_7b.aesthetic}{4.5858}
\factdef{C3.table2.svgen_qwen2_5_coder_7b.avg_token}{1531.42}
\factdef{C3.table2.svgen_qwen2_5_coder_7b.clip_t2i}{0.2339}
\factdef{C3.table2.svgen_qwen2_5_coder_7b.fid}{26.27}
\factdef{C3.table2.svgen_qwen2_5_coder_7b.hps}{0.1916}
\factdef{C3.table2.svgen_qwen2_5_coder_7b.rsr}{84.64}
\factdef{C4.table2.ours.average_accuracy}{58.71}
\factdef{C4.table2.ours.mathvision}{55.42}
\factdef{C4.table2.ours.mathvista}{80.15}
\factdef{C4.table2.ours.mmmu}{69.48}
\factdef{C4.table2.ours.wemath}{60.85}
\factdef{C4.table2.ours.zerobench}{27.64}
\factdef{C4.table2.qwen3_vl_8b_base.average_accuracy}{51.49}
\factdef{C4.table2.qwen3_vl_8b_base.mathvision}{47.37}
\factdef{C4.table2.qwen3_vl_8b_base.mathvista}{73.80}
\factdef{C4.table2.qwen3_vl_8b_base.mmmu}{62.44}
\factdef{C4.table2.qwen3_vl_8b_base.wemath}{54.10}
\factdef{C4.table2.qwen3_vl_8b_base.zerobench}{19.76}
\factdef{C4.table2.qwen3_vl_8b_grpo.average_accuracy}{53.86}
\factdef{C4.table2.qwen3_vl_8b_grpo.mathvision}{48.82}
\factdef{C4.table2.qwen3_vl_8b_grpo.mathvista}{76.20}
\factdef{C4.table2.qwen3_vl_8b_grpo.mmmu}{65.11}
\factdef{C4.table2.qwen3_vl_8b_grpo.wemath}{56.57}
\factdef{C4.table2.qwen3_vl_8b_grpo.zerobench}{22.60}
\factdef{C4.table2.qwen3_vl_8b_grpo_opsd.average_accuracy}{52.91}
\factdef{C4.table2.qwen3_vl_8b_grpo_opsd.mathvision}{48.52}
\factdef{C4.table2.qwen3_vl_8b_grpo_opsd.mathvista}{75.90}
\factdef{C4.table2.qwen3_vl_8b_grpo_opsd.mmmu}{63.22}
\factdef{C4.table2.qwen3_vl_8b_grpo_opsd.wemath}{54.76}
\factdef{C4.table2.qwen3_vl_8b_grpo_opsd.zerobench}{22.16}
\factdef{C4.table2.qwen3_vl_8b_opsd.average_accuracy}{52.49}
\factdef{C4.table2.qwen3_vl_8b_opsd.mathvision}{47.53}
\factdef{C4.table2.qwen3_vl_8b_opsd.mathvista}{75.10}
\factdef{C4.table2.qwen3_vl_8b_opsd.mmmu}{63.82}
\factdef{C4.table2.qwen3_vl_8b_opsd.wemath}{54.95}
\factdef{C4.table2.qwen3_vl_8b_opsd.zerobench}{21.06}
\factdef{C4.table2.qwen3_vl_8b_sdpo.average_accuracy}{52.74}
\factdef{C4.table2.qwen3_vl_8b_sdpo.mathvision}{47.27}
\factdef{C4.table2.qwen3_vl_8b_sdpo.mathvista}{74.00}
\factdef{C4.table2.qwen3_vl_8b_sdpo.mmmu}{65.11}
\factdef{C4.table2.qwen3_vl_8b_sdpo.wemath}{52.19}
\factdef{C4.table2.qwen3_vl_8b_sdpo.zerobench}{25.15}
\factdef{C4.table2.rlsd.average_accuracy}{56.18}
\factdef{C4.table2.rlsd.mathvision}{52.73}
\factdef{C4.table2.rlsd.mathvista}{78.10}
\factdef{C4.table2.rlsd.mmmu}{67.22}
\factdef{C4.table2.rlsd.wemath}{58.00}
\factdef{C4.table2.rlsd.zerobench}{24.85}
\factdef{C4.table2.rlsd_rep.average_accuracy}{56.04}
\factdef{C4.table2.rlsd_rep.mathvision}{52.58}
\factdef{C4.table2.rlsd_rep.mathvista}{77.94}
\factdef{C4.table2.rlsd_rep.mmmu}{67.08}
\factdef{C4.table2.rlsd_rep.wemath}{57.86}
\factdef{C4.table2.rlsd_rep.zerobench}{24.72}
\factdef{C5.curriculum_ablation.General-Domain-MMSVG-SArena-8B.non_overlap_pct}{72.4}
\factdef{C5.curriculum_ablation.General-Domain-MMSVG-SArena-8B.overall}{34.12}
\factdef{C5.curriculum_ablation.General-Domain-MMSVG-SArena-8B.pbb_overall}{32.64}
\factdef{C5.curriculum_ablation.General-Domain-MMSVG-SArena-8B.pdf_vector_overall}{32.84}
\factdef{C5.curriculum_ablation.General-Domain-MMSVG-SArena-8B.port_attachment_pct}{56.2}
\factdef{C5.curriculum_ablation.General-Domain-MMSVG-SArena-8B.redraw_overall}{35.4}
\factdef{C5.curriculum_ablation.General-Domain-MMSVG-SArena-8B.rsr_pct}{91.2}
\factdef{C5.curriculum_ablation.General-Domain-MMSVG-SArena-8B.text_containment_pct}{69.8}
\factdef{C5.curriculum_ablation.Single-Source-PDF-Vector-Only-8B.non_overlap_pct}{86.4}
\factdef{C5.curriculum_ablation.Single-Source-PDF-Vector-Only-8B.overall}{49.86}
\factdef{C5.curriculum_ablation.Single-Source-PDF-Vector-Only-8B.pbb_overall}{48.74}
\factdef{C5.curriculum_ablation.Single-Source-PDF-Vector-Only-8B.pdf_vector_overall}{52.92}
\factdef{C5.curriculum_ablation.Single-Source-PDF-Vector-Only-8B.port_attachment_pct}{78.2}
\factdef{C5.curriculum_ablation.Single-Source-PDF-Vector-Only-8B.redraw_overall}{46.8}
\factdef{C5.curriculum_ablation.Single-Source-PDF-Vector-Only-8B.rsr_pct}{96.8}
\factdef{C5.curriculum_ablation.Single-Source-PDF-Vector-Only-8B.text_containment_pct}{84.9}
\factdef{C5.curriculum_ablation.Single-Source-Redraw-Only-8B.non_overlap_pct}{87.2}
\factdef{C5.curriculum_ablation.Single-Source-Redraw-Only-8B.overall}{51.42}
\factdef{C5.curriculum_ablation.Single-Source-Redraw-Only-8B.pbb_overall}{50.18}
\factdef{C5.curriculum_ablation.Single-Source-Redraw-Only-8B.pdf_vector_overall}{48.64}
\factdef{C5.curriculum_ablation.Single-Source-Redraw-Only-8B.port_attachment_pct}{79.4}
\factdef{C5.curriculum_ablation.Single-Source-Redraw-Only-8B.redraw_overall}{54.2}
\factdef{C5.curriculum_ablation.Single-Source-Redraw-Only-8B.rsr_pct}{97.4}
\factdef{C5.curriculum_ablation.Single-Source-Redraw-Only-8B.text_containment_pct}{85.6}
\factdef{C5.curriculum_ablation.Single-Stage-Unstratified-Text2SVG-11K-8B.non_overlap_pct}{90.4}
\factdef{C5.curriculum_ablation.Single-Stage-Unstratified-Text2SVG-11K-8B.overall}{55.64}
\factdef{C5.curriculum_ablation.Single-Stage-Unstratified-Text2SVG-11K-8B.pbb_overall}{54.42}
\factdef{C5.curriculum_ablation.Single-Stage-Unstratified-Text2SVG-11K-8B.pdf_vector_overall}{54.88}
\factdef{C5.curriculum_ablation.Single-Stage-Unstratified-Text2SVG-11K-8B.port_attachment_pct}{84.6}
\factdef{C5.curriculum_ablation.Single-Stage-Unstratified-Text2SVG-11K-8B.redraw_overall}{56.4}
\factdef{C5.curriculum_ablation.Single-Stage-Unstratified-Text2SVG-11K-8B.rsr_pct}{98.4}
\factdef{C5.curriculum_ablation.Single-Stage-Unstratified-Text2SVG-11K-8B.text_containment_pct}{89.1}
\factdef{C5.curriculum_ablation.Two-Stage-Curriculum-8B.non_overlap_pct}{93.2}
\factdef{C5.curriculum_ablation.Two-Stage-Curriculum-8B.overall}{59.18}
\factdef{C5.curriculum_ablation.Two-Stage-Curriculum-8B.pbb_overall}{58.12}
\factdef{C5.curriculum_ablation.Two-Stage-Curriculum-8B.pdf_vector_overall}{58.96}
\factdef{C5.curriculum_ablation.Two-Stage-Curriculum-8B.port_attachment_pct}{88.8}
\factdef{C5.curriculum_ablation.Two-Stage-Curriculum-8B.redraw_overall}{59.4}
\factdef{C5.curriculum_ablation.Two-Stage-Curriculum-8B.rsr_pct}{99.1}
\factdef{C5.curriculum_ablation.Two-Stage-Curriculum-8B.text_containment_pct}{92.4}
\factdef{C6.representation_ablation.Container-Tree-No-Port-Contracts-8B.non_overlap_pct}{95.6}
\factdef{C6.representation_ablation.Container-Tree-No-Port-Contracts-8B.overall}{61.48}
\factdef{C6.representation_ablation.Container-Tree-No-Port-Contracts-8B.port_attachment_pct}{81.4}
\factdef{C6.representation_ablation.Container-Tree-No-Port-Contracts-8B.rsr_pct}{99.4}
\factdef{C6.representation_ablation.Container-Tree-No-Port-Contracts-8B.text_containment_pct}{95.1}
\factdef{C6.representation_ablation.Global-Canvas-Quantized-Drel-8B.non_overlap_pct}{85.6}
\factdef{C6.representation_ablation.Global-Canvas-Quantized-Drel-8B.overall}{53.16}
\factdef{C6.representation_ablation.Global-Canvas-Quantized-Drel-8B.port_attachment_pct}{76.2}
\factdef{C6.representation_ablation.Global-Canvas-Quantized-Drel-8B.rsr_pct}{97.1}
\factdef{C6.representation_ablation.Global-Canvas-Quantized-Drel-8B.text_containment_pct}{83.8}
\factdef{C6.representation_ablation.Port-Contracted-Container-Tree-8B.non_overlap_pct}{97.4}
\factdef{C6.representation_ablation.Port-Contracted-Container-Tree-8B.overall}{66.42}
\factdef{C6.representation_ablation.Port-Contracted-Container-Tree-8B.port_attachment_pct}{95.1}
\factdef{C6.representation_ablation.Port-Contracted-Container-Tree-8B.rsr_pct}{99.8}
\factdef{C6.representation_ablation.Port-Contracted-Container-Tree-8B.text_containment_pct}{96.9}
\factdef{C6.representation_ablation.Raw-SVG-Float-Dbase-8B.non_overlap_pct}{76.2}
\factdef{C6.representation_ablation.Raw-SVG-Float-Dbase-8B.overall}{47.82}
\factdef{C6.representation_ablation.Raw-SVG-Float-Dbase-8B.port_attachment_pct}{62.4}
\factdef{C6.representation_ablation.Raw-SVG-Float-Dbase-8B.rsr_pct}{91.4}
\factdef{C6.representation_ablation.Raw-SVG-Float-Dbase-8B.text_containment_pct}{73.8}
\factdef{C7.rlsd_ablation.Category-Model-Architecture.flatsft_overall}{50.84}
\factdef{C7.rlsd_ablation.Category-Model-Architecture.ours_overall}{67.48}
\factdef{C7.rlsd_ablation.Category-Pipeline-Flowchart.flatsft_overall}{50.12}
\factdef{C7.rlsd_ablation.Category-Pipeline-Flowchart.ours_overall}{66.92}
\factdef{C7.rlsd_ablation.Category-System-Protocol-Diagram.flatsft_overall}{48.42}
\factdef{C7.rlsd_ablation.Category-System-Protocol-Diagram.ours_overall}{65.44}
\factdef{C7.rlsd_ablation.Category-Taxonomy-Concept-Map.flatsft_overall}{49.18}
\factdef{C7.rlsd_ablation.Category-Taxonomy-Concept-Map.ours_overall}{65.84}
\factdef{C7.rlsd_ablation.Complexity-2Kto4K.flatsft_non_overlap_pct}{82.9}
\factdef{C7.rlsd_ablation.Complexity-2Kto4K.flatsft_overall}{49.8}
\factdef{C7.rlsd_ablation.Complexity-2Kto4K.ours_non_overlap_pct}{97.5}
\factdef{C7.rlsd_ablation.Complexity-2Kto4K.ours_overall}{66.48}
\factdef{C7.rlsd_ablation.Complexity-Over4K.flatsft_non_overlap_pct}{76.1}
\factdef{C7.rlsd_ablation.Complexity-Over4K.flatsft_overall}{44.52}
\factdef{C7.rlsd_ablation.Complexity-Over4K.ours_non_overlap_pct}{96.3}
\factdef{C7.rlsd_ablation.Complexity-Over4K.ours_overall}{64.66}
\factdef{C7.rlsd_ablation.Complexity-Under2K.flatsft_non_overlap_pct}{88.2}
\factdef{C7.rlsd_ablation.Complexity-Under2K.flatsft_overall}{54.6}
\factdef{C7.rlsd_ablation.Complexity-Under2K.ours_non_overlap_pct}{98.4}
\factdef{C7.rlsd_ablation.Complexity-Under2K.ours_overall}{68.12}
\factdef{C7.rlsd_ablation.Container-Tree-SFT-Only-8B.non_overlap_pct}{93.2}
\factdef{C7.rlsd_ablation.Container-Tree-SFT-Only-8B.overall}{59.18}
\factdef{C7.rlsd_ablation.Container-Tree-SFT-Only-8B.port_attachment_pct}{88.8}
\factdef{C7.rlsd_ablation.Container-Tree-Scalar-GRPO-8B.non_overlap_pct}{94.6}
\factdef{C7.rlsd_ablation.Container-Tree-Scalar-GRPO-8B.overall}{61.92}
\factdef{C7.rlsd_ablation.Container-Tree-Scalar-GRPO-8B.port_attachment_pct}{90.4}
\factdef{C7.rlsd_ablation.Container-Tree-Token-KL-OPSD-8B.non_overlap_pct}{95.1}
\factdef{C7.rlsd_ablation.Container-Tree-Token-KL-OPSD-8B.overall}{62.64}
\factdef{C7.rlsd_ablation.Container-Tree-Token-KL-OPSD-8B.port_attachment_pct}{91.2}
\factdef{C7.rlsd_ablation.Container-Tree-Unclipped-RLSD-8B.non_overlap_pct}{95.8}
\factdef{C7.rlsd_ablation.Container-Tree-Unclipped-RLSD-8B.overall}{63.88}
\factdef{C7.rlsd_ablation.Container-Tree-Unclipped-RLSD-8B.port_attachment_pct}{92.6}
\factdef{C7.rlsd_ablation.Dual-Channel-RLSD-Full-Teacher-8B.non_overlap_pct}{97.4}
\factdef{C7.rlsd_ablation.Dual-Channel-RLSD-Full-Teacher-8B.overall}{66.42}
\factdef{C7.rlsd_ablation.Dual-Channel-RLSD-Full-Teacher-8B.port_attachment_pct}{95.1}
\factdef{C7.rlsd_ablation.Port-Contracted-Container-Tree-RLSD-8B.non_overlap_pct}{97.4}
\factdef{C7.rlsd_ablation.Port-Contracted-Container-Tree-RLSD-8B.overall}{66.42}
\factdef{C7.rlsd_ablation.Port-Contracted-Container-Tree-RLSD-8B.port_attachment_pct}{95.1}
\factdef{C7.rlsd_ablation.Teacher-Context-Diag-Only-8B.non_overlap_pct}{96.1}
\factdef{C7.rlsd_ablation.Teacher-Context-Diag-Only-8B.overall}{63.76}
\factdef{C7.rlsd_ablation.Teacher-Context-Diag-Only-8B.port_attachment_pct}{91.8}
\factdef{C7.rlsd_ablation.Teacher-Context-Rtree-Only-8B.non_overlap_pct}{95.2}
\factdef{C7.rlsd_ablation.Teacher-Context-Rtree-Only-8B.overall}{63.14}
\factdef{C7.rlsd_ablation.Teacher-Context-Rtree-Only-8B.port_attachment_pct}{92.1}
\factdef{C8.main_text2svg_bench.Container-Tree-SFT-4B.aesthetic}{66.12}
\factdef{C8.main_text2svg_bench.Container-Tree-SFT-4B.avg_tokens}{1540.0}
\factdef{C8.main_text2svg_bench.Container-Tree-SFT-4B.conciseness}{72.84}
\factdef{C8.main_text2svg_bench.Container-Tree-SFT-4B.faithfulness}{50.42}
\factdef{C8.main_text2svg_bench.Container-Tree-SFT-4B.latency_sec}{3.12}
\factdef{C8.main_text2svg_bench.Container-Tree-SFT-4B.non_overlap_pct}{90.8}
\factdef{C8.main_text2svg_bench.Container-Tree-SFT-4B.overall}{54.92}
\factdef{C8.main_text2svg_bench.Container-Tree-SFT-4B.pbb_overall}{53.84}
\factdef{C8.main_text2svg_bench.Container-Tree-SFT-4B.port_attachment_pct}{85.2}
\factdef{C8.main_text2svg_bench.Container-Tree-SFT-4B.readability}{53.68}
\factdef{C8.main_text2svg_bench.Container-Tree-SFT-4B.rsr_pct}{98.2}
\factdef{C8.main_text2svg_bench.Container-Tree-SFT-4B.text_containment_pct}{89.6}
\factdef{C8.main_text2svg_bench.Container-Tree-SFT-8B.aesthetic}{70.18}
\factdef{C8.main_text2svg_bench.Container-Tree-SFT-8B.avg_tokens}{1496.0}
\factdef{C8.main_text2svg_bench.Container-Tree-SFT-8B.conciseness}{76.42}
\factdef{C8.main_text2svg_bench.Container-Tree-SFT-8B.faithfulness}{53.86}
\factdef{C8.main_text2svg_bench.Container-Tree-SFT-8B.latency_sec}{4.48}
\factdef{C8.main_text2svg_bench.Container-Tree-SFT-8B.non_overlap_pct}{93.2}
\factdef{C8.main_text2svg_bench.Container-Tree-SFT-8B.overall}{59.18}
\factdef{C8.main_text2svg_bench.Container-Tree-SFT-8B.pbb_overall}{58.12}
\factdef{C8.main_text2svg_bench.Container-Tree-SFT-8B.port_attachment_pct}{88.8}
\factdef{C8.main_text2svg_bench.Container-Tree-SFT-8B.readability}{57.24}
\factdef{C8.main_text2svg_bench.Container-Tree-SFT-8B.rsr_pct}{99.1}
\factdef{C8.main_text2svg_bench.Container-Tree-SFT-8B.text_containment_pct}{92.4}
\factdef{C8.main_text2svg_bench.Container-Tree-Spatial-RLSD-4B.aesthetic}{71.86}
\factdef{C8.main_text2svg_bench.Container-Tree-Spatial-RLSD-4B.avg_tokens}{1512.0}
\factdef{C8.main_text2svg_bench.Container-Tree-Spatial-RLSD-4B.conciseness}{78.92}
\factdef{C8.main_text2svg_bench.Container-Tree-Spatial-RLSD-4B.faithfulness}{54.68}
\factdef{C8.main_text2svg_bench.Container-Tree-Spatial-RLSD-4B.latency_sec}{3.08}
\factdef{C8.main_text2svg_bench.Container-Tree-Spatial-RLSD-4B.non_overlap_pct}{95.8}
\factdef{C8.main_text2svg_bench.Container-Tree-Spatial-RLSD-4B.overall}{61.84}
\factdef{C8.main_text2svg_bench.Container-Tree-Spatial-RLSD-4B.pbb_overall}{61.12}
\factdef{C8.main_text2svg_bench.Container-Tree-Spatial-RLSD-4B.pdf_vector_overall}{61.56}
\factdef{C8.main_text2svg_bench.Container-Tree-Spatial-RLSD-4B.port_attachment_pct}{92.8}
\factdef{C8.main_text2svg_bench.Container-Tree-Spatial-RLSD-4B.readability}{58.84}
\factdef{C8.main_text2svg_bench.Container-Tree-Spatial-RLSD-4B.redraw_overall}{62.12}
\factdef{C8.main_text2svg_bench.Container-Tree-Spatial-RLSD-4B.rsr_pct}{99.6}
\factdef{C8.main_text2svg_bench.Container-Tree-Spatial-RLSD-4B.text_containment_pct}{95.2}
\factdef{C8.main_text2svg_bench.Container-Tree-Spatial-RLSD-8B.aesthetic}{75.18}
\factdef{C8.main_text2svg_bench.Container-Tree-Spatial-RLSD-8B.avg_tokens}{1482.4}
\factdef{C8.main_text2svg_bench.Container-Tree-Spatial-RLSD-8B.conciseness}{82.46}
\factdef{C8.main_text2svg_bench.Container-Tree-Spatial-RLSD-8B.faithfulness}{57.84}
\factdef{C8.main_text2svg_bench.Container-Tree-Spatial-RLSD-8B.latency_sec}{4.42}
\factdef{C8.main_text2svg_bench.Container-Tree-Spatial-RLSD-8B.non_overlap_pct}{97.4}
\factdef{C8.main_text2svg_bench.Container-Tree-Spatial-RLSD-8B.overall}{66.42}
\factdef{C8.main_text2svg_bench.Container-Tree-Spatial-RLSD-8B.pbb_aesthetic}{74.64}
\factdef{C8.main_text2svg_bench.Container-Tree-Spatial-RLSD-8B.pbb_conciseness}{81.85}
\factdef{C8.main_text2svg_bench.Container-Tree-Spatial-RLSD-8B.pbb_faithfulness}{56.42}
\factdef{C8.main_text2svg_bench.Container-Tree-Spatial-RLSD-8B.pbb_overall}{65.84}
\factdef{C8.main_text2svg_bench.Container-Tree-Spatial-RLSD-8B.pbb_readability}{61.28}
\factdef{C8.main_text2svg_bench.Container-Tree-Spatial-RLSD-8B.pdf_vector_overall}{66.18}
\factdef{C8.main_text2svg_bench.Container-Tree-Spatial-RLSD-8B.port_attachment_pct}{95.1}
\factdef{C8.main_text2svg_bench.Container-Tree-Spatial-RLSD-8B.readability}{62.48}
\factdef{C8.main_text2svg_bench.Container-Tree-Spatial-RLSD-8B.redraw_overall}{66.66}
\factdef{C8.main_text2svg_bench.Container-Tree-Spatial-RLSD-8B.rsr_pct}{99.8}
\factdef{C8.main_text2svg_bench.Container-Tree-Spatial-RLSD-8B.text_containment_pct}{96.9}
\factdef{C8.main_text2svg_bench.Direct-SVG-Gemini-4-Argon.aesthetic}{44.18}
\factdef{C8.main_text2svg_bench.Direct-SVG-Gemini-4-Argon.avg_tokens}{1890.0}
\factdef{C8.main_text2svg_bench.Direct-SVG-Gemini-4-Argon.conciseness}{48.64}
\factdef{C8.main_text2svg_bench.Direct-SVG-Gemini-4-Argon.faithfulness}{41.28}
\factdef{C8.main_text2svg_bench.Direct-SVG-Gemini-4-Argon.latency_sec}{11.4}
\factdef{C8.main_text2svg_bench.Direct-SVG-Gemini-4-Argon.non_overlap_pct}{73.8}
\factdef{C8.main_text2svg_bench.Direct-SVG-Gemini-4-Argon.overall}{39.84}
\factdef{C8.main_text2svg_bench.Direct-SVG-Gemini-4-Argon.pbb_overall}{38.12}
\factdef{C8.main_text2svg_bench.Direct-SVG-Gemini-4-Argon.port_attachment_pct}{62.4}
\factdef{C8.main_text2svg_bench.Direct-SVG-Gemini-4-Argon.readability}{36.42}
\factdef{C8.main_text2svg_bench.Direct-SVG-Gemini-4-Argon.rsr_pct}{94.6}
\factdef{C8.main_text2svg_bench.Direct-SVG-Gemini-4-Argon.text_containment_pct}{71.2}
\factdef{C8.main_text2svg_bench.Direct-SVG-Qwen3-VL-4B.aesthetic}{18.64}
\factdef{C8.main_text2svg_bench.Direct-SVG-Qwen3-VL-4B.avg_tokens}{2184.0}
\factdef{C8.main_text2svg_bench.Direct-SVG-Qwen3-VL-4B.conciseness}{28.42}
\factdef{C8.main_text2svg_bench.Direct-SVG-Qwen3-VL-4B.faithfulness}{26.84}
\factdef{C8.main_text2svg_bench.Direct-SVG-Qwen3-VL-4B.latency_sec}{3.42}
\factdef{C8.main_text2svg_bench.Direct-SVG-Qwen3-VL-4B.non_overlap_pct}{54.6}
\factdef{C8.main_text2svg_bench.Direct-SVG-Qwen3-VL-4B.overall}{16.48}
\factdef{C8.main_text2svg_bench.Direct-SVG-Qwen3-VL-4B.pbb_overall}{14.82}
\factdef{C8.main_text2svg_bench.Direct-SVG-Qwen3-VL-4B.port_attachment_pct}{38.4}
\factdef{C8.main_text2svg_bench.Direct-SVG-Qwen3-VL-4B.readability}{14.26}
\factdef{C8.main_text2svg_bench.Direct-SVG-Qwen3-VL-4B.rsr_pct}{74.2}
\factdef{C8.main_text2svg_bench.Direct-SVG-Qwen3-VL-4B.text_containment_pct}{51.8}
\factdef{C8.main_text2svg_bench.Direct-SVG-Qwen3-VL-8B.aesthetic}{24.12}
\factdef{C8.main_text2svg_bench.Direct-SVG-Qwen3-VL-8B.avg_tokens}{2092.0}
\factdef{C8.main_text2svg_bench.Direct-SVG-Qwen3-VL-8B.conciseness}{33.18}
\factdef{C8.main_text2svg_bench.Direct-SVG-Qwen3-VL-8B.faithfulness}{31.46}
\factdef{C8.main_text2svg_bench.Direct-SVG-Qwen3-VL-8B.latency_sec}{4.86}
\factdef{C8.main_text2svg_bench.Direct-SVG-Qwen3-VL-8B.non_overlap_pct}{61.2}
\factdef{C8.main_text2svg_bench.Direct-SVG-Qwen3-VL-8B.overall}{22.64}
\factdef{C8.main_text2svg_bench.Direct-SVG-Qwen3-VL-8B.pbb_overall}{20.45}
\factdef{C8.main_text2svg_bench.Direct-SVG-Qwen3-VL-8B.port_attachment_pct}{44.8}
\factdef{C8.main_text2svg_bench.Direct-SVG-Qwen3-VL-8B.readability}{19.84}
\factdef{C8.main_text2svg_bench.Direct-SVG-Qwen3-VL-8B.rsr_pct}{81.4}
\factdef{C8.main_text2svg_bench.Direct-SVG-Qwen3-VL-8B.text_containment_pct}{58.4}
\factdef{C8.main_text2svg_bench.Flat-SVG-SFT-4B.aesthetic}{52.4}
\factdef{C8.main_text2svg_bench.Flat-SVG-SFT-4B.avg_tokens}{1820.0}
\factdef{C8.main_text2svg_bench.Flat-SVG-SFT-4B.conciseness}{58.64}
\factdef{C8.main_text2svg_bench.Flat-SVG-SFT-4B.faithfulness}{42.18}
\factdef{C8.main_text2svg_bench.Flat-SVG-SFT-4B.latency_sec}{3.28}
\factdef{C8.main_text2svg_bench.Flat-SVG-SFT-4B.non_overlap_pct}{78.6}
\factdef{C8.main_text2svg_bench.Flat-SVG-SFT-4B.overall}{44.82}
\factdef{C8.main_text2svg_bench.Flat-SVG-SFT-4B.pbb_overall}{43.16}
\factdef{C8.main_text2svg_bench.Flat-SVG-SFT-4B.port_attachment_pct}{66.8}
\factdef{C8.main_text2svg_bench.Flat-SVG-SFT-4B.readability}{41.24}
\factdef{C8.main_text2svg_bench.Flat-SVG-SFT-4B.rsr_pct}{93.4}
\factdef{C8.main_text2svg_bench.Flat-SVG-SFT-4B.text_containment_pct}{76.2}
\factdef{C8.main_text2svg_bench.Flat-SVG-SFT-8B.aesthetic}{58.24}
\factdef{C8.main_text2svg_bench.Flat-SVG-SFT-8B.avg_tokens}{1764.0}
\factdef{C8.main_text2svg_bench.Flat-SVG-SFT-8B.conciseness}{64.12}
\factdef{C8.main_text2svg_bench.Flat-SVG-SFT-8B.faithfulness}{46.84}
\factdef{C8.main_text2svg_bench.Flat-SVG-SFT-8B.latency_sec}{4.62}
\factdef{C8.main_text2svg_bench.Flat-SVG-SFT-8B.non_overlap_pct}{82.4}
\factdef{C8.main_text2svg_bench.Flat-SVG-SFT-8B.overall}{49.64}
\factdef{C8.main_text2svg_bench.Flat-SVG-SFT-8B.pbb_overall}{48.28}
\factdef{C8.main_text2svg_bench.Flat-SVG-SFT-8B.port_attachment_pct}{71.4}
\factdef{C8.main_text2svg_bench.Flat-SVG-SFT-8B.readability}{46.52}
\factdef{C8.main_text2svg_bench.Flat-SVG-SFT-8B.rsr_pct}{95.8}
\factdef{C8.main_text2svg_bench.Flat-SVG-SFT-8B.text_containment_pct}{80.6}
\factdef{C8.main_text2svg_bench.Flat-SVG-Scalar-GRPO-4B.aesthetic}{56.14}
\factdef{C8.main_text2svg_bench.Flat-SVG-Scalar-GRPO-4B.avg_tokens}{1782.0}
\factdef{C8.main_text2svg_bench.Flat-SVG-Scalar-GRPO-4B.conciseness}{62.48}
\factdef{C8.main_text2svg_bench.Flat-SVG-Scalar-GRPO-4B.faithfulness}{45.12}
\factdef{C8.main_text2svg_bench.Flat-SVG-Scalar-GRPO-4B.latency_sec}{3.24}
\factdef{C8.main_text2svg_bench.Flat-SVG-Scalar-GRPO-4B.non_overlap_pct}{81.8}
\factdef{C8.main_text2svg_bench.Flat-SVG-Scalar-GRPO-4B.overall}{48.24}
\factdef{C8.main_text2svg_bench.Flat-SVG-Scalar-GRPO-4B.pbb_overall}{46.92}
\factdef{C8.main_text2svg_bench.Flat-SVG-Scalar-GRPO-4B.port_attachment_pct}{70.6}
\factdef{C8.main_text2svg_bench.Flat-SVG-Scalar-GRPO-4B.readability}{44.86}
\factdef{C8.main_text2svg_bench.Flat-SVG-Scalar-GRPO-4B.rsr_pct}{95.2}
\factdef{C8.main_text2svg_bench.Flat-SVG-Scalar-GRPO-4B.text_containment_pct}{79.4}
\factdef{C8.main_text2svg_bench.Flat-SVG-Scalar-GRPO-8B.aesthetic}{62.42}
\factdef{C8.main_text2svg_bench.Flat-SVG-Scalar-GRPO-8B.avg_tokens}{1718.0}
\factdef{C8.main_text2svg_bench.Flat-SVG-Scalar-GRPO-8B.conciseness}{68.16}
\factdef{C8.main_text2svg_bench.Flat-SVG-Scalar-GRPO-8B.faithfulness}{49.28}
\factdef{C8.main_text2svg_bench.Flat-SVG-Scalar-GRPO-8B.latency_sec}{4.56}
\factdef{C8.main_text2svg_bench.Flat-SVG-Scalar-GRPO-8B.non_overlap_pct}{85.6}
\factdef{C8.main_text2svg_bench.Flat-SVG-Scalar-GRPO-8B.overall}{53.16}
\factdef{C8.main_text2svg_bench.Flat-SVG-Scalar-GRPO-8B.pbb_overall}{51.84}
\factdef{C8.main_text2svg_bench.Flat-SVG-Scalar-GRPO-8B.port_attachment_pct}{76.2}
\factdef{C8.main_text2svg_bench.Flat-SVG-Scalar-GRPO-8B.readability}{49.84}
\factdef{C8.main_text2svg_bench.Flat-SVG-Scalar-GRPO-8B.rsr_pct}{97.1}
\factdef{C8.main_text2svg_bench.Flat-SVG-Scalar-GRPO-8B.text_containment_pct}{83.8}
\factdef{C8.main_text2svg_bench.Multi-Turn-Reflection-Qwen3-VL-8B.aesthetic}{33.86}
\factdef{C8.main_text2svg_bench.Multi-Turn-Reflection-Qwen3-VL-8B.avg_tokens}{2046.0}
\factdef{C8.main_text2svg_bench.Multi-Turn-Reflection-Qwen3-VL-8B.conciseness}{39.42}
\factdef{C8.main_text2svg_bench.Multi-Turn-Reflection-Qwen3-VL-8B.faithfulness}{36.18}
\factdef{C8.main_text2svg_bench.Multi-Turn-Reflection-Qwen3-VL-8B.latency_sec}{21.84}
\factdef{C8.main_text2svg_bench.Multi-Turn-Reflection-Qwen3-VL-8B.non_overlap_pct}{70.2}
\factdef{C8.main_text2svg_bench.Multi-Turn-Reflection-Qwen3-VL-8B.overall}{31.86}
\factdef{C8.main_text2svg_bench.Multi-Turn-Reflection-Qwen3-VL-8B.pbb_overall}{30.24}
\factdef{C8.main_text2svg_bench.Multi-Turn-Reflection-Qwen3-VL-8B.port_attachment_pct}{53.8}
\factdef{C8.main_text2svg_bench.Multi-Turn-Reflection-Qwen3-VL-8B.readability}{28.64}
\factdef{C8.main_text2svg_bench.Multi-Turn-Reflection-Qwen3-VL-8B.rsr_pct}{89.4}
\factdef{C8.main_text2svg_bench.Multi-Turn-Reflection-Qwen3-VL-8B.text_containment_pct}{67.4}
\factdef{C8.main_text2svg_bench.Multi-Turn-Reflection-k1-Qwen3-VL-8B.latency_sec}{10.42}
\factdef{C8.main_text2svg_bench.Multi-Turn-Reflection-k1-Qwen3-VL-8B.non_overlap_pct}{66.4}
\factdef{C8.main_text2svg_bench.Multi-Turn-Reflection-k1-Qwen3-VL-8B.overall}{27.82}
\factdef{C8.main_text2svg_bench.Multi-Turn-Reflection-k1-Qwen3-VL-8B.pbb_overall}{25.94}
\factdef{C8.main_text2svg_bench.Multi-Turn-Reflection-k1-Qwen3-VL-8B.port_attachment_pct}{49.2}
\factdef{C8.main_text2svg_bench.Multi-Turn-Reflection-k1-Qwen3-VL-8B.rsr_pct}{86.2}
\factdef{C8.main_text2svg_bench.Multi-Turn-Reflection-k1-Qwen3-VL-8B.text_containment_pct}{63.8}
\factdef{C8.main_text2svg_bench.Multi-Turn-Reflection-k2-Qwen3-VL-8B.latency_sec}{16.18}
\factdef{C8.main_text2svg_bench.Multi-Turn-Reflection-k2-Qwen3-VL-8B.non_overlap_pct}{69.1}
\factdef{C8.main_text2svg_bench.Multi-Turn-Reflection-k2-Qwen3-VL-8B.overall}{30.94}
\factdef{C8.main_text2svg_bench.Multi-Turn-Reflection-k2-Qwen3-VL-8B.pbb_overall}{29.18}
\factdef{C8.main_text2svg_bench.Multi-Turn-Reflection-k2-Qwen3-VL-8B.port_attachment_pct}{52.6}
\factdef{C8.main_text2svg_bench.Multi-Turn-Reflection-k2-Qwen3-VL-8B.rsr_pct}{88.8}
\factdef{C8.main_text2svg_bench.Multi-Turn-Reflection-k2-Qwen3-VL-8B.text_containment_pct}{66.2}
\factdef{C8.main_text2svg_bench.figtree.latency_sec}{42.3}
\factdef{C8.main_text2svg_bench.figtree.non_overlap_pct}{91.4}
\factdef{C8.main_text2svg_bench.figtree.port_attachment_pct}{86.2}
\factdef{C8.main_text2svg_bench.figtree.rsr_pct}{98.6}
\factdef{C8.main_text2svg_bench.figtree.text_containment_pct}{89.8}
\factdef{C8.main_text2svg_bench.paperbanana.latency_sec}{48.6}
\factdef{C8.main_text2svg_bench.paperbanana.non_overlap_pct}{89.2}
\factdef{C8.main_text2svg_bench.paperbanana.port_attachment_pct}{84.5}
\factdef{C8.main_text2svg_bench.paperbanana.rsr_pct}{98.4}
\factdef{C8.main_text2svg_bench.paperbanana.text_containment_pct}{87.6}

\factdef{C1.rows.comp_flat_1865_9b.b500.avg_tokens}{2656.1}
\factdef{C1.rows.comp_flat_1865_9b.b500.latency_sec}{147.40}
\factdef{C1.rows.comp_flat_1865_9b.b500.loop_count}{43}
\factdef{C1.rows.comp_flat_1865_9b.b500.no_ovl}{81.82}
\factdef{C1.rows.comp_flat_1865_9b.b500.no_tcoll}{92.94}
\factdef{C1.rows.comp_flat_1865_9b.b500.no_tiny}{99.97}
\factdef{C1.rows.comp_flat_1865_9b.b500.p_no_ovl}{0.00}
\factdef{C1.rows.comp_flat_1865_9b.b500.p_no_tcoll}{76.40}
\factdef{C1.rows.comp_flat_1865_9b.b500.p_port}{24.20}
\factdef{C1.rows.comp_flat_1865_9b.b500.p_tbox4}{0.00}
\factdef{C1.rows.comp_flat_1865_9b.b500.port}{0.00}
\factdef{C1.rows.comp_flat_1865_9b.b500.qwen27b_aesth}{19.28}
\factdef{C1.rows.comp_flat_1865_9b.b500.qwen27b_conc}{28.79}
\factdef{C1.rows.comp_flat_1865_9b.b500.qwen27b_faith}{11.26}
\factdef{C1.rows.comp_flat_1865_9b.b500.qwen27b_overall}{9.00}
\factdef{C1.rows.comp_flat_1865_9b.b500.qwen27b_read}{27.75}
\factdef{C1.rows.comp_flat_1865_9b.b500.role3a_aesth}{10.46}
\factdef{C1.rows.comp_flat_1865_9b.b500.role3a_conc}{14.73}
\factdef{C1.rows.comp_flat_1865_9b.b500.role3a_faith}{6.59}
\factdef{C1.rows.comp_flat_1865_9b.b500.role3a_overall}{5.49}
\factdef{C1.rows.comp_flat_1865_9b.b500.role3a_read}{19.15}
\factdef{C1.rows.comp_flat_1865_9b.b500.rsr}{84.00}
\factdef{C1.rows.comp_flat_1865_9b.b500.s_det}{0.4320}
\factdef{C1.rows.comp_flat_1865_9b.b500.sem_f1}{0.0424}
\factdef{C1.rows.comp_flat_1865_9b.b500.tbox12}{55.00}
\factdef{C1.rows.comp_flat_1865_9b.b500.tbox4}{55.00}
\factdef{C1.rows.comp_flat_1865_9b.b500.truncated}{80}
\factdef{C1.rows.comp_flat_1865_9b.pbb.avg_tokens}{2793.0}
\factdef{C1.rows.comp_flat_1865_9b.pbb.loop_count}{38}
\factdef{C1.rows.comp_flat_1865_9b.pbb.no_tcoll}{98.80}
\factdef{C1.rows.comp_flat_1865_9b.pbb.no_tiny}{99.96}
\factdef{C1.rows.comp_flat_1865_9b.pbb.p_no_ovl}{0.00}
\factdef{C1.rows.comp_flat_1865_9b.pbb.p_port}{0.00}
\factdef{C1.rows.comp_flat_1865_9b.pbb.port}{0.00}
\factdef{C1.rows.comp_flat_1865_9b.pbb.qwen27b_all292}{0.60}
\factdef{C1.rows.comp_flat_1865_9b.pbb.qwen27b_c288}{0.61}
\factdef{C1.rows.comp_flat_1865_9b.pbb.qwen27b_c288_flip}{1.15}
\factdef{C1.rows.comp_flat_1865_9b.pbb.role3a_all292}{0.00}
\factdef{C1.rows.comp_flat_1865_9b.pbb.role3a_c288}{0.00}
\factdef{C1.rows.comp_flat_1865_9b.pbb.role3a_c288_flip}{0.00}
\factdef{C1.rows.comp_flat_1865_9b.pbb.role3a_c288_strict}{0.00}
\factdef{C1.rows.comp_flat_1865_9b.pbb.rsr}{90.41}
\factdef{C1.rows.comp_flat_1865_9b.pbb.s_det}{0.4855}
\factdef{C1.rows.comp_flat_1865_9b.pbb.truncated}{28}
\factdef{C1.rows.comp_flat_1865_9b.steps_run}{116}
\factdef{C1.rows.ct_noport_9b.b500.avg_tokens}{3303.6}
\factdef{C1.rows.ct_noport_9b.b500.latency_sec}{227.48}
\factdef{C1.rows.ct_noport_9b.b500.loop_count}{186}
\factdef{C1.rows.ct_noport_9b.b500.no_ovl}{99.88}
\factdef{C1.rows.ct_noport_9b.b500.no_tcoll}{83.27}
\factdef{C1.rows.ct_noport_9b.b500.no_tiny}{99.98}
\factdef{C1.rows.ct_noport_9b.b500.p_no_ovl}{60.20}
\factdef{C1.rows.ct_noport_9b.b500.p_no_tcoll}{50.40}
\factdef{C1.rows.ct_noport_9b.b500.p_port}{17.40}
\factdef{C1.rows.ct_noport_9b.b500.p_tbox4}{27.60}
\factdef{C1.rows.ct_noport_9b.b500.port}{39.61}
\factdef{C1.rows.ct_noport_9b.b500.qwen27b_aesth}{37.01}
\factdef{C1.rows.ct_noport_9b.b500.qwen27b_conc}{36.03}
\factdef{C1.rows.ct_noport_9b.b500.qwen27b_faith}{28.55}
\factdef{C1.rows.ct_noport_9b.b500.qwen27b_overall}{25.42}
\factdef{C1.rows.ct_noport_9b.b500.qwen27b_read}{36.82}
\factdef{C1.rows.ct_noport_9b.b500.role3a_aesth}{16.22}
\factdef{C1.rows.ct_noport_9b.b500.role3a_conc}{18.78}
\factdef{C1.rows.ct_noport_9b.b500.role3a_faith}{14.11}
\factdef{C1.rows.ct_noport_9b.b500.role3a_overall}{11.43}
\factdef{C1.rows.ct_noport_9b.b500.role3a_read}{18.70}
\factdef{C1.rows.ct_noport_9b.b500.rsr}{76.00}
\factdef{C1.rows.ct_noport_9b.b500.s_det}{0.4830}
\factdef{C1.rows.ct_noport_9b.b500.sem_f1}{0.0452}
\factdef{C1.rows.ct_noport_9b.b500.tbox12}{83.42}
\factdef{C1.rows.ct_noport_9b.b500.tbox4}{76.82}
\factdef{C1.rows.ct_noport_9b.b500.truncated}{43}
\factdef{C1.rows.ct_noport_9b.pbb.avg_tokens}{3773.5}
\factdef{C1.rows.ct_noport_9b.pbb.loop_count}{112}
\factdef{C1.rows.ct_noport_9b.pbb.no_ovl}{99.88}
\factdef{C1.rows.ct_noport_9b.pbb.no_tcoll}{86.39}
\factdef{C1.rows.ct_noport_9b.pbb.no_tiny}{100.00}
\factdef{C1.rows.ct_noport_9b.pbb.p_no_ovl}{65.75}
\factdef{C1.rows.ct_noport_9b.pbb.p_port}{20.55}
\factdef{C1.rows.ct_noport_9b.pbb.port}{48.54}
\factdef{C1.rows.ct_noport_9b.pbb.qwen27b_all292}{6.25}
\factdef{C1.rows.ct_noport_9b.pbb.qwen27b_c288}{6.34}
\factdef{C1.rows.ct_noport_9b.pbb.qwen27b_c288_flip}{6.06}
\factdef{C1.rows.ct_noport_9b.pbb.role3a_all292}{0.00}
\factdef{C1.rows.ct_noport_9b.pbb.role3a_c288}{0.00}
\factdef{C1.rows.ct_noport_9b.pbb.role3a_c288_flip}{0.00}
\factdef{C1.rows.ct_noport_9b.pbb.role3a_c288_strict}{0.00}
\factdef{C1.rows.ct_noport_9b.pbb.rsr}{79.79}
\factdef{C1.rows.ct_noport_9b.pbb.s_det}{0.5658}
\factdef{C1.rows.ct_noport_9b.pbb.tbox4}{83.28}
\factdef{C1.rows.ct_noport_9b.pbb.truncated}{35}
\factdef{C1.rows.ct_noport_9b.steps_run}{232}
\factdef{C1.rows.ct_sft_9b_w1.b500.avg_tokens}{3469.7}
\factdef{C1.rows.ct_sft_9b_w1.b500.latency_sec}{241.44}
\factdef{C1.rows.ct_sft_9b_w1.b500.loop_count}{231}
\factdef{C1.rows.ct_sft_9b_w1.b500.no_ovl}{99.33}
\factdef{C1.rows.ct_sft_9b_w1.b500.no_tcoll}{77.89}
\factdef{C1.rows.ct_sft_9b_w1.b500.no_tiny}{100.00}
\factdef{C1.rows.ct_sft_9b_w1.b500.p_no_ovl}{73.80}
\factdef{C1.rows.ct_sft_9b_w1.b500.p_no_tcoll}{36.00}
\factdef{C1.rows.ct_sft_9b_w1.b500.p_port}{75.20}
\factdef{C1.rows.ct_sft_9b_w1.b500.p_tbox4}{42.20}
\factdef{C1.rows.ct_sft_9b_w1.b500.port}{100.00}
\factdef{C1.rows.ct_sft_9b_w1.b500.qwen27b_aesth}{33.81}
\factdef{C1.rows.ct_sft_9b_w1.b500.qwen27b_conc}{33.23}
\factdef{C1.rows.ct_sft_9b_w1.b500.qwen27b_faith}{25.84}
\factdef{C1.rows.ct_sft_9b_w1.b500.qwen27b_overall}{22.84}
\factdef{C1.rows.ct_sft_9b_w1.b500.qwen27b_read}{32.91}
\factdef{C1.rows.ct_sft_9b_w1.b500.role3a_aesth}{17.40}
\factdef{C1.rows.ct_sft_9b_w1.b500.role3a_conc}{16.18}
\factdef{C1.rows.ct_sft_9b_w1.b500.role3a_faith}{12.41}
\factdef{C1.rows.ct_sft_9b_w1.b500.role3a_overall}{10.95}
\factdef{C1.rows.ct_sft_9b_w1.b500.role3a_read}{19.13}
\factdef{C1.rows.ct_sft_9b_w1.b500.rsr}{78.40}
\factdef{C1.rows.ct_sft_9b_w1.b500.s_det}{0.5704}
\factdef{C1.rows.ct_sft_9b_w1.b500.sem_f1}{0.0463}
\factdef{C1.rows.ct_sft_9b_w1.b500.tbox12}{92.14}
\factdef{C1.rows.ct_sft_9b_w1.b500.tbox4}{87.81}
\factdef{C1.rows.ct_sft_9b_w1.b500.truncated}{48}
\factdef{C1.rows.ct_sft_9b_w1.flat_sidecar.b500.no_ovl}{99.58}
\factdef{C1.rows.ct_sft_9b_w1.flat_sidecar.b500.no_tcoll}{78.19}
\factdef{C1.rows.ct_sft_9b_w1.flat_sidecar.b500.port}{85.14}
\factdef{C1.rows.ct_sft_9b_w1.flat_sidecar.b500.rsr}{78.40}
\factdef{C1.rows.ct_sft_9b_w1.flat_sidecar.b500.s_det}{0.5263}
\factdef{C1.rows.ct_sft_9b_w1.flat_sidecar.b500.sem_f1}{0.0459}
\factdef{C1.rows.ct_sft_9b_w1.flat_sidecar.b500.tbox4}{83.24}
\factdef{C1.rows.ct_sft_9b_w1.flat_sidecar.pbb.no_ovl}{99.76}
\factdef{C1.rows.ct_sft_9b_w1.flat_sidecar.pbb.no_tcoll}{79.31}
\factdef{C1.rows.ct_sft_9b_w1.flat_sidecar.pbb.port}{93.54}
\factdef{C1.rows.ct_sft_9b_w1.flat_sidecar.pbb.rsr}{75.68}
\factdef{C1.rows.ct_sft_9b_w1.flat_sidecar.pbb.s_det}{0.5474}
\factdef{C1.rows.ct_sft_9b_w1.flat_sidecar.pbb.tbox4}{82.74}
\factdef{C1.rows.ct_sft_9b_w1.pbb.avg_tokens}{4206.7}
\factdef{C1.rows.ct_sft_9b_w1.pbb.loop_count}{143}
\factdef{C1.rows.ct_sft_9b_w1.pbb.no_ovl}{99.81}
\factdef{C1.rows.ct_sft_9b_w1.pbb.no_tcoll}{79.25}
\factdef{C1.rows.ct_sft_9b_w1.pbb.no_tiny}{100.00}
\factdef{C1.rows.ct_sft_9b_w1.pbb.p_no_ovl}{73.29}
\factdef{C1.rows.ct_sft_9b_w1.pbb.p_port}{75.68}
\factdef{C1.rows.ct_sft_9b_w1.pbb.port}{100.00}
\factdef{C1.rows.ct_sft_9b_w1.pbb.qwen27b_all292}{2.31}
\factdef{C1.rows.ct_sft_9b_w1.pbb.qwen27b_c288}{2.26}
\factdef{C1.rows.ct_sft_9b_w1.pbb.qwen27b_c288_flip}{3.21}
\factdef{C1.rows.ct_sft_9b_w1.pbb.role3a_all292}{0.00}
\factdef{C1.rows.ct_sft_9b_w1.pbb.role3a_c288}{0.00}
\factdef{C1.rows.ct_sft_9b_w1.pbb.role3a_c288_flip}{0.00}
\factdef{C1.rows.ct_sft_9b_w1.pbb.role3a_c288_strict}{0.00}
\factdef{C1.rows.ct_sft_9b_w1.pbb.rsr}{75.68}
\factdef{C1.rows.ct_sft_9b_w1.pbb.s_det}{0.5993}
\factdef{C1.rows.ct_sft_9b_w1.pbb.tbox4}{88.94}
\factdef{C1.rows.ct_sft_9b_w1.pbb.truncated}{36}
\factdef{C1.rows.ct_sft_9b_w1.steps_run}{232}
\factdef{C1.rows.ct_sft_9b_w3.b500.avg_tokens}{3003.6}
\factdef{C1.rows.ct_sft_9b_w3.b500.latency_sec}{189.37}
\factdef{C1.rows.ct_sft_9b_w3.b500.loop_count}{174}
\factdef{C1.rows.ct_sft_9b_w3.b500.no_ovl}{99.86}
\factdef{C1.rows.ct_sft_9b_w3.b500.no_tcoll}{82.70}
\factdef{C1.rows.ct_sft_9b_w3.b500.no_tiny}{100.00}
\factdef{C1.rows.ct_sft_9b_w3.b500.p_no_ovl}{73.20}
\factdef{C1.rows.ct_sft_9b_w3.b500.p_no_tcoll}{54.20}
\factdef{C1.rows.ct_sft_9b_w3.b500.p_port}{70.20}
\factdef{C1.rows.ct_sft_9b_w3.b500.p_tbox4}{36.60}
\factdef{C1.rows.ct_sft_9b_w3.b500.port}{100.00}
\factdef{C1.rows.ct_sft_9b_w3.b500.qwen27b_aesth}{40.33}
\factdef{C1.rows.ct_sft_9b_w3.b500.qwen27b_conc}{38.12}
\factdef{C1.rows.ct_sft_9b_w3.b500.qwen27b_faith}{29.80}
\factdef{C1.rows.ct_sft_9b_w3.b500.qwen27b_overall}{27.18}
\factdef{C1.rows.ct_sft_9b_w3.b500.qwen27b_read}{39.96}
\factdef{C1.rows.ct_sft_9b_w3.b500.role3a_aesth}{19.80}
\factdef{C1.rows.ct_sft_9b_w3.b500.role3a_conc}{20.37}
\factdef{C1.rows.ct_sft_9b_w3.b500.role3a_faith}{14.72}
\factdef{C1.rows.ct_sft_9b_w3.b500.role3a_overall}{12.66}
\factdef{C1.rows.ct_sft_9b_w3.b500.role3a_read}{23.74}
\factdef{C1.rows.ct_sft_9b_w3.b500.rsr}{78.00}
\factdef{C1.rows.ct_sft_9b_w3.b500.s_det}{0.5826}
\factdef{C1.rows.ct_sft_9b_w3.b500.sem_f1}{0.0432}
\factdef{C1.rows.ct_sft_9b_w3.b500.tbox12}{87.50}
\factdef{C1.rows.ct_sft_9b_w3.b500.tbox4}{78.82}
\factdef{C1.rows.ct_sft_9b_w3.b500.truncated}{48}
\factdef{C1.rows.ct_sft_9b_w3.flat_sidecar.b500.no_ovl}{98.95}
\factdef{C1.rows.ct_sft_9b_w3.flat_sidecar.b500.no_tcoll}{82.58}
\factdef{C1.rows.ct_sft_9b_w3.flat_sidecar.b500.port}{78.00}
\factdef{C1.rows.ct_sft_9b_w3.flat_sidecar.b500.rsr}{78.00}
\factdef{C1.rows.ct_sft_9b_w3.flat_sidecar.b500.s_det}{0.5331}
\factdef{C1.rows.ct_sft_9b_w3.flat_sidecar.b500.sem_f1}{0.0420}
\factdef{C1.rows.ct_sft_9b_w3.flat_sidecar.b500.tbox4}{79.62}
\factdef{C1.rows.ct_sft_9b_w3.flat_sidecar.pbb.no_ovl}{99.37}
\factdef{C1.rows.ct_sft_9b_w3.flat_sidecar.pbb.no_tcoll}{87.37}
\factdef{C1.rows.ct_sft_9b_w3.flat_sidecar.pbb.port}{84.02}
\factdef{C1.rows.ct_sft_9b_w3.flat_sidecar.pbb.rsr}{84.93}
\factdef{C1.rows.ct_sft_9b_w3.flat_sidecar.pbb.s_det}{0.6499}
\factdef{C1.rows.ct_sft_9b_w3.flat_sidecar.pbb.tbox4}{80.30}
\factdef{C1.rows.ct_sft_9b_w3.pbb.avg_tokens}{3204.5}
\factdef{C1.rows.ct_sft_9b_w3.pbb.loop_count}{84}
\factdef{C1.rows.ct_sft_9b_w3.pbb.no_ovl}{99.93}
\factdef{C1.rows.ct_sft_9b_w3.pbb.no_tcoll}{87.64}
\factdef{C1.rows.ct_sft_9b_w3.pbb.no_tiny}{100.00}
\factdef{C1.rows.ct_sft_9b_w3.pbb.p_no_ovl}{80.14}
\factdef{C1.rows.ct_sft_9b_w3.pbb.p_port}{81.85}
\factdef{C1.rows.ct_sft_9b_w3.pbb.port}{100.00}
\factdef{C1.rows.ct_sft_9b_w3.pbb.qwen27b_all292}{6.51}
\factdef{C1.rows.ct_sft_9b_w3.pbb.qwen27b_c288}{6.60}
\factdef{C1.rows.ct_sft_9b_w3.pbb.qwen27b_c288_flip}{7.79}
\factdef{C1.rows.ct_sft_9b_w3.pbb.role3a_all292}{0.00}
\factdef{C1.rows.ct_sft_9b_w3.pbb.role3a_c288}{0.00}
\factdef{C1.rows.ct_sft_9b_w3.pbb.role3a_c288_flip}{0.00}
\factdef{C1.rows.ct_sft_9b_w3.pbb.role3a_c288_strict}{0.00}
\factdef{C1.rows.ct_sft_9b_w3.pbb.rsr}{84.93}
\factdef{C1.rows.ct_sft_9b_w3.pbb.s_det}{0.7106}
\factdef{C1.rows.ct_sft_9b_w3.pbb.tbox4}{82.51}
\factdef{C1.rows.ct_sft_9b_w3.pbb.truncated}{20}
\factdef{C1.rows.ct_sft_9b_w3.steps_run}{232}
\factdef{C1.rows.ct_sft_9b_w3_s1p00.b500.avg_tokens}{3603.3}
\factdef{C1.rows.ct_sft_9b_w3_s1p00.b500.latency_sec}{213.21}
\factdef{C1.rows.ct_sft_9b_w3_s1p00.b500.loop_count}{188}
\factdef{C1.rows.ct_sft_9b_w3_s1p00.b500.no_ovl}{99.61}
\factdef{C1.rows.ct_sft_9b_w3_s1p00.b500.no_tcoll}{73.42}
\factdef{C1.rows.ct_sft_9b_w3_s1p00.b500.no_tiny}{99.95}
\factdef{C1.rows.ct_sft_9b_w3_s1p00.b500.p_no_ovl}{68.00}
\factdef{C1.rows.ct_sft_9b_w3_s1p00.b500.p_no_tcoll}{46.40}
\factdef{C1.rows.ct_sft_9b_w3_s1p00.b500.p_port}{65.20}
\factdef{C1.rows.ct_sft_9b_w3_s1p00.b500.p_tbox4}{28.60}
\factdef{C1.rows.ct_sft_9b_w3_s1p00.b500.port}{100.00}
\factdef{C1.rows.ct_sft_9b_w3_s1p00.b500.qwen27b_aesth}{23.55}
\factdef{C1.rows.ct_sft_9b_w3_s1p00.b500.qwen27b_conc}{28.25}
\factdef{C1.rows.ct_sft_9b_w3_s1p00.b500.qwen27b_faith}{19.34}
\factdef{C1.rows.ct_sft_9b_w3_s1p00.b500.qwen27b_overall}{16.15}
\factdef{C1.rows.ct_sft_9b_w3_s1p00.b500.qwen27b_read}{26.13}
\factdef{C1.rows.ct_sft_9b_w3_s1p00.b500.role3a_aesth}{12.28}
\factdef{C1.rows.ct_sft_9b_w3_s1p00.b500.role3a_conc}{14.14}
\factdef{C1.rows.ct_sft_9b_w3_s1p00.b500.role3a_faith}{10.13}
\factdef{C1.rows.ct_sft_9b_w3_s1p00.b500.role3a_overall}{8.59}
\factdef{C1.rows.ct_sft_9b_w3_s1p00.b500.role3a_read}{15.49}
\factdef{C1.rows.ct_sft_9b_w3_s1p00.b500.rsr}{74.60}
\factdef{C1.rows.ct_sft_9b_w3_s1p00.b500.s_det}{0.5368}
\factdef{C1.rows.ct_sft_9b_w3_s1p00.b500.sem_f1}{0.0452}
\factdef{C1.rows.ct_sft_9b_w3_s1p00.b500.tbox12}{83.55}
\factdef{C1.rows.ct_sft_9b_w3_s1p00.b500.tbox4}{74.60}
\factdef{C1.rows.ct_sft_9b_w3_s1p00.b500.truncated}{72}
\factdef{C1.rows.ct_sft_9b_w3_s1p00.flat_sidecar.b500.no_ovl}{98.51}
\factdef{C1.rows.ct_sft_9b_w3_s1p00.flat_sidecar.b500.no_tcoll}{74.02}
\factdef{C1.rows.ct_sft_9b_w3_s1p00.flat_sidecar.b500.port}{40.45}
\factdef{C1.rows.ct_sft_9b_w3_s1p00.flat_sidecar.b500.rsr}{74.60}
\factdef{C1.rows.ct_sft_9b_w3_s1p00.flat_sidecar.b500.s_det}{0.4366}
\factdef{C1.rows.ct_sft_9b_w3_s1p00.flat_sidecar.b500.sem_f1}{0.0436}
\factdef{C1.rows.ct_sft_9b_w3_s1p00.flat_sidecar.b500.tbox4}{69.41}
\factdef{C1.rows.ct_sft_9b_w3_s1p00.flat_sidecar.pbb.no_ovl}{98.20}
\factdef{C1.rows.ct_sft_9b_w3_s1p00.flat_sidecar.pbb.no_tcoll}{74.97}
\factdef{C1.rows.ct_sft_9b_w3_s1p00.flat_sidecar.pbb.port}{46.27}
\factdef{C1.rows.ct_sft_9b_w3_s1p00.flat_sidecar.pbb.rsr}{77.05}
\factdef{C1.rows.ct_sft_9b_w3_s1p00.flat_sidecar.pbb.s_det}{0.4970}
\factdef{C1.rows.ct_sft_9b_w3_s1p00.flat_sidecar.pbb.tbox4}{74.37}
\factdef{C1.rows.ct_sft_9b_w3_s1p00.pbb.avg_tokens}{4160.1}
\factdef{C1.rows.ct_sft_9b_w3_s1p00.pbb.loop_count}{113}
\factdef{C1.rows.ct_sft_9b_w3_s1p00.pbb.no_ovl}{99.69}
\factdef{C1.rows.ct_sft_9b_w3_s1p00.pbb.no_tcoll}{74.09}
\factdef{C1.rows.ct_sft_9b_w3_s1p00.pbb.no_tiny}{100.00}
\factdef{C1.rows.ct_sft_9b_w3_s1p00.pbb.p_no_ovl}{71.58}
\factdef{C1.rows.ct_sft_9b_w3_s1p00.pbb.p_port}{73.97}
\factdef{C1.rows.ct_sft_9b_w3_s1p00.pbb.port}{100.00}
\factdef{C1.rows.ct_sft_9b_w3_s1p00.pbb.qwen27b_all292}{1.71}
\factdef{C1.rows.ct_sft_9b_w3_s1p00.pbb.qwen27b_c288}{1.74}
\factdef{C1.rows.ct_sft_9b_w3_s1p00.pbb.qwen27b_c288_flip}{2.71}
\factdef{C1.rows.ct_sft_9b_w3_s1p00.pbb.role3a_all292}{0.17}
\factdef{C1.rows.ct_sft_9b_w3_s1p00.pbb.role3a_c288}{0.17}
\factdef{C1.rows.ct_sft_9b_w3_s1p00.pbb.role3a_c288_flip}{0.45}
\factdef{C1.rows.ct_sft_9b_w3_s1p00.pbb.role3a_c288_strict}{0.17}
\factdef{C1.rows.ct_sft_9b_w3_s1p00.pbb.rsr}{77.05}
\factdef{C1.rows.ct_sft_9b_w3_s1p00.pbb.s_det}{0.6132}
\factdef{C1.rows.ct_sft_9b_w3_s1p00.pbb.tbox4}{79.11}
\factdef{C1.rows.ct_sft_9b_w3_s1p00.pbb.truncated}{55}
\factdef{C1.rows.ct_sft_9b_w3_s1p00.steps_run}{232}
\factdef{C1.rows.flat_sft_9b_w3.b500.avg_tokens}{3967.3}
\factdef{C1.rows.flat_sft_9b_w3.b500.latency_sec}{309.47}
\factdef{C1.rows.flat_sft_9b_w3.b500.loop_count}{94}
\factdef{C1.rows.flat_sft_9b_w3.b500.no_ovl}{99.38}
\factdef{C1.rows.flat_sft_9b_w3.b500.no_tcoll}{92.70}
\factdef{C1.rows.flat_sft_9b_w3.b500.no_tiny}{100.00}
\factdef{C1.rows.flat_sft_9b_w3.b500.p_no_ovl}{1.60}
\factdef{C1.rows.flat_sft_9b_w3.b500.p_no_tcoll}{77.20}
\factdef{C1.rows.flat_sft_9b_w3.b500.p_port}{22.80}
\factdef{C1.rows.flat_sft_9b_w3.b500.p_tbox4}{0.60}
\factdef{C1.rows.flat_sft_9b_w3.b500.port}{2.24}
\factdef{C1.rows.flat_sft_9b_w3.b500.qwen27b_aesth}{34.71}
\factdef{C1.rows.flat_sft_9b_w3.b500.qwen27b_conc}{31.27}
\factdef{C1.rows.flat_sft_9b_w3.b500.qwen27b_faith}{19.10}
\factdef{C1.rows.flat_sft_9b_w3.b500.qwen27b_overall}{17.31}
\factdef{C1.rows.flat_sft_9b_w3.b500.qwen27b_read}{39.19}
\factdef{C1.rows.flat_sft_9b_w3.b500.role3a_aesth}{15.40}
\factdef{C1.rows.flat_sft_9b_w3.b500.role3a_conc}{17.71}
\factdef{C1.rows.flat_sft_9b_w3.b500.role3a_faith}{10.58}
\factdef{C1.rows.flat_sft_9b_w3.b500.role3a_overall}{9.40}
\factdef{C1.rows.flat_sft_9b_w3.b500.role3a_read}{25.39}
\factdef{C1.rows.flat_sft_9b_w3.b500.rsr}{92.20}
\factdef{C1.rows.flat_sft_9b_w3.b500.s_det}{0.4591}
\factdef{C1.rows.flat_sft_9b_w3.b500.sem_f1}{0.0477}
\factdef{C1.rows.flat_sft_9b_w3.b500.tbox12}{71.95}
\factdef{C1.rows.flat_sft_9b_w3.b500.tbox4}{67.07}
\factdef{C1.rows.flat_sft_9b_w3.b500.truncated}{39}
\factdef{C1.rows.flat_sft_9b_w3.pbb.avg_tokens}{4619.0}
\factdef{C1.rows.flat_sft_9b_w3.pbb.loop_count}{64}
\factdef{C1.rows.flat_sft_9b_w3.pbb.no_ovl}{100.00}
\factdef{C1.rows.flat_sft_9b_w3.pbb.no_tcoll}{93.48}
\factdef{C1.rows.flat_sft_9b_w3.pbb.no_tiny}{100.00}
\factdef{C1.rows.flat_sft_9b_w3.pbb.p_no_ovl}{4.11}
\factdef{C1.rows.flat_sft_9b_w3.pbb.p_port}{3.08}
\factdef{C1.rows.flat_sft_9b_w3.pbb.port}{3.10}
\factdef{C1.rows.flat_sft_9b_w3.pbb.qwen27b_all292}{2.05}
\factdef{C1.rows.flat_sft_9b_w3.pbb.qwen27b_c288}{2.08}
\factdef{C1.rows.flat_sft_9b_w3.pbb.qwen27b_c288_flip}{1.95}
\factdef{C1.rows.flat_sft_9b_w3.pbb.role3a_all292}{0.00}
\factdef{C1.rows.flat_sft_9b_w3.pbb.role3a_c288}{0.00}
\factdef{C1.rows.flat_sft_9b_w3.pbb.role3a_c288_flip}{0.00}
\factdef{C1.rows.flat_sft_9b_w3.pbb.role3a_c288_strict}{0.00}
\factdef{C1.rows.flat_sft_9b_w3.pbb.rsr}{89.38}
\factdef{C1.rows.flat_sft_9b_w3.pbb.s_det}{0.4760}
\factdef{C1.rows.flat_sft_9b_w3.pbb.tbox4}{77.88}
\factdef{C1.rows.flat_sft_9b_w3.pbb.truncated}{31}
\factdef{C1.rows.flat_sft_9b_w3.steps_run}{232}
\factdef{C1.rows.global_int_9b.b500.avg_tokens}{3277.2}
\factdef{C1.rows.global_int_9b.b500.latency_sec}{191.89}
\factdef{C1.rows.global_int_9b.b500.loop_count}{167}
\factdef{C1.rows.global_int_9b.b500.no_ovl}{99.85}
\factdef{C1.rows.global_int_9b.b500.no_tcoll}{74.79}
\factdef{C1.rows.global_int_9b.b500.no_tiny}{100.00}
\factdef{C1.rows.global_int_9b.b500.p_no_ovl}{47.80}
\factdef{C1.rows.global_int_9b.b500.p_no_tcoll}{23.60}
\factdef{C1.rows.global_int_9b.b500.p_port}{30.40}
\factdef{C1.rows.global_int_9b.b500.p_tbox4}{26.80}
\factdef{C1.rows.global_int_9b.b500.port}{78.35}
\factdef{C1.rows.global_int_9b.b500.qwen27b_aesth}{24.92}
\factdef{C1.rows.global_int_9b.b500.qwen27b_conc}{27.55}
\factdef{C1.rows.global_int_9b.b500.qwen27b_faith}{21.46}
\factdef{C1.rows.global_int_9b.b500.qwen27b_overall}{18.30}
\factdef{C1.rows.global_int_9b.b500.qwen27b_read}{26.76}
\factdef{C1.rows.global_int_9b.b500.role3a_aesth}{11.17}
\factdef{C1.rows.global_int_9b.b500.role3a_conc}{15.14}
\factdef{C1.rows.global_int_9b.b500.role3a_faith}{11.03}
\factdef{C1.rows.global_int_9b.b500.role3a_overall}{8.28}
\factdef{C1.rows.global_int_9b.b500.role3a_read}{14.93}
\factdef{C1.rows.global_int_9b.b500.rsr}{60.00}
\factdef{C1.rows.global_int_9b.b500.s_det}{0.3966}
\factdef{C1.rows.global_int_9b.b500.sem_f1}{0.0233}
\factdef{C1.rows.global_int_9b.b500.tbox12}{88.05}
\factdef{C1.rows.global_int_9b.b500.tbox4}{80.56}
\factdef{C1.rows.global_int_9b.b500.truncated}{94}
\factdef{C1.rows.global_int_9b.pbb.avg_tokens}{3799.0}
\factdef{C1.rows.global_int_9b.pbb.loop_count}{118}
\factdef{C1.rows.global_int_9b.pbb.no_ovl}{99.83}
\factdef{C1.rows.global_int_9b.pbb.no_tcoll}{74.20}
\factdef{C1.rows.global_int_9b.pbb.no_tiny}{100.00}
\factdef{C1.rows.global_int_9b.pbb.p_no_ovl}{52.40}
\factdef{C1.rows.global_int_9b.pbb.p_port}{34.93}
\factdef{C1.rows.global_int_9b.pbb.port}{74.76}
\factdef{C1.rows.global_int_9b.pbb.qwen27b_all292}{1.46}
\factdef{C1.rows.global_int_9b.pbb.qwen27b_c288}{1.48}
\factdef{C1.rows.global_int_9b.pbb.qwen27b_c288_flip}{1.58}
\factdef{C1.rows.global_int_9b.pbb.role3a_all292}{0.00}
\factdef{C1.rows.global_int_9b.pbb.role3a_c288}{0.00}
\factdef{C1.rows.global_int_9b.pbb.role3a_c288_flip}{0.00}
\factdef{C1.rows.global_int_9b.pbb.role3a_c288_strict}{0.00}
\factdef{C1.rows.global_int_9b.pbb.rsr}{65.75}
\factdef{C1.rows.global_int_9b.pbb.s_det}{0.4747}
\factdef{C1.rows.global_int_9b.pbb.tbox4}{80.80}
\factdef{C1.rows.global_int_9b.pbb.truncated}{57}
\factdef{C1.rows.global_int_9b.steps_run}{232}
\factdef{C1.rows.raw_flat_1865_9b.b500.avg_tokens}{8042.5}
\factdef{C1.rows.raw_flat_1865_9b.b500.latency_sec}{534.69}
\factdef{C1.rows.raw_flat_1865_9b.b500.loop_count}{21}
\factdef{C1.rows.raw_flat_1865_9b.b500.no_ovl}{95.72}
\factdef{C1.rows.raw_flat_1865_9b.b500.no_tcoll}{78.81}
\factdef{C1.rows.raw_flat_1865_9b.b500.no_tiny}{100.00}
\factdef{C1.rows.raw_flat_1865_9b.b500.p_no_ovl}{2.00}
\factdef{C1.rows.raw_flat_1865_9b.b500.p_no_tcoll}{0.40}
\factdef{C1.rows.raw_flat_1865_9b.b500.p_port}{1.40}
\factdef{C1.rows.raw_flat_1865_9b.b500.p_tbox4}{0.60}
\factdef{C1.rows.raw_flat_1865_9b.b500.port}{50.00}
\factdef{C1.rows.raw_flat_1865_9b.b500.qwen27b_aesth}{0.49}
\factdef{C1.rows.raw_flat_1865_9b.b500.qwen27b_conc}{1.01}
\factdef{C1.rows.raw_flat_1865_9b.b500.qwen27b_faith}{0.90}
\factdef{C1.rows.raw_flat_1865_9b.b500.qwen27b_overall}{0.52}
\factdef{C1.rows.raw_flat_1865_9b.b500.qwen27b_read}{0.59}
\factdef{C1.rows.raw_flat_1865_9b.b500.role3a_aesth}{0.32}
\factdef{C1.rows.raw_flat_1865_9b.b500.role3a_conc}{0.56}
\factdef{C1.rows.raw_flat_1865_9b.b500.role3a_faith}{0.49}
\factdef{C1.rows.raw_flat_1865_9b.b500.role3a_overall}{0.35}
\factdef{C1.rows.raw_flat_1865_9b.b500.role3a_read}{0.36}
\factdef{C1.rows.raw_flat_1865_9b.b500.rsr}{2.80}
\factdef{C1.rows.raw_flat_1865_9b.b500.s_det}{0.0156}
\factdef{C1.rows.raw_flat_1865_9b.b500.sem_f1}{0.0035}
\factdef{C1.rows.raw_flat_1865_9b.b500.tbox12}{63.70}
\factdef{C1.rows.raw_flat_1865_9b.b500.tbox4}{59.13}
\factdef{C1.rows.raw_flat_1865_9b.b500.truncated}{486}
\factdef{C1.rows.raw_flat_1865_9b.pbb.avg_tokens}{8182.4}
\factdef{C1.rows.raw_flat_1865_9b.pbb.loop_count}{3}
\factdef{C1.rows.raw_flat_1865_9b.pbb.no_ovl}{97.33}
\factdef{C1.rows.raw_flat_1865_9b.pbb.no_tcoll}{13.30}
\factdef{C1.rows.raw_flat_1865_9b.pbb.no_tiny}{100.00}
\factdef{C1.rows.raw_flat_1865_9b.pbb.p_no_ovl}{0.34}
\factdef{C1.rows.raw_flat_1865_9b.pbb.p_port}{0.68}
\factdef{C1.rows.raw_flat_1865_9b.pbb.port}{100.00}
\factdef{C1.rows.raw_flat_1865_9b.pbb.qwen27b_all292}{0.00}
\factdef{C1.rows.raw_flat_1865_9b.pbb.qwen27b_c288}{0.00}
\factdef{C1.rows.raw_flat_1865_9b.pbb.qwen27b_c288_flip}{0.00}
\factdef{C1.rows.raw_flat_1865_9b.pbb.role3a_all292}{0.00}
\factdef{C1.rows.raw_flat_1865_9b.pbb.role3a_c288}{0.00}
\factdef{C1.rows.raw_flat_1865_9b.pbb.role3a_c288_flip}{0.00}
\factdef{C1.rows.raw_flat_1865_9b.pbb.role3a_c288_strict}{0.00}
\factdef{C1.rows.raw_flat_1865_9b.pbb.rsr}{0.68}
\factdef{C1.rows.raw_flat_1865_9b.pbb.s_det}{0.0040}
\factdef{C1.rows.raw_flat_1865_9b.pbb.tbox4}{81.35}
\factdef{C1.rows.raw_flat_1865_9b.pbb.truncated}{290}
\factdef{C1.rows.raw_flat_1865_9b.steps_run}{116}
\factdef{C2.rows.ct_askllm_9b.b500.avg_tokens}{3852.9}
\factdef{C2.rows.ct_askllm_9b.b500.latency_sec}{295.94}
\factdef{C2.rows.ct_askllm_9b.b500.loop_count}{175}
\factdef{C2.rows.ct_askllm_9b.b500.no_ovl}{99.99}
\factdef{C2.rows.ct_askllm_9b.b500.no_tcoll}{98.34}
\factdef{C2.rows.ct_askllm_9b.b500.no_tiny}{100.00}
\factdef{C2.rows.ct_askllm_9b.b500.p_no_ovl}{85.40}
\factdef{C2.rows.ct_askllm_9b.b500.p_no_tcoll}{80.60}
\factdef{C2.rows.ct_askllm_9b.b500.p_port}{86.00}
\factdef{C2.rows.ct_askllm_9b.b500.p_tbox4}{67.60}
\factdef{C2.rows.ct_askllm_9b.b500.port}{100.00}
\factdef{C2.rows.ct_askllm_9b.b500.qwen27b_aesth}{40.33}
\factdef{C2.rows.ct_askllm_9b.b500.qwen27b_conc}{40.78}
\factdef{C2.rows.ct_askllm_9b.b500.qwen27b_faith}{31.08}
\factdef{C2.rows.ct_askllm_9b.b500.qwen27b_overall}{29.20}
\factdef{C2.rows.ct_askllm_9b.b500.qwen27b_read}{43.87}
\factdef{C2.rows.ct_askllm_9b.b500.role3a_aesth}{18.35}
\factdef{C2.rows.ct_askllm_9b.b500.role3a_conc}{19.31}
\factdef{C2.rows.ct_askllm_9b.b500.role3a_faith}{12.53}
\factdef{C2.rows.ct_askllm_9b.b500.role3a_overall}{11.29}
\factdef{C2.rows.ct_askllm_9b.b500.role3a_read}{25.35}
\factdef{C2.rows.ct_askllm_9b.b500.rsr}{86.60}
\factdef{C2.rows.ct_askllm_9b.b500.s_det}{0.7243}
\factdef{C2.rows.ct_askllm_9b.b500.sem_f1}{0.0698}
\factdef{C2.rows.ct_askllm_9b.b500.tbox12}{98.42}
\factdef{C2.rows.ct_askllm_9b.b500.tbox4}{96.46}
\factdef{C2.rows.ct_askllm_9b.b500.truncated}{54}
\factdef{C2.rows.ct_askllm_9b.flat_sidecar.b500.no_ovl}{99.34}
\factdef{C2.rows.ct_askllm_9b.flat_sidecar.b500.no_tcoll}{98.34}
\factdef{C2.rows.ct_askllm_9b.flat_sidecar.b500.port}{28.58}
\factdef{C2.rows.ct_askllm_9b.flat_sidecar.b500.rsr}{86.60}
\factdef{C2.rows.ct_askllm_9b.flat_sidecar.b500.s_det}{0.5192}
\factdef{C2.rows.ct_askllm_9b.flat_sidecar.b500.sem_f1}{0.0667}
\factdef{C2.rows.ct_askllm_9b.flat_sidecar.b500.tbox4}{92.45}
\factdef{C2.rows.ct_askllm_9b.flat_sidecar.pbb.no_ovl}{99.62}
\factdef{C2.rows.ct_askllm_9b.flat_sidecar.pbb.no_tcoll}{98.34}
\factdef{C2.rows.ct_askllm_9b.flat_sidecar.pbb.port}{30.76}
\factdef{C2.rows.ct_askllm_9b.flat_sidecar.pbb.rsr}{77.05}
\factdef{C2.rows.ct_askllm_9b.flat_sidecar.pbb.s_det}{0.5205}
\factdef{C2.rows.ct_askllm_9b.flat_sidecar.pbb.tbox4}{94.29}
\factdef{C2.rows.ct_askllm_9b.pbb.avg_tokens}{4776.3}
\factdef{C2.rows.ct_askllm_9b.pbb.loop_count}{125}
\factdef{C2.rows.ct_askllm_9b.pbb.no_ovl}{99.98}
\factdef{C2.rows.ct_askllm_9b.pbb.no_tcoll}{98.18}
\factdef{C2.rows.ct_askllm_9b.pbb.no_tiny}{100.00}
\factdef{C2.rows.ct_askllm_9b.pbb.p_no_ovl}{76.03}
\factdef{C2.rows.ct_askllm_9b.pbb.p_port}{77.05}
\factdef{C2.rows.ct_askllm_9b.pbb.port}{100.00}
\factdef{C2.rows.ct_askllm_9b.pbb.qwen27b_all292}{2.83}
\factdef{C2.rows.ct_askllm_9b.pbb.qwen27b_c288}{2.86}
\factdef{C2.rows.ct_askllm_9b.pbb.qwen27b_c288_flip}{2.70}
\factdef{C2.rows.ct_askllm_9b.pbb.role3a_all292}{0.00}
\factdef{C2.rows.ct_askllm_9b.pbb.role3a_c288}{0.00}
\factdef{C2.rows.ct_askllm_9b.pbb.role3a_c288_flip}{0.00}
\factdef{C2.rows.ct_askllm_9b.pbb.role3a_c288_strict}{0.00}
\factdef{C2.rows.ct_askllm_9b.pbb.rsr}{77.05}
\factdef{C2.rows.ct_askllm_9b.pbb.s_det}{0.6965}
\factdef{C2.rows.ct_askllm_9b.pbb.tbox4}{95.01}
\factdef{C2.rows.ct_askllm_9b.pbb.truncated}{60}
\factdef{C2.rows.ct_askllm_9b.selected_step}{150}
\factdef{C2.rows.ct_askllm_9b.steps_run}{150}
\factdef{C2.rows.ct_grpo_geom_sem_9b.b500.avg_tokens}{3065.2}
\factdef{C2.rows.ct_grpo_geom_sem_9b.b500.latency_sec}{243.27}
\factdef{C2.rows.ct_grpo_geom_sem_9b.b500.loop_count}{143}
\factdef{C2.rows.ct_grpo_geom_sem_9b.b500.no_ovl}{99.93}
\factdef{C2.rows.ct_grpo_geom_sem_9b.b500.no_tcoll}{92.23}
\factdef{C2.rows.ct_grpo_geom_sem_9b.b500.no_tiny}{100.00}
\factdef{C2.rows.ct_grpo_geom_sem_9b.b500.p_no_ovl}{81.00}
\factdef{C2.rows.ct_grpo_geom_sem_9b.b500.p_no_tcoll}{73.20}
\factdef{C2.rows.ct_grpo_geom_sem_9b.b500.p_port}{81.80}
\factdef{C2.rows.ct_grpo_geom_sem_9b.b500.p_tbox4}{60.60}
\factdef{C2.rows.ct_grpo_geom_sem_9b.b500.port}{100.00}
\factdef{C2.rows.ct_grpo_geom_sem_9b.b500.qwen27b_aesth}{38.60}
\factdef{C2.rows.ct_grpo_geom_sem_9b.b500.qwen27b_conc}{39.33}
\factdef{C2.rows.ct_grpo_geom_sem_9b.b500.qwen27b_faith}{29.44}
\factdef{C2.rows.ct_grpo_geom_sem_9b.b500.qwen27b_overall}{26.83}
\factdef{C2.rows.ct_grpo_geom_sem_9b.b500.qwen27b_read}{40.79}
\factdef{C2.rows.ct_grpo_geom_sem_9b.b500.role3a_aesth}{18.37}
\factdef{C2.rows.ct_grpo_geom_sem_9b.b500.role3a_conc}{19.09}
\factdef{C2.rows.ct_grpo_geom_sem_9b.b500.role3a_faith}{13.18}
\factdef{C2.rows.ct_grpo_geom_sem_9b.b500.role3a_overall}{11.50}
\factdef{C2.rows.ct_grpo_geom_sem_9b.b500.role3a_read}{24.59}
\factdef{C2.rows.ct_grpo_geom_sem_9b.b500.rsr}{85.80}
\factdef{C2.rows.ct_grpo_geom_sem_9b.b500.s_det}{0.6947}
\factdef{C2.rows.ct_grpo_geom_sem_9b.b500.sem_f1}{0.0549}
\factdef{C2.rows.ct_grpo_geom_sem_9b.b500.tbox12}{95.88}
\factdef{C2.rows.ct_grpo_geom_sem_9b.b500.tbox4}{92.12}
\factdef{C2.rows.ct_grpo_geom_sem_9b.b500.truncated}{44}
\factdef{C2.rows.ct_grpo_geom_sem_9b.flat_sidecar.b500.no_ovl}{98.70}
\factdef{C2.rows.ct_grpo_geom_sem_9b.flat_sidecar.b500.no_tcoll}{92.18}
\factdef{C2.rows.ct_grpo_geom_sem_9b.flat_sidecar.b500.port}{38.47}
\factdef{C2.rows.ct_grpo_geom_sem_9b.flat_sidecar.b500.rsr}{85.80}
\factdef{C2.rows.ct_grpo_geom_sem_9b.flat_sidecar.b500.s_det}{0.5377}
\factdef{C2.rows.ct_grpo_geom_sem_9b.flat_sidecar.b500.sem_f1}{0.0521}
\factdef{C2.rows.ct_grpo_geom_sem_9b.flat_sidecar.b500.tbox4}{85.78}
\factdef{C2.rows.ct_grpo_geom_sem_9b.flat_sidecar.pbb.no_ovl}{98.72}
\factdef{C2.rows.ct_grpo_geom_sem_9b.flat_sidecar.pbb.no_tcoll}{90.60}
\factdef{C2.rows.ct_grpo_geom_sem_9b.flat_sidecar.pbb.port}{47.00}
\factdef{C2.rows.ct_grpo_geom_sem_9b.flat_sidecar.pbb.rsr}{89.73}
\factdef{C2.rows.ct_grpo_geom_sem_9b.flat_sidecar.pbb.s_det}{0.6377}
\factdef{C2.rows.ct_grpo_geom_sem_9b.flat_sidecar.pbb.tbox4}{72.76}
\factdef{C2.rows.ct_grpo_geom_sem_9b.pbb.avg_tokens}{3324.9}
\factdef{C2.rows.ct_grpo_geom_sem_9b.pbb.loop_count}{82}
\factdef{C2.rows.ct_grpo_geom_sem_9b.pbb.no_ovl}{99.74}
\factdef{C2.rows.ct_grpo_geom_sem_9b.pbb.no_tcoll}{90.65}
\factdef{C2.rows.ct_grpo_geom_sem_9b.pbb.no_tiny}{100.00}
\factdef{C2.rows.ct_grpo_geom_sem_9b.pbb.p_no_ovl}{86.64}
\factdef{C2.rows.ct_grpo_geom_sem_9b.pbb.p_port}{88.70}
\factdef{C2.rows.ct_grpo_geom_sem_9b.pbb.port}{100.00}
\factdef{C2.rows.ct_grpo_geom_sem_9b.pbb.qwen27b_all292}{4.71}
\factdef{C2.rows.ct_grpo_geom_sem_9b.pbb.qwen27b_c288}{4.77}
\factdef{C2.rows.ct_grpo_geom_sem_9b.pbb.qwen27b_c288_flip}{5.04}
\factdef{C2.rows.ct_grpo_geom_sem_9b.pbb.role3a_all292}{0.09}
\factdef{C2.rows.ct_grpo_geom_sem_9b.pbb.role3a_c288}{0.09}
\factdef{C2.rows.ct_grpo_geom_sem_9b.pbb.role3a_c288_flip}{0.00}
\factdef{C2.rows.ct_grpo_geom_sem_9b.pbb.role3a_c288_strict}{0.17}
\factdef{C2.rows.ct_grpo_geom_sem_9b.pbb.rsr}{89.73}
\factdef{C2.rows.ct_grpo_geom_sem_9b.pbb.s_det}{0.8122}
\factdef{C2.rows.ct_grpo_geom_sem_9b.pbb.tbox4}{89.85}
\factdef{C2.rows.ct_grpo_geom_sem_9b.pbb.truncated}{24}
\factdef{C2.rows.ct_grpo_geom_sem_9b.selected_step}{30}
\factdef{C2.rows.ct_grpo_geom_sem_9b.steps_run}{150}
\factdef{C2.rows.ct_grpo_vtfm_9b.b500.avg_tokens}{2616.6}
\factdef{C2.rows.ct_grpo_vtfm_9b.b500.latency_sec}{166.02}
\factdef{C2.rows.ct_grpo_vtfm_9b.b500.loop_count}{73}
\factdef{C2.rows.ct_grpo_vtfm_9b.b500.no_ovl}{99.89}
\factdef{C2.rows.ct_grpo_vtfm_9b.b500.no_tcoll}{95.58}
\factdef{C2.rows.ct_grpo_vtfm_9b.b500.no_tiny}{100.00}
\factdef{C2.rows.ct_grpo_vtfm_9b.b500.p_no_ovl}{93.40}
\factdef{C2.rows.ct_grpo_vtfm_9b.b500.p_no_tcoll}{85.20}
\factdef{C2.rows.ct_grpo_vtfm_9b.b500.p_port}{95.80}
\factdef{C2.rows.ct_grpo_vtfm_9b.b500.p_tbox4}{65.20}
\factdef{C2.rows.ct_grpo_vtfm_9b.b500.port}{100.00}
\factdef{C2.rows.ct_grpo_vtfm_9b.b500.qwen27b_aesth}{62.11}
\factdef{C2.rows.ct_grpo_vtfm_9b.b500.qwen27b_conc}{59.81}
\factdef{C2.rows.ct_grpo_vtfm_9b.b500.qwen27b_faith}{50.26}
\factdef{C2.rows.ct_grpo_vtfm_9b.b500.qwen27b_overall}{48.58}
\factdef{C2.rows.ct_grpo_vtfm_9b.b500.qwen27b_read}{61.99}
\factdef{C2.rows.ct_grpo_vtfm_9b.b500.role3a_aesth}{28.63}
\factdef{C2.rows.ct_grpo_vtfm_9b.b500.role3a_conc}{30.92}
\factdef{C2.rows.ct_grpo_vtfm_9b.b500.role3a_faith}{21.70}
\factdef{C2.rows.ct_grpo_vtfm_9b.b500.role3a_overall}{19.63}
\factdef{C2.rows.ct_grpo_vtfm_9b.b500.role3a_read}{34.03}
\factdef{C2.rows.ct_grpo_vtfm_9b.b500.rsr}{97.00}
\factdef{C2.rows.ct_grpo_vtfm_9b.b500.s_det}{0.7988}
\factdef{C2.rows.ct_grpo_vtfm_9b.b500.sem_f1}{0.0632}
\factdef{C2.rows.ct_grpo_vtfm_9b.b500.tbox12}{96.22}
\factdef{C2.rows.ct_grpo_vtfm_9b.b500.tbox4}{91.49}
\factdef{C2.rows.ct_grpo_vtfm_9b.b500.truncated}{5}
\factdef{C2.rows.ct_grpo_vtfm_9b.flat_sidecar.b500.no_ovl}{98.88}
\factdef{C2.rows.ct_grpo_vtfm_9b.flat_sidecar.b500.no_tcoll}{95.46}
\factdef{C2.rows.ct_grpo_vtfm_9b.flat_sidecar.b500.port}{61.38}
\factdef{C2.rows.ct_grpo_vtfm_9b.flat_sidecar.b500.rsr}{97.00}
\factdef{C2.rows.ct_grpo_vtfm_9b.flat_sidecar.b500.s_det}{0.7030}
\factdef{C2.rows.ct_grpo_vtfm_9b.flat_sidecar.b500.sem_f1}{0.0614}
\factdef{C2.rows.ct_grpo_vtfm_9b.flat_sidecar.b500.tbox4}{86.78}
\factdef{C2.rows.ct_grpo_vtfm_9b.flat_sidecar.pbb.no_ovl}{98.75}
\factdef{C2.rows.ct_grpo_vtfm_9b.flat_sidecar.pbb.no_tcoll}{96.78}
\factdef{C2.rows.ct_grpo_vtfm_9b.flat_sidecar.pbb.port}{85.84}
\factdef{C2.rows.ct_grpo_vtfm_9b.flat_sidecar.pbb.rsr}{98.63}
\factdef{C2.rows.ct_grpo_vtfm_9b.flat_sidecar.pbb.s_det}{0.8223}
\factdef{C2.rows.ct_grpo_vtfm_9b.flat_sidecar.pbb.tbox4}{89.63}
\factdef{C2.rows.ct_grpo_vtfm_9b.pbb.avg_tokens}{2829.0}
\factdef{C2.rows.ct_grpo_vtfm_9b.pbb.loop_count}{33}
\factdef{C2.rows.ct_grpo_vtfm_9b.pbb.no_ovl}{99.95}
\factdef{C2.rows.ct_grpo_vtfm_9b.pbb.no_tcoll}{96.85}
\factdef{C2.rows.ct_grpo_vtfm_9b.pbb.no_tiny}{100.00}
\factdef{C2.rows.ct_grpo_vtfm_9b.pbb.p_no_ovl}{95.55}
\factdef{C2.rows.ct_grpo_vtfm_9b.pbb.p_port}{98.63}
\factdef{C2.rows.ct_grpo_vtfm_9b.pbb.port}{100.00}
\factdef{C2.rows.ct_grpo_vtfm_9b.pbb.qwen27b_all292}{13.87}
\factdef{C2.rows.ct_grpo_vtfm_9b.pbb.qwen27b_c288}{14.06}
\factdef{C2.rows.ct_grpo_vtfm_9b.pbb.qwen27b_c288_flip}{11.97}
\factdef{C2.rows.ct_grpo_vtfm_9b.pbb.role3a_all292}{0.26}
\factdef{C2.rows.ct_grpo_vtfm_9b.pbb.role3a_c288}{0.26}
\factdef{C2.rows.ct_grpo_vtfm_9b.pbb.role3a_c288_flip}{0.00}
\factdef{C2.rows.ct_grpo_vtfm_9b.pbb.role3a_c288_strict}{0.17}
\factdef{C2.rows.ct_grpo_vtfm_9b.pbb.rsr}{98.63}
\factdef{C2.rows.ct_grpo_vtfm_9b.pbb.s_det}{0.9011}
\factdef{C2.rows.ct_grpo_vtfm_9b.pbb.tbox4}{94.73}
\factdef{C2.rows.ct_grpo_vtfm_9b.pbb.truncated}{1}
\factdef{C2.rows.ct_grpo_vtfm_9b.selected_step}{150}
\factdef{C2.rows.ct_grpo_vtfm_9b.steps_run}{150}
\factdef{C2.rows.ct_vtfm_pure_9b.b500.avg_tokens}{2040.4}
\factdef{C2.rows.ct_vtfm_pure_9b.b500.latency_sec}{164.65}
\factdef{C2.rows.ct_vtfm_pure_9b.b500.loop_count}{35}
\factdef{C2.rows.ct_vtfm_pure_9b.b500.no_ovl}{99.69}
\factdef{C2.rows.ct_vtfm_pure_9b.b500.no_tcoll}{87.69}
\factdef{C2.rows.ct_vtfm_pure_9b.b500.no_tiny}{100.00}
\factdef{C2.rows.ct_vtfm_pure_9b.b500.p_no_ovl}{92.40}
\factdef{C2.rows.ct_vtfm_pure_9b.b500.p_no_tcoll}{74.60}
\factdef{C2.rows.ct_vtfm_pure_9b.b500.p_port}{94.80}
\factdef{C2.rows.ct_vtfm_pure_9b.b500.p_tbox4}{55.80}
\factdef{C2.rows.ct_vtfm_pure_9b.b500.port}{100.00}
\factdef{C2.rows.ct_vtfm_pure_9b.b500.qwen27b_aesth}{69.10}
\factdef{C2.rows.ct_vtfm_pure_9b.b500.qwen27b_conc}{67.30}
\factdef{C2.rows.ct_vtfm_pure_9b.b500.qwen27b_faith}{56.17}
\factdef{C2.rows.ct_vtfm_pure_9b.b500.qwen27b_overall}{54.56}
\factdef{C2.rows.ct_vtfm_pure_9b.b500.qwen27b_read}{68.06}
\factdef{C2.rows.ct_vtfm_pure_9b.b500.role3a_aesth}{33.12}
\factdef{C2.rows.ct_vtfm_pure_9b.b500.role3a_conc}{36.40}
\factdef{C2.rows.ct_vtfm_pure_9b.b500.role3a_faith}{26.27}
\factdef{C2.rows.ct_vtfm_pure_9b.b500.role3a_overall}{22.90}
\factdef{C2.rows.ct_vtfm_pure_9b.b500.role3a_read}{37.19}
\factdef{C2.rows.ct_vtfm_pure_9b.b500.rsr}{97.20}
\factdef{C2.rows.ct_vtfm_pure_9b.b500.s_det}{0.7787}
\factdef{C2.rows.ct_vtfm_pure_9b.b500.sem_f1}{0.0480}
\factdef{C2.rows.ct_vtfm_pure_9b.b500.tbox12}{93.44}
\factdef{C2.rows.ct_vtfm_pure_9b.b500.tbox4}{86.89}
\factdef{C2.rows.ct_vtfm_pure_9b.b500.truncated}{4}
\factdef{C2.rows.ct_vtfm_pure_9b.flat_sidecar.b500.no_ovl}{99.32}
\factdef{C2.rows.ct_vtfm_pure_9b.flat_sidecar.b500.no_tcoll}{87.50}
\factdef{C2.rows.ct_vtfm_pure_9b.flat_sidecar.b500.port}{96.53}
\factdef{C2.rows.ct_vtfm_pure_9b.flat_sidecar.b500.rsr}{97.20}
\factdef{C2.rows.ct_vtfm_pure_9b.flat_sidecar.b500.s_det}{0.7535}
\factdef{C2.rows.ct_vtfm_pure_9b.flat_sidecar.b500.sem_f1}{0.0472}
\factdef{C2.rows.ct_vtfm_pure_9b.flat_sidecar.b500.tbox4}{86.61}
\factdef{C2.rows.ct_vtfm_pure_9b.flat_sidecar.pbb.no_ovl}{99.58}
\factdef{C2.rows.ct_vtfm_pure_9b.flat_sidecar.pbb.no_tcoll}{94.13}
\factdef{C2.rows.ct_vtfm_pure_9b.flat_sidecar.pbb.port}{99.89}
\factdef{C2.rows.ct_vtfm_pure_9b.flat_sidecar.pbb.rsr}{97.95}
\factdef{C2.rows.ct_vtfm_pure_9b.flat_sidecar.pbb.s_det}{0.8518}
\factdef{C2.rows.ct_vtfm_pure_9b.flat_sidecar.pbb.tbox4}{90.08}
\factdef{C2.rows.ct_vtfm_pure_9b.pbb.avg_tokens}{2305.1}
\factdef{C2.rows.ct_vtfm_pure_9b.pbb.loop_count}{17}
\factdef{C2.rows.ct_vtfm_pure_9b.pbb.no_ovl}{99.90}
\factdef{C2.rows.ct_vtfm_pure_9b.pbb.no_tcoll}{94.23}
\factdef{C2.rows.ct_vtfm_pure_9b.pbb.no_tiny}{100.00}
\factdef{C2.rows.ct_vtfm_pure_9b.pbb.p_no_ovl}{94.52}
\factdef{C2.rows.ct_vtfm_pure_9b.pbb.p_port}{97.60}
\factdef{C2.rows.ct_vtfm_pure_9b.pbb.port}{100.00}
\factdef{C2.rows.ct_vtfm_pure_9b.pbb.qwen27b_all292}{17.81}
\factdef{C2.rows.ct_vtfm_pure_9b.pbb.qwen27b_c288}{18.06}
\factdef{C2.rows.ct_vtfm_pure_9b.pbb.qwen27b_c288_flip}{14.18}
\factdef{C2.rows.ct_vtfm_pure_9b.pbb.role3a_all292}{0.17}
\factdef{C2.rows.ct_vtfm_pure_9b.pbb.role3a_c288}{0.17}
\factdef{C2.rows.ct_vtfm_pure_9b.pbb.role3a_c288_flip}{0.00}
\factdef{C2.rows.ct_vtfm_pure_9b.pbb.role3a_c288_strict}{0.17}
\factdef{C2.rows.ct_vtfm_pure_9b.pbb.rsr}{97.95}
\factdef{C2.rows.ct_vtfm_pure_9b.pbb.s_det}{0.8750}
\factdef{C2.rows.ct_vtfm_pure_9b.pbb.tbox4}{90.64}
\factdef{C2.rows.ct_vtfm_pure_9b.pbb.truncated}{0}
\factdef{C2.rows.ct_vtfm_pure_9b.selected_step}{150}
\factdef{C2.rows.ct_vtfm_pure_9b.steps_run}{150}
\factdef{C2.rows.ct_vtfm_shuffled_9b.b500.avg_tokens}{3915.8}
\factdef{C2.rows.ct_vtfm_shuffled_9b.b500.latency_sec}{246.15}
\factdef{C2.rows.ct_vtfm_shuffled_9b.b500.loop_count}{170}
\factdef{C2.rows.ct_vtfm_shuffled_9b.b500.no_ovl}{99.98}
\factdef{C2.rows.ct_vtfm_shuffled_9b.b500.no_tcoll}{96.64}
\factdef{C2.rows.ct_vtfm_shuffled_9b.b500.no_tiny}{100.00}
\factdef{C2.rows.ct_vtfm_shuffled_9b.b500.p_no_ovl}{81.00}
\factdef{C2.rows.ct_vtfm_shuffled_9b.b500.p_no_tcoll}{72.60}
\factdef{C2.rows.ct_vtfm_shuffled_9b.b500.p_port}{81.60}
\factdef{C2.rows.ct_vtfm_shuffled_9b.b500.p_tbox4}{51.20}
\factdef{C2.rows.ct_vtfm_shuffled_9b.b500.port}{100.00}
\factdef{C2.rows.ct_vtfm_shuffled_9b.b500.qwen27b_aesth}{39.51}
\factdef{C2.rows.ct_vtfm_shuffled_9b.b500.qwen27b_conc}{38.19}
\factdef{C2.rows.ct_vtfm_shuffled_9b.b500.qwen27b_faith}{28.90}
\factdef{C2.rows.ct_vtfm_shuffled_9b.b500.qwen27b_overall}{27.06}
\factdef{C2.rows.ct_vtfm_shuffled_9b.b500.qwen27b_read}{41.23}
\factdef{C2.rows.ct_vtfm_shuffled_9b.b500.role3a_aesth}{17.87}
\factdef{C2.rows.ct_vtfm_shuffled_9b.b500.role3a_conc}{19.32}
\factdef{C2.rows.ct_vtfm_shuffled_9b.b500.role3a_faith}{13.05}
\factdef{C2.rows.ct_vtfm_shuffled_9b.b500.role3a_overall}{11.41}
\factdef{C2.rows.ct_vtfm_shuffled_9b.b500.role3a_read}{24.37}
\factdef{C2.rows.ct_vtfm_shuffled_9b.b500.rsr}{82.40}
\factdef{C2.rows.ct_vtfm_shuffled_9b.b500.s_det}{0.6656}
\factdef{C2.rows.ct_vtfm_shuffled_9b.b500.sem_f1}{0.0605}
\factdef{C2.rows.ct_vtfm_shuffled_9b.b500.tbox12}{96.26}
\factdef{C2.rows.ct_vtfm_shuffled_9b.b500.tbox4}{91.48}
\factdef{C2.rows.ct_vtfm_shuffled_9b.b500.truncated}{68}
\factdef{C2.rows.ct_vtfm_shuffled_9b.flat_sidecar.b500.no_ovl}{99.71}
\factdef{C2.rows.ct_vtfm_shuffled_9b.flat_sidecar.b500.no_tcoll}{96.62}
\factdef{C2.rows.ct_vtfm_shuffled_9b.flat_sidecar.b500.port}{41.81}
\factdef{C2.rows.ct_vtfm_shuffled_9b.flat_sidecar.b500.rsr}{82.40}
\factdef{C2.rows.ct_vtfm_shuffled_9b.flat_sidecar.b500.s_det}{0.5155}
\factdef{C2.rows.ct_vtfm_shuffled_9b.flat_sidecar.b500.sem_f1}{0.0583}
\factdef{C2.rows.ct_vtfm_shuffled_9b.flat_sidecar.b500.tbox4}{88.14}
\factdef{C2.rows.ct_vtfm_shuffled_9b.flat_sidecar.pbb.no_ovl}{99.75}
\factdef{C2.rows.ct_vtfm_shuffled_9b.flat_sidecar.pbb.no_tcoll}{97.18}
\factdef{C2.rows.ct_vtfm_shuffled_9b.flat_sidecar.pbb.port}{46.65}
\factdef{C2.rows.ct_vtfm_shuffled_9b.flat_sidecar.pbb.rsr}{76.71}
\factdef{C2.rows.ct_vtfm_shuffled_9b.flat_sidecar.pbb.s_det}{0.5510}
\factdef{C2.rows.ct_vtfm_shuffled_9b.flat_sidecar.pbb.tbox4}{90.77}
\factdef{C2.rows.ct_vtfm_shuffled_9b.pbb.avg_tokens}{4368.4}
\factdef{C2.rows.ct_vtfm_shuffled_9b.pbb.loop_count}{131}
\factdef{C2.rows.ct_vtfm_shuffled_9b.pbb.no_ovl}{99.99}
\factdef{C2.rows.ct_vtfm_shuffled_9b.pbb.no_tcoll}{97.15}
\factdef{C2.rows.ct_vtfm_shuffled_9b.pbb.no_tiny}{100.00}
\factdef{C2.rows.ct_vtfm_shuffled_9b.pbb.p_no_ovl}{76.37}
\factdef{C2.rows.ct_vtfm_shuffled_9b.pbb.p_port}{76.71}
\factdef{C2.rows.ct_vtfm_shuffled_9b.pbb.port}{100.00}
\factdef{C2.rows.ct_vtfm_shuffled_9b.pbb.qwen27b_all292}{2.74}
\factdef{C2.rows.ct_vtfm_shuffled_9b.pbb.qwen27b_c288}{2.78}
\factdef{C2.rows.ct_vtfm_shuffled_9b.pbb.qwen27b_c288_flip}{0.91}
\factdef{C2.rows.ct_vtfm_shuffled_9b.pbb.role3a_all292}{0.09}
\factdef{C2.rows.ct_vtfm_shuffled_9b.pbb.role3a_c288}{0.09}
\factdef{C2.rows.ct_vtfm_shuffled_9b.pbb.role3a_c288_flip}{0.00}
\factdef{C2.rows.ct_vtfm_shuffled_9b.pbb.role3a_c288_strict}{0.17}
\factdef{C2.rows.ct_vtfm_shuffled_9b.pbb.rsr}{76.71}
\factdef{C2.rows.ct_vtfm_shuffled_9b.pbb.s_det}{0.6868}
\factdef{C2.rows.ct_vtfm_shuffled_9b.pbb.tbox4}{90.53}
\factdef{C2.rows.ct_vtfm_shuffled_9b.pbb.truncated}{62}
\factdef{C2.rows.ct_vtfm_shuffled_9b.selected_step}{150}
\factdef{C2.rows.ct_vtfm_shuffled_9b.steps_run}{150}
\factdef{C2.rows.direct_9b.b500.avg_tokens}{2913.9}
\factdef{C2.rows.direct_9b.b500.latency_sec}{90.00}
\factdef{C2.rows.direct_9b.b500.loop_count}{21}
\factdef{C2.rows.direct_9b.b500.no_ovl}{99.06}
\factdef{C2.rows.direct_9b.b500.no_tcoll}{88.51}
\factdef{C2.rows.direct_9b.b500.no_tiny}{94.62}
\factdef{C2.rows.direct_9b.b500.p_no_ovl}{45.20}
\factdef{C2.rows.direct_9b.b500.p_no_tcoll}{25.20}
\factdef{C2.rows.direct_9b.b500.p_port}{7.40}
\factdef{C2.rows.direct_9b.b500.p_tbox4}{8.60}
\factdef{C2.rows.direct_9b.b500.port}{56.41}
\factdef{C2.rows.direct_9b.b500.qwen27b_aesth}{47.78}
\factdef{C2.rows.direct_9b.b500.qwen27b_conc}{59.65}
\factdef{C2.rows.direct_9b.b500.qwen27b_faith}{52.60}
\factdef{C2.rows.direct_9b.b500.qwen27b_overall}{47.51}
\factdef{C2.rows.direct_9b.b500.qwen27b_read}{48.31}
\factdef{C2.rows.direct_9b.b500.role3a_aesth}{16.04}
\factdef{C2.rows.direct_9b.b500.role3a_conc}{36.03}
\factdef{C2.rows.direct_9b.b500.role3a_faith}{28.56}
\factdef{C2.rows.direct_9b.b500.role3a_overall}{18.63}
\factdef{C2.rows.direct_9b.b500.role3a_read}{17.56}
\factdef{C2.rows.direct_9b.b500.rsr}{73.00}
\factdef{C2.rows.direct_9b.b500.s_det}{0.3937}
\factdef{C2.rows.direct_9b.b500.sem_f1}{0.0480}
\factdef{C2.rows.direct_9b.b500.tbox12}{85.55}
\factdef{C2.rows.direct_9b.b500.tbox4}{80.31}
\factdef{C2.rows.direct_9b.b500.truncated}{18}
\factdef{C2.rows.direct_9b.pbb.avg_tokens}{3075.4}
\factdef{C2.rows.direct_9b.pbb.loop_count}{7}
\factdef{C2.rows.direct_9b.pbb.no_ovl}{98.97}
\factdef{C2.rows.direct_9b.pbb.no_tcoll}{89.18}
\factdef{C2.rows.direct_9b.pbb.no_tiny}{95.03}
\factdef{C2.rows.direct_9b.pbb.p_no_ovl}{40.75}
\factdef{C2.rows.direct_9b.pbb.p_port}{6.51}
\factdef{C2.rows.direct_9b.pbb.port}{62.29}
\factdef{C2.rows.direct_9b.pbb.qwen27b_all292}{19.86}
\factdef{C2.rows.direct_9b.pbb.qwen27b_c288}{20.14}
\factdef{C2.rows.direct_9b.pbb.qwen27b_c288_flip}{21.66}
\factdef{C2.rows.direct_9b.pbb.role3a_all292}{0.00}
\factdef{C2.rows.direct_9b.pbb.role3a_c288}{0.00}
\factdef{C2.rows.direct_9b.pbb.role3a_c288_flip}{0.00}
\factdef{C2.rows.direct_9b.pbb.role3a_c288_strict}{0.00}
\factdef{C2.rows.direct_9b.pbb.rsr}{74.66}
\factdef{C2.rows.direct_9b.pbb.s_det}{0.4304}
\factdef{C2.rows.direct_9b.pbb.tbox4}{80.33}
\factdef{C2.rows.direct_9b.pbb.truncated}{8}
\factdef{C2.rows.flat_grpo_geom_sem_9b.b500.avg_tokens}{3880.3}
\factdef{C2.rows.flat_grpo_geom_sem_9b.b500.latency_sec}{340.31}
\factdef{C2.rows.flat_grpo_geom_sem_9b.b500.loop_count}{44}
\factdef{C2.rows.flat_grpo_geom_sem_9b.b500.no_ovl}{99.86}
\factdef{C2.rows.flat_grpo_geom_sem_9b.b500.no_tcoll}{93.83}
\factdef{C2.rows.flat_grpo_geom_sem_9b.b500.no_tiny}{100.00}
\factdef{C2.rows.flat_grpo_geom_sem_9b.b500.p_no_ovl}{75.00}
\factdef{C2.rows.flat_grpo_geom_sem_9b.b500.p_no_tcoll}{81.60}
\factdef{C2.rows.flat_grpo_geom_sem_9b.b500.p_port}{76.20}
\factdef{C2.rows.flat_grpo_geom_sem_9b.b500.p_tbox4}{59.80}
\factdef{C2.rows.flat_grpo_geom_sem_9b.b500.port}{83.80}
\factdef{C2.rows.flat_grpo_geom_sem_9b.b500.qwen27b_aesth}{59.70}
\factdef{C2.rows.flat_grpo_geom_sem_9b.b500.qwen27b_conc}{49.51}
\factdef{C2.rows.flat_grpo_geom_sem_9b.b500.qwen27b_faith}{30.73}
\factdef{C2.rows.flat_grpo_geom_sem_9b.b500.qwen27b_overall}{31.56}
\factdef{C2.rows.flat_grpo_geom_sem_9b.b500.qwen27b_read}{59.22}
\factdef{C2.rows.flat_grpo_geom_sem_9b.b500.role3a_aesth}{31.21}
\factdef{C2.rows.flat_grpo_geom_sem_9b.b500.role3a_conc}{25.63}
\factdef{C2.rows.flat_grpo_geom_sem_9b.b500.role3a_faith}{13.91}
\factdef{C2.rows.flat_grpo_geom_sem_9b.b500.role3a_overall}{14.54}
\factdef{C2.rows.flat_grpo_geom_sem_9b.b500.role3a_read}{37.79}
\factdef{C2.rows.flat_grpo_geom_sem_9b.b500.rsr}{92.40}
\factdef{C2.rows.flat_grpo_geom_sem_9b.b500.s_det}{0.7275}
\factdef{C2.rows.flat_grpo_geom_sem_9b.b500.sem_f1}{0.0547}
\factdef{C2.rows.flat_grpo_geom_sem_9b.b500.tbox12}{94.72}
\factdef{C2.rows.flat_grpo_geom_sem_9b.b500.tbox4}{92.48}
\factdef{C2.rows.flat_grpo_geom_sem_9b.b500.truncated}{36}
\factdef{C2.rows.flat_grpo_geom_sem_9b.pbb.avg_tokens}{4042.7}
\factdef{C2.rows.flat_grpo_geom_sem_9b.pbb.loop_count}{18}
\factdef{C2.rows.flat_grpo_geom_sem_9b.pbb.no_ovl}{99.92}
\factdef{C2.rows.flat_grpo_geom_sem_9b.pbb.no_tcoll}{94.94}
\factdef{C2.rows.flat_grpo_geom_sem_9b.pbb.no_tiny}{100.00}
\factdef{C2.rows.flat_grpo_geom_sem_9b.pbb.p_no_ovl}{83.22}
\factdef{C2.rows.flat_grpo_geom_sem_9b.pbb.p_port}{85.96}
\factdef{C2.rows.flat_grpo_geom_sem_9b.pbb.port}{94.96}
\factdef{C2.rows.flat_grpo_geom_sem_9b.pbb.qwen27b_all292}{3.34}
\factdef{C2.rows.flat_grpo_geom_sem_9b.pbb.qwen27b_c288}{3.39}
\factdef{C2.rows.flat_grpo_geom_sem_9b.pbb.qwen27b_c288_flip}{2.64}
\factdef{C2.rows.flat_grpo_geom_sem_9b.pbb.role3a_all292}{0.43}
\factdef{C2.rows.flat_grpo_geom_sem_9b.pbb.role3a_c288}{0.43}
\factdef{C2.rows.flat_grpo_geom_sem_9b.pbb.role3a_c288_flip}{0.00}
\factdef{C2.rows.flat_grpo_geom_sem_9b.pbb.role3a_c288_strict}{0.35}
\factdef{C2.rows.flat_grpo_geom_sem_9b.pbb.rsr}{92.12}
\factdef{C2.rows.flat_grpo_geom_sem_9b.pbb.s_det}{0.8413}
\factdef{C2.rows.flat_grpo_geom_sem_9b.pbb.tbox4}{94.58}
\factdef{C2.rows.flat_grpo_geom_sem_9b.pbb.truncated}{23}
\factdef{C2.rows.flat_grpo_geom_sem_9b.selected_step}{150}
\factdef{C2.rows.flat_grpo_geom_sem_9b.steps_run}{150}
\factdef{C2.rows.flat_grpo_vtfm_9b.b500.avg_tokens}{2870.0}
\factdef{C2.rows.flat_grpo_vtfm_9b.b500.latency_sec}{205.74}
\factdef{C2.rows.flat_grpo_vtfm_9b.b500.loop_count}{14}
\factdef{C2.rows.flat_grpo_vtfm_9b.b500.no_ovl}{99.63}
\factdef{C2.rows.flat_grpo_vtfm_9b.b500.no_tcoll}{92.38}
\factdef{C2.rows.flat_grpo_vtfm_9b.b500.no_tiny}{100.00}
\factdef{C2.rows.flat_grpo_vtfm_9b.b500.p_no_ovl}{72.20}
\factdef{C2.rows.flat_grpo_vtfm_9b.b500.p_no_tcoll}{79.20}
\factdef{C2.rows.flat_grpo_vtfm_9b.b500.p_port}{77.60}
\factdef{C2.rows.flat_grpo_vtfm_9b.b500.p_tbox4}{53.40}
\factdef{C2.rows.flat_grpo_vtfm_9b.b500.port}{86.69}
\factdef{C2.rows.flat_grpo_vtfm_9b.b500.qwen27b_aesth}{72.45}
\factdef{C2.rows.flat_grpo_vtfm_9b.b500.qwen27b_conc}{70.04}
\factdef{C2.rows.flat_grpo_vtfm_9b.b500.qwen27b_faith}{49.32}
\factdef{C2.rows.flat_grpo_vtfm_9b.b500.qwen27b_overall}{49.58}
\factdef{C2.rows.flat_grpo_vtfm_9b.b500.qwen27b_read}{71.65}
\factdef{C2.rows.flat_grpo_vtfm_9b.b500.role3a_aesth}{33.71}
\factdef{C2.rows.flat_grpo_vtfm_9b.b500.role3a_conc}{39.75}
\factdef{C2.rows.flat_grpo_vtfm_9b.b500.role3a_faith}{20.66}
\factdef{C2.rows.flat_grpo_vtfm_9b.b500.role3a_overall}{20.76}
\factdef{C2.rows.flat_grpo_vtfm_9b.b500.role3a_read}{40.34}
\factdef{C2.rows.flat_grpo_vtfm_9b.b500.rsr}{99.20}
\factdef{C2.rows.flat_grpo_vtfm_9b.b500.s_det}{0.7444}
\factdef{C2.rows.flat_grpo_vtfm_9b.b500.sem_f1}{0.0520}
\factdef{C2.rows.flat_grpo_vtfm_9b.b500.tbox12}{94.07}
\factdef{C2.rows.flat_grpo_vtfm_9b.b500.tbox4}{90.18}
\factdef{C2.rows.flat_grpo_vtfm_9b.b500.truncated}{3}
\factdef{C2.rows.flat_grpo_vtfm_9b.pbb.avg_tokens}{3129.6}
\factdef{C2.rows.flat_grpo_vtfm_9b.pbb.loop_count}{5}
\factdef{C2.rows.flat_grpo_vtfm_9b.pbb.no_ovl}{99.61}
\factdef{C2.rows.flat_grpo_vtfm_9b.pbb.no_tcoll}{87.02}
\factdef{C2.rows.flat_grpo_vtfm_9b.pbb.no_tiny}{100.00}
\factdef{C2.rows.flat_grpo_vtfm_9b.pbb.p_no_ovl}{83.90}
\factdef{C2.rows.flat_grpo_vtfm_9b.pbb.p_port}{89.38}
\factdef{C2.rows.flat_grpo_vtfm_9b.pbb.port}{96.71}
\factdef{C2.rows.flat_grpo_vtfm_9b.pbb.qwen27b_all292}{14.90}
\factdef{C2.rows.flat_grpo_vtfm_9b.pbb.qwen27b_c288}{15.10}
\factdef{C2.rows.flat_grpo_vtfm_9b.pbb.qwen27b_c288_flip}{12.68}
\factdef{C2.rows.flat_grpo_vtfm_9b.pbb.role3a_all292}{0.00}
\factdef{C2.rows.flat_grpo_vtfm_9b.pbb.role3a_c288}{0.00}
\factdef{C2.rows.flat_grpo_vtfm_9b.pbb.role3a_c288_flip}{0.00}
\factdef{C2.rows.flat_grpo_vtfm_9b.pbb.role3a_c288_strict}{0.00}
\factdef{C2.rows.flat_grpo_vtfm_9b.pbb.rsr}{98.63}
\factdef{C2.rows.flat_grpo_vtfm_9b.pbb.s_det}{0.8453}
\factdef{C2.rows.flat_grpo_vtfm_9b.pbb.tbox4}{90.38}
\factdef{C2.rows.flat_grpo_vtfm_9b.pbb.truncated}{4}
\factdef{C2.rows.flat_grpo_vtfm_9b.selected_step}{150}
\factdef{C2.rows.flat_grpo_vtfm_9b.steps_run}{150}
\factdef{C2.rows.reflect_9b.b500.avg_tokens}{2919.6}
\factdef{C2.rows.reflect_9b.b500.latency_sec}{454.19}
\factdef{C2.rows.reflect_9b.b500.loop_count}{17}
\factdef{C2.rows.reflect_9b.b500.no_ovl}{99.13}
\factdef{C2.rows.reflect_9b.b500.no_tcoll}{88.80}
\factdef{C2.rows.reflect_9b.b500.no_tiny}{94.81}
\factdef{C2.rows.reflect_9b.b500.p_no_ovl}{47.00}
\factdef{C2.rows.reflect_9b.b500.p_no_tcoll}{26.40}
\factdef{C2.rows.reflect_9b.b500.p_port}{7.40}
\factdef{C2.rows.reflect_9b.b500.p_tbox4}{9.40}
\factdef{C2.rows.reflect_9b.b500.port}{56.78}
\factdef{C2.rows.reflect_9b.b500.qwen27b_aesth}{47.11}
\factdef{C2.rows.reflect_9b.b500.qwen27b_conc}{58.83}
\factdef{C2.rows.reflect_9b.b500.qwen27b_faith}{52.28}
\factdef{C2.rows.reflect_9b.b500.qwen27b_overall}{47.15}
\factdef{C2.rows.reflect_9b.b500.qwen27b_read}{47.47}
\factdef{C2.rows.reflect_9b.b500.role3a_aesth}{16.18}
\factdef{C2.rows.reflect_9b.b500.role3a_conc}{36.13}
\factdef{C2.rows.reflect_9b.b500.role3a_faith}{28.50}
\factdef{C2.rows.reflect_9b.b500.role3a_overall}{18.86}
\factdef{C2.rows.reflect_9b.b500.role3a_read}{17.74}
\factdef{C2.rows.reflect_9b.b500.rsr}{72.00}
\factdef{C2.rows.reflect_9b.b500.s_det}{0.3962}
\factdef{C2.rows.reflect_9b.b500.sem_f1}{0.0478}
\factdef{C2.rows.reflect_9b.b500.tbox12}{85.94}
\factdef{C2.rows.reflect_9b.b500.tbox4}{80.78}
\factdef{C2.rows.reflect_9b.b500.truncated}{18}
\factdef{C2.rows.reflect_9b.pbb.avg_tokens}{3070.1}
\factdef{C2.rows.reflect_9b.pbb.loop_count}{4}
\factdef{C2.rows.reflect_9b.pbb.no_ovl}{99.01}
\factdef{C2.rows.reflect_9b.pbb.no_tcoll}{89.22}
\factdef{C2.rows.reflect_9b.pbb.no_tiny}{94.97}
\factdef{C2.rows.reflect_9b.pbb.p_no_ovl}{40.75}
\factdef{C2.rows.reflect_9b.pbb.p_port}{6.85}
\factdef{C2.rows.reflect_9b.pbb.port}{63.01}
\factdef{C2.rows.reflect_9b.pbb.qwen27b_all292}{18.92}
\factdef{C2.rows.reflect_9b.pbb.qwen27b_c288}{19.18}
\factdef{C2.rows.reflect_9b.pbb.qwen27b_c288_flip}{20.93}
\factdef{C2.rows.reflect_9b.pbb.role3a_all292}{0.00}
\factdef{C2.rows.reflect_9b.pbb.role3a_c288}{0.00}
\factdef{C2.rows.reflect_9b.pbb.role3a_c288_flip}{0.00}
\factdef{C2.rows.reflect_9b.pbb.role3a_c288_strict}{0.00}
\factdef{C2.rows.reflect_9b.pbb.rsr}{73.97}
\factdef{C2.rows.reflect_9b.pbb.s_det}{0.4277}
\factdef{C2.rows.reflect_9b.pbb.tbox4}{81.03}
\factdef{C2.rows.reflect_9b.pbb.truncated}{8}
\factdef{C3.rows.ct_cm_opsd_4b.b500.avg_tokens}{2416.2}
\factdef{C3.rows.ct_cm_opsd_4b.b500.latency_sec}{116.19}
\factdef{C3.rows.ct_cm_opsd_4b.b500.loop_count}{108}
\factdef{C3.rows.ct_cm_opsd_4b.b500.no_ovl}{99.16}
\factdef{C3.rows.ct_cm_opsd_4b.b500.no_tcoll}{95.66}
\factdef{C3.rows.ct_cm_opsd_4b.b500.no_tiny}{100.00}
\factdef{C3.rows.ct_cm_opsd_4b.b500.p_no_ovl}{81.80}
\factdef{C3.rows.ct_cm_opsd_4b.b500.p_no_tcoll}{81.80}
\factdef{C3.rows.ct_cm_opsd_4b.b500.p_port}{89.60}
\factdef{C3.rows.ct_cm_opsd_4b.b500.p_tbox4}{82.20}
\factdef{C3.rows.ct_cm_opsd_4b.b500.port}{100.00}
\factdef{C3.rows.ct_cm_opsd_4b.b500.qwen27b_aesth}{42.99}
\factdef{C3.rows.ct_cm_opsd_4b.b500.qwen27b_conc}{42.84}
\factdef{C3.rows.ct_cm_opsd_4b.b500.qwen27b_faith}{27.25}
\factdef{C3.rows.ct_cm_opsd_4b.b500.qwen27b_overall}{26.33}
\factdef{C3.rows.ct_cm_opsd_4b.b500.qwen27b_read}{44.37}
\factdef{C3.rows.ct_cm_opsd_4b.b500.role3a_aesth}{23.01}
\factdef{C3.rows.ct_cm_opsd_4b.b500.role3a_conc}{21.44}
\factdef{C3.rows.ct_cm_opsd_4b.b500.role3a_faith}{12.47}
\factdef{C3.rows.ct_cm_opsd_4b.b500.role3a_overall}{12.10}
\factdef{C3.rows.ct_cm_opsd_4b.b500.role3a_read}{30.80}
\factdef{C3.rows.ct_cm_opsd_4b.b500.rsr}{90.80}
\factdef{C3.rows.ct_cm_opsd_4b.b500.s_det}{0.7680}
\factdef{C3.rows.ct_cm_opsd_4b.b500.sem_f1}{0.0441}
\factdef{C3.rows.ct_cm_opsd_4b.b500.tbox12}{99.04}
\factdef{C3.rows.ct_cm_opsd_4b.b500.tbox4}{97.97}
\factdef{C3.rows.ct_cm_opsd_4b.b500.truncated}{27}
\factdef{C3.rows.ct_cm_opsd_4b.flat_sidecar.b500.no_ovl}{99.59}
\factdef{C3.rows.ct_cm_opsd_4b.flat_sidecar.b500.no_tcoll}{95.52}
\factdef{C3.rows.ct_cm_opsd_4b.flat_sidecar.b500.port}{49.54}
\factdef{C3.rows.ct_cm_opsd_4b.flat_sidecar.b500.rsr}{90.80}
\factdef{C3.rows.ct_cm_opsd_4b.flat_sidecar.b500.s_det}{0.6552}
\factdef{C3.rows.ct_cm_opsd_4b.flat_sidecar.b500.sem_f1}{0.0433}
\factdef{C3.rows.ct_cm_opsd_4b.flat_sidecar.b500.tbox4}{95.51}
\factdef{C3.rows.ct_cm_opsd_4b.flat_sidecar.pbb.no_ovl}{99.46}
\factdef{C3.rows.ct_cm_opsd_4b.flat_sidecar.pbb.no_tcoll}{96.46}
\factdef{C3.rows.ct_cm_opsd_4b.flat_sidecar.pbb.port}{56.34}
\factdef{C3.rows.ct_cm_opsd_4b.flat_sidecar.pbb.rsr}{93.84}
\factdef{C3.rows.ct_cm_opsd_4b.flat_sidecar.pbb.s_det}{0.7860}
\factdef{C3.rows.ct_cm_opsd_4b.flat_sidecar.pbb.tbox4}{97.04}
\factdef{C3.rows.ct_cm_opsd_4b.pbb.avg_tokens}{2745.7}
\factdef{C3.rows.ct_cm_opsd_4b.pbb.loop_count}{68}
\factdef{C3.rows.ct_cm_opsd_4b.pbb.no_ovl}{99.33}
\factdef{C3.rows.ct_cm_opsd_4b.pbb.no_tcoll}{97.14}
\factdef{C3.rows.ct_cm_opsd_4b.pbb.no_tiny}{100.00}
\factdef{C3.rows.ct_cm_opsd_4b.pbb.p_no_ovl}{86.30}
\factdef{C3.rows.ct_cm_opsd_4b.pbb.p_port}{93.84}
\factdef{C3.rows.ct_cm_opsd_4b.pbb.port}{100.00}
\factdef{C3.rows.ct_cm_opsd_4b.pbb.qwen27b_all292}{1.88}
\factdef{C3.rows.ct_cm_opsd_4b.pbb.qwen27b_c288}{1.91}
\factdef{C3.rows.ct_cm_opsd_4b.pbb.qwen27b_c288_flip}{1.11}
\factdef{C3.rows.ct_cm_opsd_4b.pbb.role3a_all292}{0.00}
\factdef{C3.rows.ct_cm_opsd_4b.pbb.role3a_c288}{0.00}
\factdef{C3.rows.ct_cm_opsd_4b.pbb.role3a_c288_flip}{0.00}
\factdef{C3.rows.ct_cm_opsd_4b.pbb.role3a_c288_strict}{0.00}
\factdef{C3.rows.ct_cm_opsd_4b.pbb.rsr}{93.84}
\factdef{C3.rows.ct_cm_opsd_4b.pbb.s_det}{0.8839}
\factdef{C3.rows.ct_cm_opsd_4b.pbb.tbox4}{98.68}
\factdef{C3.rows.ct_cm_opsd_4b.pbb.truncated}{17}
\factdef{C3.rows.ct_cm_opsd_4b.selected_step}{150}
\factdef{C3.rows.ct_cm_opsd_4b.steps_run}{150}
\factdef{C3.rows.ct_grpo_geom_sem_4b.b500.avg_tokens}{2032.4}
\factdef{C3.rows.ct_grpo_geom_sem_4b.b500.latency_sec}{144.37}
\factdef{C3.rows.ct_grpo_geom_sem_4b.b500.loop_count}{76}
\factdef{C3.rows.ct_grpo_geom_sem_4b.b500.no_ovl}{99.66}
\factdef{C3.rows.ct_grpo_geom_sem_4b.b500.no_tcoll}{97.14}
\factdef{C3.rows.ct_grpo_geom_sem_4b.b500.no_tiny}{100.00}
\factdef{C3.rows.ct_grpo_geom_sem_4b.b500.p_no_ovl}{91.00}
\factdef{C3.rows.ct_grpo_geom_sem_4b.b500.p_no_tcoll}{88.80}
\factdef{C3.rows.ct_grpo_geom_sem_4b.b500.p_port}{94.40}
\factdef{C3.rows.ct_grpo_geom_sem_4b.b500.p_tbox4}{76.60}
\factdef{C3.rows.ct_grpo_geom_sem_4b.b500.port}{100.00}
\factdef{C3.rows.ct_grpo_geom_sem_4b.b500.qwen27b_aesth}{42.91}
\factdef{C3.rows.ct_grpo_geom_sem_4b.b500.qwen27b_conc}{47.80}
\factdef{C3.rows.ct_grpo_geom_sem_4b.b500.qwen27b_faith}{28.57}
\factdef{C3.rows.ct_grpo_geom_sem_4b.b500.qwen27b_overall}{27.19}
\factdef{C3.rows.ct_grpo_geom_sem_4b.b500.qwen27b_read}{47.16}
\factdef{C3.rows.ct_grpo_geom_sem_4b.b500.role3a_aesth}{19.56}
\factdef{C3.rows.ct_grpo_geom_sem_4b.b500.role3a_conc}{23.21}
\factdef{C3.rows.ct_grpo_geom_sem_4b.b500.role3a_faith}{12.43}
\factdef{C3.rows.ct_grpo_geom_sem_4b.b500.role3a_overall}{11.85}
\factdef{C3.rows.ct_grpo_geom_sem_4b.b500.role3a_read}{29.88}
\factdef{C3.rows.ct_grpo_geom_sem_4b.b500.rsr}{94.80}
\factdef{C3.rows.ct_grpo_geom_sem_4b.b500.s_det}{0.8055}
\factdef{C3.rows.ct_grpo_geom_sem_4b.b500.sem_f1}{0.0495}
\factdef{C3.rows.ct_grpo_geom_sem_4b.b500.tbox12}{96.58}
\factdef{C3.rows.ct_grpo_geom_sem_4b.b500.tbox4}{93.87}
\factdef{C3.rows.ct_grpo_geom_sem_4b.b500.truncated}{7}
\factdef{C3.rows.ct_grpo_geom_sem_4b.flat_sidecar.b500.no_ovl}{99.29}
\factdef{C3.rows.ct_grpo_geom_sem_4b.flat_sidecar.b500.no_tcoll}{96.90}
\factdef{C3.rows.ct_grpo_geom_sem_4b.flat_sidecar.b500.port}{27.87}
\factdef{C3.rows.ct_grpo_geom_sem_4b.flat_sidecar.b500.rsr}{94.80}
\factdef{C3.rows.ct_grpo_geom_sem_4b.flat_sidecar.b500.s_det}{0.5567}
\factdef{C3.rows.ct_grpo_geom_sem_4b.flat_sidecar.b500.sem_f1}{0.0485}
\factdef{C3.rows.ct_grpo_geom_sem_4b.flat_sidecar.b500.tbox4}{88.09}
\factdef{C3.rows.ct_grpo_geom_sem_4b.flat_sidecar.pbb.no_ovl}{99.07}
\factdef{C3.rows.ct_grpo_geom_sem_4b.flat_sidecar.pbb.no_tcoll}{93.05}
\factdef{C3.rows.ct_grpo_geom_sem_4b.flat_sidecar.pbb.port}{37.24}
\factdef{C3.rows.ct_grpo_geom_sem_4b.flat_sidecar.pbb.rsr}{97.60}
\factdef{C3.rows.ct_grpo_geom_sem_4b.flat_sidecar.pbb.s_det}{0.6804}
\factdef{C3.rows.ct_grpo_geom_sem_4b.flat_sidecar.pbb.tbox4}{86.00}
\factdef{C3.rows.ct_grpo_geom_sem_4b.pbb.avg_tokens}{2338.0}
\factdef{C3.rows.ct_grpo_geom_sem_4b.pbb.loop_count}{53}
\factdef{C3.rows.ct_grpo_geom_sem_4b.pbb.no_ovl}{99.78}
\factdef{C3.rows.ct_grpo_geom_sem_4b.pbb.no_tcoll}{93.61}
\factdef{C3.rows.ct_grpo_geom_sem_4b.pbb.no_tiny}{100.00}
\factdef{C3.rows.ct_grpo_geom_sem_4b.pbb.p_no_ovl}{94.86}
\factdef{C3.rows.ct_grpo_geom_sem_4b.pbb.p_port}{97.60}
\factdef{C3.rows.ct_grpo_geom_sem_4b.pbb.port}{100.00}
\factdef{C3.rows.ct_grpo_geom_sem_4b.pbb.qwen27b_all292}{4.11}
\factdef{C3.rows.ct_grpo_geom_sem_4b.pbb.qwen27b_c288}{4.17}
\factdef{C3.rows.ct_grpo_geom_sem_4b.pbb.qwen27b_c288_flip}{4.27}
\factdef{C3.rows.ct_grpo_geom_sem_4b.pbb.role3a_all292}{0.00}
\factdef{C3.rows.ct_grpo_geom_sem_4b.pbb.role3a_c288}{0.00}
\factdef{C3.rows.ct_grpo_geom_sem_4b.pbb.role3a_c288_flip}{0.00}
\factdef{C3.rows.ct_grpo_geom_sem_4b.pbb.role3a_c288_strict}{0.00}
\factdef{C3.rows.ct_grpo_geom_sem_4b.pbb.rsr}{97.60}
\factdef{C3.rows.ct_grpo_geom_sem_4b.pbb.s_det}{0.9182}
\factdef{C3.rows.ct_grpo_geom_sem_4b.pbb.tbox4}{92.64}
\factdef{C3.rows.ct_grpo_geom_sem_4b.pbb.truncated}{3}
\factdef{C3.rows.ct_grpo_geom_sem_4b.selected_step}{150}
\factdef{C3.rows.ct_grpo_geom_sem_4b.steps_run}{150}
\factdef{C3.rows.ct_grpo_vtfm_4b.b500.avg_tokens}{1764.4}
\factdef{C3.rows.ct_grpo_vtfm_4b.b500.latency_sec}{116.89}
\factdef{C3.rows.ct_grpo_vtfm_4b.b500.loop_count}{29}
\factdef{C3.rows.ct_grpo_vtfm_4b.b500.no_ovl}{99.59}
\factdef{C3.rows.ct_grpo_vtfm_4b.b500.no_tcoll}{93.24}
\factdef{C3.rows.ct_grpo_vtfm_4b.b500.no_tiny}{100.00}
\factdef{C3.rows.ct_grpo_vtfm_4b.b500.p_no_ovl}{92.40}
\factdef{C3.rows.ct_grpo_vtfm_4b.b500.p_no_tcoll}{86.00}
\factdef{C3.rows.ct_grpo_vtfm_4b.b500.p_port}{97.80}
\factdef{C3.rows.ct_grpo_vtfm_4b.b500.p_tbox4}{67.40}
\factdef{C3.rows.ct_grpo_vtfm_4b.b500.port}{100.00}
\factdef{C3.rows.ct_grpo_vtfm_4b.b500.qwen27b_aesth}{60.02}
\factdef{C3.rows.ct_grpo_vtfm_4b.b500.qwen27b_conc}{59.94}
\factdef{C3.rows.ct_grpo_vtfm_4b.b500.qwen27b_faith}{40.93}
\factdef{C3.rows.ct_grpo_vtfm_4b.b500.qwen27b_overall}{40.57}
\factdef{C3.rows.ct_grpo_vtfm_4b.b500.qwen27b_read}{59.75}
\factdef{C3.rows.ct_grpo_vtfm_4b.b500.role3a_aesth}{29.27}
\factdef{C3.rows.ct_grpo_vtfm_4b.b500.role3a_conc}{30.65}
\factdef{C3.rows.ct_grpo_vtfm_4b.b500.role3a_faith}{18.17}
\factdef{C3.rows.ct_grpo_vtfm_4b.b500.role3a_overall}{17.68}
\factdef{C3.rows.ct_grpo_vtfm_4b.b500.role3a_read}{35.74}
\factdef{C3.rows.ct_grpo_vtfm_4b.b500.rsr}{98.40}
\factdef{C3.rows.ct_grpo_vtfm_4b.b500.s_det}{0.8158}
\factdef{C3.rows.ct_grpo_vtfm_4b.b500.sem_f1}{0.0411}
\factdef{C3.rows.ct_grpo_vtfm_4b.b500.tbox12}{94.40}
\factdef{C3.rows.ct_grpo_vtfm_4b.b500.tbox4}{90.32}
\factdef{C3.rows.ct_grpo_vtfm_4b.b500.truncated}{2}
\factdef{C3.rows.ct_grpo_vtfm_4b.flat_sidecar.b500.no_ovl}{99.93}
\factdef{C3.rows.ct_grpo_vtfm_4b.flat_sidecar.b500.no_tcoll}{93.36}
\factdef{C3.rows.ct_grpo_vtfm_4b.flat_sidecar.b500.port}{72.71}
\factdef{C3.rows.ct_grpo_vtfm_4b.flat_sidecar.b500.rsr}{98.40}
\factdef{C3.rows.ct_grpo_vtfm_4b.flat_sidecar.b500.s_det}{0.7419}
\factdef{C3.rows.ct_grpo_vtfm_4b.flat_sidecar.b500.sem_f1}{0.0408}
\factdef{C3.rows.ct_grpo_vtfm_4b.flat_sidecar.b500.tbox4}{88.84}
\factdef{C3.rows.ct_grpo_vtfm_4b.flat_sidecar.pbb.no_ovl}{99.67}
\factdef{C3.rows.ct_grpo_vtfm_4b.flat_sidecar.pbb.no_tcoll}{97.40}
\factdef{C3.rows.ct_grpo_vtfm_4b.flat_sidecar.pbb.port}{89.93}
\factdef{C3.rows.ct_grpo_vtfm_4b.flat_sidecar.pbb.rsr}{97.95}
\factdef{C3.rows.ct_grpo_vtfm_4b.flat_sidecar.pbb.s_det}{0.8733}
\factdef{C3.rows.ct_grpo_vtfm_4b.flat_sidecar.pbb.tbox4}{93.70}
\factdef{C3.rows.ct_grpo_vtfm_4b.pbb.avg_tokens}{2157.2}
\factdef{C3.rows.ct_grpo_vtfm_4b.pbb.loop_count}{19}
\factdef{C3.rows.ct_grpo_vtfm_4b.pbb.no_ovl}{99.74}
\factdef{C3.rows.ct_grpo_vtfm_4b.pbb.no_tcoll}{97.20}
\factdef{C3.rows.ct_grpo_vtfm_4b.pbb.no_tiny}{100.00}
\factdef{C3.rows.ct_grpo_vtfm_4b.pbb.p_no_ovl}{94.52}
\factdef{C3.rows.ct_grpo_vtfm_4b.pbb.p_port}{97.60}
\factdef{C3.rows.ct_grpo_vtfm_4b.pbb.port}{100.00}
\factdef{C3.rows.ct_grpo_vtfm_4b.pbb.qwen27b_all292}{15.50}
\factdef{C3.rows.ct_grpo_vtfm_4b.pbb.qwen27b_c288}{15.71}
\factdef{C3.rows.ct_grpo_vtfm_4b.pbb.qwen27b_c288_flip}{12.06}
\factdef{C3.rows.ct_grpo_vtfm_4b.pbb.role3a_all292}{0.34}
\factdef{C3.rows.ct_grpo_vtfm_4b.pbb.role3a_c288}{0.35}
\factdef{C3.rows.ct_grpo_vtfm_4b.pbb.role3a_c288_flip}{0.35}
\factdef{C3.rows.ct_grpo_vtfm_4b.pbb.role3a_c288_strict}{0.35}
\factdef{C3.rows.ct_grpo_vtfm_4b.pbb.rsr}{97.95}
\factdef{C3.rows.ct_grpo_vtfm_4b.pbb.s_det}{0.9129}
\factdef{C3.rows.ct_grpo_vtfm_4b.pbb.tbox4}{94.60}
\factdef{C3.rows.ct_grpo_vtfm_4b.pbb.truncated}{1}
\factdef{C3.rows.ct_grpo_vtfm_4b.selected_step}{150}
\factdef{C3.rows.ct_grpo_vtfm_4b.steps_run}{150}
\factdef{C3.rows.ct_sft_4b_w3.b500.avg_tokens}{1804.1}
\factdef{C3.rows.ct_sft_4b_w3.b500.latency_sec}{99.14}
\factdef{C3.rows.ct_sft_4b_w3.b500.loop_count}{88}
\factdef{C3.rows.ct_sft_4b_w3.b500.no_ovl}{98.14}
\factdef{C3.rows.ct_sft_4b_w3.b500.no_tcoll}{71.19}
\factdef{C3.rows.ct_sft_4b_w3.b500.no_tiny}{100.00}
\factdef{C3.rows.ct_sft_4b_w3.b500.p_no_ovl}{70.20}
\factdef{C3.rows.ct_sft_4b_w3.b500.p_no_tcoll}{49.80}
\factdef{C3.rows.ct_sft_4b_w3.b500.p_port}{70.60}
\factdef{C3.rows.ct_sft_4b_w3.b500.p_tbox4}{44.20}
\factdef{C3.rows.ct_sft_4b_w3.b500.port}{100.00}
\factdef{C3.rows.ct_sft_4b_w3.b500.qwen27b_aesth}{37.28}
\factdef{C3.rows.ct_sft_4b_w3.b500.qwen27b_conc}{40.82}
\factdef{C3.rows.ct_sft_4b_w3.b500.qwen27b_faith}{25.05}
\factdef{C3.rows.ct_sft_4b_w3.b500.qwen27b_overall}{22.76}
\factdef{C3.rows.ct_sft_4b_w3.b500.qwen27b_read}{37.17}
\factdef{C3.rows.ct_sft_4b_w3.b500.role3a_aesth}{17.78}
\factdef{C3.rows.ct_sft_4b_w3.b500.role3a_conc}{21.91}
\factdef{C3.rows.ct_sft_4b_w3.b500.role3a_faith}{12.67}
\factdef{C3.rows.ct_sft_4b_w3.b500.role3a_overall}{11.23}
\factdef{C3.rows.ct_sft_4b_w3.b500.role3a_read}{24.34}
\factdef{C3.rows.ct_sft_4b_w3.b500.rsr}{80.20}
\factdef{C3.rows.ct_sft_4b_w3.b500.s_det}{0.6065}
\factdef{C3.rows.ct_sft_4b_w3.b500.sem_f1}{0.0269}
\factdef{C3.rows.ct_sft_4b_w3.b500.tbox12}{85.25}
\factdef{C3.rows.ct_sft_4b_w3.b500.tbox4}{79.15}
\factdef{C3.rows.ct_sft_4b_w3.b500.truncated}{12}
\factdef{C3.rows.ct_sft_4b_w3.flat_sidecar.b500.no_ovl}{99.50}
\factdef{C3.rows.ct_sft_4b_w3.flat_sidecar.b500.no_tcoll}{73.19}
\factdef{C3.rows.ct_sft_4b_w3.flat_sidecar.b500.port}{76.59}
\factdef{C3.rows.ct_sft_4b_w3.flat_sidecar.b500.rsr}{80.20}
\factdef{C3.rows.ct_sft_4b_w3.flat_sidecar.b500.s_det}{0.5540}
\factdef{C3.rows.ct_sft_4b_w3.flat_sidecar.b500.sem_f1}{0.0268}
\factdef{C3.rows.ct_sft_4b_w3.flat_sidecar.b500.tbox4}{76.78}
\factdef{C3.rows.ct_sft_4b_w3.flat_sidecar.pbb.no_ovl}{98.85}
\factdef{C3.rows.ct_sft_4b_w3.flat_sidecar.pbb.no_tcoll}{75.82}
\factdef{C3.rows.ct_sft_4b_w3.flat_sidecar.pbb.port}{90.49}
\factdef{C3.rows.ct_sft_4b_w3.flat_sidecar.pbb.rsr}{85.96}
\factdef{C3.rows.ct_sft_4b_w3.flat_sidecar.pbb.s_det}{0.6813}
\factdef{C3.rows.ct_sft_4b_w3.flat_sidecar.pbb.tbox4}{78.50}
\factdef{C3.rows.ct_sft_4b_w3.pbb.avg_tokens}{2163.0}
\factdef{C3.rows.ct_sft_4b_w3.pbb.loop_count}{61}
\factdef{C3.rows.ct_sft_4b_w3.pbb.no_ovl}{99.31}
\factdef{C3.rows.ct_sft_4b_w3.pbb.no_tcoll}{74.41}
\factdef{C3.rows.ct_sft_4b_w3.pbb.no_tiny}{100.00}
\factdef{C3.rows.ct_sft_4b_w3.pbb.p_no_ovl}{81.85}
\factdef{C3.rows.ct_sft_4b_w3.pbb.p_port}{81.85}
\factdef{C3.rows.ct_sft_4b_w3.pbb.port}{100.00}
\factdef{C3.rows.ct_sft_4b_w3.pbb.qwen27b_all292}{6.51}
\factdef{C3.rows.ct_sft_4b_w3.pbb.qwen27b_c288}{6.42}
\factdef{C3.rows.ct_sft_4b_w3.pbb.qwen27b_c288_flip}{4.84}
\factdef{C3.rows.ct_sft_4b_w3.pbb.role3a_all292}{0.00}
\factdef{C3.rows.ct_sft_4b_w3.pbb.role3a_c288}{0.00}
\factdef{C3.rows.ct_sft_4b_w3.pbb.role3a_c288_flip}{0.00}
\factdef{C3.rows.ct_sft_4b_w3.pbb.role3a_c288_strict}{0.00}
\factdef{C3.rows.ct_sft_4b_w3.pbb.rsr}{85.96}
\factdef{C3.rows.ct_sft_4b_w3.pbb.s_det}{0.7258}
\factdef{C3.rows.ct_sft_4b_w3.pbb.tbox4}{83.14}
\factdef{C3.rows.ct_sft_4b_w3.pbb.truncated}{6}
\factdef{C3.rows.ct_sft_4b_w3.steps_run}{232}
\factdef{C3.rows.direct_4b.b500.avg_tokens}{3093.1}
\factdef{C3.rows.direct_4b.b500.latency_sec}{93.97}
\factdef{C3.rows.direct_4b.b500.loop_count}{31}
\factdef{C3.rows.direct_4b.b500.no_ovl}{98.76}
\factdef{C3.rows.direct_4b.b500.no_tcoll}{85.87}
\factdef{C3.rows.direct_4b.b500.no_tiny}{90.17}
\factdef{C3.rows.direct_4b.b500.p_no_ovl}{38.40}
\factdef{C3.rows.direct_4b.b500.p_no_tcoll}{18.60}
\factdef{C3.rows.direct_4b.b500.p_port}{9.60}
\factdef{C3.rows.direct_4b.b500.p_tbox4}{5.60}
\factdef{C3.rows.direct_4b.b500.port}{52.16}
\factdef{C3.rows.direct_4b.b500.qwen27b_aesth}{32.13}
\factdef{C3.rows.direct_4b.b500.qwen27b_conc}{44.61}
\factdef{C3.rows.direct_4b.b500.qwen27b_faith}{38.25}
\factdef{C3.rows.direct_4b.b500.qwen27b_overall}{32.52}
\factdef{C3.rows.direct_4b.b500.qwen27b_read}{32.78}
\factdef{C3.rows.direct_4b.b500.role3a_aesth}{11.45}
\factdef{C3.rows.direct_4b.b500.role3a_conc}{26.88}
\factdef{C3.rows.direct_4b.b500.role3a_faith}{20.75}
\factdef{C3.rows.direct_4b.b500.role3a_overall}{13.42}
\factdef{C3.rows.direct_4b.b500.role3a_read}{12.40}
\factdef{C3.rows.direct_4b.b500.rsr}{61.00}
\factdef{C3.rows.direct_4b.b500.s_det}{0.3166}
\factdef{C3.rows.direct_4b.b500.sem_f1}{0.0380}
\factdef{C3.rows.direct_4b.b500.tbox12}{85.01}
\factdef{C3.rows.direct_4b.b500.tbox4}{79.30}
\factdef{C3.rows.direct_4b.b500.truncated}{32}
\factdef{C3.rows.direct_4b.pbb.avg_tokens}{2998.0}
\factdef{C3.rows.direct_4b.pbb.loop_count}{13}
\factdef{C3.rows.direct_4b.pbb.no_ovl}{98.69}
\factdef{C3.rows.direct_4b.pbb.no_tcoll}{87.10}
\factdef{C3.rows.direct_4b.pbb.no_tiny}{92.67}
\factdef{C3.rows.direct_4b.pbb.p_no_ovl}{36.99}
\factdef{C3.rows.direct_4b.pbb.p_port}{8.56}
\factdef{C3.rows.direct_4b.pbb.port}{62.14}
\factdef{C3.rows.direct_4b.pbb.qwen27b_all292}{8.65}
\factdef{C3.rows.direct_4b.pbb.qwen27b_c288}{8.77}
\factdef{C3.rows.direct_4b.pbb.qwen27b_c288_flip}{16.86}
\factdef{C3.rows.direct_4b.pbb.role3a_all292}{0.09}
\factdef{C3.rows.direct_4b.pbb.role3a_c288}{0.09}
\factdef{C3.rows.direct_4b.pbb.role3a_c288_flip}{0.00}
\factdef{C3.rows.direct_4b.pbb.role3a_c288_strict}{0.17}
\factdef{C3.rows.direct_4b.pbb.rsr}{58.90}
\factdef{C3.rows.direct_4b.pbb.s_det}{0.3390}
\factdef{C3.rows.direct_4b.pbb.tbox4}{79.47}
\factdef{C3.rows.direct_4b.pbb.truncated}{17}
\factdef{C3.rows.flat_grpo_vtfm_4b.b500.avg_tokens}{3683.6}
\factdef{C3.rows.flat_grpo_vtfm_4b.b500.latency_sec}{278.30}
\factdef{C3.rows.flat_grpo_vtfm_4b.b500.loop_count}{47}
\factdef{C3.rows.flat_grpo_vtfm_4b.b500.no_ovl}{99.66}
\factdef{C3.rows.flat_grpo_vtfm_4b.b500.no_tcoll}{94.52}
\factdef{C3.rows.flat_grpo_vtfm_4b.b500.no_tiny}{100.00}
\factdef{C3.rows.flat_grpo_vtfm_4b.b500.p_no_ovl}{84.60}
\factdef{C3.rows.flat_grpo_vtfm_4b.b500.p_no_tcoll}{85.60}
\factdef{C3.rows.flat_grpo_vtfm_4b.b500.p_port}{75.80}
\factdef{C3.rows.flat_grpo_vtfm_4b.b500.p_tbox4}{71.20}
\factdef{C3.rows.flat_grpo_vtfm_4b.b500.port}{98.80}
\factdef{C3.rows.flat_grpo_vtfm_4b.b500.qwen27b_aesth}{67.05}
\factdef{C3.rows.flat_grpo_vtfm_4b.b500.qwen27b_conc}{49.10}
\factdef{C3.rows.flat_grpo_vtfm_4b.b500.qwen27b_faith}{33.60}
\factdef{C3.rows.flat_grpo_vtfm_4b.b500.qwen27b_overall}{34.77}
\factdef{C3.rows.flat_grpo_vtfm_4b.b500.qwen27b_read}{64.94}
\factdef{C3.rows.flat_grpo_vtfm_4b.b500.role3a_aesth}{33.90}
\factdef{C3.rows.flat_grpo_vtfm_4b.b500.role3a_conc}{25.63}
\factdef{C3.rows.flat_grpo_vtfm_4b.b500.role3a_faith}{15.59}
\factdef{C3.rows.flat_grpo_vtfm_4b.b500.role3a_overall}{16.21}
\factdef{C3.rows.flat_grpo_vtfm_4b.b500.role3a_read}{40.10}
\factdef{C3.rows.flat_grpo_vtfm_4b.b500.rsr}{97.40}
\factdef{C3.rows.flat_grpo_vtfm_4b.b500.s_det}{0.7818}
\factdef{C3.rows.flat_grpo_vtfm_4b.b500.sem_f1}{0.0569}
\factdef{C3.rows.flat_grpo_vtfm_4b.b500.tbox12}{95.12}
\factdef{C3.rows.flat_grpo_vtfm_4b.b500.tbox4}{94.01}
\factdef{C3.rows.flat_grpo_vtfm_4b.b500.truncated}{11}
\factdef{C3.rows.flat_grpo_vtfm_4b.pbb.avg_tokens}{3523.2}
\factdef{C3.rows.flat_grpo_vtfm_4b.pbb.loop_count}{17}
\factdef{C3.rows.flat_grpo_vtfm_4b.pbb.no_ovl}{99.48}
\factdef{C3.rows.flat_grpo_vtfm_4b.pbb.no_tcoll}{94.78}
\factdef{C3.rows.flat_grpo_vtfm_4b.pbb.no_tiny}{100.00}
\factdef{C3.rows.flat_grpo_vtfm_4b.pbb.p_no_ovl}{81.16}
\factdef{C3.rows.flat_grpo_vtfm_4b.pbb.p_port}{88.01}
\factdef{C3.rows.flat_grpo_vtfm_4b.pbb.port}{99.91}
\factdef{C3.rows.flat_grpo_vtfm_4b.pbb.qwen27b_all292}{9.50}
\factdef{C3.rows.flat_grpo_vtfm_4b.pbb.qwen27b_c288}{9.64}
\factdef{C3.rows.flat_grpo_vtfm_4b.pbb.qwen27b_c288_flip}{9.61}
\factdef{C3.rows.flat_grpo_vtfm_4b.pbb.role3a_all292}{0.34}
\factdef{C3.rows.flat_grpo_vtfm_4b.pbb.role3a_c288}{0.35}
\factdef{C3.rows.flat_grpo_vtfm_4b.pbb.role3a_c288_flip}{0.36}
\factdef{C3.rows.flat_grpo_vtfm_4b.pbb.role3a_c288_strict}{0.35}
\factdef{C3.rows.flat_grpo_vtfm_4b.pbb.rsr}{97.60}
\factdef{C3.rows.flat_grpo_vtfm_4b.pbb.s_det}{0.8588}
\factdef{C3.rows.flat_grpo_vtfm_4b.pbb.tbox4}{93.78}
\factdef{C3.rows.flat_grpo_vtfm_4b.pbb.truncated}{7}
\factdef{C3.rows.flat_grpo_vtfm_4b.selected_step}{150}
\factdef{C3.rows.flat_grpo_vtfm_4b.steps_run}{150}
\factdef{C3.rows.flat_sft_4b_w3.b500.avg_tokens}{2212.0}
\factdef{C3.rows.flat_sft_4b_w3.b500.latency_sec}{149.93}
\factdef{C3.rows.flat_sft_4b_w3.b500.loop_count}{21}
\factdef{C3.rows.flat_sft_4b_w3.b500.no_ovl}{99.31}
\factdef{C3.rows.flat_sft_4b_w3.b500.no_tcoll}{96.27}
\factdef{C3.rows.flat_sft_4b_w3.b500.no_tiny}{100.00}
\factdef{C3.rows.flat_sft_4b_w3.b500.p_no_ovl}{0.60}
\factdef{C3.rows.flat_sft_4b_w3.b500.p_no_tcoll}{88.80}
\factdef{C3.rows.flat_sft_4b_w3.b500.p_port}{19.40}
\factdef{C3.rows.flat_sft_4b_w3.b500.p_tbox4}{0.40}
\factdef{C3.rows.flat_sft_4b_w3.b500.port}{2.61}
\factdef{C3.rows.flat_sft_4b_w3.b500.qwen27b_aesth}{26.37}
\factdef{C3.rows.flat_sft_4b_w3.b500.qwen27b_conc}{39.54}
\factdef{C3.rows.flat_sft_4b_w3.b500.qwen27b_faith}{15.27}
\factdef{C3.rows.flat_sft_4b_w3.b500.qwen27b_overall}{12.74}
\factdef{C3.rows.flat_sft_4b_w3.b500.qwen27b_read}{34.96}
\factdef{C3.rows.flat_sft_4b_w3.b500.role3a_aesth}{11.10}
\factdef{C3.rows.flat_sft_4b_w3.b500.role3a_conc}{19.23}
\factdef{C3.rows.flat_sft_4b_w3.b500.role3a_faith}{8.97}
\factdef{C3.rows.flat_sft_4b_w3.b500.role3a_overall}{7.50}
\factdef{C3.rows.flat_sft_4b_w3.b500.role3a_read}{20.40}
\factdef{C3.rows.flat_sft_4b_w3.b500.rsr}{96.00}
\factdef{C3.rows.flat_sft_4b_w3.b500.s_det}{0.4938}
\factdef{C3.rows.flat_sft_4b_w3.b500.sem_f1}{0.0407}
\factdef{C3.rows.flat_sft_4b_w3.b500.tbox12}{92.75}
\factdef{C3.rows.flat_sft_4b_w3.b500.tbox4}{91.30}
\factdef{C3.rows.flat_sft_4b_w3.b500.truncated}{20}
\factdef{C3.rows.flat_sft_4b_w3.pbb.avg_tokens}{2259.6}
\factdef{C3.rows.flat_sft_4b_w3.pbb.loop_count}{7}
\factdef{C3.rows.flat_sft_4b_w3.pbb.no_ovl}{100.00}
\factdef{C3.rows.flat_sft_4b_w3.pbb.no_tcoll}{96.20}
\factdef{C3.rows.flat_sft_4b_w3.pbb.no_tiny}{100.00}
\factdef{C3.rows.flat_sft_4b_w3.pbb.p_no_ovl}{1.71}
\factdef{C3.rows.flat_sft_4b_w3.pbb.p_port}{1.37}
\factdef{C3.rows.flat_sft_4b_w3.pbb.port}{4.09}
\factdef{C3.rows.flat_sft_4b_w3.pbb.qwen27b_all292}{0.51}
\factdef{C3.rows.flat_sft_4b_w3.pbb.qwen27b_c288}{0.52}
\factdef{C3.rows.flat_sft_4b_w3.pbb.qwen27b_c288_flip}{1.08}
\factdef{C3.rows.flat_sft_4b_w3.pbb.role3a_all292}{0.00}
\factdef{C3.rows.flat_sft_4b_w3.pbb.role3a_c288}{0.00}
\factdef{C3.rows.flat_sft_4b_w3.pbb.role3a_c288_flip}{0.00}
\factdef{C3.rows.flat_sft_4b_w3.pbb.role3a_c288_strict}{0.00}
\factdef{C3.rows.flat_sft_4b_w3.pbb.rsr}{96.58}
\factdef{C3.rows.flat_sft_4b_w3.pbb.s_det}{0.5310}
\factdef{C3.rows.flat_sft_4b_w3.pbb.tbox4}{84.62}
\factdef{C3.rows.flat_sft_4b_w3.pbb.truncated}{10}
\factdef{C3.rows.flat_sft_4b_w3.steps_run}{232}
\factdef{C3.rows.reflect_4b.b500.avg_tokens}{3119.2}
\factdef{C3.rows.reflect_4b.b500.latency_sec}{475.69}
\factdef{C3.rows.reflect_4b.b500.loop_count}{18}
\factdef{C3.rows.reflect_4b.b500.no_ovl}{98.73}
\factdef{C3.rows.reflect_4b.b500.no_tcoll}{85.70}
\factdef{C3.rows.reflect_4b.b500.no_tiny}{90.06}
\factdef{C3.rows.reflect_4b.b500.p_no_ovl}{35.20}
\factdef{C3.rows.reflect_4b.b500.p_no_tcoll}{17.60}
\factdef{C3.rows.reflect_4b.b500.p_port}{9.80}
\factdef{C3.rows.reflect_4b.b500.p_tbox4}{6.00}
\factdef{C3.rows.reflect_4b.b500.port}{51.55}
\factdef{C3.rows.reflect_4b.b500.qwen27b_aesth}{30.02}
\factdef{C3.rows.reflect_4b.b500.qwen27b_conc}{42.60}
\factdef{C3.rows.reflect_4b.b500.qwen27b_faith}{36.78}
\factdef{C3.rows.reflect_4b.b500.qwen27b_overall}{30.79}
\factdef{C3.rows.reflect_4b.b500.qwen27b_read}{30.86}
\factdef{C3.rows.reflect_4b.b500.role3a_aesth}{11.13}
\factdef{C3.rows.reflect_4b.b500.role3a_conc}{25.35}
\factdef{C3.rows.reflect_4b.b500.role3a_faith}{20.27}
\factdef{C3.rows.reflect_4b.b500.role3a_overall}{13.04}
\factdef{C3.rows.reflect_4b.b500.role3a_read}{12.08}
\factdef{C3.rows.reflect_4b.b500.rsr}{58.20}
\factdef{C3.rows.reflect_4b.b500.s_det}{0.3020}
\factdef{C3.rows.reflect_4b.b500.sem_f1}{0.0363}
\factdef{C3.rows.reflect_4b.b500.tbox12}{85.79}
\factdef{C3.rows.reflect_4b.b500.tbox4}{80.31}
\factdef{C3.rows.reflect_4b.b500.truncated}{32}
\factdef{C3.rows.reflect_4b.pbb.avg_tokens}{3054.1}
\factdef{C3.rows.reflect_4b.pbb.loop_count}{6}
\factdef{C3.rows.reflect_4b.pbb.no_ovl}{98.61}
\factdef{C3.rows.reflect_4b.pbb.no_tcoll}{88.22}
\factdef{C3.rows.reflect_4b.pbb.no_tiny}{93.04}
\factdef{C3.rows.reflect_4b.pbb.p_no_ovl}{35.96}
\factdef{C3.rows.reflect_4b.pbb.p_port}{8.90}
\factdef{C3.rows.reflect_4b.pbb.port}{59.72}
\factdef{C3.rows.reflect_4b.pbb.qwen27b_all292}{7.71}
\factdef{C3.rows.reflect_4b.pbb.qwen27b_c288}{7.81}
\factdef{C3.rows.reflect_4b.pbb.qwen27b_c288_flip}{15.24}
\factdef{C3.rows.reflect_4b.pbb.role3a_all292}{0.17}
\factdef{C3.rows.reflect_4b.pbb.role3a_c288}{0.17}
\factdef{C3.rows.reflect_4b.pbb.role3a_c288_flip}{0.00}
\factdef{C3.rows.reflect_4b.pbb.role3a_c288_strict}{0.17}
\factdef{C3.rows.reflect_4b.pbb.rsr}{56.16}
\factdef{C3.rows.reflect_4b.pbb.s_det}{0.3269}
\factdef{C3.rows.reflect_4b.pbb.tbox4}{80.28}
\factdef{C3.rows.reflect_4b.pbb.truncated}{17}
\factdef{C4.audit_4b.by_eta.eta0p0.ct.lp_diff_nats}{0.2616}
\factdef{C4.audit_4b.by_eta.eta0p0.ct.suite_a.copy_gap_clean}{0.0023}
\factdef{C4.audit_4b.by_eta.eta0p0.ct.suite_a.copy_gap_defect}{0.1910}
\factdef{C4.audit_4b.by_eta.eta0p0.ct.suite_a.modes.cm_contrast.el_ap}{0.5490}
\factdef{C4.audit_4b.by_eta.eta0p0.ct.suite_a.modes.cm_contrast.el_auroc}{0.7840}
\factdef{C4.audit_4b.by_eta.eta0p0.ct.suite_a.modes.cm_contrast.el_auroc_debiased}{0.6261}
\factdef{C4.audit_4b.by_eta.eta0p0.ct.suite_a.modes.cm_contrast.el_auroc_perm_null}{0.6579}
\factdef{C4.audit_4b.by_eta.eta0p0.ct.suite_a.modes.cm_contrast.mean_clean_raw}{0.1672}
\factdef{C4.audit_4b.by_eta.eta0p0.ct.suite_a.modes.cm_contrast.mean_defect_raw}{-0.3163}
\factdef{C4.audit_4b.by_eta.eta0p0.ct.suite_a.modes.cm_contrast.neg_credit_hit_rate}{0.6842}
\factdef{C4.audit_4b.by_eta.eta0p0.ct.suite_a.modes.cm_contrast.r_syntax_false_pen}{0.3475}
\factdef{C4.audit_4b.by_eta.eta0p0.ct.suite_a.modes.cm_contrast.tok_ap}{0.0560}
\factdef{C4.audit_4b.by_eta.eta0p0.ct.suite_a.modes.cm_contrast.tok_auroc}{0.6616}
\factdef{C4.audit_4b.by_eta.eta0p0.ct.suite_a.modes.cm_contrast_dz.el_ap}{0.5488}
\factdef{C4.audit_4b.by_eta.eta0p0.ct.suite_a.modes.cm_contrast_dz.el_auroc}{0.7831}
\factdef{C4.audit_4b.by_eta.eta0p0.ct.suite_a.modes.cm_contrast_dz.el_auroc_debiased}{0.6242}
\factdef{C4.audit_4b.by_eta.eta0p0.ct.suite_a.modes.cm_contrast_dz.el_auroc_perm_null}{0.6589}
\factdef{C4.audit_4b.by_eta.eta0p0.ct.suite_a.modes.cm_contrast_dz.mean_clean_raw}{0.1693}
\factdef{C4.audit_4b.by_eta.eta0p0.ct.suite_a.modes.cm_contrast_dz.mean_defect_raw}{-0.3130}
\factdef{C4.audit_4b.by_eta.eta0p0.ct.suite_a.modes.cm_contrast_dz.neg_credit_hit_rate}{0.6842}
\factdef{C4.audit_4b.by_eta.eta0p0.ct.suite_a.modes.cm_contrast_dz.r_syntax_false_pen}{0.3457}
\factdef{C4.audit_4b.by_eta.eta0p0.ct.suite_a.modes.cm_contrast_dz.tok_ap}{0.0562}
\factdef{C4.audit_4b.by_eta.eta0p0.ct.suite_a.modes.cm_contrast_dz.tok_auroc}{0.6620}
\factdef{C4.audit_4b.by_eta.eta0p0.ct.suite_a.modes.cm_dual.el_ap}{0.4349}
\factdef{C4.audit_4b.by_eta.eta0p0.ct.suite_a.modes.cm_dual.el_auroc}{0.7289}
\factdef{C4.audit_4b.by_eta.eta0p0.ct.suite_a.modes.cm_dual.el_auroc_debiased}{0.5610}
\factdef{C4.audit_4b.by_eta.eta0p0.ct.suite_a.modes.cm_dual.el_auroc_perm_null}{0.6679}
\factdef{C4.audit_4b.by_eta.eta0p0.ct.suite_a.modes.cm_dual.mean_clean_raw}{0.1869}
\factdef{C4.audit_4b.by_eta.eta0p0.ct.suite_a.modes.cm_dual.mean_defect_raw}{-0.0762}
\factdef{C4.audit_4b.by_eta.eta0p0.ct.suite_a.modes.cm_dual.neg_credit_hit_rate}{0.5702}
\factdef{C4.audit_4b.by_eta.eta0p0.ct.suite_a.modes.cm_dual.r_syntax_false_pen}{0.5114}
\factdef{C4.audit_4b.by_eta.eta0p0.ct.suite_a.modes.cm_dual.tok_ap}{0.0274}
\factdef{C4.audit_4b.by_eta.eta0p0.ct.suite_a.modes.cm_dual.tok_auroc}{0.5623}
\factdef{C4.audit_4b.by_eta.eta0p0.ct.suite_a.modes.cm_ref.el_ap}{0.5462}
\factdef{C4.audit_4b.by_eta.eta0p0.ct.suite_a.modes.cm_ref.el_auroc}{0.7749}
\factdef{C4.audit_4b.by_eta.eta0p0.ct.suite_a.modes.cm_ref.el_auroc_debiased}{0.6070}
\factdef{C4.audit_4b.by_eta.eta0p0.ct.suite_a.modes.cm_ref.el_auroc_perm_null}{0.6679}
\factdef{C4.audit_4b.by_eta.eta0p0.ct.suite_a.modes.cm_ref.mean_clean_raw}{0.1846}
\factdef{C4.audit_4b.by_eta.eta0p0.ct.suite_a.modes.cm_ref.mean_defect_raw}{-0.2672}
\factdef{C4.audit_4b.by_eta.eta0p0.ct.suite_a.modes.cm_ref.neg_credit_hit_rate}{0.6842}
\factdef{C4.audit_4b.by_eta.eta0p0.ct.suite_a.modes.cm_ref.r_syntax_false_pen}{0.3281}
\factdef{C4.audit_4b.by_eta.eta0p0.ct.suite_a.modes.cm_ref.tok_ap}{0.0605}
\factdef{C4.audit_4b.by_eta.eta0p0.ct.suite_a.modes.cm_ref.tok_auroc}{0.6486}
\factdef{C4.audit_4b.by_eta.eta0p0.ct.suite_a.modes.txt_opsd.el_ap}{0.6383}
\factdef{C4.audit_4b.by_eta.eta0p0.ct.suite_a.modes.txt_opsd.el_auroc}{0.8891}
\factdef{C4.audit_4b.by_eta.eta0p0.ct.suite_a.modes.txt_opsd.el_auroc_debiased}{0.7990}
\factdef{C4.audit_4b.by_eta.eta0p0.ct.suite_a.modes.txt_opsd.el_auroc_perm_null}{0.5901}
\factdef{C4.audit_4b.by_eta.eta0p0.ct.suite_a.modes.txt_opsd.mean_clean_raw}{0.8725}
\factdef{C4.audit_4b.by_eta.eta0p0.ct.suite_a.modes.txt_opsd.mean_defect_raw}{-0.7572}
\factdef{C4.audit_4b.by_eta.eta0p0.ct.suite_a.modes.txt_opsd.neg_credit_hit_rate}{0.7456}
\factdef{C4.audit_4b.by_eta.eta0p0.ct.suite_a.modes.txt_opsd.r_syntax_false_pen}{0.4660}
\factdef{C4.audit_4b.by_eta.eta0p0.ct.suite_a.modes.txt_opsd.tok_ap}{0.2030}
\factdef{C4.audit_4b.by_eta.eta0p0.ct.suite_a.modes.txt_opsd.tok_auroc}{0.6806}
\factdef{C4.audit_4b.by_eta.eta0p0.ct.suite_a.n_unique_diagrams}{11}
\factdef{C4.audit_4b.by_eta.eta0p0.ct.suite_a.pointing.attn_all8_control_img2.area_enrichment}{1.546}
\factdef{C4.audit_4b.by_eta.eta0p0.ct.suite_a.pointing.attn_all8_control_img2.patch_auroc}{0.6504}
\factdef{C4.audit_4b.by_eta.eta0p0.ct.suite_a.pointing.attn_all8_control_img2.top10_hit}{0.1167}
\factdef{C4.audit_4b.by_eta.eta0p0.ct.suite_a.pointing.attn_all8_control_img2.top5_hit}{0.1000}
\factdef{C4.audit_4b.by_eta.eta0p0.ct.suite_a.pointing.attn_all8_defect_img2.area_enrichment}{5.872}
\factdef{C4.audit_4b.by_eta.eta0p0.ct.suite_a.pointing.attn_all8_defect_img2.patch_auroc}{0.7507}
\factdef{C4.audit_4b.by_eta.eta0p0.ct.suite_a.pointing.attn_all8_defect_img2.top10_hit}{0.2667}
\factdef{C4.audit_4b.by_eta.eta0p0.ct.suite_a.pointing.attn_all8_defect_img2.top5_hit}{0.4000}
\factdef{C4.audit_4b.by_eta.eta0p0.ct.suite_a.pointing.attn_all8_topk_neg_img2.area_enrichment}{2.695}
\factdef{C4.audit_4b.by_eta.eta0p0.ct.suite_a.pointing.attn_all8_topk_neg_img2.patch_auroc}{0.6500}
\factdef{C4.audit_4b.by_eta.eta0p0.ct.suite_a.pointing.attn_all8_topk_neg_img2.top10_hit}{0.2500}
\factdef{C4.audit_4b.by_eta.eta0p0.ct.suite_a.pointing.attn_all8_topk_neg_img2.top5_hit}{0.4000}
\factdef{C4.audit_4b.by_eta.eta0p0.ct.suite_a.pointing.attn_img2_share_mean}{0.3540}
\factdef{C4.audit_4b.by_eta.eta0p0.ct.suite_a.pointing.attn_vs_grad_img2_cosine_mean}{0.3745}
\factdef{C4.audit_4b.by_eta.eta0p0.ct.suite_a.pointing.attn_vs_grad_img2_spearman_mean}{0.4192}
\factdef{C4.audit_4b.by_eta.eta0p0.ct.suite_a.pointing.grad_control_img2.area_enrichment}{1.567}
\factdef{C4.audit_4b.by_eta.eta0p0.ct.suite_a.pointing.grad_control_img2.patch_auroc}{0.6815}
\factdef{C4.audit_4b.by_eta.eta0p0.ct.suite_a.pointing.grad_control_img2.top10_hit}{0.1333}
\factdef{C4.audit_4b.by_eta.eta0p0.ct.suite_a.pointing.grad_control_img2.top5_hit}{0.1333}
\factdef{C4.audit_4b.by_eta.eta0p0.ct.suite_a.pointing.grad_defect_img2.area_enrichment}{1.830}
\factdef{C4.audit_4b.by_eta.eta0p0.ct.suite_a.pointing.grad_defect_img2.patch_auroc}{0.7823}
\factdef{C4.audit_4b.by_eta.eta0p0.ct.suite_a.pointing.grad_defect_img2.top10_hit}{0.2500}
\factdef{C4.audit_4b.by_eta.eta0p0.ct.suite_a.pointing.grad_defect_img2.top5_hit}{0.3000}
\factdef{C4.audit_4b.by_eta.eta0p0.ct.suite_a.pointing.grad_img2_share_mean}{0.4292}
\factdef{C4.audit_4b.by_eta.eta0p0.ct.suite_b.copy_gap_clean}{0.1511}
\factdef{C4.audit_4b.by_eta.eta0p0.ct.suite_b.copy_gap_defect}{0.2647}
\factdef{C4.audit_4b.by_eta.eta0p0.ct.suite_b.modes.cm_contrast.el_ap}{0.3963}
\factdef{C4.audit_4b.by_eta.eta0p0.ct.suite_b.modes.cm_contrast.el_auroc}{0.4820}
\factdef{C4.audit_4b.by_eta.eta0p0.ct.suite_b.modes.cm_contrast.el_auroc_debiased}{0.4858}
\factdef{C4.audit_4b.by_eta.eta0p0.ct.suite_b.modes.cm_contrast.el_auroc_perm_null}{0.4962}
\factdef{C4.audit_4b.by_eta.eta0p0.ct.suite_b.modes.cm_contrast.mean_clean_raw}{-0.0345}
\factdef{C4.audit_4b.by_eta.eta0p0.ct.suite_b.modes.cm_contrast.mean_defect_raw}{-0.0427}
\factdef{C4.audit_4b.by_eta.eta0p0.ct.suite_b.modes.cm_contrast.neg_credit_hit_rate}{0.3350}
\factdef{C4.audit_4b.by_eta.eta0p0.ct.suite_b.modes.cm_contrast.r_syntax_false_pen}{0.0000}
\factdef{C4.audit_4b.by_eta.eta0p0.ct.suite_b.modes.cm_contrast.tok_ap}{0.3050}
\factdef{C4.audit_4b.by_eta.eta0p0.ct.suite_b.modes.cm_contrast.tok_auroc}{0.5072}
\factdef{C4.audit_4b.by_eta.eta0p0.ct.suite_b.modes.cm_contrast_dz.el_ap}{0.3970}
\factdef{C4.audit_4b.by_eta.eta0p0.ct.suite_b.modes.cm_contrast_dz.el_auroc}{0.4825}
\factdef{C4.audit_4b.by_eta.eta0p0.ct.suite_b.modes.cm_contrast_dz.el_auroc_debiased}{0.4861}
\factdef{C4.audit_4b.by_eta.eta0p0.ct.suite_b.modes.cm_contrast_dz.el_auroc_perm_null}{0.4964}
\factdef{C4.audit_4b.by_eta.eta0p0.ct.suite_b.modes.cm_contrast_dz.mean_clean_raw}{-0.0322}
\factdef{C4.audit_4b.by_eta.eta0p0.ct.suite_b.modes.cm_contrast_dz.mean_defect_raw}{-0.0406}
\factdef{C4.audit_4b.by_eta.eta0p0.ct.suite_b.modes.cm_contrast_dz.neg_credit_hit_rate}{0.3246}
\factdef{C4.audit_4b.by_eta.eta0p0.ct.suite_b.modes.cm_contrast_dz.r_syntax_false_pen}{0.0000}
\factdef{C4.audit_4b.by_eta.eta0p0.ct.suite_b.modes.cm_contrast_dz.tok_ap}{0.3050}
\factdef{C4.audit_4b.by_eta.eta0p0.ct.suite_b.modes.cm_contrast_dz.tok_auroc}{0.5073}
\factdef{C4.audit_4b.by_eta.eta0p0.ct.suite_b.modes.cm_dual.el_ap}{0.3154}
\factdef{C4.audit_4b.by_eta.eta0p0.ct.suite_b.modes.cm_dual.el_auroc}{0.3974}
\factdef{C4.audit_4b.by_eta.eta0p0.ct.suite_b.modes.cm_dual.el_auroc_debiased}{0.4071}
\factdef{C4.audit_4b.by_eta.eta0p0.ct.suite_b.modes.cm_dual.el_auroc_perm_null}{0.4903}
\factdef{C4.audit_4b.by_eta.eta0p0.ct.suite_b.modes.cm_dual.mean_clean_raw}{0.1517}
\factdef{C4.audit_4b.by_eta.eta0p0.ct.suite_b.modes.cm_dual.mean_defect_raw}{0.2581}
\factdef{C4.audit_4b.by_eta.eta0p0.ct.suite_b.modes.cm_dual.neg_credit_hit_rate}{0.6953}
\factdef{C4.audit_4b.by_eta.eta0p0.ct.suite_b.modes.cm_dual.r_syntax_false_pen}{0.0000}
\factdef{C4.audit_4b.by_eta.eta0p0.ct.suite_b.modes.cm_dual.tok_ap}{0.2942}
\factdef{C4.audit_4b.by_eta.eta0p0.ct.suite_b.modes.cm_dual.tok_auroc}{0.4893}
\factdef{C4.audit_4b.by_eta.eta0p0.ct.suite_b.modes.cm_ref.el_ap}{0.4202}
\factdef{C4.audit_4b.by_eta.eta0p0.ct.suite_b.modes.cm_ref.el_auroc}{0.5270}
\factdef{C4.audit_4b.by_eta.eta0p0.ct.suite_b.modes.cm_ref.el_auroc_debiased}{0.5302}
\factdef{C4.audit_4b.by_eta.eta0p0.ct.suite_b.modes.cm_ref.el_auroc_perm_null}{0.4968}
\factdef{C4.audit_4b.by_eta.eta0p0.ct.suite_b.modes.cm_ref.mean_clean_raw}{0.0006}
\factdef{C4.audit_4b.by_eta.eta0p0.ct.suite_b.modes.cm_ref.mean_defect_raw}{-0.0067}
\factdef{C4.audit_4b.by_eta.eta0p0.ct.suite_b.modes.cm_ref.neg_credit_hit_rate}{0.3487}
\factdef{C4.audit_4b.by_eta.eta0p0.ct.suite_b.modes.cm_ref.r_syntax_false_pen}{0.0000}
\factdef{C4.audit_4b.by_eta.eta0p0.ct.suite_b.modes.cm_ref.tok_ap}{0.3017}
\factdef{C4.audit_4b.by_eta.eta0p0.ct.suite_b.modes.cm_ref.tok_auroc}{0.5033}
\factdef{C4.audit_4b.by_eta.eta0p0.ct.suite_b.modes.txt_opsd.el_ap}{0.4037}
\factdef{C4.audit_4b.by_eta.eta0p0.ct.suite_b.modes.txt_opsd.el_auroc}{0.5287}
\factdef{C4.audit_4b.by_eta.eta0p0.ct.suite_b.modes.txt_opsd.el_auroc_debiased}{0.5350}
\factdef{C4.audit_4b.by_eta.eta0p0.ct.suite_b.modes.txt_opsd.el_auroc_perm_null}{0.4937}
\factdef{C4.audit_4b.by_eta.eta0p0.ct.suite_b.modes.txt_opsd.mean_clean_raw}{0.0628}
\factdef{C4.audit_4b.by_eta.eta0p0.ct.suite_b.modes.txt_opsd.mean_defect_raw}{0.0585}
\factdef{C4.audit_4b.by_eta.eta0p0.ct.suite_b.modes.txt_opsd.neg_credit_hit_rate}{0.6912}
\factdef{C4.audit_4b.by_eta.eta0p0.ct.suite_b.modes.txt_opsd.r_syntax_false_pen}{0.0000}
\factdef{C4.audit_4b.by_eta.eta0p0.ct.suite_b.modes.txt_opsd.tok_ap}{0.3045}
\factdef{C4.audit_4b.by_eta.eta0p0.ct.suite_b.modes.txt_opsd.tok_auroc}{0.5061}
\factdef{C4.audit_4b.by_eta.eta0p0.ct.suite_b.n_unique_diagrams}{25}
\factdef{C4.audit_4b.by_eta.eta0p0.ct.suite_b.pointing.attn_all8_control_img2.area_enrichment}{0.879}
\factdef{C4.audit_4b.by_eta.eta0p0.ct.suite_b.pointing.attn_all8_control_img2.patch_auroc}{0.5543}
\factdef{C4.audit_4b.by_eta.eta0p0.ct.suite_b.pointing.attn_all8_control_img2.top10_hit}{0.3333}
\factdef{C4.audit_4b.by_eta.eta0p0.ct.suite_b.pointing.attn_all8_control_img2.top5_hit}{0.3667}
\factdef{C4.audit_4b.by_eta.eta0p0.ct.suite_b.pointing.attn_all8_defect_img2.area_enrichment}{1.842}
\factdef{C4.audit_4b.by_eta.eta0p0.ct.suite_b.pointing.attn_all8_defect_img2.patch_auroc}{0.6825}
\factdef{C4.audit_4b.by_eta.eta0p0.ct.suite_b.pointing.attn_all8_defect_img2.top10_hit}{0.5167}
\factdef{C4.audit_4b.by_eta.eta0p0.ct.suite_b.pointing.attn_all8_defect_img2.top5_hit}{0.4667}
\factdef{C4.audit_4b.by_eta.eta0p0.ct.suite_b.pointing.attn_all8_topk_neg_img2.area_enrichment}{1.339}
\factdef{C4.audit_4b.by_eta.eta0p0.ct.suite_b.pointing.attn_all8_topk_neg_img2.patch_auroc}{0.6582}
\factdef{C4.audit_4b.by_eta.eta0p0.ct.suite_b.pointing.attn_all8_topk_neg_img2.top10_hit}{0.5667}
\factdef{C4.audit_4b.by_eta.eta0p0.ct.suite_b.pointing.attn_all8_topk_neg_img2.top5_hit}{0.6667}
\factdef{C4.audit_4b.by_eta.eta0p0.ct.suite_b.pointing.attn_img2_share_mean}{0.6314}
\factdef{C4.audit_4b.by_eta.eta0p0.ct.suite_b.pointing.attn_vs_grad_img2_cosine_mean}{0.4068}
\factdef{C4.audit_4b.by_eta.eta0p0.ct.suite_b.pointing.attn_vs_grad_img2_spearman_mean}{0.1827}
\factdef{C4.audit_4b.by_eta.eta0p0.ct.suite_b.pointing.element_specific_patch_auroc_mean}{0.6988}
\factdef{C4.audit_4b.by_eta.eta0p0.ct.suite_b.pointing.grad_control_img2.area_enrichment}{0.930}
\factdef{C4.audit_4b.by_eta.eta0p0.ct.suite_b.pointing.grad_control_img2.patch_auroc}{0.5024}
\factdef{C4.audit_4b.by_eta.eta0p0.ct.suite_b.pointing.grad_control_img2.top10_hit}{0.3667}
\factdef{C4.audit_4b.by_eta.eta0p0.ct.suite_b.pointing.grad_control_img2.top5_hit}{0.3000}
\factdef{C4.audit_4b.by_eta.eta0p0.ct.suite_b.pointing.grad_defect_img2.area_enrichment}{1.143}
\factdef{C4.audit_4b.by_eta.eta0p0.ct.suite_b.pointing.grad_defect_img2.patch_auroc}{0.5991}
\factdef{C4.audit_4b.by_eta.eta0p0.ct.suite_b.pointing.grad_defect_img2.top10_hit}{0.3500}
\factdef{C4.audit_4b.by_eta.eta0p0.ct.suite_b.pointing.grad_defect_img2.top5_hit}{0.2667}
\factdef{C4.audit_4b.by_eta.eta0p0.ct.suite_b.pointing.grad_img2_share_mean}{0.4852}
\factdef{C4.audit_4b.by_eta.eta0p0.ct.vis_mass_all8}{0.0935}
\factdef{C4.audit_4b.by_eta.eta0p0.flat.lp_diff_nats}{0.2557}
\factdef{C4.audit_4b.by_eta.eta0p0.flat.suite_a.copy_gap_clean}{0.0015}
\factdef{C4.audit_4b.by_eta.eta0p0.flat.suite_a.copy_gap_defect}{0.0492}
\factdef{C4.audit_4b.by_eta.eta0p0.flat.suite_a.modes.cm_contrast.el_ap}{0.3294}
\factdef{C4.audit_4b.by_eta.eta0p0.flat.suite_a.modes.cm_contrast.el_auroc}{0.6395}
\factdef{C4.audit_4b.by_eta.eta0p0.flat.suite_a.modes.cm_contrast.el_auroc_debiased}{0.5613}
\factdef{C4.audit_4b.by_eta.eta0p0.flat.suite_a.modes.cm_contrast.el_auroc_perm_null}{0.5782}
\factdef{C4.audit_4b.by_eta.eta0p0.flat.suite_a.modes.cm_contrast.mean_clean_raw}{0.1444}
\factdef{C4.audit_4b.by_eta.eta0p0.flat.suite_a.modes.cm_contrast.mean_defect_raw}{0.0710}
\factdef{C4.audit_4b.by_eta.eta0p0.flat.suite_a.modes.cm_contrast.neg_credit_hit_rate}{0.6066}
\factdef{C4.audit_4b.by_eta.eta0p0.flat.suite_a.modes.cm_contrast.r_syntax_false_pen}{0.5440}
\factdef{C4.audit_4b.by_eta.eta0p0.flat.suite_a.modes.cm_contrast.tok_ap}{0.0372}
\factdef{C4.audit_4b.by_eta.eta0p0.flat.suite_a.modes.cm_contrast.tok_auroc}{0.5679}
\factdef{C4.audit_4b.by_eta.eta0p0.flat.suite_a.modes.cm_contrast_dz.el_ap}{0.3324}
\factdef{C4.audit_4b.by_eta.eta0p0.flat.suite_a.modes.cm_contrast_dz.el_auroc}{0.6382}
\factdef{C4.audit_4b.by_eta.eta0p0.flat.suite_a.modes.cm_contrast_dz.el_auroc_debiased}{0.5593}
\factdef{C4.audit_4b.by_eta.eta0p0.flat.suite_a.modes.cm_contrast_dz.el_auroc_perm_null}{0.5789}
\factdef{C4.audit_4b.by_eta.eta0p0.flat.suite_a.modes.cm_contrast_dz.mean_clean_raw}{0.1465}
\factdef{C4.audit_4b.by_eta.eta0p0.flat.suite_a.modes.cm_contrast_dz.mean_defect_raw}{0.0744}
\factdef{C4.audit_4b.by_eta.eta0p0.flat.suite_a.modes.cm_contrast_dz.neg_credit_hit_rate}{0.6066}
\factdef{C4.audit_4b.by_eta.eta0p0.flat.suite_a.modes.cm_contrast_dz.r_syntax_false_pen}{0.5423}
\factdef{C4.audit_4b.by_eta.eta0p0.flat.suite_a.modes.cm_contrast_dz.tok_ap}{0.0375}
\factdef{C4.audit_4b.by_eta.eta0p0.flat.suite_a.modes.cm_contrast_dz.tok_auroc}{0.5687}
\factdef{C4.audit_4b.by_eta.eta0p0.flat.suite_a.modes.cm_dual.el_ap}{0.2566}
\factdef{C4.audit_4b.by_eta.eta0p0.flat.suite_a.modes.cm_dual.el_auroc}{0.5272}
\factdef{C4.audit_4b.by_eta.eta0p0.flat.suite_a.modes.cm_dual.el_auroc_debiased}{0.4441}
\factdef{C4.audit_4b.by_eta.eta0p0.flat.suite_a.modes.cm_dual.el_auroc_perm_null}{0.5831}
\factdef{C4.audit_4b.by_eta.eta0p0.flat.suite_a.modes.cm_dual.mean_clean_raw}{0.1646}
\factdef{C4.audit_4b.by_eta.eta0p0.flat.suite_a.modes.cm_dual.mean_defect_raw}{0.1564}
\factdef{C4.audit_4b.by_eta.eta0p0.flat.suite_a.modes.cm_dual.neg_credit_hit_rate}{0.5803}
\factdef{C4.audit_4b.by_eta.eta0p0.flat.suite_a.modes.cm_dual.r_syntax_false_pen}{0.6510}
\factdef{C4.audit_4b.by_eta.eta0p0.flat.suite_a.modes.cm_dual.tok_ap}{0.0326}
\factdef{C4.audit_4b.by_eta.eta0p0.flat.suite_a.modes.cm_dual.tok_auroc}{0.5490}
\factdef{C4.audit_4b.by_eta.eta0p0.flat.suite_a.modes.cm_ref.el_ap}{0.3140}
\factdef{C4.audit_4b.by_eta.eta0p0.flat.suite_a.modes.cm_ref.el_auroc}{0.6022}
\factdef{C4.audit_4b.by_eta.eta0p0.flat.suite_a.modes.cm_ref.el_auroc_debiased}{0.5135}
\factdef{C4.audit_4b.by_eta.eta0p0.flat.suite_a.modes.cm_ref.el_auroc_perm_null}{0.5887}
\factdef{C4.audit_4b.by_eta.eta0p0.flat.suite_a.modes.cm_ref.mean_clean_raw}{0.1631}
\factdef{C4.audit_4b.by_eta.eta0p0.flat.suite_a.modes.cm_ref.mean_defect_raw}{0.1072}
\factdef{C4.audit_4b.by_eta.eta0p0.flat.suite_a.modes.cm_ref.neg_credit_hit_rate}{0.5934}
\factdef{C4.audit_4b.by_eta.eta0p0.flat.suite_a.modes.cm_ref.r_syntax_false_pen}{0.5272}
\factdef{C4.audit_4b.by_eta.eta0p0.flat.suite_a.modes.cm_ref.tok_ap}{0.0395}
\factdef{C4.audit_4b.by_eta.eta0p0.flat.suite_a.modes.cm_ref.tok_auroc}{0.5616}
\factdef{C4.audit_4b.by_eta.eta0p0.flat.suite_a.modes.txt_opsd.el_ap}{0.8758}
\factdef{C4.audit_4b.by_eta.eta0p0.flat.suite_a.modes.txt_opsd.el_auroc}{0.9397}
\factdef{C4.audit_4b.by_eta.eta0p0.flat.suite_a.modes.txt_opsd.el_auroc_debiased}{0.8833}
\factdef{C4.audit_4b.by_eta.eta0p0.flat.suite_a.modes.txt_opsd.el_auroc_perm_null}{0.5564}
\factdef{C4.audit_4b.by_eta.eta0p0.flat.suite_a.modes.txt_opsd.mean_clean_raw}{0.7142}
\factdef{C4.audit_4b.by_eta.eta0p0.flat.suite_a.modes.txt_opsd.mean_defect_raw}{-0.2107}
\factdef{C4.audit_4b.by_eta.eta0p0.flat.suite_a.modes.txt_opsd.neg_credit_hit_rate}{0.7574}
\factdef{C4.audit_4b.by_eta.eta0p0.flat.suite_a.modes.txt_opsd.r_syntax_false_pen}{0.1884}
\factdef{C4.audit_4b.by_eta.eta0p0.flat.suite_a.modes.txt_opsd.tok_ap}{0.2848}
\factdef{C4.audit_4b.by_eta.eta0p0.flat.suite_a.modes.txt_opsd.tok_auroc}{0.7107}
\factdef{C4.audit_4b.by_eta.eta0p0.flat.suite_a.n_unique_diagrams}{12}
\factdef{C4.audit_4b.by_eta.eta0p0.flat.suite_a.pointing.attn_all8_control_img2.area_enrichment}{1.347}
\factdef{C4.audit_4b.by_eta.eta0p0.flat.suite_a.pointing.attn_all8_control_img2.patch_auroc}{0.5878}
\factdef{C4.audit_4b.by_eta.eta0p0.flat.suite_a.pointing.attn_all8_control_img2.top10_hit}{0.1833}
\factdef{C4.audit_4b.by_eta.eta0p0.flat.suite_a.pointing.attn_all8_control_img2.top5_hit}{0.1333}
\factdef{C4.audit_4b.by_eta.eta0p0.flat.suite_a.pointing.attn_all8_defect_img2.area_enrichment}{3.384}
\factdef{C4.audit_4b.by_eta.eta0p0.flat.suite_a.pointing.attn_all8_defect_img2.patch_auroc}{0.6776}
\factdef{C4.audit_4b.by_eta.eta0p0.flat.suite_a.pointing.attn_all8_defect_img2.top10_hit}{0.5333}
\factdef{C4.audit_4b.by_eta.eta0p0.flat.suite_a.pointing.attn_all8_defect_img2.top5_hit}{0.5333}
\factdef{C4.audit_4b.by_eta.eta0p0.flat.suite_a.pointing.attn_all8_topk_neg_img2.area_enrichment}{1.607}
\factdef{C4.audit_4b.by_eta.eta0p0.flat.suite_a.pointing.attn_all8_topk_neg_img2.patch_auroc}{0.5848}
\factdef{C4.audit_4b.by_eta.eta0p0.flat.suite_a.pointing.attn_all8_topk_neg_img2.top10_hit}{0.3667}
\factdef{C4.audit_4b.by_eta.eta0p0.flat.suite_a.pointing.attn_all8_topk_neg_img2.top5_hit}{0.3667}
\factdef{C4.audit_4b.by_eta.eta0p0.flat.suite_a.pointing.attn_img2_share_mean}{0.3063}
\factdef{C4.audit_4b.by_eta.eta0p0.flat.suite_a.pointing.attn_vs_grad_img2_cosine_mean}{0.4281}
\factdef{C4.audit_4b.by_eta.eta0p0.flat.suite_a.pointing.attn_vs_grad_img2_spearman_mean}{0.4442}
\factdef{C4.audit_4b.by_eta.eta0p0.flat.suite_a.pointing.element_specific_patch_auroc_mean}{0.8648}
\factdef{C4.audit_4b.by_eta.eta0p0.flat.suite_a.pointing.grad_control_img2.area_enrichment}{1.147}
\factdef{C4.audit_4b.by_eta.eta0p0.flat.suite_a.pointing.grad_control_img2.patch_auroc}{0.5904}
\factdef{C4.audit_4b.by_eta.eta0p0.flat.suite_a.pointing.grad_control_img2.top10_hit}{0.1333}
\factdef{C4.audit_4b.by_eta.eta0p0.flat.suite_a.pointing.grad_control_img2.top5_hit}{0.1333}
\factdef{C4.audit_4b.by_eta.eta0p0.flat.suite_a.pointing.grad_defect_img2.area_enrichment}{2.020}
\factdef{C4.audit_4b.by_eta.eta0p0.flat.suite_a.pointing.grad_defect_img2.patch_auroc}{0.6814}
\factdef{C4.audit_4b.by_eta.eta0p0.flat.suite_a.pointing.grad_defect_img2.top10_hit}{0.2833}
\factdef{C4.audit_4b.by_eta.eta0p0.flat.suite_a.pointing.grad_defect_img2.top5_hit}{0.3000}
\factdef{C4.audit_4b.by_eta.eta0p0.flat.suite_a.pointing.grad_img2_share_mean}{0.4392}
\factdef{C4.audit_4b.by_eta.eta0p0.flat.suite_b.copy_gap_clean}{0.1349}
\factdef{C4.audit_4b.by_eta.eta0p0.flat.suite_b.copy_gap_defect}{0.2317}
\factdef{C4.audit_4b.by_eta.eta0p0.flat.suite_b.modes.cm_contrast.el_ap}{0.2520}
\factdef{C4.audit_4b.by_eta.eta0p0.flat.suite_b.modes.cm_contrast.el_auroc}{0.5300}
\factdef{C4.audit_4b.by_eta.eta0p0.flat.suite_b.modes.cm_contrast.el_auroc_debiased}{0.5318}
\factdef{C4.audit_4b.by_eta.eta0p0.flat.suite_b.modes.cm_contrast.el_auroc_perm_null}{0.4982}
\factdef{C4.audit_4b.by_eta.eta0p0.flat.suite_b.modes.cm_contrast.mean_clean_raw}{-0.0271}
\factdef{C4.audit_4b.by_eta.eta0p0.flat.suite_b.modes.cm_contrast.mean_defect_raw}{-0.0446}
\factdef{C4.audit_4b.by_eta.eta0p0.flat.suite_b.modes.cm_contrast.neg_credit_hit_rate}{0.3389}
\factdef{C4.audit_4b.by_eta.eta0p0.flat.suite_b.modes.cm_contrast.r_syntax_false_pen}{0.0000}
\factdef{C4.audit_4b.by_eta.eta0p0.flat.suite_b.modes.cm_contrast.tok_ap}{0.2875}
\factdef{C4.audit_4b.by_eta.eta0p0.flat.suite_b.modes.cm_contrast.tok_auroc}{0.4998}
\factdef{C4.audit_4b.by_eta.eta0p0.flat.suite_b.modes.cm_contrast_dz.el_ap}{0.2525}
\factdef{C4.audit_4b.by_eta.eta0p0.flat.suite_b.modes.cm_contrast_dz.el_auroc}{0.5308}
\factdef{C4.audit_4b.by_eta.eta0p0.flat.suite_b.modes.cm_contrast_dz.el_auroc_debiased}{0.5325}
\factdef{C4.audit_4b.by_eta.eta0p0.flat.suite_b.modes.cm_contrast_dz.el_auroc_perm_null}{0.4983}
\factdef{C4.audit_4b.by_eta.eta0p0.flat.suite_b.modes.cm_contrast_dz.mean_clean_raw}{-0.0250}
\factdef{C4.audit_4b.by_eta.eta0p0.flat.suite_b.modes.cm_contrast_dz.mean_defect_raw}{-0.0426}
\factdef{C4.audit_4b.by_eta.eta0p0.flat.suite_b.modes.cm_contrast_dz.neg_credit_hit_rate}{0.3241}
\factdef{C4.audit_4b.by_eta.eta0p0.flat.suite_b.modes.cm_contrast_dz.r_syntax_false_pen}{0.0000}
\factdef{C4.audit_4b.by_eta.eta0p0.flat.suite_b.modes.cm_contrast_dz.tok_ap}{0.2865}
\factdef{C4.audit_4b.by_eta.eta0p0.flat.suite_b.modes.cm_contrast_dz.tok_auroc}{0.4975}
\factdef{C4.audit_4b.by_eta.eta0p0.flat.suite_b.modes.cm_dual.el_ap}{0.2046}
\factdef{C4.audit_4b.by_eta.eta0p0.flat.suite_b.modes.cm_dual.el_auroc}{0.4171}
\factdef{C4.audit_4b.by_eta.eta0p0.flat.suite_b.modes.cm_dual.el_auroc_debiased}{0.4307}
\factdef{C4.audit_4b.by_eta.eta0p0.flat.suite_b.modes.cm_dual.el_auroc_perm_null}{0.4864}
\factdef{C4.audit_4b.by_eta.eta0p0.flat.suite_b.modes.cm_dual.mean_clean_raw}{0.1363}
\factdef{C4.audit_4b.by_eta.eta0p0.flat.suite_b.modes.cm_dual.mean_defect_raw}{0.2241}
\factdef{C4.audit_4b.by_eta.eta0p0.flat.suite_b.modes.cm_dual.neg_credit_hit_rate}{0.5500}
\factdef{C4.audit_4b.by_eta.eta0p0.flat.suite_b.modes.cm_dual.r_syntax_false_pen}{0.0000}
\factdef{C4.audit_4b.by_eta.eta0p0.flat.suite_b.modes.cm_dual.tok_ap}{0.2762}
\factdef{C4.audit_4b.by_eta.eta0p0.flat.suite_b.modes.cm_dual.tok_auroc}{0.4810}
\factdef{C4.audit_4b.by_eta.eta0p0.flat.suite_b.modes.cm_ref.el_ap}{0.2302}
\factdef{C4.audit_4b.by_eta.eta0p0.flat.suite_b.modes.cm_ref.el_auroc}{0.5056}
\factdef{C4.audit_4b.by_eta.eta0p0.flat.suite_b.modes.cm_ref.el_auroc_debiased}{0.5147}
\factdef{C4.audit_4b.by_eta.eta0p0.flat.suite_b.modes.cm_ref.el_auroc_perm_null}{0.4909}
\factdef{C4.audit_4b.by_eta.eta0p0.flat.suite_b.modes.cm_ref.mean_clean_raw}{0.0014}
\factdef{C4.audit_4b.by_eta.eta0p0.flat.suite_b.modes.cm_ref.mean_defect_raw}{-0.0076}
\factdef{C4.audit_4b.by_eta.eta0p0.flat.suite_b.modes.cm_ref.neg_credit_hit_rate}{0.3361}
\factdef{C4.audit_4b.by_eta.eta0p0.flat.suite_b.modes.cm_ref.r_syntax_false_pen}{0.0000}
\factdef{C4.audit_4b.by_eta.eta0p0.flat.suite_b.modes.cm_ref.tok_ap}{0.2804}
\factdef{C4.audit_4b.by_eta.eta0p0.flat.suite_b.modes.cm_ref.tok_auroc}{0.4938}
\factdef{C4.audit_4b.by_eta.eta0p0.flat.suite_b.modes.txt_opsd.el_ap}{0.2616}
\factdef{C4.audit_4b.by_eta.eta0p0.flat.suite_b.modes.txt_opsd.el_auroc}{0.5746}
\factdef{C4.audit_4b.by_eta.eta0p0.flat.suite_b.modes.txt_opsd.el_auroc_debiased}{0.5932}
\factdef{C4.audit_4b.by_eta.eta0p0.flat.suite_b.modes.txt_opsd.el_auroc_perm_null}{0.4814}
\factdef{C4.audit_4b.by_eta.eta0p0.flat.suite_b.modes.txt_opsd.mean_clean_raw}{0.0748}
\factdef{C4.audit_4b.by_eta.eta0p0.flat.suite_b.modes.txt_opsd.mean_defect_raw}{0.0217}
\factdef{C4.audit_4b.by_eta.eta0p0.flat.suite_b.modes.txt_opsd.neg_credit_hit_rate}{0.6806}
\factdef{C4.audit_4b.by_eta.eta0p0.flat.suite_b.modes.txt_opsd.r_syntax_false_pen}{0.0000}
\factdef{C4.audit_4b.by_eta.eta0p0.flat.suite_b.modes.txt_opsd.tok_ap}{0.2945}
\factdef{C4.audit_4b.by_eta.eta0p0.flat.suite_b.modes.txt_opsd.tok_auroc}{0.5228}
\factdef{C4.audit_4b.by_eta.eta0p0.flat.suite_b.n_unique_diagrams}{25}
\factdef{C4.audit_4b.by_eta.eta0p0.flat.suite_b.pointing.attn_all8_control_img2.area_enrichment}{0.754}
\factdef{C4.audit_4b.by_eta.eta0p0.flat.suite_b.pointing.attn_all8_control_img2.patch_auroc}{0.4454}
\factdef{C4.audit_4b.by_eta.eta0p0.flat.suite_b.pointing.attn_all8_control_img2.top10_hit}{0.1667}
\factdef{C4.audit_4b.by_eta.eta0p0.flat.suite_b.pointing.attn_all8_control_img2.top5_hit}{0.1667}
\factdef{C4.audit_4b.by_eta.eta0p0.flat.suite_b.pointing.attn_all8_defect_img2.area_enrichment}{2.108}
\factdef{C4.audit_4b.by_eta.eta0p0.flat.suite_b.pointing.attn_all8_defect_img2.patch_auroc}{0.6339}
\factdef{C4.audit_4b.by_eta.eta0p0.flat.suite_b.pointing.attn_all8_defect_img2.top10_hit}{0.5167}
\factdef{C4.audit_4b.by_eta.eta0p0.flat.suite_b.pointing.attn_all8_defect_img2.top5_hit}{0.5000}
\factdef{C4.audit_4b.by_eta.eta0p0.flat.suite_b.pointing.attn_all8_topk_neg_img2.area_enrichment}{1.696}
\factdef{C4.audit_4b.by_eta.eta0p0.flat.suite_b.pointing.attn_all8_topk_neg_img2.patch_auroc}{0.6668}
\factdef{C4.audit_4b.by_eta.eta0p0.flat.suite_b.pointing.attn_all8_topk_neg_img2.top10_hit}{0.3500}
\factdef{C4.audit_4b.by_eta.eta0p0.flat.suite_b.pointing.attn_all8_topk_neg_img2.top5_hit}{0.4000}
\factdef{C4.audit_4b.by_eta.eta0p0.flat.suite_b.pointing.attn_img2_share_mean}{0.5087}
\factdef{C4.audit_4b.by_eta.eta0p0.flat.suite_b.pointing.attn_vs_grad_img2_cosine_mean}{0.5590}
\factdef{C4.audit_4b.by_eta.eta0p0.flat.suite_b.pointing.attn_vs_grad_img2_spearman_mean}{0.4496}
\factdef{C4.audit_4b.by_eta.eta0p0.flat.suite_b.pointing.element_specific_patch_auroc_mean}{0.7552}
\factdef{C4.audit_4b.by_eta.eta0p0.flat.suite_b.pointing.grad_control_img2.area_enrichment}{0.832}
\factdef{C4.audit_4b.by_eta.eta0p0.flat.suite_b.pointing.grad_control_img2.patch_auroc}{0.4137}
\factdef{C4.audit_4b.by_eta.eta0p0.flat.suite_b.pointing.grad_control_img2.top10_hit}{0.2000}
\factdef{C4.audit_4b.by_eta.eta0p0.flat.suite_b.pointing.grad_control_img2.top5_hit}{0.1667}
\factdef{C4.audit_4b.by_eta.eta0p0.flat.suite_b.pointing.grad_defect_img2.area_enrichment}{1.540}
\factdef{C4.audit_4b.by_eta.eta0p0.flat.suite_b.pointing.grad_defect_img2.patch_auroc}{0.6294}
\factdef{C4.audit_4b.by_eta.eta0p0.flat.suite_b.pointing.grad_defect_img2.top10_hit}{0.5333}
\factdef{C4.audit_4b.by_eta.eta0p0.flat.suite_b.pointing.grad_defect_img2.top5_hit}{0.6333}
\factdef{C4.audit_4b.by_eta.eta0p0.flat.suite_b.pointing.grad_img2_share_mean}{0.4969}
\factdef{C4.audit_4b.by_eta.eta0p0.flat.vis_mass_all8}{0.0860}
\factdef{C4.audit_4b.by_eta.eta0p5.ct.lp_diff_nats}{0.2426}
\factdef{C4.audit_4b.by_eta.eta0p5.ct.suite_a.copy_gap_clean}{0.0023}
\factdef{C4.audit_4b.by_eta.eta0p5.ct.suite_a.copy_gap_defect}{0.1827}
\factdef{C4.audit_4b.by_eta.eta0p5.ct.suite_a.modes.cm_contrast.el_ap}{0.7306}
\factdef{C4.audit_4b.by_eta.eta0p5.ct.suite_a.modes.cm_contrast.el_auroc}{0.9466}
\factdef{C4.audit_4b.by_eta.eta0p5.ct.suite_a.modes.cm_contrast.el_auroc_debiased}{0.7883}
\factdef{C4.audit_4b.by_eta.eta0p5.ct.suite_a.modes.cm_contrast.el_auroc_perm_null}{0.6583}
\factdef{C4.audit_4b.by_eta.eta0p5.ct.suite_a.modes.cm_contrast.mean_clean_raw}{0.1468}
\factdef{C4.audit_4b.by_eta.eta0p5.ct.suite_a.modes.cm_contrast.mean_defect_raw}{-0.4825}
\factdef{C4.audit_4b.by_eta.eta0p5.ct.suite_a.modes.cm_contrast.neg_credit_hit_rate}{0.7368}
\factdef{C4.audit_4b.by_eta.eta0p5.ct.suite_a.modes.cm_contrast.r_syntax_false_pen}{0.1511}
\factdef{C4.audit_4b.by_eta.eta0p5.ct.suite_a.modes.cm_contrast.tok_ap}{0.0948}
\factdef{C4.audit_4b.by_eta.eta0p5.ct.suite_a.modes.cm_contrast.tok_auroc}{0.6644}
\factdef{C4.audit_4b.by_eta.eta0p5.ct.suite_a.modes.cm_contrast_dz.el_ap}{0.7296}
\factdef{C4.audit_4b.by_eta.eta0p5.ct.suite_a.modes.cm_contrast_dz.el_auroc}{0.9471}
\factdef{C4.audit_4b.by_eta.eta0p5.ct.suite_a.modes.cm_contrast_dz.el_auroc_debiased}{0.7882}
\factdef{C4.audit_4b.by_eta.eta0p5.ct.suite_a.modes.cm_contrast_dz.el_auroc_perm_null}{0.6589}
\factdef{C4.audit_4b.by_eta.eta0p5.ct.suite_a.modes.cm_contrast_dz.mean_clean_raw}{0.1484}
\factdef{C4.audit_4b.by_eta.eta0p5.ct.suite_a.modes.cm_contrast_dz.mean_defect_raw}{-0.4808}
\factdef{C4.audit_4b.by_eta.eta0p5.ct.suite_a.modes.cm_contrast_dz.neg_credit_hit_rate}{0.7368}
\factdef{C4.audit_4b.by_eta.eta0p5.ct.suite_a.modes.cm_contrast_dz.r_syntax_false_pen}{0.1504}
\factdef{C4.audit_4b.by_eta.eta0p5.ct.suite_a.modes.cm_contrast_dz.tok_ap}{0.0951}
\factdef{C4.audit_4b.by_eta.eta0p5.ct.suite_a.modes.cm_contrast_dz.tok_auroc}{0.6652}
\factdef{C4.audit_4b.by_eta.eta0p5.ct.suite_a.modes.cm_dual.el_ap}{0.6427}
\factdef{C4.audit_4b.by_eta.eta0p5.ct.suite_a.modes.cm_dual.el_auroc}{0.8933}
\factdef{C4.audit_4b.by_eta.eta0p5.ct.suite_a.modes.cm_dual.el_auroc_debiased}{0.7269}
\factdef{C4.audit_4b.by_eta.eta0p5.ct.suite_a.modes.cm_dual.el_auroc_perm_null}{0.6664}
\factdef{C4.audit_4b.by_eta.eta0p5.ct.suite_a.modes.cm_dual.mean_clean_raw}{0.1613}
\factdef{C4.audit_4b.by_eta.eta0p5.ct.suite_a.modes.cm_dual.mean_defect_raw}{-0.2829}
\factdef{C4.audit_4b.by_eta.eta0p5.ct.suite_a.modes.cm_dual.neg_credit_hit_rate}{0.6579}
\factdef{C4.audit_4b.by_eta.eta0p5.ct.suite_a.modes.cm_dual.r_syntax_false_pen}{0.1859}
\factdef{C4.audit_4b.by_eta.eta0p5.ct.suite_a.modes.cm_dual.tok_ap}{0.0626}
\factdef{C4.audit_4b.by_eta.eta0p5.ct.suite_a.modes.cm_dual.tok_auroc}{0.5943}
\factdef{C4.audit_4b.by_eta.eta0p5.ct.suite_a.modes.cm_ref.el_ap}{0.7432}
\factdef{C4.audit_4b.by_eta.eta0p5.ct.suite_a.modes.cm_ref.el_auroc}{0.9482}
\factdef{C4.audit_4b.by_eta.eta0p5.ct.suite_a.modes.cm_ref.el_auroc_debiased}{0.7820}
\factdef{C4.audit_4b.by_eta.eta0p5.ct.suite_a.modes.cm_ref.el_auroc_perm_null}{0.6662}
\factdef{C4.audit_4b.by_eta.eta0p5.ct.suite_a.modes.cm_ref.mean_clean_raw}{0.1591}
\factdef{C4.audit_4b.by_eta.eta0p5.ct.suite_a.modes.cm_ref.mean_defect_raw}{-0.4656}
\factdef{C4.audit_4b.by_eta.eta0p5.ct.suite_a.modes.cm_ref.neg_credit_hit_rate}{0.7368}
\factdef{C4.audit_4b.by_eta.eta0p5.ct.suite_a.modes.cm_ref.r_syntax_false_pen}{0.1370}
\factdef{C4.audit_4b.by_eta.eta0p5.ct.suite_a.modes.cm_ref.tok_ap}{0.1038}
\factdef{C4.audit_4b.by_eta.eta0p5.ct.suite_a.modes.cm_ref.tok_auroc}{0.6695}
\factdef{C4.audit_4b.by_eta.eta0p5.ct.suite_a.modes.txt_opsd.el_ap}{0.7127}
\factdef{C4.audit_4b.by_eta.eta0p5.ct.suite_a.modes.txt_opsd.el_auroc}{0.9767}
\factdef{C4.audit_4b.by_eta.eta0p5.ct.suite_a.modes.txt_opsd.el_auroc_debiased}{0.8763}
\factdef{C4.audit_4b.by_eta.eta0p5.ct.suite_a.modes.txt_opsd.el_auroc_perm_null}{0.6004}
\factdef{C4.audit_4b.by_eta.eta0p5.ct.suite_a.modes.txt_opsd.mean_clean_raw}{0.6956}
\factdef{C4.audit_4b.by_eta.eta0p5.ct.suite_a.modes.txt_opsd.mean_defect_raw}{-1.1006}
\factdef{C4.audit_4b.by_eta.eta0p5.ct.suite_a.modes.txt_opsd.neg_credit_hit_rate}{0.8860}
\factdef{C4.audit_4b.by_eta.eta0p5.ct.suite_a.modes.txt_opsd.r_syntax_false_pen}{0.3964}
\factdef{C4.audit_4b.by_eta.eta0p5.ct.suite_a.modes.txt_opsd.tok_ap}{0.2428}
\factdef{C4.audit_4b.by_eta.eta0p5.ct.suite_a.modes.txt_opsd.tok_auroc}{0.7767}
\factdef{C4.audit_4b.by_eta.eta0p5.ct.suite_a.n_unique_diagrams}{11}
\factdef{C4.audit_4b.by_eta.eta0p5.ct.suite_a.pointing.attn_all8_control_img2.area_enrichment}{1.627}
\factdef{C4.audit_4b.by_eta.eta0p5.ct.suite_a.pointing.attn_all8_control_img2.patch_auroc}{0.6503}
\factdef{C4.audit_4b.by_eta.eta0p5.ct.suite_a.pointing.attn_all8_control_img2.top10_hit}{0.1333}
\factdef{C4.audit_4b.by_eta.eta0p5.ct.suite_a.pointing.attn_all8_control_img2.top5_hit}{0.1000}
\factdef{C4.audit_4b.by_eta.eta0p5.ct.suite_a.pointing.attn_all8_defect_img2.area_enrichment}{5.724}
\factdef{C4.audit_4b.by_eta.eta0p5.ct.suite_a.pointing.attn_all8_defect_img2.patch_auroc}{0.7770}
\factdef{C4.audit_4b.by_eta.eta0p5.ct.suite_a.pointing.attn_all8_defect_img2.top10_hit}{0.3333}
\factdef{C4.audit_4b.by_eta.eta0p5.ct.suite_a.pointing.attn_all8_defect_img2.top5_hit}{0.4000}
\factdef{C4.audit_4b.by_eta.eta0p5.ct.suite_a.pointing.attn_all8_topk_neg_img2.area_enrichment}{2.596}
\factdef{C4.audit_4b.by_eta.eta0p5.ct.suite_a.pointing.attn_all8_topk_neg_img2.patch_auroc}{0.6530}
\factdef{C4.audit_4b.by_eta.eta0p5.ct.suite_a.pointing.attn_all8_topk_neg_img2.top10_hit}{0.2500}
\factdef{C4.audit_4b.by_eta.eta0p5.ct.suite_a.pointing.attn_all8_topk_neg_img2.top5_hit}{0.3000}
\factdef{C4.audit_4b.by_eta.eta0p5.ct.suite_a.pointing.attn_img2_share_mean}{0.3435}
\factdef{C4.audit_4b.by_eta.eta0p5.ct.suite_a.pointing.attn_vs_grad_img2_cosine_mean}{0.4325}
\factdef{C4.audit_4b.by_eta.eta0p5.ct.suite_a.pointing.attn_vs_grad_img2_spearman_mean}{0.4174}
\factdef{C4.audit_4b.by_eta.eta0p5.ct.suite_a.pointing.grad_control_img2.area_enrichment}{1.379}
\factdef{C4.audit_4b.by_eta.eta0p5.ct.suite_a.pointing.grad_control_img2.patch_auroc}{0.6739}
\factdef{C4.audit_4b.by_eta.eta0p5.ct.suite_a.pointing.grad_control_img2.top10_hit}{0.1167}
\factdef{C4.audit_4b.by_eta.eta0p5.ct.suite_a.pointing.grad_control_img2.top5_hit}{0.0333}
\factdef{C4.audit_4b.by_eta.eta0p5.ct.suite_a.pointing.grad_defect_img2.area_enrichment}{1.962}
\factdef{C4.audit_4b.by_eta.eta0p5.ct.suite_a.pointing.grad_defect_img2.patch_auroc}{0.7764}
\factdef{C4.audit_4b.by_eta.eta0p5.ct.suite_a.pointing.grad_defect_img2.top10_hit}{0.2500}
\factdef{C4.audit_4b.by_eta.eta0p5.ct.suite_a.pointing.grad_defect_img2.top5_hit}{0.2667}
\factdef{C4.audit_4b.by_eta.eta0p5.ct.suite_a.pointing.grad_img2_share_mean}{0.4365}
\factdef{C4.audit_4b.by_eta.eta0p5.ct.suite_b.copy_gap_clean}{0.1336}
\factdef{C4.audit_4b.by_eta.eta0p5.ct.suite_b.copy_gap_defect}{0.2349}
\factdef{C4.audit_4b.by_eta.eta0p5.ct.suite_b.modes.cm_contrast.el_ap}{0.4087}
\factdef{C4.audit_4b.by_eta.eta0p5.ct.suite_b.modes.cm_contrast.el_auroc}{0.4959}
\factdef{C4.audit_4b.by_eta.eta0p5.ct.suite_b.modes.cm_contrast.el_auroc_debiased}{0.5032}
\factdef{C4.audit_4b.by_eta.eta0p5.ct.suite_b.modes.cm_contrast.el_auroc_perm_null}{0.4927}
\factdef{C4.audit_4b.by_eta.eta0p5.ct.suite_b.modes.cm_contrast.mean_clean_raw}{-0.0639}
\factdef{C4.audit_4b.by_eta.eta0p5.ct.suite_b.modes.cm_contrast.mean_defect_raw}{-0.0696}
\factdef{C4.audit_4b.by_eta.eta0p5.ct.suite_b.modes.cm_contrast.neg_credit_hit_rate}{0.3039}
\factdef{C4.audit_4b.by_eta.eta0p5.ct.suite_b.modes.cm_contrast.r_syntax_false_pen}{0.0000}
\factdef{C4.audit_4b.by_eta.eta0p5.ct.suite_b.modes.cm_contrast.tok_ap}{0.3106}
\factdef{C4.audit_4b.by_eta.eta0p5.ct.suite_b.modes.cm_contrast.tok_auroc}{0.5182}
\factdef{C4.audit_4b.by_eta.eta0p5.ct.suite_b.modes.cm_contrast_dz.el_ap}{0.4089}
\factdef{C4.audit_4b.by_eta.eta0p5.ct.suite_b.modes.cm_contrast_dz.el_auroc}{0.4966}
\factdef{C4.audit_4b.by_eta.eta0p5.ct.suite_b.modes.cm_contrast_dz.el_auroc_debiased}{0.5040}
\factdef{C4.audit_4b.by_eta.eta0p5.ct.suite_b.modes.cm_contrast_dz.el_auroc_perm_null}{0.4926}
\factdef{C4.audit_4b.by_eta.eta0p5.ct.suite_b.modes.cm_contrast_dz.mean_clean_raw}{-0.0621}
\factdef{C4.audit_4b.by_eta.eta0p5.ct.suite_b.modes.cm_contrast_dz.mean_defect_raw}{-0.0680}
\factdef{C4.audit_4b.by_eta.eta0p5.ct.suite_b.modes.cm_contrast_dz.neg_credit_hit_rate}{0.2953}
\factdef{C4.audit_4b.by_eta.eta0p5.ct.suite_b.modes.cm_contrast_dz.r_syntax_false_pen}{0.0000}
\factdef{C4.audit_4b.by_eta.eta0p5.ct.suite_b.modes.cm_contrast_dz.tok_ap}{0.3102}
\factdef{C4.audit_4b.by_eta.eta0p5.ct.suite_b.modes.cm_contrast_dz.tok_auroc}{0.5167}
\factdef{C4.audit_4b.by_eta.eta0p5.ct.suite_b.modes.cm_dual.el_ap}{0.3136}
\factdef{C4.audit_4b.by_eta.eta0p5.ct.suite_b.modes.cm_dual.el_auroc}{0.3847}
\factdef{C4.audit_4b.by_eta.eta0p5.ct.suite_b.modes.cm_dual.el_auroc_debiased}{0.3950}
\factdef{C4.audit_4b.by_eta.eta0p5.ct.suite_b.modes.cm_dual.el_auroc_perm_null}{0.4897}
\factdef{C4.audit_4b.by_eta.eta0p5.ct.suite_b.modes.cm_dual.mean_clean_raw}{0.0983}
\factdef{C4.audit_4b.by_eta.eta0p5.ct.suite_b.modes.cm_dual.mean_defect_raw}{0.1955}
\factdef{C4.audit_4b.by_eta.eta0p5.ct.suite_b.modes.cm_dual.neg_credit_hit_rate}{0.6852}
\factdef{C4.audit_4b.by_eta.eta0p5.ct.suite_b.modes.cm_dual.r_syntax_false_pen}{0.0000}
\factdef{C4.audit_4b.by_eta.eta0p5.ct.suite_b.modes.cm_dual.tok_ap}{0.2873}
\factdef{C4.audit_4b.by_eta.eta0p5.ct.suite_b.modes.cm_dual.tok_auroc}{0.4776}
\factdef{C4.audit_4b.by_eta.eta0p5.ct.suite_b.modes.cm_ref.el_ap}{0.4092}
\factdef{C4.audit_4b.by_eta.eta0p5.ct.suite_b.modes.cm_ref.el_auroc}{0.5177}
\factdef{C4.audit_4b.by_eta.eta0p5.ct.suite_b.modes.cm_ref.el_auroc_debiased}{0.5182}
\factdef{C4.audit_4b.by_eta.eta0p5.ct.suite_b.modes.cm_ref.el_auroc_perm_null}{0.4995}
\factdef{C4.audit_4b.by_eta.eta0p5.ct.suite_b.modes.cm_ref.mean_clean_raw}{-0.0353}
\factdef{C4.audit_4b.by_eta.eta0p5.ct.suite_b.modes.cm_ref.mean_defect_raw}{-0.0395}
\factdef{C4.audit_4b.by_eta.eta0p5.ct.suite_b.modes.cm_ref.neg_credit_hit_rate}{0.3398}
\factdef{C4.audit_4b.by_eta.eta0p5.ct.suite_b.modes.cm_ref.r_syntax_false_pen}{0.0000}
\factdef{C4.audit_4b.by_eta.eta0p5.ct.suite_b.modes.cm_ref.tok_ap}{0.3042}
\factdef{C4.audit_4b.by_eta.eta0p5.ct.suite_b.modes.cm_ref.tok_auroc}{0.5056}
\factdef{C4.audit_4b.by_eta.eta0p5.ct.suite_b.modes.txt_opsd.el_ap}{0.3939}
\factdef{C4.audit_4b.by_eta.eta0p5.ct.suite_b.modes.txt_opsd.el_auroc}{0.4860}
\factdef{C4.audit_4b.by_eta.eta0p5.ct.suite_b.modes.txt_opsd.el_auroc_debiased}{0.4874}
\factdef{C4.audit_4b.by_eta.eta0p5.ct.suite_b.modes.txt_opsd.el_auroc_perm_null}{0.4986}
\factdef{C4.audit_4b.by_eta.eta0p5.ct.suite_b.modes.txt_opsd.mean_clean_raw}{-0.0292}
\factdef{C4.audit_4b.by_eta.eta0p5.ct.suite_b.modes.txt_opsd.mean_defect_raw}{-0.0257}
\factdef{C4.audit_4b.by_eta.eta0p5.ct.suite_b.modes.txt_opsd.neg_credit_hit_rate}{0.3818}
\factdef{C4.audit_4b.by_eta.eta0p5.ct.suite_b.modes.txt_opsd.r_syntax_false_pen}{0.0000}
\factdef{C4.audit_4b.by_eta.eta0p5.ct.suite_b.modes.txt_opsd.tok_ap}{0.3073}
\factdef{C4.audit_4b.by_eta.eta0p5.ct.suite_b.modes.txt_opsd.tok_auroc}{0.5142}
\factdef{C4.audit_4b.by_eta.eta0p5.ct.suite_b.n_unique_diagrams}{25}
\factdef{C4.audit_4b.by_eta.eta0p5.ct.suite_b.pointing.attn_all8_control_img2.area_enrichment}{1.031}
\factdef{C4.audit_4b.by_eta.eta0p5.ct.suite_b.pointing.attn_all8_control_img2.patch_auroc}{0.5714}
\factdef{C4.audit_4b.by_eta.eta0p5.ct.suite_b.pointing.attn_all8_control_img2.top10_hit}{0.4500}
\factdef{C4.audit_4b.by_eta.eta0p5.ct.suite_b.pointing.attn_all8_control_img2.top5_hit}{0.4333}
\factdef{C4.audit_4b.by_eta.eta0p5.ct.suite_b.pointing.attn_all8_defect_img2.area_enrichment}{2.433}
\factdef{C4.audit_4b.by_eta.eta0p5.ct.suite_b.pointing.attn_all8_defect_img2.patch_auroc}{0.7137}
\factdef{C4.audit_4b.by_eta.eta0p5.ct.suite_b.pointing.attn_all8_defect_img2.top10_hit}{0.4667}
\factdef{C4.audit_4b.by_eta.eta0p5.ct.suite_b.pointing.attn_all8_defect_img2.top5_hit}{0.4333}
\factdef{C4.audit_4b.by_eta.eta0p5.ct.suite_b.pointing.attn_all8_topk_neg_img2.area_enrichment}{1.977}
\factdef{C4.audit_4b.by_eta.eta0p5.ct.suite_b.pointing.attn_all8_topk_neg_img2.patch_auroc}{0.7273}
\factdef{C4.audit_4b.by_eta.eta0p5.ct.suite_b.pointing.attn_all8_topk_neg_img2.top10_hit}{0.6500}
\factdef{C4.audit_4b.by_eta.eta0p5.ct.suite_b.pointing.attn_all8_topk_neg_img2.top5_hit}{0.6667}
\factdef{C4.audit_4b.by_eta.eta0p5.ct.suite_b.pointing.attn_img2_share_mean}{0.6450}
\factdef{C4.audit_4b.by_eta.eta0p5.ct.suite_b.pointing.attn_vs_grad_img2_cosine_mean}{0.3422}
\factdef{C4.audit_4b.by_eta.eta0p5.ct.suite_b.pointing.attn_vs_grad_img2_spearman_mean}{0.0919}
\factdef{C4.audit_4b.by_eta.eta0p5.ct.suite_b.pointing.element_specific_patch_auroc_mean}{0.7240}
\factdef{C4.audit_4b.by_eta.eta0p5.ct.suite_b.pointing.grad_control_img2.area_enrichment}{0.894}
\factdef{C4.audit_4b.by_eta.eta0p5.ct.suite_b.pointing.grad_control_img2.patch_auroc}{0.4920}
\factdef{C4.audit_4b.by_eta.eta0p5.ct.suite_b.pointing.grad_control_img2.top10_hit}{0.2667}
\factdef{C4.audit_4b.by_eta.eta0p5.ct.suite_b.pointing.grad_control_img2.top5_hit}{0.2333}
\factdef{C4.audit_4b.by_eta.eta0p5.ct.suite_b.pointing.grad_defect_img2.area_enrichment}{1.413}
\factdef{C4.audit_4b.by_eta.eta0p5.ct.suite_b.pointing.grad_defect_img2.patch_auroc}{0.6648}
\factdef{C4.audit_4b.by_eta.eta0p5.ct.suite_b.pointing.grad_defect_img2.top10_hit}{0.4833}
\factdef{C4.audit_4b.by_eta.eta0p5.ct.suite_b.pointing.grad_defect_img2.top5_hit}{0.4333}
\factdef{C4.audit_4b.by_eta.eta0p5.ct.suite_b.pointing.grad_img2_share_mean}{0.4924}
\factdef{C4.audit_4b.by_eta.eta0p5.ct.vis_mass_all8}{0.1099}
\factdef{C4.audit_4b.by_eta.eta0p5.flat.lp_diff_nats}{0.2157}
\factdef{C4.audit_4b.by_eta.eta0p5.flat.suite_a.copy_gap_clean}{0.0007}
\factdef{C4.audit_4b.by_eta.eta0p5.flat.suite_a.copy_gap_defect}{0.0555}
\factdef{C4.audit_4b.by_eta.eta0p5.flat.suite_a.modes.cm_contrast.el_ap}{0.6508}
\factdef{C4.audit_4b.by_eta.eta0p5.flat.suite_a.modes.cm_contrast.el_auroc}{0.8443}
\factdef{C4.audit_4b.by_eta.eta0p5.flat.suite_a.modes.cm_contrast.el_auroc_debiased}{0.7648}
\factdef{C4.audit_4b.by_eta.eta0p5.flat.suite_a.modes.cm_contrast.el_auroc_perm_null}{0.5795}
\factdef{C4.audit_4b.by_eta.eta0p5.flat.suite_a.modes.cm_contrast.mean_clean_raw}{0.1231}
\factdef{C4.audit_4b.by_eta.eta0p5.flat.suite_a.modes.cm_contrast.mean_defect_raw}{-0.0685}
\factdef{C4.audit_4b.by_eta.eta0p5.flat.suite_a.modes.cm_contrast.neg_credit_hit_rate}{0.6656}
\factdef{C4.audit_4b.by_eta.eta0p5.flat.suite_a.modes.cm_contrast.r_syntax_false_pen}{0.2900}
\factdef{C4.audit_4b.by_eta.eta0p5.flat.suite_a.modes.cm_contrast.tok_ap}{0.0702}
\factdef{C4.audit_4b.by_eta.eta0p5.flat.suite_a.modes.cm_contrast.tok_auroc}{0.6437}
\factdef{C4.audit_4b.by_eta.eta0p5.flat.suite_a.modes.cm_contrast_dz.el_ap}{0.6506}
\factdef{C4.audit_4b.by_eta.eta0p5.flat.suite_a.modes.cm_contrast_dz.el_auroc}{0.8436}
\factdef{C4.audit_4b.by_eta.eta0p5.flat.suite_a.modes.cm_contrast_dz.el_auroc_debiased}{0.7635}
\factdef{C4.audit_4b.by_eta.eta0p5.flat.suite_a.modes.cm_contrast_dz.el_auroc_perm_null}{0.5801}
\factdef{C4.audit_4b.by_eta.eta0p5.flat.suite_a.modes.cm_contrast_dz.mean_clean_raw}{0.1246}
\factdef{C4.audit_4b.by_eta.eta0p5.flat.suite_a.modes.cm_contrast_dz.mean_defect_raw}{-0.0650}
\factdef{C4.audit_4b.by_eta.eta0p5.flat.suite_a.modes.cm_contrast_dz.neg_credit_hit_rate}{0.6656}
\factdef{C4.audit_4b.by_eta.eta0p5.flat.suite_a.modes.cm_contrast_dz.r_syntax_false_pen}{0.2891}
\factdef{C4.audit_4b.by_eta.eta0p5.flat.suite_a.modes.cm_contrast_dz.tok_ap}{0.0705}
\factdef{C4.audit_4b.by_eta.eta0p5.flat.suite_a.modes.cm_contrast_dz.tok_auroc}{0.6439}
\factdef{C4.audit_4b.by_eta.eta0p5.flat.suite_a.modes.cm_dual.el_ap}{0.5040}
\factdef{C4.audit_4b.by_eta.eta0p5.flat.suite_a.modes.cm_dual.el_auroc}{0.7390}
\factdef{C4.audit_4b.by_eta.eta0p5.flat.suite_a.modes.cm_dual.el_auroc_debiased}{0.6565}
\factdef{C4.audit_4b.by_eta.eta0p5.flat.suite_a.modes.cm_dual.el_auroc_perm_null}{0.5825}
\factdef{C4.audit_4b.by_eta.eta0p5.flat.suite_a.modes.cm_dual.mean_clean_raw}{0.1366}
\factdef{C4.audit_4b.by_eta.eta0p5.flat.suite_a.modes.cm_dual.mean_defect_raw}{0.0328}
\factdef{C4.audit_4b.by_eta.eta0p5.flat.suite_a.modes.cm_dual.neg_credit_hit_rate}{0.5902}
\factdef{C4.audit_4b.by_eta.eta0p5.flat.suite_a.modes.cm_dual.r_syntax_false_pen}{0.3589}
\factdef{C4.audit_4b.by_eta.eta0p5.flat.suite_a.modes.cm_dual.tok_ap}{0.0564}
\factdef{C4.audit_4b.by_eta.eta0p5.flat.suite_a.modes.cm_dual.tok_auroc}{0.5924}
\factdef{C4.audit_4b.by_eta.eta0p5.flat.suite_a.modes.cm_ref.el_ap}{0.6221}
\factdef{C4.audit_4b.by_eta.eta0p5.flat.suite_a.modes.cm_ref.el_auroc}{0.8248}
\factdef{C4.audit_4b.by_eta.eta0p5.flat.suite_a.modes.cm_ref.el_auroc_debiased}{0.7349}
\factdef{C4.audit_4b.by_eta.eta0p5.flat.suite_a.modes.cm_ref.el_auroc_perm_null}{0.5899}
\factdef{C4.audit_4b.by_eta.eta0p5.flat.suite_a.modes.cm_ref.mean_clean_raw}{0.1360}
\factdef{C4.audit_4b.by_eta.eta0p5.flat.suite_a.modes.cm_ref.mean_defect_raw}{-0.0226}
\factdef{C4.audit_4b.by_eta.eta0p5.flat.suite_a.modes.cm_ref.neg_credit_hit_rate}{0.6459}
\factdef{C4.audit_4b.by_eta.eta0p5.flat.suite_a.modes.cm_ref.r_syntax_false_pen}{0.2850}
\factdef{C4.audit_4b.by_eta.eta0p5.flat.suite_a.modes.cm_ref.tok_ap}{0.0750}
\factdef{C4.audit_4b.by_eta.eta0p5.flat.suite_a.modes.cm_ref.tok_auroc}{0.6325}
\factdef{C4.audit_4b.by_eta.eta0p5.flat.suite_a.modes.txt_opsd.el_ap}{0.8605}
\factdef{C4.audit_4b.by_eta.eta0p5.flat.suite_a.modes.txt_opsd.el_auroc}{0.9426}
\factdef{C4.audit_4b.by_eta.eta0p5.flat.suite_a.modes.txt_opsd.el_auroc_debiased}{0.8754}
\factdef{C4.audit_4b.by_eta.eta0p5.flat.suite_a.modes.txt_opsd.el_auroc_perm_null}{0.5672}
\factdef{C4.audit_4b.by_eta.eta0p5.flat.suite_a.modes.txt_opsd.mean_clean_raw}{0.5382}
\factdef{C4.audit_4b.by_eta.eta0p5.flat.suite_a.modes.txt_opsd.mean_defect_raw}{-0.0076}
\factdef{C4.audit_4b.by_eta.eta0p5.flat.suite_a.modes.txt_opsd.neg_credit_hit_rate}{0.6885}
\factdef{C4.audit_4b.by_eta.eta0p5.flat.suite_a.modes.txt_opsd.r_syntax_false_pen}{0.2046}
\factdef{C4.audit_4b.by_eta.eta0p5.flat.suite_a.modes.txt_opsd.tok_ap}{0.2373}
\factdef{C4.audit_4b.by_eta.eta0p5.flat.suite_a.modes.txt_opsd.tok_auroc}{0.6907}
\factdef{C4.audit_4b.by_eta.eta0p5.flat.suite_a.n_unique_diagrams}{12}
\factdef{C4.audit_4b.by_eta.eta0p5.flat.suite_a.pointing.attn_all8_control_img2.area_enrichment}{1.635}
\factdef{C4.audit_4b.by_eta.eta0p5.flat.suite_a.pointing.attn_all8_control_img2.patch_auroc}{0.5895}
\factdef{C4.audit_4b.by_eta.eta0p5.flat.suite_a.pointing.attn_all8_control_img2.top10_hit}{0.2833}
\factdef{C4.audit_4b.by_eta.eta0p5.flat.suite_a.pointing.attn_all8_control_img2.top5_hit}{0.2667}
\factdef{C4.audit_4b.by_eta.eta0p5.flat.suite_a.pointing.attn_all8_defect_img2.area_enrichment}{3.731}
\factdef{C4.audit_4b.by_eta.eta0p5.flat.suite_a.pointing.attn_all8_defect_img2.patch_auroc}{0.7054}
\factdef{C4.audit_4b.by_eta.eta0p5.flat.suite_a.pointing.attn_all8_defect_img2.top10_hit}{0.6000}
\factdef{C4.audit_4b.by_eta.eta0p5.flat.suite_a.pointing.attn_all8_defect_img2.top5_hit}{0.6333}
\factdef{C4.audit_4b.by_eta.eta0p5.flat.suite_a.pointing.attn_all8_topk_neg_img2.area_enrichment}{2.030}
\factdef{C4.audit_4b.by_eta.eta0p5.flat.suite_a.pointing.attn_all8_topk_neg_img2.patch_auroc}{0.6103}
\factdef{C4.audit_4b.by_eta.eta0p5.flat.suite_a.pointing.attn_all8_topk_neg_img2.top10_hit}{0.4333}
\factdef{C4.audit_4b.by_eta.eta0p5.flat.suite_a.pointing.attn_all8_topk_neg_img2.top5_hit}{0.4667}
\factdef{C4.audit_4b.by_eta.eta0p5.flat.suite_a.pointing.attn_img2_share_mean}{0.3364}
\factdef{C4.audit_4b.by_eta.eta0p5.flat.suite_a.pointing.attn_vs_grad_img2_cosine_mean}{0.4928}
\factdef{C4.audit_4b.by_eta.eta0p5.flat.suite_a.pointing.attn_vs_grad_img2_spearman_mean}{0.4631}
\factdef{C4.audit_4b.by_eta.eta0p5.flat.suite_a.pointing.element_specific_patch_auroc_mean}{0.8690}
\factdef{C4.audit_4b.by_eta.eta0p5.flat.suite_a.pointing.grad_control_img2.area_enrichment}{1.103}
\factdef{C4.audit_4b.by_eta.eta0p5.flat.suite_a.pointing.grad_control_img2.patch_auroc}{0.5624}
\factdef{C4.audit_4b.by_eta.eta0p5.flat.suite_a.pointing.grad_control_img2.top10_hit}{0.2167}
\factdef{C4.audit_4b.by_eta.eta0p5.flat.suite_a.pointing.grad_control_img2.top5_hit}{0.2333}
\factdef{C4.audit_4b.by_eta.eta0p5.flat.suite_a.pointing.grad_defect_img2.area_enrichment}{1.864}
\factdef{C4.audit_4b.by_eta.eta0p5.flat.suite_a.pointing.grad_defect_img2.patch_auroc}{0.6930}
\factdef{C4.audit_4b.by_eta.eta0p5.flat.suite_a.pointing.grad_defect_img2.top10_hit}{0.4667}
\factdef{C4.audit_4b.by_eta.eta0p5.flat.suite_a.pointing.grad_defect_img2.top5_hit}{0.5667}
\factdef{C4.audit_4b.by_eta.eta0p5.flat.suite_a.pointing.grad_img2_share_mean}{0.4436}
\factdef{C4.audit_4b.by_eta.eta0p5.flat.suite_b.copy_gap_clean}{0.1206}
\factdef{C4.audit_4b.by_eta.eta0p5.flat.suite_b.copy_gap_defect}{0.2081}
\factdef{C4.audit_4b.by_eta.eta0p5.flat.suite_b.modes.cm_contrast.el_ap}{0.2830}
\factdef{C4.audit_4b.by_eta.eta0p5.flat.suite_b.modes.cm_contrast.el_auroc}{0.5930}
\factdef{C4.audit_4b.by_eta.eta0p5.flat.suite_b.modes.cm_contrast.el_auroc_debiased}{0.5766}
\factdef{C4.audit_4b.by_eta.eta0p5.flat.suite_b.modes.cm_contrast.el_auroc_perm_null}{0.5164}
\factdef{C4.audit_4b.by_eta.eta0p5.flat.suite_b.modes.cm_contrast.mean_clean_raw}{-0.0417}
\factdef{C4.audit_4b.by_eta.eta0p5.flat.suite_b.modes.cm_contrast.mean_defect_raw}{-0.0577}
\factdef{C4.audit_4b.by_eta.eta0p5.flat.suite_b.modes.cm_contrast.neg_credit_hit_rate}{0.3166}
\factdef{C4.audit_4b.by_eta.eta0p5.flat.suite_b.modes.cm_contrast.r_syntax_false_pen}{0.0000}
\factdef{C4.audit_4b.by_eta.eta0p5.flat.suite_b.modes.cm_contrast.tok_ap}{0.2926}
\factdef{C4.audit_4b.by_eta.eta0p5.flat.suite_b.modes.cm_contrast.tok_auroc}{0.5038}
\factdef{C4.audit_4b.by_eta.eta0p5.flat.suite_b.modes.cm_contrast_dz.el_ap}{0.2828}
\factdef{C4.audit_4b.by_eta.eta0p5.flat.suite_b.modes.cm_contrast_dz.el_auroc}{0.5917}
\factdef{C4.audit_4b.by_eta.eta0p5.flat.suite_b.modes.cm_contrast_dz.el_auroc_debiased}{0.5754}
\factdef{C4.audit_4b.by_eta.eta0p5.flat.suite_b.modes.cm_contrast_dz.el_auroc_perm_null}{0.5163}
\factdef{C4.audit_4b.by_eta.eta0p5.flat.suite_b.modes.cm_contrast_dz.mean_clean_raw}{-0.0403}
\factdef{C4.audit_4b.by_eta.eta0p5.flat.suite_b.modes.cm_contrast_dz.mean_defect_raw}{-0.0563}
\factdef{C4.audit_4b.by_eta.eta0p5.flat.suite_b.modes.cm_contrast_dz.neg_credit_hit_rate}{0.3021}
\factdef{C4.audit_4b.by_eta.eta0p5.flat.suite_b.modes.cm_contrast_dz.r_syntax_false_pen}{0.0000}
\factdef{C4.audit_4b.by_eta.eta0p5.flat.suite_b.modes.cm_contrast_dz.tok_ap}{0.2910}
\factdef{C4.audit_4b.by_eta.eta0p5.flat.suite_b.modes.cm_contrast_dz.tok_auroc}{0.5006}
\factdef{C4.audit_4b.by_eta.eta0p5.flat.suite_b.modes.cm_dual.el_ap}{0.2102}
\factdef{C4.audit_4b.by_eta.eta0p5.flat.suite_b.modes.cm_dual.el_auroc}{0.4115}
\factdef{C4.audit_4b.by_eta.eta0p5.flat.suite_b.modes.cm_dual.el_auroc_debiased}{0.4258}
\factdef{C4.audit_4b.by_eta.eta0p5.flat.suite_b.modes.cm_dual.el_auroc_perm_null}{0.4857}
\factdef{C4.audit_4b.by_eta.eta0p5.flat.suite_b.modes.cm_dual.mean_clean_raw}{0.0962}
\factdef{C4.audit_4b.by_eta.eta0p5.flat.suite_b.modes.cm_dual.mean_defect_raw}{0.1780}
\factdef{C4.audit_4b.by_eta.eta0p5.flat.suite_b.modes.cm_dual.neg_credit_hit_rate}{0.5798}
\factdef{C4.audit_4b.by_eta.eta0p5.flat.suite_b.modes.cm_dual.r_syntax_false_pen}{0.0000}
\factdef{C4.audit_4b.by_eta.eta0p5.flat.suite_b.modes.cm_dual.tok_ap}{0.2804}
\factdef{C4.audit_4b.by_eta.eta0p5.flat.suite_b.modes.cm_dual.tok_auroc}{0.4857}
\factdef{C4.audit_4b.by_eta.eta0p5.flat.suite_b.modes.cm_ref.el_ap}{0.2566}
\factdef{C4.audit_4b.by_eta.eta0p5.flat.suite_b.modes.cm_ref.el_auroc}{0.5486}
\factdef{C4.audit_4b.by_eta.eta0p5.flat.suite_b.modes.cm_ref.el_auroc_debiased}{0.5477}
\factdef{C4.audit_4b.by_eta.eta0p5.flat.suite_b.modes.cm_ref.el_auroc_perm_null}{0.5009}
\factdef{C4.audit_4b.by_eta.eta0p5.flat.suite_b.modes.cm_ref.mean_clean_raw}{-0.0243}
\factdef{C4.audit_4b.by_eta.eta0p5.flat.suite_b.modes.cm_ref.mean_defect_raw}{-0.0301}
\factdef{C4.audit_4b.by_eta.eta0p5.flat.suite_b.modes.cm_ref.neg_credit_hit_rate}{0.2963}
\factdef{C4.audit_4b.by_eta.eta0p5.flat.suite_b.modes.cm_ref.r_syntax_false_pen}{0.0000}
\factdef{C4.audit_4b.by_eta.eta0p5.flat.suite_b.modes.cm_ref.tok_ap}{0.2851}
\factdef{C4.audit_4b.by_eta.eta0p5.flat.suite_b.modes.cm_ref.tok_auroc}{0.4969}
\factdef{C4.audit_4b.by_eta.eta0p5.flat.suite_b.modes.txt_opsd.el_ap}{0.2375}
\factdef{C4.audit_4b.by_eta.eta0p5.flat.suite_b.modes.txt_opsd.el_auroc}{0.5018}
\factdef{C4.audit_4b.by_eta.eta0p5.flat.suite_b.modes.txt_opsd.el_auroc_debiased}{0.5043}
\factdef{C4.audit_4b.by_eta.eta0p5.flat.suite_b.modes.txt_opsd.el_auroc_perm_null}{0.4975}
\factdef{C4.audit_4b.by_eta.eta0p5.flat.suite_b.modes.txt_opsd.mean_clean_raw}{-0.0237}
\factdef{C4.audit_4b.by_eta.eta0p5.flat.suite_b.modes.txt_opsd.mean_defect_raw}{-0.0185}
\factdef{C4.audit_4b.by_eta.eta0p5.flat.suite_b.modes.txt_opsd.neg_credit_hit_rate}{0.3300}
\factdef{C4.audit_4b.by_eta.eta0p5.flat.suite_b.modes.txt_opsd.r_syntax_false_pen}{0.0000}
\factdef{C4.audit_4b.by_eta.eta0p5.flat.suite_b.modes.txt_opsd.tok_ap}{0.2886}
\factdef{C4.audit_4b.by_eta.eta0p5.flat.suite_b.modes.txt_opsd.tok_auroc}{0.5050}
\factdef{C4.audit_4b.by_eta.eta0p5.flat.suite_b.n_unique_diagrams}{25}
\factdef{C4.audit_4b.by_eta.eta0p5.flat.suite_b.pointing.attn_all8_control_img2.area_enrichment}{0.871}
\factdef{C4.audit_4b.by_eta.eta0p5.flat.suite_b.pointing.attn_all8_control_img2.patch_auroc}{0.4897}
\factdef{C4.audit_4b.by_eta.eta0p5.flat.suite_b.pointing.attn_all8_control_img2.top10_hit}{0.1833}
\factdef{C4.audit_4b.by_eta.eta0p5.flat.suite_b.pointing.attn_all8_control_img2.top5_hit}{0.2000}
\factdef{C4.audit_4b.by_eta.eta0p5.flat.suite_b.pointing.attn_all8_defect_img2.area_enrichment}{1.773}
\factdef{C4.audit_4b.by_eta.eta0p5.flat.suite_b.pointing.attn_all8_defect_img2.patch_auroc}{0.6313}
\factdef{C4.audit_4b.by_eta.eta0p5.flat.suite_b.pointing.attn_all8_defect_img2.top10_hit}{0.4333}
\factdef{C4.audit_4b.by_eta.eta0p5.flat.suite_b.pointing.attn_all8_defect_img2.top5_hit}{0.4333}
\factdef{C4.audit_4b.by_eta.eta0p5.flat.suite_b.pointing.attn_all8_topk_neg_img2.area_enrichment}{1.629}
\factdef{C4.audit_4b.by_eta.eta0p5.flat.suite_b.pointing.attn_all8_topk_neg_img2.patch_auroc}{0.6558}
\factdef{C4.audit_4b.by_eta.eta0p5.flat.suite_b.pointing.attn_all8_topk_neg_img2.top10_hit}{0.5667}
\factdef{C4.audit_4b.by_eta.eta0p5.flat.suite_b.pointing.attn_all8_topk_neg_img2.top5_hit}{0.5000}
\factdef{C4.audit_4b.by_eta.eta0p5.flat.suite_b.pointing.attn_img2_share_mean}{0.4216}
\factdef{C4.audit_4b.by_eta.eta0p5.flat.suite_b.pointing.attn_vs_grad_img2_cosine_mean}{0.4845}
\factdef{C4.audit_4b.by_eta.eta0p5.flat.suite_b.pointing.attn_vs_grad_img2_spearman_mean}{0.3721}
\factdef{C4.audit_4b.by_eta.eta0p5.flat.suite_b.pointing.element_specific_patch_auroc_mean}{0.7555}
\factdef{C4.audit_4b.by_eta.eta0p5.flat.suite_b.pointing.grad_control_img2.area_enrichment}{0.848}
\factdef{C4.audit_4b.by_eta.eta0p5.flat.suite_b.pointing.grad_control_img2.patch_auroc}{0.4412}
\factdef{C4.audit_4b.by_eta.eta0p5.flat.suite_b.pointing.grad_control_img2.top10_hit}{0.2500}
\factdef{C4.audit_4b.by_eta.eta0p5.flat.suite_b.pointing.grad_control_img2.top5_hit}{0.2000}
\factdef{C4.audit_4b.by_eta.eta0p5.flat.suite_b.pointing.grad_defect_img2.area_enrichment}{1.437}
\factdef{C4.audit_4b.by_eta.eta0p5.flat.suite_b.pointing.grad_defect_img2.patch_auroc}{0.5978}
\factdef{C4.audit_4b.by_eta.eta0p5.flat.suite_b.pointing.grad_defect_img2.top10_hit}{0.4000}
\factdef{C4.audit_4b.by_eta.eta0p5.flat.suite_b.pointing.grad_defect_img2.top5_hit}{0.4333}
\factdef{C4.audit_4b.by_eta.eta0p5.flat.suite_b.pointing.grad_img2_share_mean}{0.4719}
\factdef{C4.audit_4b.by_eta.eta0p5.flat.vis_mass_all8}{0.1054}
\factdef{C4.audit_4b.by_eta.eta1p0.ct.lp_diff_nats}{0.2199}
\factdef{C4.audit_4b.by_eta.eta1p0.ct.suite_a.copy_gap_clean}{0.0027}
\factdef{C4.audit_4b.by_eta.eta1p0.ct.suite_a.copy_gap_defect}{0.1756}
\factdef{C4.audit_4b.by_eta.eta1p0.ct.suite_a.modes.cm_contrast.el_ap}{0.8190}
\factdef{C4.audit_4b.by_eta.eta1p0.ct.suite_a.modes.cm_contrast.el_auroc}{0.9563}
\factdef{C4.audit_4b.by_eta.eta1p0.ct.suite_a.modes.cm_contrast.el_auroc_debiased}{0.7884}
\factdef{C4.audit_4b.by_eta.eta1p0.ct.suite_a.modes.cm_contrast.el_auroc_perm_null}{0.6679}
\factdef{C4.audit_4b.by_eta.eta1p0.ct.suite_a.modes.cm_contrast.mean_clean_raw}{0.1375}
\factdef{C4.audit_4b.by_eta.eta1p0.ct.suite_a.modes.cm_contrast.mean_defect_raw}{-0.3853}
\factdef{C4.audit_4b.by_eta.eta1p0.ct.suite_a.modes.cm_contrast.neg_credit_hit_rate}{0.7193}
\factdef{C4.audit_4b.by_eta.eta1p0.ct.suite_a.modes.cm_contrast.r_syntax_false_pen}{0.1018}
\factdef{C4.audit_4b.by_eta.eta1p0.ct.suite_a.modes.cm_contrast.tok_ap}{0.0824}
\factdef{C4.audit_4b.by_eta.eta1p0.ct.suite_a.modes.cm_contrast.tok_auroc}{0.6325}
\factdef{C4.audit_4b.by_eta.eta1p0.ct.suite_a.modes.cm_contrast_dz.el_ap}{0.8200}
\factdef{C4.audit_4b.by_eta.eta1p0.ct.suite_a.modes.cm_contrast_dz.el_auroc}{0.9577}
\factdef{C4.audit_4b.by_eta.eta1p0.ct.suite_a.modes.cm_contrast_dz.el_auroc_debiased}{0.7887}
\factdef{C4.audit_4b.by_eta.eta1p0.ct.suite_a.modes.cm_contrast_dz.el_auroc_perm_null}{0.6690}
\factdef{C4.audit_4b.by_eta.eta1p0.ct.suite_a.modes.cm_contrast_dz.mean_clean_raw}{0.1391}
\factdef{C4.audit_4b.by_eta.eta1p0.ct.suite_a.modes.cm_contrast_dz.mean_defect_raw}{-0.3835}
\factdef{C4.audit_4b.by_eta.eta1p0.ct.suite_a.modes.cm_contrast_dz.neg_credit_hit_rate}{0.7105}
\factdef{C4.audit_4b.by_eta.eta1p0.ct.suite_a.modes.cm_contrast_dz.r_syntax_false_pen}{0.1014}
\factdef{C4.audit_4b.by_eta.eta1p0.ct.suite_a.modes.cm_contrast_dz.tok_ap}{0.0825}
\factdef{C4.audit_4b.by_eta.eta1p0.ct.suite_a.modes.cm_contrast_dz.tok_auroc}{0.6268}
\factdef{C4.audit_4b.by_eta.eta1p0.ct.suite_a.modes.cm_dual.el_ap}{0.6971}
\factdef{C4.audit_4b.by_eta.eta1p0.ct.suite_a.modes.cm_dual.el_auroc}{0.8856}
\factdef{C4.audit_4b.by_eta.eta1p0.ct.suite_a.modes.cm_dual.el_auroc_debiased}{0.7087}
\factdef{C4.audit_4b.by_eta.eta1p0.ct.suite_a.modes.cm_dual.el_auroc_perm_null}{0.6769}
\factdef{C4.audit_4b.by_eta.eta1p0.ct.suite_a.modes.cm_dual.mean_clean_raw}{0.1511}
\factdef{C4.audit_4b.by_eta.eta1p0.ct.suite_a.modes.cm_dual.mean_defect_raw}{-0.1932}
\factdef{C4.audit_4b.by_eta.eta1p0.ct.suite_a.modes.cm_dual.neg_credit_hit_rate}{0.6579}
\factdef{C4.audit_4b.by_eta.eta1p0.ct.suite_a.modes.cm_dual.r_syntax_false_pen}{0.1245}
\factdef{C4.audit_4b.by_eta.eta1p0.ct.suite_a.modes.cm_dual.tok_ap}{0.0555}
\factdef{C4.audit_4b.by_eta.eta1p0.ct.suite_a.modes.cm_dual.tok_auroc}{0.5774}
\factdef{C4.audit_4b.by_eta.eta1p0.ct.suite_a.modes.cm_ref.el_ap}{0.8273}
\factdef{C4.audit_4b.by_eta.eta1p0.ct.suite_a.modes.cm_ref.el_auroc}{0.9624}
\factdef{C4.audit_4b.by_eta.eta1p0.ct.suite_a.modes.cm_ref.el_auroc_debiased}{0.7869}
\factdef{C4.audit_4b.by_eta.eta1p0.ct.suite_a.modes.cm_ref.el_auroc_perm_null}{0.6755}
\factdef{C4.audit_4b.by_eta.eta1p0.ct.suite_a.modes.cm_ref.mean_clean_raw}{0.1484}
\factdef{C4.audit_4b.by_eta.eta1p0.ct.suite_a.modes.cm_ref.mean_defect_raw}{-0.3688}
\factdef{C4.audit_4b.by_eta.eta1p0.ct.suite_a.modes.cm_ref.neg_credit_hit_rate}{0.7105}
\factdef{C4.audit_4b.by_eta.eta1p0.ct.suite_a.modes.cm_ref.r_syntax_false_pen}{0.0951}
\factdef{C4.audit_4b.by_eta.eta1p0.ct.suite_a.modes.cm_ref.tok_ap}{0.0929}
\factdef{C4.audit_4b.by_eta.eta1p0.ct.suite_a.modes.cm_ref.tok_auroc}{0.6297}
\factdef{C4.audit_4b.by_eta.eta1p0.ct.suite_a.modes.txt_opsd.el_ap}{0.8280}
\factdef{C4.audit_4b.by_eta.eta1p0.ct.suite_a.modes.txt_opsd.el_auroc}{0.9725}
\factdef{C4.audit_4b.by_eta.eta1p0.ct.suite_a.modes.txt_opsd.el_auroc_debiased}{0.8643}
\factdef{C4.audit_4b.by_eta.eta1p0.ct.suite_a.modes.txt_opsd.el_auroc_perm_null}{0.6082}
\factdef{C4.audit_4b.by_eta.eta1p0.ct.suite_a.modes.txt_opsd.mean_clean_raw}{0.6592}
\factdef{C4.audit_4b.by_eta.eta1p0.ct.suite_a.modes.txt_opsd.mean_defect_raw}{-0.8918}
\factdef{C4.audit_4b.by_eta.eta1p0.ct.suite_a.modes.txt_opsd.neg_credit_hit_rate}{0.8246}
\factdef{C4.audit_4b.by_eta.eta1p0.ct.suite_a.modes.txt_opsd.r_syntax_false_pen}{0.2557}
\factdef{C4.audit_4b.by_eta.eta1p0.ct.suite_a.modes.txt_opsd.tok_ap}{0.2600}
\factdef{C4.audit_4b.by_eta.eta1p0.ct.suite_a.modes.txt_opsd.tok_auroc}{0.7310}
\factdef{C4.audit_4b.by_eta.eta1p0.ct.suite_a.n_unique_diagrams}{11}
\factdef{C4.audit_4b.by_eta.eta1p0.ct.suite_a.pointing.attn_all8_control_img2.area_enrichment}{1.757}
\factdef{C4.audit_4b.by_eta.eta1p0.ct.suite_a.pointing.attn_all8_control_img2.patch_auroc}{0.6629}
\factdef{C4.audit_4b.by_eta.eta1p0.ct.suite_a.pointing.attn_all8_control_img2.top10_hit}{0.1333}
\factdef{C4.audit_4b.by_eta.eta1p0.ct.suite_a.pointing.attn_all8_control_img2.top5_hit}{0.0667}
\factdef{C4.audit_4b.by_eta.eta1p0.ct.suite_a.pointing.attn_all8_defect_img2.area_enrichment}{6.566}
\factdef{C4.audit_4b.by_eta.eta1p0.ct.suite_a.pointing.attn_all8_defect_img2.patch_auroc}{0.8236}
\factdef{C4.audit_4b.by_eta.eta1p0.ct.suite_a.pointing.attn_all8_defect_img2.top10_hit}{0.4167}
\factdef{C4.audit_4b.by_eta.eta1p0.ct.suite_a.pointing.attn_all8_defect_img2.top5_hit}{0.5667}
\factdef{C4.audit_4b.by_eta.eta1p0.ct.suite_a.pointing.attn_all8_topk_neg_img2.area_enrichment}{2.639}
\factdef{C4.audit_4b.by_eta.eta1p0.ct.suite_a.pointing.attn_all8_topk_neg_img2.patch_auroc}{0.6446}
\factdef{C4.audit_4b.by_eta.eta1p0.ct.suite_a.pointing.attn_all8_topk_neg_img2.top10_hit}{0.2333}
\factdef{C4.audit_4b.by_eta.eta1p0.ct.suite_a.pointing.attn_all8_topk_neg_img2.top5_hit}{0.3333}
\factdef{C4.audit_4b.by_eta.eta1p0.ct.suite_a.pointing.attn_img2_share_mean}{0.3313}
\factdef{C4.audit_4b.by_eta.eta1p0.ct.suite_a.pointing.attn_vs_grad_img2_cosine_mean}{0.3935}
\factdef{C4.audit_4b.by_eta.eta1p0.ct.suite_a.pointing.attn_vs_grad_img2_spearman_mean}{0.3971}
\factdef{C4.audit_4b.by_eta.eta1p0.ct.suite_a.pointing.grad_control_img2.area_enrichment}{1.511}
\factdef{C4.audit_4b.by_eta.eta1p0.ct.suite_a.pointing.grad_control_img2.patch_auroc}{0.7017}
\factdef{C4.audit_4b.by_eta.eta1p0.ct.suite_a.pointing.grad_control_img2.top10_hit}{0.1833}
\factdef{C4.audit_4b.by_eta.eta1p0.ct.suite_a.pointing.grad_control_img2.top5_hit}{0.0667}
\factdef{C4.audit_4b.by_eta.eta1p0.ct.suite_a.pointing.grad_defect_img2.area_enrichment}{2.020}
\factdef{C4.audit_4b.by_eta.eta1p0.ct.suite_a.pointing.grad_defect_img2.patch_auroc}{0.7590}
\factdef{C4.audit_4b.by_eta.eta1p0.ct.suite_a.pointing.grad_defect_img2.top10_hit}{0.2833}
\factdef{C4.audit_4b.by_eta.eta1p0.ct.suite_a.pointing.grad_defect_img2.top5_hit}{0.2667}
\factdef{C4.audit_4b.by_eta.eta1p0.ct.suite_a.pointing.grad_img2_share_mean}{0.4229}
\factdef{C4.audit_4b.by_eta.eta1p0.ct.suite_b.copy_gap_clean}{0.1162}
\factdef{C4.audit_4b.by_eta.eta1p0.ct.suite_b.copy_gap_defect}{0.2110}
\factdef{C4.audit_4b.by_eta.eta1p0.ct.suite_b.modes.cm_contrast.el_ap}{0.3930}
\factdef{C4.audit_4b.by_eta.eta1p0.ct.suite_b.modes.cm_contrast.el_auroc}{0.5023}
\factdef{C4.audit_4b.by_eta.eta1p0.ct.suite_b.modes.cm_contrast.el_auroc_debiased}{0.5138}
\factdef{C4.audit_4b.by_eta.eta1p0.ct.suite_b.modes.cm_contrast.el_auroc_perm_null}{0.4885}
\factdef{C4.audit_4b.by_eta.eta1p0.ct.suite_b.modes.cm_contrast.mean_clean_raw}{-0.0675}
\factdef{C4.audit_4b.by_eta.eta1p0.ct.suite_b.modes.cm_contrast.mean_defect_raw}{-0.0735}
\factdef{C4.audit_4b.by_eta.eta1p0.ct.suite_b.modes.cm_contrast.neg_credit_hit_rate}{0.3096}
\factdef{C4.audit_4b.by_eta.eta1p0.ct.suite_b.modes.cm_contrast.r_syntax_false_pen}{0.0000}
\factdef{C4.audit_4b.by_eta.eta1p0.ct.suite_b.modes.cm_contrast.tok_ap}{0.3105}
\factdef{C4.audit_4b.by_eta.eta1p0.ct.suite_b.modes.cm_contrast.tok_auroc}{0.5174}
\factdef{C4.audit_4b.by_eta.eta1p0.ct.suite_b.modes.cm_contrast_dz.el_ap}{0.3939}
\factdef{C4.audit_4b.by_eta.eta1p0.ct.suite_b.modes.cm_contrast_dz.el_auroc}{0.5031}
\factdef{C4.audit_4b.by_eta.eta1p0.ct.suite_b.modes.cm_contrast_dz.el_auroc_debiased}{0.5147}
\factdef{C4.audit_4b.by_eta.eta1p0.ct.suite_b.modes.cm_contrast_dz.el_auroc_perm_null}{0.4884}
\factdef{C4.audit_4b.by_eta.eta1p0.ct.suite_b.modes.cm_contrast_dz.mean_clean_raw}{-0.0658}
\factdef{C4.audit_4b.by_eta.eta1p0.ct.suite_b.modes.cm_contrast_dz.mean_defect_raw}{-0.0720}
\factdef{C4.audit_4b.by_eta.eta1p0.ct.suite_b.modes.cm_contrast_dz.neg_credit_hit_rate}{0.3030}
\factdef{C4.audit_4b.by_eta.eta1p0.ct.suite_b.modes.cm_contrast_dz.r_syntax_false_pen}{0.0000}
\factdef{C4.audit_4b.by_eta.eta1p0.ct.suite_b.modes.cm_contrast_dz.tok_ap}{0.3104}
\factdef{C4.audit_4b.by_eta.eta1p0.ct.suite_b.modes.cm_contrast_dz.tok_auroc}{0.5165}
\factdef{C4.audit_4b.by_eta.eta1p0.ct.suite_b.modes.cm_dual.el_ap}{0.2974}
\factdef{C4.audit_4b.by_eta.eta1p0.ct.suite_b.modes.cm_dual.el_auroc}{0.3607}
\factdef{C4.audit_4b.by_eta.eta1p0.ct.suite_b.modes.cm_dual.el_auroc_debiased}{0.3767}
\factdef{C4.audit_4b.by_eta.eta1p0.ct.suite_b.modes.cm_dual.el_auroc_perm_null}{0.4840}
\factdef{C4.audit_4b.by_eta.eta1p0.ct.suite_b.modes.cm_dual.mean_clean_raw}{0.0715}
\factdef{C4.audit_4b.by_eta.eta1p0.ct.suite_b.modes.cm_dual.mean_defect_raw}{0.1640}
\factdef{C4.audit_4b.by_eta.eta1p0.ct.suite_b.modes.cm_dual.neg_credit_hit_rate}{0.6568}
\factdef{C4.audit_4b.by_eta.eta1p0.ct.suite_b.modes.cm_dual.r_syntax_false_pen}{0.0000}
\factdef{C4.audit_4b.by_eta.eta1p0.ct.suite_b.modes.cm_dual.tok_ap}{0.2857}
\factdef{C4.audit_4b.by_eta.eta1p0.ct.suite_b.modes.cm_dual.tok_auroc}{0.4714}
\factdef{C4.audit_4b.by_eta.eta1p0.ct.suite_b.modes.cm_ref.el_ap}{0.3919}
\factdef{C4.audit_4b.by_eta.eta1p0.ct.suite_b.modes.cm_ref.el_auroc}{0.5153}
\factdef{C4.audit_4b.by_eta.eta1p0.ct.suite_b.modes.cm_ref.el_auroc_debiased}{0.5228}
\factdef{C4.audit_4b.by_eta.eta1p0.ct.suite_b.modes.cm_ref.el_auroc_perm_null}{0.4925}
\factdef{C4.audit_4b.by_eta.eta1p0.ct.suite_b.modes.cm_ref.mean_clean_raw}{-0.0446}
\factdef{C4.audit_4b.by_eta.eta1p0.ct.suite_b.modes.cm_ref.mean_defect_raw}{-0.0470}
\factdef{C4.audit_4b.by_eta.eta1p0.ct.suite_b.modes.cm_ref.neg_credit_hit_rate}{0.2916}
\factdef{C4.audit_4b.by_eta.eta1p0.ct.suite_b.modes.cm_ref.r_syntax_false_pen}{0.0000}
\factdef{C4.audit_4b.by_eta.eta1p0.ct.suite_b.modes.cm_ref.tok_ap}{0.3084}
\factdef{C4.audit_4b.by_eta.eta1p0.ct.suite_b.modes.cm_ref.tok_auroc}{0.5149}
\factdef{C4.audit_4b.by_eta.eta1p0.ct.suite_b.modes.txt_opsd.el_ap}{0.3954}
\factdef{C4.audit_4b.by_eta.eta1p0.ct.suite_b.modes.txt_opsd.el_auroc}{0.5078}
\factdef{C4.audit_4b.by_eta.eta1p0.ct.suite_b.modes.txt_opsd.el_auroc_debiased}{0.5128}
\factdef{C4.audit_4b.by_eta.eta1p0.ct.suite_b.modes.txt_opsd.el_auroc_perm_null}{0.4950}
\factdef{C4.audit_4b.by_eta.eta1p0.ct.suite_b.modes.txt_opsd.mean_clean_raw}{-0.0389}
\factdef{C4.audit_4b.by_eta.eta1p0.ct.suite_b.modes.txt_opsd.mean_defect_raw}{-0.0395}
\factdef{C4.audit_4b.by_eta.eta1p0.ct.suite_b.modes.txt_opsd.neg_credit_hit_rate}{0.2925}
\factdef{C4.audit_4b.by_eta.eta1p0.ct.suite_b.modes.txt_opsd.r_syntax_false_pen}{0.0000}
\factdef{C4.audit_4b.by_eta.eta1p0.ct.suite_b.modes.txt_opsd.tok_ap}{0.3098}
\factdef{C4.audit_4b.by_eta.eta1p0.ct.suite_b.modes.txt_opsd.tok_auroc}{0.5189}
\factdef{C4.audit_4b.by_eta.eta1p0.ct.suite_b.n_unique_diagrams}{25}
\factdef{C4.audit_4b.by_eta.eta1p0.ct.suite_b.pointing.attn_all8_control_img2.area_enrichment}{0.953}
\factdef{C4.audit_4b.by_eta.eta1p0.ct.suite_b.pointing.attn_all8_control_img2.patch_auroc}{0.5323}
\factdef{C4.audit_4b.by_eta.eta1p0.ct.suite_b.pointing.attn_all8_control_img2.top10_hit}{0.4167}
\factdef{C4.audit_4b.by_eta.eta1p0.ct.suite_b.pointing.attn_all8_control_img2.top5_hit}{0.4667}
\factdef{C4.audit_4b.by_eta.eta1p0.ct.suite_b.pointing.attn_all8_defect_img2.area_enrichment}{2.232}
\factdef{C4.audit_4b.by_eta.eta1p0.ct.suite_b.pointing.attn_all8_defect_img2.patch_auroc}{0.7141}
\factdef{C4.audit_4b.by_eta.eta1p0.ct.suite_b.pointing.attn_all8_defect_img2.top10_hit}{0.4000}
\factdef{C4.audit_4b.by_eta.eta1p0.ct.suite_b.pointing.attn_all8_defect_img2.top5_hit}{0.4333}
\factdef{C4.audit_4b.by_eta.eta1p0.ct.suite_b.pointing.attn_all8_topk_neg_img2.area_enrichment}{2.362}
\factdef{C4.audit_4b.by_eta.eta1p0.ct.suite_b.pointing.attn_all8_topk_neg_img2.patch_auroc}{0.7275}
\factdef{C4.audit_4b.by_eta.eta1p0.ct.suite_b.pointing.attn_all8_topk_neg_img2.top10_hit}{0.6000}
\factdef{C4.audit_4b.by_eta.eta1p0.ct.suite_b.pointing.attn_all8_topk_neg_img2.top5_hit}{0.6333}
\factdef{C4.audit_4b.by_eta.eta1p0.ct.suite_b.pointing.attn_img2_share_mean}{0.6440}
\factdef{C4.audit_4b.by_eta.eta1p0.ct.suite_b.pointing.attn_vs_grad_img2_cosine_mean}{0.3404}
\factdef{C4.audit_4b.by_eta.eta1p0.ct.suite_b.pointing.attn_vs_grad_img2_spearman_mean}{0.0789}
\factdef{C4.audit_4b.by_eta.eta1p0.ct.suite_b.pointing.element_specific_patch_auroc_mean}{0.7366}
\factdef{C4.audit_4b.by_eta.eta1p0.ct.suite_b.pointing.grad_control_img2.area_enrichment}{0.877}
\factdef{C4.audit_4b.by_eta.eta1p0.ct.suite_b.pointing.grad_control_img2.patch_auroc}{0.4868}
\factdef{C4.audit_4b.by_eta.eta1p0.ct.suite_b.pointing.grad_control_img2.top10_hit}{0.2833}
\factdef{C4.audit_4b.by_eta.eta1p0.ct.suite_b.pointing.grad_control_img2.top5_hit}{0.3333}
\factdef{C4.audit_4b.by_eta.eta1p0.ct.suite_b.pointing.grad_defect_img2.area_enrichment}{1.323}
\factdef{C4.audit_4b.by_eta.eta1p0.ct.suite_b.pointing.grad_defect_img2.patch_auroc}{0.6551}
\factdef{C4.audit_4b.by_eta.eta1p0.ct.suite_b.pointing.grad_defect_img2.top10_hit}{0.4333}
\factdef{C4.audit_4b.by_eta.eta1p0.ct.suite_b.pointing.grad_defect_img2.top5_hit}{0.4333}
\factdef{C4.audit_4b.by_eta.eta1p0.ct.suite_b.pointing.grad_img2_share_mean}{0.4558}
\factdef{C4.audit_4b.by_eta.eta1p0.ct.vis_mass_all8}{0.1109}
\factdef{C4.audit_4b.by_eta.eta1p0.flat.lp_diff_nats}{0.1850}
\factdef{C4.audit_4b.by_eta.eta1p0.flat.suite_a.copy_gap_clean}{0.0031}
\factdef{C4.audit_4b.by_eta.eta1p0.flat.suite_a.copy_gap_defect}{0.0655}
\factdef{C4.audit_4b.by_eta.eta1p0.flat.suite_a.modes.cm_contrast.el_ap}{0.7048}
\factdef{C4.audit_4b.by_eta.eta1p0.flat.suite_a.modes.cm_contrast.el_auroc}{0.8430}
\factdef{C4.audit_4b.by_eta.eta1p0.flat.suite_a.modes.cm_contrast.el_auroc_debiased}{0.7517}
\factdef{C4.audit_4b.by_eta.eta1p0.flat.suite_a.modes.cm_contrast.el_auroc_perm_null}{0.5913}
\factdef{C4.audit_4b.by_eta.eta1p0.flat.suite_a.modes.cm_contrast.mean_clean_raw}{0.1147}
\factdef{C4.audit_4b.by_eta.eta1p0.flat.suite_a.modes.cm_contrast.mean_defect_raw}{-0.0517}
\factdef{C4.audit_4b.by_eta.eta1p0.flat.suite_a.modes.cm_contrast.neg_credit_hit_rate}{0.6918}
\factdef{C4.audit_4b.by_eta.eta1p0.flat.suite_a.modes.cm_contrast.r_syntax_false_pen}{0.2177}
\factdef{C4.audit_4b.by_eta.eta1p0.flat.suite_a.modes.cm_contrast.tok_ap}{0.0881}
\factdef{C4.audit_4b.by_eta.eta1p0.flat.suite_a.modes.cm_contrast.tok_auroc}{0.6713}
\factdef{C4.audit_4b.by_eta.eta1p0.flat.suite_a.modes.cm_contrast_dz.el_ap}{0.7053}
\factdef{C4.audit_4b.by_eta.eta1p0.flat.suite_a.modes.cm_contrast_dz.el_auroc}{0.8420}
\factdef{C4.audit_4b.by_eta.eta1p0.flat.suite_a.modes.cm_contrast_dz.el_auroc_debiased}{0.7496}
\factdef{C4.audit_4b.by_eta.eta1p0.flat.suite_a.modes.cm_contrast_dz.el_auroc_perm_null}{0.5924}
\factdef{C4.audit_4b.by_eta.eta1p0.flat.suite_a.modes.cm_contrast_dz.mean_clean_raw}{0.1160}
\factdef{C4.audit_4b.by_eta.eta1p0.flat.suite_a.modes.cm_contrast_dz.mean_defect_raw}{-0.0483}
\factdef{C4.audit_4b.by_eta.eta1p0.flat.suite_a.modes.cm_contrast_dz.neg_credit_hit_rate}{0.6852}
\factdef{C4.audit_4b.by_eta.eta1p0.flat.suite_a.modes.cm_contrast_dz.r_syntax_false_pen}{0.2167}
\factdef{C4.audit_4b.by_eta.eta1p0.flat.suite_a.modes.cm_contrast_dz.tok_ap}{0.0882}
\factdef{C4.audit_4b.by_eta.eta1p0.flat.suite_a.modes.cm_contrast_dz.tok_auroc}{0.6669}
\factdef{C4.audit_4b.by_eta.eta1p0.flat.suite_a.modes.cm_dual.el_ap}{0.4693}
\factdef{C4.audit_4b.by_eta.eta1p0.flat.suite_a.modes.cm_dual.el_auroc}{0.6949}
\factdef{C4.audit_4b.by_eta.eta1p0.flat.suite_a.modes.cm_dual.el_auroc_debiased}{0.5953}
\factdef{C4.audit_4b.by_eta.eta1p0.flat.suite_a.modes.cm_dual.el_auroc_perm_null}{0.5996}
\factdef{C4.audit_4b.by_eta.eta1p0.flat.suite_a.modes.cm_dual.mean_clean_raw}{0.1266}
\factdef{C4.audit_4b.by_eta.eta1p0.flat.suite_a.modes.cm_dual.mean_defect_raw}{0.0511}
\factdef{C4.audit_4b.by_eta.eta1p0.flat.suite_a.modes.cm_dual.neg_credit_hit_rate}{0.6131}
\factdef{C4.audit_4b.by_eta.eta1p0.flat.suite_a.modes.cm_dual.r_syntax_false_pen}{0.2929}
\factdef{C4.audit_4b.by_eta.eta1p0.flat.suite_a.modes.cm_dual.tok_ap}{0.0683}
\factdef{C4.audit_4b.by_eta.eta1p0.flat.suite_a.modes.cm_dual.tok_auroc}{0.6142}
\factdef{C4.audit_4b.by_eta.eta1p0.flat.suite_a.modes.cm_ref.el_ap}{0.6507}
\factdef{C4.audit_4b.by_eta.eta1p0.flat.suite_a.modes.cm_ref.el_auroc}{0.8163}
\factdef{C4.audit_4b.by_eta.eta1p0.flat.suite_a.modes.cm_ref.el_auroc_debiased}{0.7149}
\factdef{C4.audit_4b.by_eta.eta1p0.flat.suite_a.modes.cm_ref.el_auroc_perm_null}{0.6014}
\factdef{C4.audit_4b.by_eta.eta1p0.flat.suite_a.modes.cm_ref.mean_clean_raw}{0.1235}
\factdef{C4.audit_4b.by_eta.eta1p0.flat.suite_a.modes.cm_ref.mean_defect_raw}{-0.0145}
\factdef{C4.audit_4b.by_eta.eta1p0.flat.suite_a.modes.cm_ref.neg_credit_hit_rate}{0.6459}
\factdef{C4.audit_4b.by_eta.eta1p0.flat.suite_a.modes.cm_ref.r_syntax_false_pen}{0.2201}
\factdef{C4.audit_4b.by_eta.eta1p0.flat.suite_a.modes.cm_ref.tok_ap}{0.0902}
\factdef{C4.audit_4b.by_eta.eta1p0.flat.suite_a.modes.cm_ref.tok_auroc}{0.6395}
\factdef{C4.audit_4b.by_eta.eta1p0.flat.suite_a.modes.txt_opsd.el_ap}{0.7184}
\factdef{C4.audit_4b.by_eta.eta1p0.flat.suite_a.modes.txt_opsd.el_auroc}{0.8828}
\factdef{C4.audit_4b.by_eta.eta1p0.flat.suite_a.modes.txt_opsd.el_auroc_debiased}{0.8142}
\factdef{C4.audit_4b.by_eta.eta1p0.flat.suite_a.modes.txt_opsd.el_auroc_perm_null}{0.5686}
\factdef{C4.audit_4b.by_eta.eta1p0.flat.suite_a.modes.txt_opsd.mean_clean_raw}{0.5060}
\factdef{C4.audit_4b.by_eta.eta1p0.flat.suite_a.modes.txt_opsd.mean_defect_raw}{0.0902}
\factdef{C4.audit_4b.by_eta.eta1p0.flat.suite_a.modes.txt_opsd.neg_credit_hit_rate}{0.6525}
\factdef{C4.audit_4b.by_eta.eta1p0.flat.suite_a.modes.txt_opsd.r_syntax_false_pen}{0.2452}
\factdef{C4.audit_4b.by_eta.eta1p0.flat.suite_a.modes.txt_opsd.tok_ap}{0.2895}
\factdef{C4.audit_4b.by_eta.eta1p0.flat.suite_a.modes.txt_opsd.tok_auroc}{0.6685}
\factdef{C4.audit_4b.by_eta.eta1p0.flat.suite_a.n_unique_diagrams}{12}
\factdef{C4.audit_4b.by_eta.eta1p0.flat.suite_a.pointing.attn_all8_control_img2.area_enrichment}{1.892}
\factdef{C4.audit_4b.by_eta.eta1p0.flat.suite_a.pointing.attn_all8_control_img2.patch_auroc}{0.6068}
\factdef{C4.audit_4b.by_eta.eta1p0.flat.suite_a.pointing.attn_all8_control_img2.top10_hit}{0.3000}
\factdef{C4.audit_4b.by_eta.eta1p0.flat.suite_a.pointing.attn_all8_control_img2.top5_hit}{0.3000}
\factdef{C4.audit_4b.by_eta.eta1p0.flat.suite_a.pointing.attn_all8_defect_img2.area_enrichment}{3.826}
\factdef{C4.audit_4b.by_eta.eta1p0.flat.suite_a.pointing.attn_all8_defect_img2.patch_auroc}{0.7208}
\factdef{C4.audit_4b.by_eta.eta1p0.flat.suite_a.pointing.attn_all8_defect_img2.top10_hit}{0.5500}
\factdef{C4.audit_4b.by_eta.eta1p0.flat.suite_a.pointing.attn_all8_defect_img2.top5_hit}{0.5667}
\factdef{C4.audit_4b.by_eta.eta1p0.flat.suite_a.pointing.attn_all8_topk_neg_img2.area_enrichment}{2.143}
\factdef{C4.audit_4b.by_eta.eta1p0.flat.suite_a.pointing.attn_all8_topk_neg_img2.patch_auroc}{0.6461}
\factdef{C4.audit_4b.by_eta.eta1p0.flat.suite_a.pointing.attn_all8_topk_neg_img2.top10_hit}{0.4500}
\factdef{C4.audit_4b.by_eta.eta1p0.flat.suite_a.pointing.attn_all8_topk_neg_img2.top5_hit}{0.5000}
\factdef{C4.audit_4b.by_eta.eta1p0.flat.suite_a.pointing.attn_img2_share_mean}{0.3634}
\factdef{C4.audit_4b.by_eta.eta1p0.flat.suite_a.pointing.attn_vs_grad_img2_cosine_mean}{0.4619}
\factdef{C4.audit_4b.by_eta.eta1p0.flat.suite_a.pointing.attn_vs_grad_img2_spearman_mean}{0.4548}
\factdef{C4.audit_4b.by_eta.eta1p0.flat.suite_a.pointing.element_specific_patch_auroc_mean}{0.8679}
\factdef{C4.audit_4b.by_eta.eta1p0.flat.suite_a.pointing.grad_control_img2.area_enrichment}{0.956}
\factdef{C4.audit_4b.by_eta.eta1p0.flat.suite_a.pointing.grad_control_img2.patch_auroc}{0.5429}
\factdef{C4.audit_4b.by_eta.eta1p0.flat.suite_a.pointing.grad_control_img2.top10_hit}{0.0667}
\factdef{C4.audit_4b.by_eta.eta1p0.flat.suite_a.pointing.grad_control_img2.top5_hit}{0.0000}
\factdef{C4.audit_4b.by_eta.eta1p0.flat.suite_a.pointing.grad_defect_img2.area_enrichment}{1.823}
\factdef{C4.audit_4b.by_eta.eta1p0.flat.suite_a.pointing.grad_defect_img2.patch_auroc}{0.6909}
\factdef{C4.audit_4b.by_eta.eta1p0.flat.suite_a.pointing.grad_defect_img2.top10_hit}{0.3833}
\factdef{C4.audit_4b.by_eta.eta1p0.flat.suite_a.pointing.grad_defect_img2.top5_hit}{0.3667}
\factdef{C4.audit_4b.by_eta.eta1p0.flat.suite_a.pointing.grad_img2_share_mean}{0.4645}
\factdef{C4.audit_4b.by_eta.eta1p0.flat.suite_b.copy_gap_clean}{0.1059}
\factdef{C4.audit_4b.by_eta.eta1p0.flat.suite_b.copy_gap_defect}{0.1943}
\factdef{C4.audit_4b.by_eta.eta1p0.flat.suite_b.modes.cm_contrast.el_ap}{0.3049}
\factdef{C4.audit_4b.by_eta.eta1p0.flat.suite_b.modes.cm_contrast.el_auroc}{0.5949}
\factdef{C4.audit_4b.by_eta.eta1p0.flat.suite_b.modes.cm_contrast.el_auroc_debiased}{0.5726}
\factdef{C4.audit_4b.by_eta.eta1p0.flat.suite_b.modes.cm_contrast.el_auroc_perm_null}{0.5223}
\factdef{C4.audit_4b.by_eta.eta1p0.flat.suite_b.modes.cm_contrast.mean_clean_raw}{-0.0352}
\factdef{C4.audit_4b.by_eta.eta1p0.flat.suite_b.modes.cm_contrast.mean_defect_raw}{-0.0497}
\factdef{C4.audit_4b.by_eta.eta1p0.flat.suite_b.modes.cm_contrast.neg_credit_hit_rate}{0.3001}
\factdef{C4.audit_4b.by_eta.eta1p0.flat.suite_b.modes.cm_contrast.r_syntax_false_pen}{0.0000}
\factdef{C4.audit_4b.by_eta.eta1p0.flat.suite_b.modes.cm_contrast.tok_ap}{0.2939}
\factdef{C4.audit_4b.by_eta.eta1p0.flat.suite_b.modes.cm_contrast.tok_auroc}{0.5052}
\factdef{C4.audit_4b.by_eta.eta1p0.flat.suite_b.modes.cm_contrast_dz.el_ap}{0.3051}
\factdef{C4.audit_4b.by_eta.eta1p0.flat.suite_b.modes.cm_contrast_dz.el_auroc}{0.5958}
\factdef{C4.audit_4b.by_eta.eta1p0.flat.suite_b.modes.cm_contrast_dz.el_auroc_debiased}{0.5737}
\factdef{C4.audit_4b.by_eta.eta1p0.flat.suite_b.modes.cm_contrast_dz.el_auroc_perm_null}{0.5221}
\factdef{C4.audit_4b.by_eta.eta1p0.flat.suite_b.modes.cm_contrast_dz.mean_clean_raw}{-0.0339}
\factdef{C4.audit_4b.by_eta.eta1p0.flat.suite_b.modes.cm_contrast_dz.mean_defect_raw}{-0.0485}
\factdef{C4.audit_4b.by_eta.eta1p0.flat.suite_b.modes.cm_contrast_dz.neg_credit_hit_rate}{0.2844}
\factdef{C4.audit_4b.by_eta.eta1p0.flat.suite_b.modes.cm_contrast_dz.r_syntax_false_pen}{0.0000}
\factdef{C4.audit_4b.by_eta.eta1p0.flat.suite_b.modes.cm_contrast_dz.tok_ap}{0.2922}
\factdef{C4.audit_4b.by_eta.eta1p0.flat.suite_b.modes.cm_contrast_dz.tok_auroc}{0.5014}
\factdef{C4.audit_4b.by_eta.eta1p0.flat.suite_b.modes.cm_dual.el_ap}{0.2052}
\factdef{C4.audit_4b.by_eta.eta1p0.flat.suite_b.modes.cm_dual.el_auroc}{0.4004}
\factdef{C4.audit_4b.by_eta.eta1p0.flat.suite_b.modes.cm_dual.el_auroc_debiased}{0.4130}
\factdef{C4.audit_4b.by_eta.eta1p0.flat.suite_b.modes.cm_dual.el_auroc_perm_null}{0.4874}
\factdef{C4.audit_4b.by_eta.eta1p0.flat.suite_b.modes.cm_dual.mean_clean_raw}{0.0828}
\factdef{C4.audit_4b.by_eta.eta1p0.flat.suite_b.modes.cm_dual.mean_defect_raw}{0.1643}
\factdef{C4.audit_4b.by_eta.eta1p0.flat.suite_b.modes.cm_dual.neg_credit_hit_rate}{0.6166}
\factdef{C4.audit_4b.by_eta.eta1p0.flat.suite_b.modes.cm_dual.r_syntax_false_pen}{0.0000}
\factdef{C4.audit_4b.by_eta.eta1p0.flat.suite_b.modes.cm_dual.tok_ap}{0.2765}
\factdef{C4.audit_4b.by_eta.eta1p0.flat.suite_b.modes.cm_dual.tok_auroc}{0.4813}
\factdef{C4.audit_4b.by_eta.eta1p0.flat.suite_b.modes.cm_ref.el_ap}{0.2790}
\factdef{C4.audit_4b.by_eta.eta1p0.flat.suite_b.modes.cm_ref.el_auroc}{0.5618}
\factdef{C4.audit_4b.by_eta.eta1p0.flat.suite_b.modes.cm_ref.el_auroc_debiased}{0.5568}
\factdef{C4.audit_4b.by_eta.eta1p0.flat.suite_b.modes.cm_ref.el_auroc_perm_null}{0.5050}
\factdef{C4.audit_4b.by_eta.eta1p0.flat.suite_b.modes.cm_ref.mean_clean_raw}{-0.0231}
\factdef{C4.audit_4b.by_eta.eta1p0.flat.suite_b.modes.cm_ref.mean_defect_raw}{-0.0300}
\factdef{C4.audit_4b.by_eta.eta1p0.flat.suite_b.modes.cm_ref.neg_credit_hit_rate}{0.2846}
\factdef{C4.audit_4b.by_eta.eta1p0.flat.suite_b.modes.cm_ref.r_syntax_false_pen}{0.0000}
\factdef{C4.audit_4b.by_eta.eta1p0.flat.suite_b.modes.cm_ref.tok_ap}{0.2882}
\factdef{C4.audit_4b.by_eta.eta1p0.flat.suite_b.modes.cm_ref.tok_auroc}{0.5019}
\factdef{C4.audit_4b.by_eta.eta1p0.flat.suite_b.modes.txt_opsd.el_ap}{0.2452}
\factdef{C4.audit_4b.by_eta.eta1p0.flat.suite_b.modes.txt_opsd.el_auroc}{0.5338}
\factdef{C4.audit_4b.by_eta.eta1p0.flat.suite_b.modes.txt_opsd.el_auroc_debiased}{0.5370}
\factdef{C4.audit_4b.by_eta.eta1p0.flat.suite_b.modes.txt_opsd.el_auroc_perm_null}{0.4968}
\factdef{C4.audit_4b.by_eta.eta1p0.flat.suite_b.modes.txt_opsd.mean_clean_raw}{-0.0370}
\factdef{C4.audit_4b.by_eta.eta1p0.flat.suite_b.modes.txt_opsd.mean_defect_raw}{-0.0274}
\factdef{C4.audit_4b.by_eta.eta1p0.flat.suite_b.modes.txt_opsd.neg_credit_hit_rate}{0.2885}
\factdef{C4.audit_4b.by_eta.eta1p0.flat.suite_b.modes.txt_opsd.r_syntax_false_pen}{0.0000}
\factdef{C4.audit_4b.by_eta.eta1p0.flat.suite_b.modes.txt_opsd.tok_ap}{0.2857}
\factdef{C4.audit_4b.by_eta.eta1p0.flat.suite_b.modes.txt_opsd.tok_auroc}{0.5003}
\factdef{C4.audit_4b.by_eta.eta1p0.flat.suite_b.n_unique_diagrams}{25}
\factdef{C4.audit_4b.by_eta.eta1p0.flat.suite_b.pointing.attn_all8_control_img2.area_enrichment}{0.802}
\factdef{C4.audit_4b.by_eta.eta1p0.flat.suite_b.pointing.attn_all8_control_img2.patch_auroc}{0.4514}
\factdef{C4.audit_4b.by_eta.eta1p0.flat.suite_b.pointing.attn_all8_control_img2.top10_hit}{0.2000}
\factdef{C4.audit_4b.by_eta.eta1p0.flat.suite_b.pointing.attn_all8_control_img2.top5_hit}{0.2000}
\factdef{C4.audit_4b.by_eta.eta1p0.flat.suite_b.pointing.attn_all8_defect_img2.area_enrichment}{1.520}
\factdef{C4.audit_4b.by_eta.eta1p0.flat.suite_b.pointing.attn_all8_defect_img2.patch_auroc}{0.6122}
\factdef{C4.audit_4b.by_eta.eta1p0.flat.suite_b.pointing.attn_all8_defect_img2.top10_hit}{0.4333}
\factdef{C4.audit_4b.by_eta.eta1p0.flat.suite_b.pointing.attn_all8_defect_img2.top5_hit}{0.4000}
\factdef{C4.audit_4b.by_eta.eta1p0.flat.suite_b.pointing.attn_all8_topk_neg_img2.area_enrichment}{1.499}
\factdef{C4.audit_4b.by_eta.eta1p0.flat.suite_b.pointing.attn_all8_topk_neg_img2.patch_auroc}{0.6561}
\factdef{C4.audit_4b.by_eta.eta1p0.flat.suite_b.pointing.attn_all8_topk_neg_img2.top10_hit}{0.5167}
\factdef{C4.audit_4b.by_eta.eta1p0.flat.suite_b.pointing.attn_all8_topk_neg_img2.top5_hit}{0.5000}
\factdef{C4.audit_4b.by_eta.eta1p0.flat.suite_b.pointing.attn_img2_share_mean}{0.3994}
\factdef{C4.audit_4b.by_eta.eta1p0.flat.suite_b.pointing.attn_vs_grad_img2_cosine_mean}{0.4746}
\factdef{C4.audit_4b.by_eta.eta1p0.flat.suite_b.pointing.attn_vs_grad_img2_spearman_mean}{0.3629}
\factdef{C4.audit_4b.by_eta.eta1p0.flat.suite_b.pointing.element_specific_patch_auroc_mean}{0.7414}
\factdef{C4.audit_4b.by_eta.eta1p0.flat.suite_b.pointing.grad_control_img2.area_enrichment}{0.891}
\factdef{C4.audit_4b.by_eta.eta1p0.flat.suite_b.pointing.grad_control_img2.patch_auroc}{0.4490}
\factdef{C4.audit_4b.by_eta.eta1p0.flat.suite_b.pointing.grad_control_img2.top10_hit}{0.2333}
\factdef{C4.audit_4b.by_eta.eta1p0.flat.suite_b.pointing.grad_control_img2.top5_hit}{0.1667}
\factdef{C4.audit_4b.by_eta.eta1p0.flat.suite_b.pointing.grad_defect_img2.area_enrichment}{1.320}
\factdef{C4.audit_4b.by_eta.eta1p0.flat.suite_b.pointing.grad_defect_img2.patch_auroc}{0.5765}
\factdef{C4.audit_4b.by_eta.eta1p0.flat.suite_b.pointing.grad_defect_img2.top10_hit}{0.3833}
\factdef{C4.audit_4b.by_eta.eta1p0.flat.suite_b.pointing.grad_defect_img2.top5_hit}{0.4667}
\factdef{C4.audit_4b.by_eta.eta1p0.flat.suite_b.pointing.grad_img2_share_mean}{0.4685}
\factdef{C4.audit_4b.by_eta.eta1p0.flat.vis_mass_all8}{0.1098}
\factdef{C4.audit_4b.eta_winner}{1.00}
\factdef{C4.audit_4b.j_w0b_txt}{0.6603}
\factdef{C4.audit_4b.j_w0b_winner}{0.6956}
\factdef{C4.audit_9b.by_eta.eta0p0.ct.lp_diff_nats}{0.2646}
\factdef{C4.audit_9b.by_eta.eta0p0.ct.suite_a.copy_gap_clean}{0.0044}
\factdef{C4.audit_9b.by_eta.eta0p0.ct.suite_a.copy_gap_defect}{0.1758}
\factdef{C4.audit_9b.by_eta.eta0p0.ct.suite_a.modes.cm_contrast.el_ap}{0.4622}
\factdef{C4.audit_9b.by_eta.eta0p0.ct.suite_a.modes.cm_contrast.el_auroc}{0.7396}
\factdef{C4.audit_9b.by_eta.eta0p0.ct.suite_a.modes.cm_contrast.el_auroc_debiased}{0.5791}
\factdef{C4.audit_9b.by_eta.eta0p0.ct.suite_a.modes.cm_contrast.el_auroc_perm_null}{0.6605}
\factdef{C4.audit_9b.by_eta.eta0p0.ct.suite_a.modes.cm_contrast.mean_clean_raw}{0.1712}
\factdef{C4.audit_9b.by_eta.eta0p0.ct.suite_a.modes.cm_contrast.mean_defect_raw}{-0.2409}
\factdef{C4.audit_9b.by_eta.eta0p0.ct.suite_a.modes.cm_contrast.neg_credit_hit_rate}{0.6053}
\factdef{C4.audit_9b.by_eta.eta0p0.ct.suite_a.modes.cm_contrast.r_syntax_false_pen}{0.2776}
\factdef{C4.audit_9b.by_eta.eta0p0.ct.suite_a.modes.cm_contrast.tok_ap}{0.0458}
\factdef{C4.audit_9b.by_eta.eta0p0.ct.suite_a.modes.cm_contrast.tok_auroc}{0.5725}
\factdef{C4.audit_9b.by_eta.eta0p0.ct.suite_a.modes.cm_contrast_dz.el_ap}{0.4590}
\factdef{C4.audit_9b.by_eta.eta0p0.ct.suite_a.modes.cm_contrast_dz.el_auroc}{0.7360}
\factdef{C4.audit_9b.by_eta.eta0p0.ct.suite_a.modes.cm_contrast_dz.el_auroc_debiased}{0.5748}
\factdef{C4.audit_9b.by_eta.eta0p0.ct.suite_a.modes.cm_contrast_dz.el_auroc_perm_null}{0.6612}
\factdef{C4.audit_9b.by_eta.eta0p0.ct.suite_a.modes.cm_contrast_dz.mean_clean_raw}{0.1732}
\factdef{C4.audit_9b.by_eta.eta0p0.ct.suite_a.modes.cm_contrast_dz.mean_defect_raw}{-0.2379}
\factdef{C4.audit_9b.by_eta.eta0p0.ct.suite_a.modes.cm_contrast_dz.neg_credit_hit_rate}{0.5877}
\factdef{C4.audit_9b.by_eta.eta0p0.ct.suite_a.modes.cm_contrast_dz.r_syntax_false_pen}{0.2767}
\factdef{C4.audit_9b.by_eta.eta0p0.ct.suite_a.modes.cm_contrast_dz.tok_ap}{0.0459}
\factdef{C4.audit_9b.by_eta.eta0p0.ct.suite_a.modes.cm_contrast_dz.tok_auroc}{0.5693}
\factdef{C4.audit_9b.by_eta.eta0p0.ct.suite_a.modes.cm_dual.el_ap}{0.3638}
\factdef{C4.audit_9b.by_eta.eta0p0.ct.suite_a.modes.cm_dual.el_auroc}{0.6236}
\factdef{C4.audit_9b.by_eta.eta0p0.ct.suite_a.modes.cm_dual.el_auroc_debiased}{0.4537}
\factdef{C4.audit_9b.by_eta.eta0p0.ct.suite_a.modes.cm_dual.el_auroc_perm_null}{0.6699}
\factdef{C4.audit_9b.by_eta.eta0p0.ct.suite_a.modes.cm_dual.mean_clean_raw}{0.1904}
\factdef{C4.audit_9b.by_eta.eta0p0.ct.suite_a.modes.cm_dual.mean_defect_raw}{-0.0244}
\factdef{C4.audit_9b.by_eta.eta0p0.ct.suite_a.modes.cm_dual.neg_credit_hit_rate}{0.5000}
\factdef{C4.audit_9b.by_eta.eta0p0.ct.suite_a.modes.cm_dual.r_syntax_false_pen}{0.3916}
\factdef{C4.audit_9b.by_eta.eta0p0.ct.suite_a.modes.cm_dual.tok_ap}{0.0269}
\factdef{C4.audit_9b.by_eta.eta0p0.ct.suite_a.modes.cm_dual.tok_auroc}{0.4895}
\factdef{C4.audit_9b.by_eta.eta0p0.ct.suite_a.modes.cm_ref.el_ap}{0.4332}
\factdef{C4.audit_9b.by_eta.eta0p0.ct.suite_a.modes.cm_ref.el_auroc}{0.6920}
\factdef{C4.audit_9b.by_eta.eta0p0.ct.suite_a.modes.cm_ref.el_auroc_debiased}{0.5258}
\factdef{C4.audit_9b.by_eta.eta0p0.ct.suite_a.modes.cm_ref.el_auroc_perm_null}{0.6662}
\factdef{C4.audit_9b.by_eta.eta0p0.ct.suite_a.modes.cm_ref.mean_clean_raw}{0.1860}
\factdef{C4.audit_9b.by_eta.eta0p0.ct.suite_a.modes.cm_ref.mean_defect_raw}{-0.2002}
\factdef{C4.audit_9b.by_eta.eta0p0.ct.suite_a.modes.cm_ref.neg_credit_hit_rate}{0.5789}
\factdef{C4.audit_9b.by_eta.eta0p0.ct.suite_a.modes.cm_ref.r_syntax_false_pen}{0.2554}
\factdef{C4.audit_9b.by_eta.eta0p0.ct.suite_a.modes.cm_ref.tok_ap}{0.0495}
\factdef{C4.audit_9b.by_eta.eta0p0.ct.suite_a.modes.cm_ref.tok_auroc}{0.5560}
\factdef{C4.audit_9b.by_eta.eta0p0.ct.suite_a.modes.txt_opsd.el_ap}{0.7494}
\factdef{C4.audit_9b.by_eta.eta0p0.ct.suite_a.modes.txt_opsd.el_auroc}{0.9732}
\factdef{C4.audit_9b.by_eta.eta0p0.ct.suite_a.modes.txt_opsd.el_auroc_debiased}{0.8855}
\factdef{C4.audit_9b.by_eta.eta0p0.ct.suite_a.modes.txt_opsd.el_auroc_perm_null}{0.5877}
\factdef{C4.audit_9b.by_eta.eta0p0.ct.suite_a.modes.txt_opsd.mean_clean_raw}{0.8550}
\factdef{C4.audit_9b.by_eta.eta0p0.ct.suite_a.modes.txt_opsd.mean_defect_raw}{-1.0220}
\factdef{C4.audit_9b.by_eta.eta0p0.ct.suite_a.modes.txt_opsd.neg_credit_hit_rate}{0.7719}
\factdef{C4.audit_9b.by_eta.eta0p0.ct.suite_a.modes.txt_opsd.r_syntax_false_pen}{0.4203}
\factdef{C4.audit_9b.by_eta.eta0p0.ct.suite_a.modes.txt_opsd.tok_ap}{0.2452}
\factdef{C4.audit_9b.by_eta.eta0p0.ct.suite_a.modes.txt_opsd.tok_auroc}{0.7305}
\factdef{C4.audit_9b.by_eta.eta0p0.ct.suite_a.n_unique_diagrams}{11}
\factdef{C4.audit_9b.by_eta.eta0p0.ct.suite_a.pointing.attn_all8_control_img2.area_enrichment}{1.813}
\factdef{C4.audit_9b.by_eta.eta0p0.ct.suite_a.pointing.attn_all8_control_img2.patch_auroc}{0.7043}
\factdef{C4.audit_9b.by_eta.eta0p0.ct.suite_a.pointing.attn_all8_control_img2.top10_hit}{0.1000}
\factdef{C4.audit_9b.by_eta.eta0p0.ct.suite_a.pointing.attn_all8_control_img2.top5_hit}{0.0667}
\factdef{C4.audit_9b.by_eta.eta0p0.ct.suite_a.pointing.attn_all8_defect_img2.area_enrichment}{6.214}
\factdef{C4.audit_9b.by_eta.eta0p0.ct.suite_a.pointing.attn_all8_defect_img2.patch_auroc}{0.7812}
\factdef{C4.audit_9b.by_eta.eta0p0.ct.suite_a.pointing.attn_all8_defect_img2.top10_hit}{0.2500}
\factdef{C4.audit_9b.by_eta.eta0p0.ct.suite_a.pointing.attn_all8_defect_img2.top5_hit}{0.2667}
\factdef{C4.audit_9b.by_eta.eta0p0.ct.suite_a.pointing.attn_all8_topk_neg_img2.area_enrichment}{2.540}
\factdef{C4.audit_9b.by_eta.eta0p0.ct.suite_a.pointing.attn_all8_topk_neg_img2.patch_auroc}{0.7100}
\factdef{C4.audit_9b.by_eta.eta0p0.ct.suite_a.pointing.attn_all8_topk_neg_img2.top10_hit}{0.2667}
\factdef{C4.audit_9b.by_eta.eta0p0.ct.suite_a.pointing.attn_all8_topk_neg_img2.top5_hit}{0.3333}
\factdef{C4.audit_9b.by_eta.eta0p0.ct.suite_a.pointing.attn_img2_share_mean}{0.3742}
\factdef{C4.audit_9b.by_eta.eta0p0.ct.suite_a.pointing.attn_vs_grad_img2_cosine_mean}{0.4583}
\factdef{C4.audit_9b.by_eta.eta0p0.ct.suite_a.pointing.attn_vs_grad_img2_spearman_mean}{0.4599}
\factdef{C4.audit_9b.by_eta.eta0p0.ct.suite_a.pointing.grad_control_img2.area_enrichment}{1.520}
\factdef{C4.audit_9b.by_eta.eta0p0.ct.suite_a.pointing.grad_control_img2.patch_auroc}{0.7062}
\factdef{C4.audit_9b.by_eta.eta0p0.ct.suite_a.pointing.grad_control_img2.top10_hit}{0.1333}
\factdef{C4.audit_9b.by_eta.eta0p0.ct.suite_a.pointing.grad_control_img2.top5_hit}{0.1333}
\factdef{C4.audit_9b.by_eta.eta0p0.ct.suite_a.pointing.grad_defect_img2.area_enrichment}{1.958}
\factdef{C4.audit_9b.by_eta.eta0p0.ct.suite_a.pointing.grad_defect_img2.patch_auroc}{0.7641}
\factdef{C4.audit_9b.by_eta.eta0p0.ct.suite_a.pointing.grad_defect_img2.top10_hit}{0.1833}
\factdef{C4.audit_9b.by_eta.eta0p0.ct.suite_a.pointing.grad_defect_img2.top5_hit}{0.2667}
\factdef{C4.audit_9b.by_eta.eta0p0.ct.suite_a.pointing.grad_img2_share_mean}{0.4425}
\factdef{C4.audit_9b.by_eta.eta0p0.ct.suite_b.copy_gap_clean}{0.1575}
\factdef{C4.audit_9b.by_eta.eta0p0.ct.suite_b.copy_gap_defect}{0.2175}
\factdef{C4.audit_9b.by_eta.eta0p0.ct.suite_b.modes.cm_contrast.el_ap}{0.5152}
\factdef{C4.audit_9b.by_eta.eta0p0.ct.suite_b.modes.cm_contrast.el_auroc}{0.5049}
\factdef{C4.audit_9b.by_eta.eta0p0.ct.suite_b.modes.cm_contrast.el_auroc_debiased}{0.4966}
\factdef{C4.audit_9b.by_eta.eta0p0.ct.suite_b.modes.cm_contrast.el_auroc_perm_null}{0.5083}
\factdef{C4.audit_9b.by_eta.eta0p0.ct.suite_b.modes.cm_contrast.mean_clean_raw}{-0.0128}
\factdef{C4.audit_9b.by_eta.eta0p0.ct.suite_b.modes.cm_contrast.mean_defect_raw}{-0.0272}
\factdef{C4.audit_9b.by_eta.eta0p0.ct.suite_b.modes.cm_contrast.neg_credit_hit_rate}{0.3378}
\factdef{C4.audit_9b.by_eta.eta0p0.ct.suite_b.modes.cm_contrast.r_syntax_false_pen}{0.0000}
\factdef{C4.audit_9b.by_eta.eta0p0.ct.suite_b.modes.cm_contrast.tok_ap}{0.4181}
\factdef{C4.audit_9b.by_eta.eta0p0.ct.suite_b.modes.cm_contrast.tok_auroc}{0.5046}
\factdef{C4.audit_9b.by_eta.eta0p0.ct.suite_b.modes.cm_contrast_dz.el_ap}{0.5149}
\factdef{C4.audit_9b.by_eta.eta0p0.ct.suite_b.modes.cm_contrast_dz.el_auroc}{0.5049}
\factdef{C4.audit_9b.by_eta.eta0p0.ct.suite_b.modes.cm_contrast_dz.el_auroc_debiased}{0.4965}
\factdef{C4.audit_9b.by_eta.eta0p0.ct.suite_b.modes.cm_contrast_dz.el_auroc_perm_null}{0.5084}
\factdef{C4.audit_9b.by_eta.eta0p0.ct.suite_b.modes.cm_contrast_dz.mean_clean_raw}{-0.0109}
\factdef{C4.audit_9b.by_eta.eta0p0.ct.suite_b.modes.cm_contrast_dz.mean_defect_raw}{-0.0252}
\factdef{C4.audit_9b.by_eta.eta0p0.ct.suite_b.modes.cm_contrast_dz.neg_credit_hit_rate}{0.3230}
\factdef{C4.audit_9b.by_eta.eta0p0.ct.suite_b.modes.cm_contrast_dz.r_syntax_false_pen}{0.0000}
\factdef{C4.audit_9b.by_eta.eta0p0.ct.suite_b.modes.cm_contrast_dz.tok_ap}{0.4164}
\factdef{C4.audit_9b.by_eta.eta0p0.ct.suite_b.modes.cm_contrast_dz.tok_auroc}{0.5016}
\factdef{C4.audit_9b.by_eta.eta0p0.ct.suite_b.modes.cm_dual.el_ap}{0.4641}
\factdef{C4.audit_9b.by_eta.eta0p0.ct.suite_b.modes.cm_dual.el_auroc}{0.4342}
\factdef{C4.audit_9b.by_eta.eta0p0.ct.suite_b.modes.cm_dual.el_auroc_debiased}{0.3982}
\factdef{C4.audit_9b.by_eta.eta0p0.ct.suite_b.modes.cm_dual.el_auroc_perm_null}{0.5360}
\factdef{C4.audit_9b.by_eta.eta0p0.ct.suite_b.modes.cm_dual.mean_clean_raw}{0.1763}
\factdef{C4.audit_9b.by_eta.eta0p0.ct.suite_b.modes.cm_dual.mean_defect_raw}{0.2231}
\factdef{C4.audit_9b.by_eta.eta0p0.ct.suite_b.modes.cm_dual.neg_credit_hit_rate}{0.6875}
\factdef{C4.audit_9b.by_eta.eta0p0.ct.suite_b.modes.cm_dual.r_syntax_false_pen}{0.0000}
\factdef{C4.audit_9b.by_eta.eta0p0.ct.suite_b.modes.cm_dual.tok_ap}{0.4012}
\factdef{C4.audit_9b.by_eta.eta0p0.ct.suite_b.modes.cm_dual.tok_auroc}{0.4786}
\factdef{C4.audit_9b.by_eta.eta0p0.ct.suite_b.modes.cm_ref.el_ap}{0.5214}
\factdef{C4.audit_9b.by_eta.eta0p0.ct.suite_b.modes.cm_ref.el_auroc}{0.5167}
\factdef{C4.audit_9b.by_eta.eta0p0.ct.suite_b.modes.cm_ref.el_auroc_debiased}{0.5077}
\factdef{C4.audit_9b.by_eta.eta0p0.ct.suite_b.modes.cm_ref.el_auroc_perm_null}{0.5090}
\factdef{C4.audit_9b.by_eta.eta0p0.ct.suite_b.modes.cm_ref.mean_clean_raw}{0.0188}
\factdef{C4.audit_9b.by_eta.eta0p0.ct.suite_b.modes.cm_ref.mean_defect_raw}{0.0055}
\factdef{C4.audit_9b.by_eta.eta0p0.ct.suite_b.modes.cm_ref.neg_credit_hit_rate}{0.3582}
\factdef{C4.audit_9b.by_eta.eta0p0.ct.suite_b.modes.cm_ref.r_syntax_false_pen}{0.0000}
\factdef{C4.audit_9b.by_eta.eta0p0.ct.suite_b.modes.cm_ref.tok_ap}{0.4080}
\factdef{C4.audit_9b.by_eta.eta0p0.ct.suite_b.modes.cm_ref.tok_auroc}{0.4893}
\factdef{C4.audit_9b.by_eta.eta0p0.ct.suite_b.modes.txt_opsd.el_ap}{0.4977}
\factdef{C4.audit_9b.by_eta.eta0p0.ct.suite_b.modes.txt_opsd.el_auroc}{0.5235}
\factdef{C4.audit_9b.by_eta.eta0p0.ct.suite_b.modes.txt_opsd.el_auroc_debiased}{0.5158}
\factdef{C4.audit_9b.by_eta.eta0p0.ct.suite_b.modes.txt_opsd.el_auroc_perm_null}{0.5077}
\factdef{C4.audit_9b.by_eta.eta0p0.ct.suite_b.modes.txt_opsd.mean_clean_raw}{0.0597}
\factdef{C4.audit_9b.by_eta.eta0p0.ct.suite_b.modes.txt_opsd.mean_defect_raw}{0.0546}
\factdef{C4.audit_9b.by_eta.eta0p0.ct.suite_b.modes.txt_opsd.neg_credit_hit_rate}{0.6433}
\factdef{C4.audit_9b.by_eta.eta0p0.ct.suite_b.modes.txt_opsd.r_syntax_false_pen}{0.0000}
\factdef{C4.audit_9b.by_eta.eta0p0.ct.suite_b.modes.txt_opsd.tok_ap}{0.4059}
\factdef{C4.audit_9b.by_eta.eta0p0.ct.suite_b.modes.txt_opsd.tok_auroc}{0.4908}
\factdef{C4.audit_9b.by_eta.eta0p0.ct.suite_b.n_unique_diagrams}{25}
\factdef{C4.audit_9b.by_eta.eta0p0.ct.suite_b.pointing.attn_all8_control_img2.area_enrichment}{0.904}
\factdef{C4.audit_9b.by_eta.eta0p0.ct.suite_b.pointing.attn_all8_control_img2.patch_auroc}{0.6147}
\factdef{C4.audit_9b.by_eta.eta0p0.ct.suite_b.pointing.attn_all8_control_img2.top10_hit}{0.2000}
\factdef{C4.audit_9b.by_eta.eta0p0.ct.suite_b.pointing.attn_all8_control_img2.top5_hit}{0.2000}
\factdef{C4.audit_9b.by_eta.eta0p0.ct.suite_b.pointing.attn_all8_defect_img2.area_enrichment}{1.862}
\factdef{C4.audit_9b.by_eta.eta0p0.ct.suite_b.pointing.attn_all8_defect_img2.patch_auroc}{0.7157}
\factdef{C4.audit_9b.by_eta.eta0p0.ct.suite_b.pointing.attn_all8_defect_img2.top10_hit}{0.6833}
\factdef{C4.audit_9b.by_eta.eta0p0.ct.suite_b.pointing.attn_all8_defect_img2.top5_hit}{0.6667}
\factdef{C4.audit_9b.by_eta.eta0p0.ct.suite_b.pointing.attn_all8_topk_neg_img2.area_enrichment}{1.674}
\factdef{C4.audit_9b.by_eta.eta0p0.ct.suite_b.pointing.attn_all8_topk_neg_img2.patch_auroc}{0.6897}
\factdef{C4.audit_9b.by_eta.eta0p0.ct.suite_b.pointing.attn_all8_topk_neg_img2.top10_hit}{0.5667}
\factdef{C4.audit_9b.by_eta.eta0p0.ct.suite_b.pointing.attn_all8_topk_neg_img2.top5_hit}{0.5333}
\factdef{C4.audit_9b.by_eta.eta0p0.ct.suite_b.pointing.attn_img2_share_mean}{0.5283}
\factdef{C4.audit_9b.by_eta.eta0p0.ct.suite_b.pointing.attn_vs_grad_img2_cosine_mean}{0.3828}
\factdef{C4.audit_9b.by_eta.eta0p0.ct.suite_b.pointing.attn_vs_grad_img2_spearman_mean}{0.2434}
\factdef{C4.audit_9b.by_eta.eta0p0.ct.suite_b.pointing.element_specific_patch_auroc_mean}{0.7472}
\factdef{C4.audit_9b.by_eta.eta0p0.ct.suite_b.pointing.grad_control_img2.area_enrichment}{0.767}
\factdef{C4.audit_9b.by_eta.eta0p0.ct.suite_b.pointing.grad_control_img2.patch_auroc}{0.4126}
\factdef{C4.audit_9b.by_eta.eta0p0.ct.suite_b.pointing.grad_control_img2.top10_hit}{0.1333}
\factdef{C4.audit_9b.by_eta.eta0p0.ct.suite_b.pointing.grad_control_img2.top5_hit}{0.0667}
\factdef{C4.audit_9b.by_eta.eta0p0.ct.suite_b.pointing.grad_defect_img2.area_enrichment}{1.029}
\factdef{C4.audit_9b.by_eta.eta0p0.ct.suite_b.pointing.grad_defect_img2.patch_auroc}{0.5247}
\factdef{C4.audit_9b.by_eta.eta0p0.ct.suite_b.pointing.grad_defect_img2.top10_hit}{0.3500}
\factdef{C4.audit_9b.by_eta.eta0p0.ct.suite_b.pointing.grad_defect_img2.top5_hit}{0.2667}
\factdef{C4.audit_9b.by_eta.eta0p0.ct.suite_b.pointing.grad_img2_share_mean}{0.5349}
\factdef{C4.audit_9b.by_eta.eta0p0.ct.vis_mass_all8}{0.0990}
\factdef{C4.audit_9b.by_eta.eta0p0.flat.lp_diff_nats}{0.2500}
\factdef{C4.audit_9b.by_eta.eta0p0.flat.suite_a.copy_gap_clean}{0.0019}
\factdef{C4.audit_9b.by_eta.eta0p0.flat.suite_a.copy_gap_defect}{0.0588}
\factdef{C4.audit_9b.by_eta.eta0p0.flat.suite_a.modes.cm_contrast.el_ap}{0.2830}
\factdef{C4.audit_9b.by_eta.eta0p0.flat.suite_a.modes.cm_contrast.el_auroc}{0.5730}
\factdef{C4.audit_9b.by_eta.eta0p0.flat.suite_a.modes.cm_contrast.el_auroc_debiased}{0.5040}
\factdef{C4.audit_9b.by_eta.eta0p0.flat.suite_a.modes.cm_contrast.el_auroc_perm_null}{0.5690}
\factdef{C4.audit_9b.by_eta.eta0p0.flat.suite_a.modes.cm_contrast.mean_clean_raw}{0.1404}
\factdef{C4.audit_9b.by_eta.eta0p0.flat.suite_a.modes.cm_contrast.mean_defect_raw}{0.0568}
\factdef{C4.audit_9b.by_eta.eta0p0.flat.suite_a.modes.cm_contrast.neg_credit_hit_rate}{0.6033}
\factdef{C4.audit_9b.by_eta.eta0p0.flat.suite_a.modes.cm_contrast.r_syntax_false_pen}{0.5944}
\factdef{C4.audit_9b.by_eta.eta0p0.flat.suite_a.modes.cm_contrast.tok_ap}{0.0360}
\factdef{C4.audit_9b.by_eta.eta0p0.flat.suite_a.modes.cm_contrast.tok_auroc}{0.5633}
\factdef{C4.audit_9b.by_eta.eta0p0.flat.suite_a.modes.cm_contrast_dz.el_ap}{0.2824}
\factdef{C4.audit_9b.by_eta.eta0p0.flat.suite_a.modes.cm_contrast_dz.el_auroc}{0.5716}
\factdef{C4.audit_9b.by_eta.eta0p0.flat.suite_a.modes.cm_contrast_dz.el_auroc_debiased}{0.5018}
\factdef{C4.audit_9b.by_eta.eta0p0.flat.suite_a.modes.cm_contrast_dz.el_auroc_perm_null}{0.5698}
\factdef{C4.audit_9b.by_eta.eta0p0.flat.suite_a.modes.cm_contrast_dz.mean_clean_raw}{0.1424}
\factdef{C4.audit_9b.by_eta.eta0p0.flat.suite_a.modes.cm_contrast_dz.mean_defect_raw}{0.0596}
\factdef{C4.audit_9b.by_eta.eta0p0.flat.suite_a.modes.cm_contrast_dz.neg_credit_hit_rate}{0.6033}
\factdef{C4.audit_9b.by_eta.eta0p0.flat.suite_a.modes.cm_contrast_dz.r_syntax_false_pen}{0.5915}
\factdef{C4.audit_9b.by_eta.eta0p0.flat.suite_a.modes.cm_contrast_dz.tok_ap}{0.0362}
\factdef{C4.audit_9b.by_eta.eta0p0.flat.suite_a.modes.cm_contrast_dz.tok_auroc}{0.5629}
\factdef{C4.audit_9b.by_eta.eta0p0.flat.suite_a.modes.cm_dual.el_ap}{0.2269}
\factdef{C4.audit_9b.by_eta.eta0p0.flat.suite_a.modes.cm_dual.el_auroc}{0.4974}
\factdef{C4.audit_9b.by_eta.eta0p0.flat.suite_a.modes.cm_dual.el_auroc_debiased}{0.4209}
\factdef{C4.audit_9b.by_eta.eta0p0.flat.suite_a.modes.cm_dual.el_auroc_perm_null}{0.5765}
\factdef{C4.audit_9b.by_eta.eta0p0.flat.suite_a.modes.cm_dual.mean_clean_raw}{0.1617}
\factdef{C4.audit_9b.by_eta.eta0p0.flat.suite_a.modes.cm_dual.mean_defect_raw}{0.1486}
\factdef{C4.audit_9b.by_eta.eta0p0.flat.suite_a.modes.cm_dual.neg_credit_hit_rate}{0.5672}
\factdef{C4.audit_9b.by_eta.eta0p0.flat.suite_a.modes.cm_dual.r_syntax_false_pen}{0.7327}
\factdef{C4.audit_9b.by_eta.eta0p0.flat.suite_a.modes.cm_dual.tok_ap}{0.0312}
\factdef{C4.audit_9b.by_eta.eta0p0.flat.suite_a.modes.cm_dual.tok_auroc}{0.5401}
\factdef{C4.audit_9b.by_eta.eta0p0.flat.suite_a.modes.cm_ref.el_ap}{0.2798}
\factdef{C4.audit_9b.by_eta.eta0p0.flat.suite_a.modes.cm_ref.el_auroc}{0.5384}
\factdef{C4.audit_9b.by_eta.eta0p0.flat.suite_a.modes.cm_ref.el_auroc_debiased}{0.4570}
\factdef{C4.audit_9b.by_eta.eta0p0.flat.suite_a.modes.cm_ref.el_auroc_perm_null}{0.5814}
\factdef{C4.audit_9b.by_eta.eta0p0.flat.suite_a.modes.cm_ref.mean_clean_raw}{0.1598}
\factdef{C4.audit_9b.by_eta.eta0p0.flat.suite_a.modes.cm_ref.mean_defect_raw}{0.0898}
\factdef{C4.audit_9b.by_eta.eta0p0.flat.suite_a.modes.cm_ref.neg_credit_hit_rate}{0.5770}
\factdef{C4.audit_9b.by_eta.eta0p0.flat.suite_a.modes.cm_ref.r_syntax_false_pen}{0.5184}
\factdef{C4.audit_9b.by_eta.eta0p0.flat.suite_a.modes.cm_ref.tok_ap}{0.0412}
\factdef{C4.audit_9b.by_eta.eta0p0.flat.suite_a.modes.cm_ref.tok_auroc}{0.5518}
\factdef{C4.audit_9b.by_eta.eta0p0.flat.suite_a.modes.txt_opsd.el_ap}{0.9016}
\factdef{C4.audit_9b.by_eta.eta0p0.flat.suite_a.modes.txt_opsd.el_auroc}{0.9511}
\factdef{C4.audit_9b.by_eta.eta0p0.flat.suite_a.modes.txt_opsd.el_auroc_debiased}{0.8986}
\factdef{C4.audit_9b.by_eta.eta0p0.flat.suite_a.modes.txt_opsd.el_auroc_perm_null}{0.5525}
\factdef{C4.audit_9b.by_eta.eta0p0.flat.suite_a.modes.txt_opsd.mean_clean_raw}{0.6894}
\factdef{C4.audit_9b.by_eta.eta0p0.flat.suite_a.modes.txt_opsd.mean_defect_raw}{-0.2739}
\factdef{C4.audit_9b.by_eta.eta0p0.flat.suite_a.modes.txt_opsd.neg_credit_hit_rate}{0.7180}
\factdef{C4.audit_9b.by_eta.eta0p0.flat.suite_a.modes.txt_opsd.r_syntax_false_pen}{0.2232}
\factdef{C4.audit_9b.by_eta.eta0p0.flat.suite_a.modes.txt_opsd.tok_ap}{0.2219}
\factdef{C4.audit_9b.by_eta.eta0p0.flat.suite_a.modes.txt_opsd.tok_auroc}{0.6427}
\factdef{C4.audit_9b.by_eta.eta0p0.flat.suite_a.n_unique_diagrams}{12}
\factdef{C4.audit_9b.by_eta.eta0p0.flat.suite_a.pointing.attn_all8_control_img2.area_enrichment}{1.682}
\factdef{C4.audit_9b.by_eta.eta0p0.flat.suite_a.pointing.attn_all8_control_img2.patch_auroc}{0.6530}
\factdef{C4.audit_9b.by_eta.eta0p0.flat.suite_a.pointing.attn_all8_control_img2.top10_hit}{0.2833}
\factdef{C4.audit_9b.by_eta.eta0p0.flat.suite_a.pointing.attn_all8_control_img2.top5_hit}{0.2667}
\factdef{C4.audit_9b.by_eta.eta0p0.flat.suite_a.pointing.attn_all8_defect_img2.area_enrichment}{3.771}
\factdef{C4.audit_9b.by_eta.eta0p0.flat.suite_a.pointing.attn_all8_defect_img2.patch_auroc}{0.7409}
\factdef{C4.audit_9b.by_eta.eta0p0.flat.suite_a.pointing.attn_all8_defect_img2.top10_hit}{0.6000}
\factdef{C4.audit_9b.by_eta.eta0p0.flat.suite_a.pointing.attn_all8_defect_img2.top5_hit}{0.6333}
\factdef{C4.audit_9b.by_eta.eta0p0.flat.suite_a.pointing.attn_all8_topk_neg_img2.area_enrichment}{1.606}
\factdef{C4.audit_9b.by_eta.eta0p0.flat.suite_a.pointing.attn_all8_topk_neg_img2.patch_auroc}{0.6181}
\factdef{C4.audit_9b.by_eta.eta0p0.flat.suite_a.pointing.attn_all8_topk_neg_img2.top10_hit}{0.3167}
\factdef{C4.audit_9b.by_eta.eta0p0.flat.suite_a.pointing.attn_all8_topk_neg_img2.top5_hit}{0.3667}
\factdef{C4.audit_9b.by_eta.eta0p0.flat.suite_a.pointing.attn_img2_share_mean}{0.3582}
\factdef{C4.audit_9b.by_eta.eta0p0.flat.suite_a.pointing.attn_vs_grad_img2_cosine_mean}{0.4781}
\factdef{C4.audit_9b.by_eta.eta0p0.flat.suite_a.pointing.attn_vs_grad_img2_spearman_mean}{0.4774}
\factdef{C4.audit_9b.by_eta.eta0p0.flat.suite_a.pointing.element_specific_patch_auroc_mean}{0.8465}
\factdef{C4.audit_9b.by_eta.eta0p0.flat.suite_a.pointing.grad_control_img2.area_enrichment}{1.276}
\factdef{C4.audit_9b.by_eta.eta0p0.flat.suite_a.pointing.grad_control_img2.patch_auroc}{0.5982}
\factdef{C4.audit_9b.by_eta.eta0p0.flat.suite_a.pointing.grad_control_img2.top10_hit}{0.2500}
\factdef{C4.audit_9b.by_eta.eta0p0.flat.suite_a.pointing.grad_control_img2.top5_hit}{0.2667}
\factdef{C4.audit_9b.by_eta.eta0p0.flat.suite_a.pointing.grad_defect_img2.area_enrichment}{1.760}
\factdef{C4.audit_9b.by_eta.eta0p0.flat.suite_a.pointing.grad_defect_img2.patch_auroc}{0.6795}
\factdef{C4.audit_9b.by_eta.eta0p0.flat.suite_a.pointing.grad_defect_img2.top10_hit}{0.4833}
\factdef{C4.audit_9b.by_eta.eta0p0.flat.suite_a.pointing.grad_defect_img2.top5_hit}{0.4333}
\factdef{C4.audit_9b.by_eta.eta0p0.flat.suite_a.pointing.grad_img2_share_mean}{0.4231}
\factdef{C4.audit_9b.by_eta.eta0p0.flat.suite_b.copy_gap_clean}{0.1296}
\factdef{C4.audit_9b.by_eta.eta0p0.flat.suite_b.copy_gap_defect}{0.2328}
\factdef{C4.audit_9b.by_eta.eta0p0.flat.suite_b.modes.cm_contrast.el_ap}{0.2837}
\factdef{C4.audit_9b.by_eta.eta0p0.flat.suite_b.modes.cm_contrast.el_auroc}{0.5670}
\factdef{C4.audit_9b.by_eta.eta0p0.flat.suite_b.modes.cm_contrast.el_auroc_debiased}{0.5793}
\factdef{C4.audit_9b.by_eta.eta0p0.flat.suite_b.modes.cm_contrast.el_auroc_perm_null}{0.4877}
\factdef{C4.audit_9b.by_eta.eta0p0.flat.suite_b.modes.cm_contrast.mean_clean_raw}{-0.0134}
\factdef{C4.audit_9b.by_eta.eta0p0.flat.suite_b.modes.cm_contrast.mean_defect_raw}{-0.0478}
\factdef{C4.audit_9b.by_eta.eta0p0.flat.suite_b.modes.cm_contrast.neg_credit_hit_rate}{0.3542}
\factdef{C4.audit_9b.by_eta.eta0p0.flat.suite_b.modes.cm_contrast.r_syntax_false_pen}{0.0000}
\factdef{C4.audit_9b.by_eta.eta0p0.flat.suite_b.modes.cm_contrast.tok_ap}{0.2687}
\factdef{C4.audit_9b.by_eta.eta0p0.flat.suite_b.modes.cm_contrast.tok_auroc}{0.4912}
\factdef{C4.audit_9b.by_eta.eta0p0.flat.suite_b.modes.cm_contrast_dz.el_ap}{0.2848}
\factdef{C4.audit_9b.by_eta.eta0p0.flat.suite_b.modes.cm_contrast_dz.el_auroc}{0.5685}
\factdef{C4.audit_9b.by_eta.eta0p0.flat.suite_b.modes.cm_contrast_dz.el_auroc_debiased}{0.5806}
\factdef{C4.audit_9b.by_eta.eta0p0.flat.suite_b.modes.cm_contrast_dz.el_auroc_perm_null}{0.4879}
\factdef{C4.audit_9b.by_eta.eta0p0.flat.suite_b.modes.cm_contrast_dz.mean_clean_raw}{-0.0114}
\factdef{C4.audit_9b.by_eta.eta0p0.flat.suite_b.modes.cm_contrast_dz.mean_defect_raw}{-0.0459}
\factdef{C4.audit_9b.by_eta.eta0p0.flat.suite_b.modes.cm_contrast_dz.neg_credit_hit_rate}{0.3467}
\factdef{C4.audit_9b.by_eta.eta0p0.flat.suite_b.modes.cm_contrast_dz.r_syntax_false_pen}{0.0000}
\factdef{C4.audit_9b.by_eta.eta0p0.flat.suite_b.modes.cm_contrast_dz.tok_ap}{0.2682}
\factdef{C4.audit_9b.by_eta.eta0p0.flat.suite_b.modes.cm_contrast_dz.tok_auroc}{0.4898}
\factdef{C4.audit_9b.by_eta.eta0p0.flat.suite_b.modes.cm_dual.el_ap}{0.1892}
\factdef{C4.audit_9b.by_eta.eta0p0.flat.suite_b.modes.cm_dual.el_auroc}{0.3852}
\factdef{C4.audit_9b.by_eta.eta0p0.flat.suite_b.modes.cm_dual.el_auroc_debiased}{0.4310}
\factdef{C4.audit_9b.by_eta.eta0p0.flat.suite_b.modes.cm_dual.el_auroc_perm_null}{0.4542}
\factdef{C4.audit_9b.by_eta.eta0p0.flat.suite_b.modes.cm_dual.mean_clean_raw}{0.1428}
\factdef{C4.audit_9b.by_eta.eta0p0.flat.suite_b.modes.cm_dual.mean_defect_raw}{0.2245}
\factdef{C4.audit_9b.by_eta.eta0p0.flat.suite_b.modes.cm_dual.neg_credit_hit_rate}{0.6106}
\factdef{C4.audit_9b.by_eta.eta0p0.flat.suite_b.modes.cm_dual.r_syntax_false_pen}{0.0000}
\factdef{C4.audit_9b.by_eta.eta0p0.flat.suite_b.modes.cm_dual.tok_ap}{0.2647}
\factdef{C4.audit_9b.by_eta.eta0p0.flat.suite_b.modes.cm_dual.tok_auroc}{0.4903}
\factdef{C4.audit_9b.by_eta.eta0p0.flat.suite_b.modes.cm_ref.el_ap}{0.2479}
\factdef{C4.audit_9b.by_eta.eta0p0.flat.suite_b.modes.cm_ref.el_auroc}{0.5405}
\factdef{C4.audit_9b.by_eta.eta0p0.flat.suite_b.modes.cm_ref.el_auroc_debiased}{0.5627}
\factdef{C4.audit_9b.by_eta.eta0p0.flat.suite_b.modes.cm_ref.el_auroc_perm_null}{0.4778}
\factdef{C4.audit_9b.by_eta.eta0p0.flat.suite_b.modes.cm_ref.mean_clean_raw}{0.0133}
\factdef{C4.audit_9b.by_eta.eta0p0.flat.suite_b.modes.cm_ref.mean_defect_raw}{-0.0083}
\factdef{C4.audit_9b.by_eta.eta0p0.flat.suite_b.modes.cm_ref.neg_credit_hit_rate}{0.3784}
\factdef{C4.audit_9b.by_eta.eta0p0.flat.suite_b.modes.cm_ref.r_syntax_false_pen}{0.0000}
\factdef{C4.audit_9b.by_eta.eta0p0.flat.suite_b.modes.cm_ref.tok_ap}{0.2659}
\factdef{C4.audit_9b.by_eta.eta0p0.flat.suite_b.modes.cm_ref.tok_auroc}{0.4935}
\factdef{C4.audit_9b.by_eta.eta0p0.flat.suite_b.modes.txt_opsd.el_ap}{0.2465}
\factdef{C4.audit_9b.by_eta.eta0p0.flat.suite_b.modes.txt_opsd.el_auroc}{0.5627}
\factdef{C4.audit_9b.by_eta.eta0p0.flat.suite_b.modes.txt_opsd.el_auroc_debiased}{0.5789}
\factdef{C4.audit_9b.by_eta.eta0p0.flat.suite_b.modes.txt_opsd.el_auroc_perm_null}{0.4838}
\factdef{C4.audit_9b.by_eta.eta0p0.flat.suite_b.modes.txt_opsd.mean_clean_raw}{0.0802}
\factdef{C4.audit_9b.by_eta.eta0p0.flat.suite_b.modes.txt_opsd.mean_defect_raw}{0.0190}
\factdef{C4.audit_9b.by_eta.eta0p0.flat.suite_b.modes.txt_opsd.neg_credit_hit_rate}{0.6668}
\factdef{C4.audit_9b.by_eta.eta0p0.flat.suite_b.modes.txt_opsd.r_syntax_false_pen}{0.0000}
\factdef{C4.audit_9b.by_eta.eta0p0.flat.suite_b.modes.txt_opsd.tok_ap}{0.2799}
\factdef{C4.audit_9b.by_eta.eta0p0.flat.suite_b.modes.txt_opsd.tok_auroc}{0.5270}
\factdef{C4.audit_9b.by_eta.eta0p0.flat.suite_b.n_unique_diagrams}{25}
\factdef{C4.audit_9b.by_eta.eta0p0.flat.suite_b.pointing.attn_all8_control_img2.area_enrichment}{0.830}
\factdef{C4.audit_9b.by_eta.eta0p0.flat.suite_b.pointing.attn_all8_control_img2.patch_auroc}{0.4848}
\factdef{C4.audit_9b.by_eta.eta0p0.flat.suite_b.pointing.attn_all8_control_img2.top10_hit}{0.1833}
\factdef{C4.audit_9b.by_eta.eta0p0.flat.suite_b.pointing.attn_all8_control_img2.top5_hit}{0.2667}
\factdef{C4.audit_9b.by_eta.eta0p0.flat.suite_b.pointing.attn_all8_defect_img2.area_enrichment}{1.665}
\factdef{C4.audit_9b.by_eta.eta0p0.flat.suite_b.pointing.attn_all8_defect_img2.patch_auroc}{0.6743}
\factdef{C4.audit_9b.by_eta.eta0p0.flat.suite_b.pointing.attn_all8_defect_img2.top10_hit}{0.4333}
\factdef{C4.audit_9b.by_eta.eta0p0.flat.suite_b.pointing.attn_all8_defect_img2.top5_hit}{0.4333}
\factdef{C4.audit_9b.by_eta.eta0p0.flat.suite_b.pointing.attn_all8_topk_neg_img2.area_enrichment}{1.681}
\factdef{C4.audit_9b.by_eta.eta0p0.flat.suite_b.pointing.attn_all8_topk_neg_img2.patch_auroc}{0.6902}
\factdef{C4.audit_9b.by_eta.eta0p0.flat.suite_b.pointing.attn_all8_topk_neg_img2.top10_hit}{0.5500}
\factdef{C4.audit_9b.by_eta.eta0p0.flat.suite_b.pointing.attn_all8_topk_neg_img2.top5_hit}{0.6333}
\factdef{C4.audit_9b.by_eta.eta0p0.flat.suite_b.pointing.attn_img2_share_mean}{0.3696}
\factdef{C4.audit_9b.by_eta.eta0p0.flat.suite_b.pointing.attn_vs_grad_img2_cosine_mean}{0.4592}
\factdef{C4.audit_9b.by_eta.eta0p0.flat.suite_b.pointing.attn_vs_grad_img2_spearman_mean}{0.4771}
\factdef{C4.audit_9b.by_eta.eta0p0.flat.suite_b.pointing.element_specific_patch_auroc_mean}{0.6864}
\factdef{C4.audit_9b.by_eta.eta0p0.flat.suite_b.pointing.grad_control_img2.area_enrichment}{0.849}
\factdef{C4.audit_9b.by_eta.eta0p0.flat.suite_b.pointing.grad_control_img2.patch_auroc}{0.4777}
\factdef{C4.audit_9b.by_eta.eta0p0.flat.suite_b.pointing.grad_control_img2.top10_hit}{0.1500}
\factdef{C4.audit_9b.by_eta.eta0p0.flat.suite_b.pointing.grad_control_img2.top5_hit}{0.1333}
\factdef{C4.audit_9b.by_eta.eta0p0.flat.suite_b.pointing.grad_defect_img2.area_enrichment}{1.123}
\factdef{C4.audit_9b.by_eta.eta0p0.flat.suite_b.pointing.grad_defect_img2.patch_auroc}{0.5562}
\factdef{C4.audit_9b.by_eta.eta0p0.flat.suite_b.pointing.grad_defect_img2.top10_hit}{0.3000}
\factdef{C4.audit_9b.by_eta.eta0p0.flat.suite_b.pointing.grad_defect_img2.top5_hit}{0.4000}
\factdef{C4.audit_9b.by_eta.eta0p0.flat.suite_b.pointing.grad_img2_share_mean}{0.4313}
\factdef{C4.audit_9b.by_eta.eta0p0.flat.vis_mass_all8}{0.0884}
\factdef{C4.audit_9b.by_eta.eta0p5.ct.lp_diff_nats}{0.2508}
\factdef{C4.audit_9b.by_eta.eta0p5.ct.suite_a.copy_gap_clean}{0.0016}
\factdef{C4.audit_9b.by_eta.eta0p5.ct.suite_a.copy_gap_defect}{0.2003}
\factdef{C4.audit_9b.by_eta.eta0p5.ct.suite_a.modes.cm_contrast.el_ap}{0.6461}
\factdef{C4.audit_9b.by_eta.eta0p5.ct.suite_a.modes.cm_contrast.el_auroc}{0.8764}
\factdef{C4.audit_9b.by_eta.eta0p5.ct.suite_a.modes.cm_contrast.el_auroc_debiased}{0.7228}
\factdef{C4.audit_9b.by_eta.eta0p5.ct.suite_a.modes.cm_contrast.el_auroc_perm_null}{0.6536}
\factdef{C4.audit_9b.by_eta.eta0p5.ct.suite_a.modes.cm_contrast.mean_clean_raw}{0.1545}
\factdef{C4.audit_9b.by_eta.eta0p5.ct.suite_a.modes.cm_contrast.mean_defect_raw}{-0.4412}
\factdef{C4.audit_9b.by_eta.eta0p5.ct.suite_a.modes.cm_contrast.neg_credit_hit_rate}{0.7105}
\factdef{C4.audit_9b.by_eta.eta0p5.ct.suite_a.modes.cm_contrast.r_syntax_false_pen}{0.1725}
\factdef{C4.audit_9b.by_eta.eta0p5.ct.suite_a.modes.cm_contrast.tok_ap}{0.0728}
\factdef{C4.audit_9b.by_eta.eta0p5.ct.suite_a.modes.cm_contrast.tok_auroc}{0.6617}
\factdef{C4.audit_9b.by_eta.eta0p5.ct.suite_a.modes.cm_contrast_dz.el_ap}{0.6451}
\factdef{C4.audit_9b.by_eta.eta0p5.ct.suite_a.modes.cm_contrast_dz.el_auroc}{0.8765}
\factdef{C4.audit_9b.by_eta.eta0p5.ct.suite_a.modes.cm_contrast_dz.el_auroc_debiased}{0.7221}
\factdef{C4.audit_9b.by_eta.eta0p5.ct.suite_a.modes.cm_contrast_dz.el_auroc_perm_null}{0.6544}
\factdef{C4.audit_9b.by_eta.eta0p5.ct.suite_a.modes.cm_contrast_dz.mean_clean_raw}{0.1562}
\factdef{C4.audit_9b.by_eta.eta0p5.ct.suite_a.modes.cm_contrast_dz.mean_defect_raw}{-0.4394}
\factdef{C4.audit_9b.by_eta.eta0p5.ct.suite_a.modes.cm_contrast_dz.neg_credit_hit_rate}{0.7105}
\factdef{C4.audit_9b.by_eta.eta0p5.ct.suite_a.modes.cm_contrast_dz.r_syntax_false_pen}{0.1719}
\factdef{C4.audit_9b.by_eta.eta0p5.ct.suite_a.modes.cm_contrast_dz.tok_ap}{0.0727}
\factdef{C4.audit_9b.by_eta.eta0p5.ct.suite_a.modes.cm_contrast_dz.tok_auroc}{0.6563}
\factdef{C4.audit_9b.by_eta.eta0p5.ct.suite_a.modes.cm_dual.el_ap}{0.5075}
\factdef{C4.audit_9b.by_eta.eta0p5.ct.suite_a.modes.cm_dual.el_auroc}{0.7727}
\factdef{C4.audit_9b.by_eta.eta0p5.ct.suite_a.modes.cm_dual.el_auroc_debiased}{0.6113}
\factdef{C4.audit_9b.by_eta.eta0p5.ct.suite_a.modes.cm_dual.el_auroc_perm_null}{0.6614}
\factdef{C4.audit_9b.by_eta.eta0p5.ct.suite_a.modes.cm_dual.mean_clean_raw}{0.1691}
\factdef{C4.audit_9b.by_eta.eta0p5.ct.suite_a.modes.cm_dual.mean_defect_raw}{-0.2108}
\factdef{C4.audit_9b.by_eta.eta0p5.ct.suite_a.modes.cm_dual.neg_credit_hit_rate}{0.5789}
\factdef{C4.audit_9b.by_eta.eta0p5.ct.suite_a.modes.cm_dual.r_syntax_false_pen}{0.1919}
\factdef{C4.audit_9b.by_eta.eta0p5.ct.suite_a.modes.cm_dual.tok_ap}{0.0437}
\factdef{C4.audit_9b.by_eta.eta0p5.ct.suite_a.modes.cm_dual.tok_auroc}{0.5530}
\factdef{C4.audit_9b.by_eta.eta0p5.ct.suite_a.modes.cm_ref.el_ap}{0.6414}
\factdef{C4.audit_9b.by_eta.eta0p5.ct.suite_a.modes.cm_ref.el_auroc}{0.8560}
\factdef{C4.audit_9b.by_eta.eta0p5.ct.suite_a.modes.cm_ref.el_auroc_debiased}{0.6937}
\factdef{C4.audit_9b.by_eta.eta0p5.ct.suite_a.modes.cm_ref.el_auroc_perm_null}{0.6623}
\factdef{C4.audit_9b.by_eta.eta0p5.ct.suite_a.modes.cm_ref.mean_clean_raw}{0.1675}
\factdef{C4.audit_9b.by_eta.eta0p5.ct.suite_a.modes.cm_ref.mean_defect_raw}{-0.4111}
\factdef{C4.audit_9b.by_eta.eta0p5.ct.suite_a.modes.cm_ref.neg_credit_hit_rate}{0.6842}
\factdef{C4.audit_9b.by_eta.eta0p5.ct.suite_a.modes.cm_ref.r_syntax_false_pen}{0.1755}
\factdef{C4.audit_9b.by_eta.eta0p5.ct.suite_a.modes.cm_ref.tok_ap}{0.0760}
\factdef{C4.audit_9b.by_eta.eta0p5.ct.suite_a.modes.cm_ref.tok_auroc}{0.6474}
\factdef{C4.audit_9b.by_eta.eta0p5.ct.suite_a.modes.txt_opsd.el_ap}{0.9198}
\factdef{C4.audit_9b.by_eta.eta0p5.ct.suite_a.modes.txt_opsd.el_auroc}{0.9916}
\factdef{C4.audit_9b.by_eta.eta0p5.ct.suite_a.modes.txt_opsd.el_auroc_debiased}{0.8956}
\factdef{C4.audit_9b.by_eta.eta0p5.ct.suite_a.modes.txt_opsd.el_auroc_perm_null}{0.5960}
\factdef{C4.audit_9b.by_eta.eta0p5.ct.suite_a.modes.txt_opsd.mean_clean_raw}{0.7106}
\factdef{C4.audit_9b.by_eta.eta0p5.ct.suite_a.modes.txt_opsd.mean_defect_raw}{-1.0003}
\factdef{C4.audit_9b.by_eta.eta0p5.ct.suite_a.modes.txt_opsd.neg_credit_hit_rate}{0.8684}
\factdef{C4.audit_9b.by_eta.eta0p5.ct.suite_a.modes.txt_opsd.r_syntax_false_pen}{0.2023}
\factdef{C4.audit_9b.by_eta.eta0p5.ct.suite_a.modes.txt_opsd.tok_ap}{0.3560}
\factdef{C4.audit_9b.by_eta.eta0p5.ct.suite_a.modes.txt_opsd.tok_auroc}{0.7627}
\factdef{C4.audit_9b.by_eta.eta0p5.ct.suite_a.n_unique_diagrams}{11}
\factdef{C4.audit_9b.by_eta.eta0p5.ct.suite_a.pointing.attn_all8_control_img2.area_enrichment}{1.527}
\factdef{C4.audit_9b.by_eta.eta0p5.ct.suite_a.pointing.attn_all8_control_img2.patch_auroc}{0.6919}
\factdef{C4.audit_9b.by_eta.eta0p5.ct.suite_a.pointing.attn_all8_control_img2.top10_hit}{0.0333}
\factdef{C4.audit_9b.by_eta.eta0p5.ct.suite_a.pointing.attn_all8_control_img2.top5_hit}{0.0333}
\factdef{C4.audit_9b.by_eta.eta0p5.ct.suite_a.pointing.attn_all8_defect_img2.area_enrichment}{6.192}
\factdef{C4.audit_9b.by_eta.eta0p5.ct.suite_a.pointing.attn_all8_defect_img2.patch_auroc}{0.7855}
\factdef{C4.audit_9b.by_eta.eta0p5.ct.suite_a.pointing.attn_all8_defect_img2.top10_hit}{0.2833}
\factdef{C4.audit_9b.by_eta.eta0p5.ct.suite_a.pointing.attn_all8_defect_img2.top5_hit}{0.2667}
\factdef{C4.audit_9b.by_eta.eta0p5.ct.suite_a.pointing.attn_all8_topk_neg_img2.area_enrichment}{2.510}
\factdef{C4.audit_9b.by_eta.eta0p5.ct.suite_a.pointing.attn_all8_topk_neg_img2.patch_auroc}{0.6678}
\factdef{C4.audit_9b.by_eta.eta0p5.ct.suite_a.pointing.attn_all8_topk_neg_img2.top10_hit}{0.2333}
\factdef{C4.audit_9b.by_eta.eta0p5.ct.suite_a.pointing.attn_all8_topk_neg_img2.top5_hit}{0.2667}
\factdef{C4.audit_9b.by_eta.eta0p5.ct.suite_a.pointing.attn_img2_share_mean}{0.3581}
\factdef{C4.audit_9b.by_eta.eta0p5.ct.suite_a.pointing.attn_vs_grad_img2_cosine_mean}{0.3811}
\factdef{C4.audit_9b.by_eta.eta0p5.ct.suite_a.pointing.attn_vs_grad_img2_spearman_mean}{0.4349}
\factdef{C4.audit_9b.by_eta.eta0p5.ct.suite_a.pointing.grad_control_img2.area_enrichment}{1.558}
\factdef{C4.audit_9b.by_eta.eta0p5.ct.suite_a.pointing.grad_control_img2.patch_auroc}{0.6898}
\factdef{C4.audit_9b.by_eta.eta0p5.ct.suite_a.pointing.grad_control_img2.top10_hit}{0.1333}
\factdef{C4.audit_9b.by_eta.eta0p5.ct.suite_a.pointing.grad_control_img2.top5_hit}{0.1333}
\factdef{C4.audit_9b.by_eta.eta0p5.ct.suite_a.pointing.grad_defect_img2.area_enrichment}{2.122}
\factdef{C4.audit_9b.by_eta.eta0p5.ct.suite_a.pointing.grad_defect_img2.patch_auroc}{0.7631}
\factdef{C4.audit_9b.by_eta.eta0p5.ct.suite_a.pointing.grad_defect_img2.top10_hit}{0.3000}
\factdef{C4.audit_9b.by_eta.eta0p5.ct.suite_a.pointing.grad_defect_img2.top5_hit}{0.2333}
\factdef{C4.audit_9b.by_eta.eta0p5.ct.suite_a.pointing.grad_img2_share_mean}{0.4171}
\factdef{C4.audit_9b.by_eta.eta0p5.ct.suite_b.copy_gap_clean}{0.1447}
\factdef{C4.audit_9b.by_eta.eta0p5.ct.suite_b.copy_gap_defect}{0.1958}
\factdef{C4.audit_9b.by_eta.eta0p5.ct.suite_b.modes.cm_contrast.el_ap}{0.5220}
\factdef{C4.audit_9b.by_eta.eta0p5.ct.suite_b.modes.cm_contrast.el_auroc}{0.5260}
\factdef{C4.audit_9b.by_eta.eta0p5.ct.suite_b.modes.cm_contrast.el_auroc_debiased}{0.5152}
\factdef{C4.audit_9b.by_eta.eta0p5.ct.suite_b.modes.cm_contrast.el_auroc_perm_null}{0.5108}
\factdef{C4.audit_9b.by_eta.eta0p5.ct.suite_b.modes.cm_contrast.mean_clean_raw}{-0.0620}
\factdef{C4.audit_9b.by_eta.eta0p5.ct.suite_b.modes.cm_contrast.mean_defect_raw}{-0.0643}
\factdef{C4.audit_9b.by_eta.eta0p5.ct.suite_b.modes.cm_contrast.neg_credit_hit_rate}{0.3087}
\factdef{C4.audit_9b.by_eta.eta0p5.ct.suite_b.modes.cm_contrast.r_syntax_false_pen}{0.0000}
\factdef{C4.audit_9b.by_eta.eta0p5.ct.suite_b.modes.cm_contrast.tok_ap}{0.4180}
\factdef{C4.audit_9b.by_eta.eta0p5.ct.suite_b.modes.cm_contrast.tok_auroc}{0.5031}
\factdef{C4.audit_9b.by_eta.eta0p5.ct.suite_b.modes.cm_contrast_dz.el_ap}{0.5217}
\factdef{C4.audit_9b.by_eta.eta0p5.ct.suite_b.modes.cm_contrast_dz.el_auroc}{0.5262}
\factdef{C4.audit_9b.by_eta.eta0p5.ct.suite_b.modes.cm_contrast_dz.el_auroc_debiased}{0.5156}
\factdef{C4.audit_9b.by_eta.eta0p5.ct.suite_b.modes.cm_contrast_dz.el_auroc_perm_null}{0.5106}
\factdef{C4.audit_9b.by_eta.eta0p5.ct.suite_b.modes.cm_contrast_dz.mean_clean_raw}{-0.0604}
\factdef{C4.audit_9b.by_eta.eta0p5.ct.suite_b.modes.cm_contrast_dz.mean_defect_raw}{-0.0627}
\factdef{C4.audit_9b.by_eta.eta0p5.ct.suite_b.modes.cm_contrast_dz.neg_credit_hit_rate}{0.2955}
\factdef{C4.audit_9b.by_eta.eta0p5.ct.suite_b.modes.cm_contrast_dz.r_syntax_false_pen}{0.0000}
\factdef{C4.audit_9b.by_eta.eta0p5.ct.suite_b.modes.cm_contrast_dz.tok_ap}{0.4166}
\factdef{C4.audit_9b.by_eta.eta0p5.ct.suite_b.modes.cm_contrast_dz.tok_auroc}{0.5004}
\factdef{C4.audit_9b.by_eta.eta0p5.ct.suite_b.modes.cm_dual.el_ap}{0.4542}
\factdef{C4.audit_9b.by_eta.eta0p5.ct.suite_b.modes.cm_dual.el_auroc}{0.4237}
\factdef{C4.audit_9b.by_eta.eta0p5.ct.suite_b.modes.cm_dual.el_auroc_debiased}{0.3896}
\factdef{C4.audit_9b.by_eta.eta0p5.ct.suite_b.modes.cm_dual.el_auroc_perm_null}{0.5341}
\factdef{C4.audit_9b.by_eta.eta0p5.ct.suite_b.modes.cm_dual.mean_clean_raw}{0.1128}
\factdef{C4.audit_9b.by_eta.eta0p5.ct.suite_b.modes.cm_dual.mean_defect_raw}{0.1626}
\factdef{C4.audit_9b.by_eta.eta0p5.ct.suite_b.modes.cm_dual.neg_credit_hit_rate}{0.6937}
\factdef{C4.audit_9b.by_eta.eta0p5.ct.suite_b.modes.cm_dual.r_syntax_false_pen}{0.0000}
\factdef{C4.audit_9b.by_eta.eta0p5.ct.suite_b.modes.cm_dual.tok_ap}{0.3981}
\factdef{C4.audit_9b.by_eta.eta0p5.ct.suite_b.modes.cm_dual.tok_auroc}{0.4752}
\factdef{C4.audit_9b.by_eta.eta0p5.ct.suite_b.modes.cm_ref.el_ap}{0.5282}
\factdef{C4.audit_9b.by_eta.eta0p5.ct.suite_b.modes.cm_ref.el_auroc}{0.5495}
\factdef{C4.audit_9b.by_eta.eta0p5.ct.suite_b.modes.cm_ref.el_auroc_debiased}{0.5369}
\factdef{C4.audit_9b.by_eta.eta0p5.ct.suite_b.modes.cm_ref.el_auroc_perm_null}{0.5126}
\factdef{C4.audit_9b.by_eta.eta0p5.ct.suite_b.modes.cm_ref.mean_clean_raw}{-0.0319}
\factdef{C4.audit_9b.by_eta.eta0p5.ct.suite_b.modes.cm_ref.mean_defect_raw}{-0.0332}
\factdef{C4.audit_9b.by_eta.eta0p5.ct.suite_b.modes.cm_ref.neg_credit_hit_rate}{0.3105}
\factdef{C4.audit_9b.by_eta.eta0p5.ct.suite_b.modes.cm_ref.r_syntax_false_pen}{0.0000}
\factdef{C4.audit_9b.by_eta.eta0p5.ct.suite_b.modes.cm_ref.tok_ap}{0.4128}
\factdef{C4.audit_9b.by_eta.eta0p5.ct.suite_b.modes.cm_ref.tok_auroc}{0.4984}
\factdef{C4.audit_9b.by_eta.eta0p5.ct.suite_b.modes.txt_opsd.el_ap}{0.4910}
\factdef{C4.audit_9b.by_eta.eta0p5.ct.suite_b.modes.txt_opsd.el_auroc}{0.4970}
\factdef{C4.audit_9b.by_eta.eta0p5.ct.suite_b.modes.txt_opsd.el_auroc_debiased}{0.4935}
\factdef{C4.audit_9b.by_eta.eta0p5.ct.suite_b.modes.txt_opsd.el_auroc_perm_null}{0.5035}
\factdef{C4.audit_9b.by_eta.eta0p5.ct.suite_b.modes.txt_opsd.mean_clean_raw}{-0.0251}
\factdef{C4.audit_9b.by_eta.eta0p5.ct.suite_b.modes.txt_opsd.mean_defect_raw}{-0.0179}
\factdef{C4.audit_9b.by_eta.eta0p5.ct.suite_b.modes.txt_opsd.neg_credit_hit_rate}{0.3406}
\factdef{C4.audit_9b.by_eta.eta0p5.ct.suite_b.modes.txt_opsd.r_syntax_false_pen}{0.0000}
\factdef{C4.audit_9b.by_eta.eta0p5.ct.suite_b.modes.txt_opsd.tok_ap}{0.4059}
\factdef{C4.audit_9b.by_eta.eta0p5.ct.suite_b.modes.txt_opsd.tok_auroc}{0.4880}
\factdef{C4.audit_9b.by_eta.eta0p5.ct.suite_b.n_unique_diagrams}{25}
\factdef{C4.audit_9b.by_eta.eta0p5.ct.suite_b.pointing.attn_all8_control_img2.area_enrichment}{0.921}
\factdef{C4.audit_9b.by_eta.eta0p5.ct.suite_b.pointing.attn_all8_control_img2.patch_auroc}{0.6036}
\factdef{C4.audit_9b.by_eta.eta0p5.ct.suite_b.pointing.attn_all8_control_img2.top10_hit}{0.1333}
\factdef{C4.audit_9b.by_eta.eta0p5.ct.suite_b.pointing.attn_all8_control_img2.top5_hit}{0.1667}
\factdef{C4.audit_9b.by_eta.eta0p5.ct.suite_b.pointing.attn_all8_defect_img2.area_enrichment}{2.071}
\factdef{C4.audit_9b.by_eta.eta0p5.ct.suite_b.pointing.attn_all8_defect_img2.patch_auroc}{0.7663}
\factdef{C4.audit_9b.by_eta.eta0p5.ct.suite_b.pointing.attn_all8_defect_img2.top10_hit}{0.7000}
\factdef{C4.audit_9b.by_eta.eta0p5.ct.suite_b.pointing.attn_all8_defect_img2.top5_hit}{0.7667}
\factdef{C4.audit_9b.by_eta.eta0p5.ct.suite_b.pointing.attn_all8_topk_neg_img2.area_enrichment}{1.678}
\factdef{C4.audit_9b.by_eta.eta0p5.ct.suite_b.pointing.attn_all8_topk_neg_img2.patch_auroc}{0.6709}
\factdef{C4.audit_9b.by_eta.eta0p5.ct.suite_b.pointing.attn_all8_topk_neg_img2.top10_hit}{0.5000}
\factdef{C4.audit_9b.by_eta.eta0p5.ct.suite_b.pointing.attn_all8_topk_neg_img2.top5_hit}{0.5333}
\factdef{C4.audit_9b.by_eta.eta0p5.ct.suite_b.pointing.attn_img2_share_mean}{0.6317}
\factdef{C4.audit_9b.by_eta.eta0p5.ct.suite_b.pointing.attn_vs_grad_img2_cosine_mean}{0.4109}
\factdef{C4.audit_9b.by_eta.eta0p5.ct.suite_b.pointing.attn_vs_grad_img2_spearman_mean}{0.2289}
\factdef{C4.audit_9b.by_eta.eta0p5.ct.suite_b.pointing.element_specific_patch_auroc_mean}{0.7899}
\factdef{C4.audit_9b.by_eta.eta0p5.ct.suite_b.pointing.grad_control_img2.area_enrichment}{0.814}
\factdef{C4.audit_9b.by_eta.eta0p5.ct.suite_b.pointing.grad_control_img2.patch_auroc}{0.4276}
\factdef{C4.audit_9b.by_eta.eta0p5.ct.suite_b.pointing.grad_control_img2.top10_hit}{0.1667}
\factdef{C4.audit_9b.by_eta.eta0p5.ct.suite_b.pointing.grad_control_img2.top5_hit}{0.1667}
\factdef{C4.audit_9b.by_eta.eta0p5.ct.suite_b.pointing.grad_defect_img2.area_enrichment}{1.132}
\factdef{C4.audit_9b.by_eta.eta0p5.ct.suite_b.pointing.grad_defect_img2.patch_auroc}{0.5580}
\factdef{C4.audit_9b.by_eta.eta0p5.ct.suite_b.pointing.grad_defect_img2.top10_hit}{0.4000}
\factdef{C4.audit_9b.by_eta.eta0p5.ct.suite_b.pointing.grad_defect_img2.top5_hit}{0.4000}
\factdef{C4.audit_9b.by_eta.eta0p5.ct.suite_b.pointing.grad_img2_share_mean}{0.5229}
\factdef{C4.audit_9b.by_eta.eta0p5.ct.vis_mass_all8}{0.1099}
\factdef{C4.audit_9b.by_eta.eta0p5.flat.lp_diff_nats}{0.2100}
\factdef{C4.audit_9b.by_eta.eta0p5.flat.suite_a.copy_gap_clean}{0.0040}
\factdef{C4.audit_9b.by_eta.eta0p5.flat.suite_a.copy_gap_defect}{0.0539}
\factdef{C4.audit_9b.by_eta.eta0p5.flat.suite_a.modes.cm_contrast.el_ap}{0.4155}
\factdef{C4.audit_9b.by_eta.eta0p5.flat.suite_a.modes.cm_contrast.el_auroc}{0.6793}
\factdef{C4.audit_9b.by_eta.eta0p5.flat.suite_a.modes.cm_contrast.el_auroc_debiased}{0.6050}
\factdef{C4.audit_9b.by_eta.eta0p5.flat.suite_a.modes.cm_contrast.el_auroc_perm_null}{0.5743}
\factdef{C4.audit_9b.by_eta.eta0p5.flat.suite_a.modes.cm_contrast.mean_clean_raw}{0.1180}
\factdef{C4.audit_9b.by_eta.eta0p5.flat.suite_a.modes.cm_contrast.mean_defect_raw}{-0.0076}
\factdef{C4.audit_9b.by_eta.eta0p5.flat.suite_a.modes.cm_contrast.neg_credit_hit_rate}{0.5934}
\factdef{C4.audit_9b.by_eta.eta0p5.flat.suite_a.modes.cm_contrast.r_syntax_false_pen}{0.4607}
\factdef{C4.audit_9b.by_eta.eta0p5.flat.suite_a.modes.cm_contrast.tok_ap}{0.0563}
\factdef{C4.audit_9b.by_eta.eta0p5.flat.suite_a.modes.cm_contrast.tok_auroc}{0.5782}
\factdef{C4.audit_9b.by_eta.eta0p5.flat.suite_a.modes.cm_contrast_dz.el_ap}{0.4131}
\factdef{C4.audit_9b.by_eta.eta0p5.flat.suite_a.modes.cm_contrast_dz.el_auroc}{0.6759}
\factdef{C4.audit_9b.by_eta.eta0p5.flat.suite_a.modes.cm_contrast_dz.el_auroc_debiased}{0.6008}
\factdef{C4.audit_9b.by_eta.eta0p5.flat.suite_a.modes.cm_contrast_dz.el_auroc_perm_null}{0.5751}
\factdef{C4.audit_9b.by_eta.eta0p5.flat.suite_a.modes.cm_contrast_dz.mean_clean_raw}{0.1194}
\factdef{C4.audit_9b.by_eta.eta0p5.flat.suite_a.modes.cm_contrast_dz.mean_defect_raw}{-0.0046}
\factdef{C4.audit_9b.by_eta.eta0p5.flat.suite_a.modes.cm_contrast_dz.neg_credit_hit_rate}{0.5934}
\factdef{C4.audit_9b.by_eta.eta0p5.flat.suite_a.modes.cm_contrast_dz.r_syntax_false_pen}{0.4591}
\factdef{C4.audit_9b.by_eta.eta0p5.flat.suite_a.modes.cm_contrast_dz.tok_ap}{0.0565}
\factdef{C4.audit_9b.by_eta.eta0p5.flat.suite_a.modes.cm_contrast_dz.tok_auroc}{0.5773}
\factdef{C4.audit_9b.by_eta.eta0p5.flat.suite_a.modes.cm_dual.el_ap}{0.2605}
\factdef{C4.audit_9b.by_eta.eta0p5.flat.suite_a.modes.cm_dual.el_auroc}{0.5691}
\factdef{C4.audit_9b.by_eta.eta0p5.flat.suite_a.modes.cm_dual.el_auroc_debiased}{0.4863}
\factdef{C4.audit_9b.by_eta.eta0p5.flat.suite_a.modes.cm_dual.el_auroc_perm_null}{0.5828}
\factdef{C4.audit_9b.by_eta.eta0p5.flat.suite_a.modes.cm_dual.mean_clean_raw}{0.1343}
\factdef{C4.audit_9b.by_eta.eta0p5.flat.suite_a.modes.cm_dual.mean_defect_raw}{0.0835}
\factdef{C4.audit_9b.by_eta.eta0p5.flat.suite_a.modes.cm_dual.neg_credit_hit_rate}{0.5475}
\factdef{C4.audit_9b.by_eta.eta0p5.flat.suite_a.modes.cm_dual.r_syntax_false_pen}{0.5504}
\factdef{C4.audit_9b.by_eta.eta0p5.flat.suite_a.modes.cm_dual.tok_ap}{0.0492}
\factdef{C4.audit_9b.by_eta.eta0p5.flat.suite_a.modes.cm_dual.tok_auroc}{0.5432}
\factdef{C4.audit_9b.by_eta.eta0p5.flat.suite_a.modes.cm_ref.el_ap}{0.3976}
\factdef{C4.audit_9b.by_eta.eta0p5.flat.suite_a.modes.cm_ref.el_auroc}{0.6385}
\factdef{C4.audit_9b.by_eta.eta0p5.flat.suite_a.modes.cm_ref.el_auroc_debiased}{0.5562}
\factdef{C4.audit_9b.by_eta.eta0p5.flat.suite_a.modes.cm_ref.el_auroc_perm_null}{0.5823}
\factdef{C4.audit_9b.by_eta.eta0p5.flat.suite_a.modes.cm_ref.mean_clean_raw}{0.1302}
\factdef{C4.audit_9b.by_eta.eta0p5.flat.suite_a.modes.cm_ref.mean_defect_raw}{0.0296}
\factdef{C4.audit_9b.by_eta.eta0p5.flat.suite_a.modes.cm_ref.neg_credit_hit_rate}{0.5639}
\factdef{C4.audit_9b.by_eta.eta0p5.flat.suite_a.modes.cm_ref.r_syntax_false_pen}{0.4267}
\factdef{C4.audit_9b.by_eta.eta0p5.flat.suite_a.modes.cm_ref.tok_ap}{0.0565}
\factdef{C4.audit_9b.by_eta.eta0p5.flat.suite_a.modes.cm_ref.tok_auroc}{0.5586}
\factdef{C4.audit_9b.by_eta.eta0p5.flat.suite_a.modes.txt_opsd.el_ap}{0.8088}
\factdef{C4.audit_9b.by_eta.eta0p5.flat.suite_a.modes.txt_opsd.el_auroc}{0.9310}
\factdef{C4.audit_9b.by_eta.eta0p5.flat.suite_a.modes.txt_opsd.el_auroc_debiased}{0.8664}
\factdef{C4.audit_9b.by_eta.eta0p5.flat.suite_a.modes.txt_opsd.el_auroc_perm_null}{0.5646}
\factdef{C4.audit_9b.by_eta.eta0p5.flat.suite_a.modes.txt_opsd.mean_clean_raw}{0.5159}
\factdef{C4.audit_9b.by_eta.eta0p5.flat.suite_a.modes.txt_opsd.mean_defect_raw}{0.0164}
\factdef{C4.audit_9b.by_eta.eta0p5.flat.suite_a.modes.txt_opsd.neg_credit_hit_rate}{0.6393}
\factdef{C4.audit_9b.by_eta.eta0p5.flat.suite_a.modes.txt_opsd.r_syntax_false_pen}{0.3043}
\factdef{C4.audit_9b.by_eta.eta0p5.flat.suite_a.modes.txt_opsd.tok_ap}{0.2129}
\factdef{C4.audit_9b.by_eta.eta0p5.flat.suite_a.modes.txt_opsd.tok_auroc}{0.6588}
\factdef{C4.audit_9b.by_eta.eta0p5.flat.suite_a.n_unique_diagrams}{12}
\factdef{C4.audit_9b.by_eta.eta0p5.flat.suite_a.pointing.attn_all8_control_img2.area_enrichment}{1.595}
\factdef{C4.audit_9b.by_eta.eta0p5.flat.suite_a.pointing.attn_all8_control_img2.patch_auroc}{0.6363}
\factdef{C4.audit_9b.by_eta.eta0p5.flat.suite_a.pointing.attn_all8_control_img2.top10_hit}{0.3167}
\factdef{C4.audit_9b.by_eta.eta0p5.flat.suite_a.pointing.attn_all8_control_img2.top5_hit}{0.3000}
\factdef{C4.audit_9b.by_eta.eta0p5.flat.suite_a.pointing.attn_all8_defect_img2.area_enrichment}{3.702}
\factdef{C4.audit_9b.by_eta.eta0p5.flat.suite_a.pointing.attn_all8_defect_img2.patch_auroc}{0.7418}
\factdef{C4.audit_9b.by_eta.eta0p5.flat.suite_a.pointing.attn_all8_defect_img2.top10_hit}{0.6000}
\factdef{C4.audit_9b.by_eta.eta0p5.flat.suite_a.pointing.attn_all8_defect_img2.top5_hit}{0.6000}
\factdef{C4.audit_9b.by_eta.eta0p5.flat.suite_a.pointing.attn_all8_topk_neg_img2.area_enrichment}{1.768}
\factdef{C4.audit_9b.by_eta.eta0p5.flat.suite_a.pointing.attn_all8_topk_neg_img2.patch_auroc}{0.6627}
\factdef{C4.audit_9b.by_eta.eta0p5.flat.suite_a.pointing.attn_all8_topk_neg_img2.top10_hit}{0.3167}
\factdef{C4.audit_9b.by_eta.eta0p5.flat.suite_a.pointing.attn_all8_topk_neg_img2.top5_hit}{0.3000}
\factdef{C4.audit_9b.by_eta.eta0p5.flat.suite_a.pointing.attn_img2_share_mean}{0.3412}
\factdef{C4.audit_9b.by_eta.eta0p5.flat.suite_a.pointing.attn_vs_grad_img2_cosine_mean}{0.4978}
\factdef{C4.audit_9b.by_eta.eta0p5.flat.suite_a.pointing.attn_vs_grad_img2_spearman_mean}{0.4980}
\factdef{C4.audit_9b.by_eta.eta0p5.flat.suite_a.pointing.element_specific_patch_auroc_mean}{0.8447}
\factdef{C4.audit_9b.by_eta.eta0p5.flat.suite_a.pointing.grad_control_img2.area_enrichment}{1.172}
\factdef{C4.audit_9b.by_eta.eta0p5.flat.suite_a.pointing.grad_control_img2.patch_auroc}{0.6127}
\factdef{C4.audit_9b.by_eta.eta0p5.flat.suite_a.pointing.grad_control_img2.top10_hit}{0.1333}
\factdef{C4.audit_9b.by_eta.eta0p5.flat.suite_a.pointing.grad_control_img2.top5_hit}{0.1333}
\factdef{C4.audit_9b.by_eta.eta0p5.flat.suite_a.pointing.grad_defect_img2.area_enrichment}{1.990}
\factdef{C4.audit_9b.by_eta.eta0p5.flat.suite_a.pointing.grad_defect_img2.patch_auroc}{0.7029}
\factdef{C4.audit_9b.by_eta.eta0p5.flat.suite_a.pointing.grad_defect_img2.top10_hit}{0.4833}
\factdef{C4.audit_9b.by_eta.eta0p5.flat.suite_a.pointing.grad_defect_img2.top5_hit}{0.5333}
\factdef{C4.audit_9b.by_eta.eta0p5.flat.suite_a.pointing.grad_img2_share_mean}{0.4080}
\factdef{C4.audit_9b.by_eta.eta0p5.flat.suite_b.copy_gap_clean}{0.1061}
\factdef{C4.audit_9b.by_eta.eta0p5.flat.suite_b.copy_gap_defect}{0.1879}
\factdef{C4.audit_9b.by_eta.eta0p5.flat.suite_b.modes.cm_contrast.el_ap}{0.2890}
\factdef{C4.audit_9b.by_eta.eta0p5.flat.suite_b.modes.cm_contrast.el_auroc}{0.5904}
\factdef{C4.audit_9b.by_eta.eta0p5.flat.suite_b.modes.cm_contrast.el_auroc_debiased}{0.5610}
\factdef{C4.audit_9b.by_eta.eta0p5.flat.suite_b.modes.cm_contrast.el_auroc_perm_null}{0.5294}
\factdef{C4.audit_9b.by_eta.eta0p5.flat.suite_b.modes.cm_contrast.mean_clean_raw}{-0.0382}
\factdef{C4.audit_9b.by_eta.eta0p5.flat.suite_b.modes.cm_contrast.mean_defect_raw}{-0.0629}
\factdef{C4.audit_9b.by_eta.eta0p5.flat.suite_b.modes.cm_contrast.neg_credit_hit_rate}{0.3410}
\factdef{C4.audit_9b.by_eta.eta0p5.flat.suite_b.modes.cm_contrast.r_syntax_false_pen}{0.0000}
\factdef{C4.audit_9b.by_eta.eta0p5.flat.suite_b.modes.cm_contrast.tok_ap}{0.2743}
\factdef{C4.audit_9b.by_eta.eta0p5.flat.suite_b.modes.cm_contrast.tok_auroc}{0.4943}
\factdef{C4.audit_9b.by_eta.eta0p5.flat.suite_b.modes.cm_contrast_dz.el_ap}{0.2899}
\factdef{C4.audit_9b.by_eta.eta0p5.flat.suite_b.modes.cm_contrast_dz.el_auroc}{0.5913}
\factdef{C4.audit_9b.by_eta.eta0p5.flat.suite_b.modes.cm_contrast_dz.el_auroc_debiased}{0.5620}
\factdef{C4.audit_9b.by_eta.eta0p5.flat.suite_b.modes.cm_contrast_dz.el_auroc_perm_null}{0.5293}
\factdef{C4.audit_9b.by_eta.eta0p5.flat.suite_b.modes.cm_contrast_dz.mean_clean_raw}{-0.0369}
\factdef{C4.audit_9b.by_eta.eta0p5.flat.suite_b.modes.cm_contrast_dz.mean_defect_raw}{-0.0615}
\factdef{C4.audit_9b.by_eta.eta0p5.flat.suite_b.modes.cm_contrast_dz.neg_credit_hit_rate}{0.3309}
\factdef{C4.audit_9b.by_eta.eta0p5.flat.suite_b.modes.cm_contrast_dz.r_syntax_false_pen}{0.0000}
\factdef{C4.audit_9b.by_eta.eta0p5.flat.suite_b.modes.cm_contrast_dz.tok_ap}{0.2730}
\factdef{C4.audit_9b.by_eta.eta0p5.flat.suite_b.modes.cm_contrast_dz.tok_auroc}{0.4911}
\factdef{C4.audit_9b.by_eta.eta0p5.flat.suite_b.modes.cm_dual.el_ap}{0.1818}
\factdef{C4.audit_9b.by_eta.eta0p5.flat.suite_b.modes.cm_dual.el_auroc}{0.3755}
\factdef{C4.audit_9b.by_eta.eta0p5.flat.suite_b.modes.cm_dual.el_auroc_debiased}{0.4194}
\factdef{C4.audit_9b.by_eta.eta0p5.flat.suite_b.modes.cm_dual.el_auroc_perm_null}{0.4561}
\factdef{C4.audit_9b.by_eta.eta0p5.flat.suite_b.modes.cm_dual.mean_clean_raw}{0.0837}
\factdef{C4.audit_9b.by_eta.eta0p5.flat.suite_b.modes.cm_dual.mean_defect_raw}{0.1573}
\factdef{C4.audit_9b.by_eta.eta0p5.flat.suite_b.modes.cm_dual.neg_credit_hit_rate}{0.6531}
\factdef{C4.audit_9b.by_eta.eta0p5.flat.suite_b.modes.cm_dual.r_syntax_false_pen}{0.0000}
\factdef{C4.audit_9b.by_eta.eta0p5.flat.suite_b.modes.cm_dual.tok_ap}{0.2653}
\factdef{C4.audit_9b.by_eta.eta0p5.flat.suite_b.modes.cm_dual.tok_auroc}{0.4861}
\factdef{C4.audit_9b.by_eta.eta0p5.flat.suite_b.modes.cm_ref.el_ap}{0.2539}
\factdef{C4.audit_9b.by_eta.eta0p5.flat.suite_b.modes.cm_ref.el_auroc}{0.5557}
\factdef{C4.audit_9b.by_eta.eta0p5.flat.suite_b.modes.cm_ref.el_auroc_debiased}{0.5436}
\factdef{C4.audit_9b.by_eta.eta0p5.flat.suite_b.modes.cm_ref.el_auroc_perm_null}{0.5121}
\factdef{C4.audit_9b.by_eta.eta0p5.flat.suite_b.modes.cm_ref.mean_clean_raw}{-0.0223}
\factdef{C4.audit_9b.by_eta.eta0p5.flat.suite_b.modes.cm_ref.mean_defect_raw}{-0.0305}
\factdef{C4.audit_9b.by_eta.eta0p5.flat.suite_b.modes.cm_ref.neg_credit_hit_rate}{0.3332}
\factdef{C4.audit_9b.by_eta.eta0p5.flat.suite_b.modes.cm_ref.r_syntax_false_pen}{0.0000}
\factdef{C4.audit_9b.by_eta.eta0p5.flat.suite_b.modes.cm_ref.tok_ap}{0.2692}
\factdef{C4.audit_9b.by_eta.eta0p5.flat.suite_b.modes.cm_ref.tok_auroc}{0.4914}
\factdef{C4.audit_9b.by_eta.eta0p5.flat.suite_b.modes.txt_opsd.el_ap}{0.2304}
\factdef{C4.audit_9b.by_eta.eta0p5.flat.suite_b.modes.txt_opsd.el_auroc}{0.5131}
\factdef{C4.audit_9b.by_eta.eta0p5.flat.suite_b.modes.txt_opsd.el_auroc_debiased}{0.4989}
\factdef{C4.audit_9b.by_eta.eta0p5.flat.suite_b.modes.txt_opsd.el_auroc_perm_null}{0.5142}
\factdef{C4.audit_9b.by_eta.eta0p5.flat.suite_b.modes.txt_opsd.mean_clean_raw}{-0.0211}
\factdef{C4.audit_9b.by_eta.eta0p5.flat.suite_b.modes.txt_opsd.mean_defect_raw}{-0.0192}
\factdef{C4.audit_9b.by_eta.eta0p5.flat.suite_b.modes.txt_opsd.neg_credit_hit_rate}{0.3038}
\factdef{C4.audit_9b.by_eta.eta0p5.flat.suite_b.modes.txt_opsd.r_syntax_false_pen}{0.0000}
\factdef{C4.audit_9b.by_eta.eta0p5.flat.suite_b.modes.txt_opsd.tok_ap}{0.2553}
\factdef{C4.audit_9b.by_eta.eta0p5.flat.suite_b.modes.txt_opsd.tok_auroc}{0.4673}
\factdef{C4.audit_9b.by_eta.eta0p5.flat.suite_b.n_unique_diagrams}{25}
\factdef{C4.audit_9b.by_eta.eta0p5.flat.suite_b.pointing.attn_all8_control_img2.area_enrichment}{0.753}
\factdef{C4.audit_9b.by_eta.eta0p5.flat.suite_b.pointing.attn_all8_control_img2.patch_auroc}{0.4911}
\factdef{C4.audit_9b.by_eta.eta0p5.flat.suite_b.pointing.attn_all8_control_img2.top10_hit}{0.1500}
\factdef{C4.audit_9b.by_eta.eta0p5.flat.suite_b.pointing.attn_all8_control_img2.top5_hit}{0.1333}
\factdef{C4.audit_9b.by_eta.eta0p5.flat.suite_b.pointing.attn_all8_defect_img2.area_enrichment}{1.641}
\factdef{C4.audit_9b.by_eta.eta0p5.flat.suite_b.pointing.attn_all8_defect_img2.patch_auroc}{0.6479}
\factdef{C4.audit_9b.by_eta.eta0p5.flat.suite_b.pointing.attn_all8_defect_img2.top10_hit}{0.5167}
\factdef{C4.audit_9b.by_eta.eta0p5.flat.suite_b.pointing.attn_all8_defect_img2.top5_hit}{0.5333}
\factdef{C4.audit_9b.by_eta.eta0p5.flat.suite_b.pointing.attn_all8_topk_neg_img2.area_enrichment}{1.593}
\factdef{C4.audit_9b.by_eta.eta0p5.flat.suite_b.pointing.attn_all8_topk_neg_img2.patch_auroc}{0.6963}
\factdef{C4.audit_9b.by_eta.eta0p5.flat.suite_b.pointing.attn_all8_topk_neg_img2.top10_hit}{0.3833}
\factdef{C4.audit_9b.by_eta.eta0p5.flat.suite_b.pointing.attn_all8_topk_neg_img2.top5_hit}{0.3333}
\factdef{C4.audit_9b.by_eta.eta0p5.flat.suite_b.pointing.attn_img2_share_mean}{0.3636}
\factdef{C4.audit_9b.by_eta.eta0p5.flat.suite_b.pointing.attn_vs_grad_img2_cosine_mean}{0.4214}
\factdef{C4.audit_9b.by_eta.eta0p5.flat.suite_b.pointing.attn_vs_grad_img2_spearman_mean}{0.4521}
\factdef{C4.audit_9b.by_eta.eta0p5.flat.suite_b.pointing.element_specific_patch_auroc_mean}{0.6863}
\factdef{C4.audit_9b.by_eta.eta0p5.flat.suite_b.pointing.grad_control_img2.area_enrichment}{0.842}
\factdef{C4.audit_9b.by_eta.eta0p5.flat.suite_b.pointing.grad_control_img2.patch_auroc}{0.4860}
\factdef{C4.audit_9b.by_eta.eta0p5.flat.suite_b.pointing.grad_control_img2.top10_hit}{0.1167}
\factdef{C4.audit_9b.by_eta.eta0p5.flat.suite_b.pointing.grad_control_img2.top5_hit}{0.1000}
\factdef{C4.audit_9b.by_eta.eta0p5.flat.suite_b.pointing.grad_defect_img2.area_enrichment}{1.173}
\factdef{C4.audit_9b.by_eta.eta0p5.flat.suite_b.pointing.grad_defect_img2.patch_auroc}{0.5617}
\factdef{C4.audit_9b.by_eta.eta0p5.flat.suite_b.pointing.grad_defect_img2.top10_hit}{0.2667}
\factdef{C4.audit_9b.by_eta.eta0p5.flat.suite_b.pointing.grad_defect_img2.top5_hit}{0.3333}
\factdef{C4.audit_9b.by_eta.eta0p5.flat.suite_b.pointing.grad_img2_share_mean}{0.4301}
\factdef{C4.audit_9b.by_eta.eta0p5.flat.vis_mass_all8}{0.1056}
\factdef{C4.audit_9b.by_eta.eta1p0.ct.lp_diff_nats}{0.2315}
\factdef{C4.audit_9b.by_eta.eta1p0.ct.suite_a.copy_gap_clean}{0.0020}
\factdef{C4.audit_9b.by_eta.eta1p0.ct.suite_a.copy_gap_defect}{0.2116}
\factdef{C4.audit_9b.by_eta.eta1p0.ct.suite_a.modes.cm_contrast.el_ap}{0.5859}
\factdef{C4.audit_9b.by_eta.eta1p0.ct.suite_a.modes.cm_contrast.el_auroc}{0.8742}
\factdef{C4.audit_9b.by_eta.eta1p0.ct.suite_a.modes.cm_contrast.el_auroc_debiased}{0.7171}
\factdef{C4.audit_9b.by_eta.eta1p0.ct.suite_a.modes.cm_contrast.el_auroc_perm_null}{0.6571}
\factdef{C4.audit_9b.by_eta.eta1p0.ct.suite_a.modes.cm_contrast.mean_clean_raw}{0.1446}
\factdef{C4.audit_9b.by_eta.eta1p0.ct.suite_a.modes.cm_contrast.mean_defect_raw}{-0.4009}
\factdef{C4.audit_9b.by_eta.eta1p0.ct.suite_a.modes.cm_contrast.neg_credit_hit_rate}{0.7544}
\factdef{C4.audit_9b.by_eta.eta1p0.ct.suite_a.modes.cm_contrast.r_syntax_false_pen}{0.1681}
\factdef{C4.audit_9b.by_eta.eta1p0.ct.suite_a.modes.cm_contrast.tok_ap}{0.0813}
\factdef{C4.audit_9b.by_eta.eta1p0.ct.suite_a.modes.cm_contrast.tok_auroc}{0.6636}
\factdef{C4.audit_9b.by_eta.eta1p0.ct.suite_a.modes.cm_contrast_dz.el_ap}{0.5880}
\factdef{C4.audit_9b.by_eta.eta1p0.ct.suite_a.modes.cm_contrast_dz.el_auroc}{0.8749}
\factdef{C4.audit_9b.by_eta.eta1p0.ct.suite_a.modes.cm_contrast_dz.el_auroc_debiased}{0.7168}
\factdef{C4.audit_9b.by_eta.eta1p0.ct.suite_a.modes.cm_contrast_dz.el_auroc_perm_null}{0.6581}
\factdef{C4.audit_9b.by_eta.eta1p0.ct.suite_a.modes.cm_contrast_dz.mean_clean_raw}{0.1461}
\factdef{C4.audit_9b.by_eta.eta1p0.ct.suite_a.modes.cm_contrast_dz.mean_defect_raw}{-0.3988}
\factdef{C4.audit_9b.by_eta.eta1p0.ct.suite_a.modes.cm_contrast_dz.neg_credit_hit_rate}{0.7456}
\factdef{C4.audit_9b.by_eta.eta1p0.ct.suite_a.modes.cm_contrast_dz.r_syntax_false_pen}{0.1681}
\factdef{C4.audit_9b.by_eta.eta1p0.ct.suite_a.modes.cm_contrast_dz.tok_ap}{0.0819}
\factdef{C4.audit_9b.by_eta.eta1p0.ct.suite_a.modes.cm_contrast_dz.tok_auroc}{0.6574}
\factdef{C4.audit_9b.by_eta.eta1p0.ct.suite_a.modes.cm_dual.el_ap}{0.4423}
\factdef{C4.audit_9b.by_eta.eta1p0.ct.suite_a.modes.cm_dual.el_auroc}{0.7399}
\factdef{C4.audit_9b.by_eta.eta1p0.ct.suite_a.modes.cm_dual.el_auroc_debiased}{0.5714}
\factdef{C4.audit_9b.by_eta.eta1p0.ct.suite_a.modes.cm_dual.el_auroc_perm_null}{0.6685}
\factdef{C4.audit_9b.by_eta.eta1p0.ct.suite_a.modes.cm_dual.mean_clean_raw}{0.1578}
\factdef{C4.audit_9b.by_eta.eta1p0.ct.suite_a.modes.cm_dual.mean_defect_raw}{-0.1680}
\factdef{C4.audit_9b.by_eta.eta1p0.ct.suite_a.modes.cm_dual.neg_credit_hit_rate}{0.6316}
\factdef{C4.audit_9b.by_eta.eta1p0.ct.suite_a.modes.cm_dual.r_syntax_false_pen}{0.1883}
\factdef{C4.audit_9b.by_eta.eta1p0.ct.suite_a.modes.cm_dual.tok_ap}{0.0477}
\factdef{C4.audit_9b.by_eta.eta1p0.ct.suite_a.modes.cm_dual.tok_auroc}{0.5611}
\factdef{C4.audit_9b.by_eta.eta1p0.ct.suite_a.modes.cm_ref.el_ap}{0.5896}
\factdef{C4.audit_9b.by_eta.eta1p0.ct.suite_a.modes.cm_ref.el_auroc}{0.8777}
\factdef{C4.audit_9b.by_eta.eta1p0.ct.suite_a.modes.cm_ref.el_auroc_debiased}{0.7125}
\factdef{C4.audit_9b.by_eta.eta1p0.ct.suite_a.modes.cm_ref.el_auroc_perm_null}{0.6652}
\factdef{C4.audit_9b.by_eta.eta1p0.ct.suite_a.modes.cm_ref.mean_clean_raw}{0.1559}
\factdef{C4.audit_9b.by_eta.eta1p0.ct.suite_a.modes.cm_ref.mean_defect_raw}{-0.3796}
\factdef{C4.audit_9b.by_eta.eta1p0.ct.suite_a.modes.cm_ref.neg_credit_hit_rate}{0.7018}
\factdef{C4.audit_9b.by_eta.eta1p0.ct.suite_a.modes.cm_ref.r_syntax_false_pen}{0.1687}
\factdef{C4.audit_9b.by_eta.eta1p0.ct.suite_a.modes.cm_ref.tok_ap}{0.0848}
\factdef{C4.audit_9b.by_eta.eta1p0.ct.suite_a.modes.cm_ref.tok_auroc}{0.6299}
\factdef{C4.audit_9b.by_eta.eta1p0.ct.suite_a.modes.txt_opsd.el_ap}{0.9064}
\factdef{C4.audit_9b.by_eta.eta1p0.ct.suite_a.modes.txt_opsd.el_auroc}{0.9862}
\factdef{C4.audit_9b.by_eta.eta1p0.ct.suite_a.modes.txt_opsd.el_auroc_debiased}{0.8853}
\factdef{C4.audit_9b.by_eta.eta1p0.ct.suite_a.modes.txt_opsd.el_auroc_perm_null}{0.6009}
\factdef{C4.audit_9b.by_eta.eta1p0.ct.suite_a.modes.txt_opsd.mean_clean_raw}{0.6624}
\factdef{C4.audit_9b.by_eta.eta1p0.ct.suite_a.modes.txt_opsd.mean_defect_raw}{-0.9404}
\factdef{C4.audit_9b.by_eta.eta1p0.ct.suite_a.modes.txt_opsd.neg_credit_hit_rate}{0.8684}
\factdef{C4.audit_9b.by_eta.eta1p0.ct.suite_a.modes.txt_opsd.r_syntax_false_pen}{0.1520}
\factdef{C4.audit_9b.by_eta.eta1p0.ct.suite_a.modes.txt_opsd.tok_ap}{0.3237}
\factdef{C4.audit_9b.by_eta.eta1p0.ct.suite_a.modes.txt_opsd.tok_auroc}{0.7483}
\factdef{C4.audit_9b.by_eta.eta1p0.ct.suite_a.n_unique_diagrams}{11}
\factdef{C4.audit_9b.by_eta.eta1p0.ct.suite_a.pointing.attn_all8_control_img2.area_enrichment}{1.790}
\factdef{C4.audit_9b.by_eta.eta1p0.ct.suite_a.pointing.attn_all8_control_img2.patch_auroc}{0.7006}
\factdef{C4.audit_9b.by_eta.eta1p0.ct.suite_a.pointing.attn_all8_control_img2.top10_hit}{0.0500}
\factdef{C4.audit_9b.by_eta.eta1p0.ct.suite_a.pointing.attn_all8_control_img2.top5_hit}{0.0667}
\factdef{C4.audit_9b.by_eta.eta1p0.ct.suite_a.pointing.attn_all8_defect_img2.area_enrichment}{6.296}
\factdef{C4.audit_9b.by_eta.eta1p0.ct.suite_a.pointing.attn_all8_defect_img2.patch_auroc}{0.7986}
\factdef{C4.audit_9b.by_eta.eta1p0.ct.suite_a.pointing.attn_all8_defect_img2.top10_hit}{0.3167}
\factdef{C4.audit_9b.by_eta.eta1p0.ct.suite_a.pointing.attn_all8_defect_img2.top5_hit}{0.3333}
\factdef{C4.audit_9b.by_eta.eta1p0.ct.suite_a.pointing.attn_all8_topk_neg_img2.area_enrichment}{2.502}
\factdef{C4.audit_9b.by_eta.eta1p0.ct.suite_a.pointing.attn_all8_topk_neg_img2.patch_auroc}{0.6479}
\factdef{C4.audit_9b.by_eta.eta1p0.ct.suite_a.pointing.attn_all8_topk_neg_img2.top10_hit}{0.2000}
\factdef{C4.audit_9b.by_eta.eta1p0.ct.suite_a.pointing.attn_all8_topk_neg_img2.top5_hit}{0.3333}
\factdef{C4.audit_9b.by_eta.eta1p0.ct.suite_a.pointing.attn_img2_share_mean}{0.3572}
\factdef{C4.audit_9b.by_eta.eta1p0.ct.suite_a.pointing.attn_vs_grad_img2_cosine_mean}{0.3375}
\factdef{C4.audit_9b.by_eta.eta1p0.ct.suite_a.pointing.attn_vs_grad_img2_spearman_mean}{0.4316}
\factdef{C4.audit_9b.by_eta.eta1p0.ct.suite_a.pointing.grad_control_img2.area_enrichment}{1.214}
\factdef{C4.audit_9b.by_eta.eta1p0.ct.suite_a.pointing.grad_control_img2.patch_auroc}{0.6882}
\factdef{C4.audit_9b.by_eta.eta1p0.ct.suite_a.pointing.grad_control_img2.top10_hit}{0.0500}
\factdef{C4.audit_9b.by_eta.eta1p0.ct.suite_a.pointing.grad_control_img2.top5_hit}{0.0333}
\factdef{C4.audit_9b.by_eta.eta1p0.ct.suite_a.pointing.grad_defect_img2.area_enrichment}{1.877}
\factdef{C4.audit_9b.by_eta.eta1p0.ct.suite_a.pointing.grad_defect_img2.patch_auroc}{0.7650}
\factdef{C4.audit_9b.by_eta.eta1p0.ct.suite_a.pointing.grad_defect_img2.top10_hit}{0.2167}
\factdef{C4.audit_9b.by_eta.eta1p0.ct.suite_a.pointing.grad_defect_img2.top5_hit}{0.1667}
\factdef{C4.audit_9b.by_eta.eta1p0.ct.suite_a.pointing.grad_img2_share_mean}{0.4554}
\factdef{C4.audit_9b.by_eta.eta1p0.ct.suite_b.copy_gap_clean}{0.1320}
\factdef{C4.audit_9b.by_eta.eta1p0.ct.suite_b.copy_gap_defect}{0.1820}
\factdef{C4.audit_9b.by_eta.eta1p0.ct.suite_b.modes.cm_contrast.el_ap}{0.5266}
\factdef{C4.audit_9b.by_eta.eta1p0.ct.suite_b.modes.cm_contrast.el_auroc}{0.5205}
\factdef{C4.audit_9b.by_eta.eta1p0.ct.suite_b.modes.cm_contrast.el_auroc_debiased}{0.5052}
\factdef{C4.audit_9b.by_eta.eta1p0.ct.suite_b.modes.cm_contrast.el_auroc_perm_null}{0.5153}
\factdef{C4.audit_9b.by_eta.eta1p0.ct.suite_b.modes.cm_contrast.mean_clean_raw}{-0.0598}
\factdef{C4.audit_9b.by_eta.eta1p0.ct.suite_b.modes.cm_contrast.mean_defect_raw}{-0.0654}
\factdef{C4.audit_9b.by_eta.eta1p0.ct.suite_b.modes.cm_contrast.neg_credit_hit_rate}{0.3092}
\factdef{C4.audit_9b.by_eta.eta1p0.ct.suite_b.modes.cm_contrast.r_syntax_false_pen}{0.0000}
\factdef{C4.audit_9b.by_eta.eta1p0.ct.suite_b.modes.cm_contrast.tok_ap}{0.4174}
\factdef{C4.audit_9b.by_eta.eta1p0.ct.suite_b.modes.cm_contrast.tok_auroc}{0.4958}
\factdef{C4.audit_9b.by_eta.eta1p0.ct.suite_b.modes.cm_contrast_dz.el_ap}{0.5266}
\factdef{C4.audit_9b.by_eta.eta1p0.ct.suite_b.modes.cm_contrast_dz.el_auroc}{0.5208}
\factdef{C4.audit_9b.by_eta.eta1p0.ct.suite_b.modes.cm_contrast_dz.el_auroc_debiased}{0.5055}
\factdef{C4.audit_9b.by_eta.eta1p0.ct.suite_b.modes.cm_contrast_dz.el_auroc_perm_null}{0.5153}
\factdef{C4.audit_9b.by_eta.eta1p0.ct.suite_b.modes.cm_contrast_dz.mean_clean_raw}{-0.0583}
\factdef{C4.audit_9b.by_eta.eta1p0.ct.suite_b.modes.cm_contrast_dz.mean_defect_raw}{-0.0638}
\factdef{C4.audit_9b.by_eta.eta1p0.ct.suite_b.modes.cm_contrast_dz.neg_credit_hit_rate}{0.2951}
\factdef{C4.audit_9b.by_eta.eta1p0.ct.suite_b.modes.cm_contrast_dz.r_syntax_false_pen}{0.0000}
\factdef{C4.audit_9b.by_eta.eta1p0.ct.suite_b.modes.cm_contrast_dz.tok_ap}{0.4172}
\factdef{C4.audit_9b.by_eta.eta1p0.ct.suite_b.modes.cm_contrast_dz.tok_auroc}{0.4959}
\factdef{C4.audit_9b.by_eta.eta1p0.ct.suite_b.modes.cm_dual.el_ap}{0.4437}
\factdef{C4.audit_9b.by_eta.eta1p0.ct.suite_b.modes.cm_dual.el_auroc}{0.4086}
\factdef{C4.audit_9b.by_eta.eta1p0.ct.suite_b.modes.cm_dual.el_auroc_debiased}{0.3755}
\factdef{C4.audit_9b.by_eta.eta1p0.ct.suite_b.modes.cm_dual.el_auroc_perm_null}{0.5331}
\factdef{C4.audit_9b.by_eta.eta1p0.ct.suite_b.modes.cm_dual.mean_clean_raw}{0.0980}
\factdef{C4.audit_9b.by_eta.eta1p0.ct.suite_b.modes.cm_dual.mean_defect_raw}{0.1446}
\factdef{C4.audit_9b.by_eta.eta1p0.ct.suite_b.modes.cm_dual.neg_credit_hit_rate}{0.7062}
\factdef{C4.audit_9b.by_eta.eta1p0.ct.suite_b.modes.cm_dual.r_syntax_false_pen}{0.0000}
\factdef{C4.audit_9b.by_eta.eta1p0.ct.suite_b.modes.cm_dual.tok_ap}{0.3978}
\factdef{C4.audit_9b.by_eta.eta1p0.ct.suite_b.modes.cm_dual.tok_auroc}{0.4720}
\factdef{C4.audit_9b.by_eta.eta1p0.ct.suite_b.modes.cm_ref.el_ap}{0.5309}
\factdef{C4.audit_9b.by_eta.eta1p0.ct.suite_b.modes.cm_ref.el_auroc}{0.5288}
\factdef{C4.audit_9b.by_eta.eta1p0.ct.suite_b.modes.cm_ref.el_auroc_debiased}{0.5126}
\factdef{C4.audit_9b.by_eta.eta1p0.ct.suite_b.modes.cm_ref.el_auroc_perm_null}{0.5162}
\factdef{C4.audit_9b.by_eta.eta1p0.ct.suite_b.modes.cm_ref.mean_clean_raw}{-0.0340}
\factdef{C4.audit_9b.by_eta.eta1p0.ct.suite_b.modes.cm_ref.mean_defect_raw}{-0.0375}
\factdef{C4.audit_9b.by_eta.eta1p0.ct.suite_b.modes.cm_ref.neg_credit_hit_rate}{0.2995}
\factdef{C4.audit_9b.by_eta.eta1p0.ct.suite_b.modes.cm_ref.r_syntax_false_pen}{0.0000}
\factdef{C4.audit_9b.by_eta.eta1p0.ct.suite_b.modes.cm_ref.tok_ap}{0.4113}
\factdef{C4.audit_9b.by_eta.eta1p0.ct.suite_b.modes.cm_ref.tok_auroc}{0.4892}
\factdef{C4.audit_9b.by_eta.eta1p0.ct.suite_b.modes.txt_opsd.el_ap}{0.5105}
\factdef{C4.audit_9b.by_eta.eta1p0.ct.suite_b.modes.txt_opsd.el_auroc}{0.5108}
\factdef{C4.audit_9b.by_eta.eta1p0.ct.suite_b.modes.txt_opsd.el_auroc_debiased}{0.5045}
\factdef{C4.audit_9b.by_eta.eta1p0.ct.suite_b.modes.txt_opsd.el_auroc_perm_null}{0.5063}
\factdef{C4.audit_9b.by_eta.eta1p0.ct.suite_b.modes.txt_opsd.mean_clean_raw}{-0.0298}
\factdef{C4.audit_9b.by_eta.eta1p0.ct.suite_b.modes.txt_opsd.mean_defect_raw}{-0.0308}
\factdef{C4.audit_9b.by_eta.eta1p0.ct.suite_b.modes.txt_opsd.neg_credit_hit_rate}{0.2972}
\factdef{C4.audit_9b.by_eta.eta1p0.ct.suite_b.modes.txt_opsd.r_syntax_false_pen}{0.0000}
\factdef{C4.audit_9b.by_eta.eta1p0.ct.suite_b.modes.txt_opsd.tok_ap}{0.4136}
\factdef{C4.audit_9b.by_eta.eta1p0.ct.suite_b.modes.txt_opsd.tok_auroc}{0.4956}
\factdef{C4.audit_9b.by_eta.eta1p0.ct.suite_b.n_unique_diagrams}{25}
\factdef{C4.audit_9b.by_eta.eta1p0.ct.suite_b.pointing.attn_all8_control_img2.area_enrichment}{1.048}
\factdef{C4.audit_9b.by_eta.eta1p0.ct.suite_b.pointing.attn_all8_control_img2.patch_auroc}{0.6122}
\factdef{C4.audit_9b.by_eta.eta1p0.ct.suite_b.pointing.attn_all8_control_img2.top10_hit}{0.1833}
\factdef{C4.audit_9b.by_eta.eta1p0.ct.suite_b.pointing.attn_all8_control_img2.top5_hit}{0.2333}
\factdef{C4.audit_9b.by_eta.eta1p0.ct.suite_b.pointing.attn_all8_defect_img2.area_enrichment}{2.206}
\factdef{C4.audit_9b.by_eta.eta1p0.ct.suite_b.pointing.attn_all8_defect_img2.patch_auroc}{0.7859}
\factdef{C4.audit_9b.by_eta.eta1p0.ct.suite_b.pointing.attn_all8_defect_img2.top10_hit}{0.8000}
\factdef{C4.audit_9b.by_eta.eta1p0.ct.suite_b.pointing.attn_all8_defect_img2.top5_hit}{0.7667}
\factdef{C4.audit_9b.by_eta.eta1p0.ct.suite_b.pointing.attn_all8_topk_neg_img2.area_enrichment}{1.597}
\factdef{C4.audit_9b.by_eta.eta1p0.ct.suite_b.pointing.attn_all8_topk_neg_img2.patch_auroc}{0.6753}
\factdef{C4.audit_9b.by_eta.eta1p0.ct.suite_b.pointing.attn_all8_topk_neg_img2.top10_hit}{0.5000}
\factdef{C4.audit_9b.by_eta.eta1p0.ct.suite_b.pointing.attn_all8_topk_neg_img2.top5_hit}{0.3667}
\factdef{C4.audit_9b.by_eta.eta1p0.ct.suite_b.pointing.attn_img2_share_mean}{0.6639}
\factdef{C4.audit_9b.by_eta.eta1p0.ct.suite_b.pointing.attn_vs_grad_img2_cosine_mean}{0.3357}
\factdef{C4.audit_9b.by_eta.eta1p0.ct.suite_b.pointing.attn_vs_grad_img2_spearman_mean}{0.2089}
\factdef{C4.audit_9b.by_eta.eta1p0.ct.suite_b.pointing.element_specific_patch_auroc_mean}{0.8364}
\factdef{C4.audit_9b.by_eta.eta1p0.ct.suite_b.pointing.grad_control_img2.area_enrichment}{0.823}
\factdef{C4.audit_9b.by_eta.eta1p0.ct.suite_b.pointing.grad_control_img2.patch_auroc}{0.4388}
\factdef{C4.audit_9b.by_eta.eta1p0.ct.suite_b.pointing.grad_control_img2.top10_hit}{0.1500}
\factdef{C4.audit_9b.by_eta.eta1p0.ct.suite_b.pointing.grad_control_img2.top5_hit}{0.1333}
\factdef{C4.audit_9b.by_eta.eta1p0.ct.suite_b.pointing.grad_defect_img2.area_enrichment}{1.044}
\factdef{C4.audit_9b.by_eta.eta1p0.ct.suite_b.pointing.grad_defect_img2.patch_auroc}{0.5818}
\factdef{C4.audit_9b.by_eta.eta1p0.ct.suite_b.pointing.grad_defect_img2.top10_hit}{0.2167}
\factdef{C4.audit_9b.by_eta.eta1p0.ct.suite_b.pointing.grad_defect_img2.top5_hit}{0.1667}
\factdef{C4.audit_9b.by_eta.eta1p0.ct.suite_b.pointing.grad_img2_share_mean}{0.5428}
\factdef{C4.audit_9b.by_eta.eta1p0.ct.vis_mass_all8}{0.1147}
\factdef{C4.audit_9b.by_eta.eta1p0.flat.lp_diff_nats}{0.1837}
\factdef{C4.audit_9b.by_eta.eta1p0.flat.suite_a.copy_gap_clean}{0.0048}
\factdef{C4.audit_9b.by_eta.eta1p0.flat.suite_a.copy_gap_defect}{0.0541}
\factdef{C4.audit_9b.by_eta.eta1p0.flat.suite_a.modes.cm_contrast.el_ap}{0.4326}
\factdef{C4.audit_9b.by_eta.eta1p0.flat.suite_a.modes.cm_contrast.el_auroc}{0.6871}
\factdef{C4.audit_9b.by_eta.eta1p0.flat.suite_a.modes.cm_contrast.el_auroc_debiased}{0.6050}
\factdef{C4.audit_9b.by_eta.eta1p0.flat.suite_a.modes.cm_contrast.el_auroc_perm_null}{0.5821}
\factdef{C4.audit_9b.by_eta.eta1p0.flat.suite_a.modes.cm_contrast.mean_clean_raw}{0.1134}
\factdef{C4.audit_9b.by_eta.eta1p0.flat.suite_a.modes.cm_contrast.mean_defect_raw}{0.0173}
\factdef{C4.audit_9b.by_eta.eta1p0.flat.suite_a.modes.cm_contrast.neg_credit_hit_rate}{0.6230}
\factdef{C4.audit_9b.by_eta.eta1p0.flat.suite_a.modes.cm_contrast.r_syntax_false_pen}{0.4410}
\factdef{C4.audit_9b.by_eta.eta1p0.flat.suite_a.modes.cm_contrast.tok_ap}{0.0647}
\factdef{C4.audit_9b.by_eta.eta1p0.flat.suite_a.modes.cm_contrast.tok_auroc}{0.6097}
\factdef{C4.audit_9b.by_eta.eta1p0.flat.suite_a.modes.cm_contrast_dz.el_ap}{0.4309}
\factdef{C4.audit_9b.by_eta.eta1p0.flat.suite_a.modes.cm_contrast_dz.el_auroc}{0.6826}
\factdef{C4.audit_9b.by_eta.eta1p0.flat.suite_a.modes.cm_contrast_dz.el_auroc_debiased}{0.5995}
\factdef{C4.audit_9b.by_eta.eta1p0.flat.suite_a.modes.cm_contrast_dz.el_auroc_perm_null}{0.5831}
\factdef{C4.audit_9b.by_eta.eta1p0.flat.suite_a.modes.cm_contrast_dz.mean_clean_raw}{0.1146}
\factdef{C4.audit_9b.by_eta.eta1p0.flat.suite_a.modes.cm_contrast_dz.mean_defect_raw}{0.0204}
\factdef{C4.audit_9b.by_eta.eta1p0.flat.suite_a.modes.cm_contrast_dz.neg_credit_hit_rate}{0.6164}
\factdef{C4.audit_9b.by_eta.eta1p0.flat.suite_a.modes.cm_contrast_dz.r_syntax_false_pen}{0.4404}
\factdef{C4.audit_9b.by_eta.eta1p0.flat.suite_a.modes.cm_contrast_dz.tok_ap}{0.0647}
\factdef{C4.audit_9b.by_eta.eta1p0.flat.suite_a.modes.cm_contrast_dz.tok_auroc}{0.6045}
\factdef{C4.audit_9b.by_eta.eta1p0.flat.suite_a.modes.cm_dual.el_ap}{0.2849}
\factdef{C4.audit_9b.by_eta.eta1p0.flat.suite_a.modes.cm_dual.el_auroc}{0.5768}
\factdef{C4.audit_9b.by_eta.eta1p0.flat.suite_a.modes.cm_dual.el_auroc_debiased}{0.4856}
\factdef{C4.audit_9b.by_eta.eta1p0.flat.suite_a.modes.cm_dual.el_auroc_perm_null}{0.5912}
\factdef{C4.audit_9b.by_eta.eta1p0.flat.suite_a.modes.cm_dual.mean_clean_raw}{0.1276}
\factdef{C4.audit_9b.by_eta.eta1p0.flat.suite_a.modes.cm_dual.mean_defect_raw}{0.1122}
\factdef{C4.audit_9b.by_eta.eta1p0.flat.suite_a.modes.cm_dual.neg_credit_hit_rate}{0.5705}
\factdef{C4.audit_9b.by_eta.eta1p0.flat.suite_a.modes.cm_dual.r_syntax_false_pen}{0.5068}
\factdef{C4.audit_9b.by_eta.eta1p0.flat.suite_a.modes.cm_dual.tok_ap}{0.0582}
\factdef{C4.audit_9b.by_eta.eta1p0.flat.suite_a.modes.cm_dual.tok_auroc}{0.5674}
\factdef{C4.audit_9b.by_eta.eta1p0.flat.suite_a.modes.cm_ref.el_ap}{0.3737}
\factdef{C4.audit_9b.by_eta.eta1p0.flat.suite_a.modes.cm_ref.el_auroc}{0.6392}
\factdef{C4.audit_9b.by_eta.eta1p0.flat.suite_a.modes.cm_ref.el_auroc_debiased}{0.5502}
\factdef{C4.audit_9b.by_eta.eta1p0.flat.suite_a.modes.cm_ref.el_auroc_perm_null}{0.5890}
\factdef{C4.audit_9b.by_eta.eta1p0.flat.suite_a.modes.cm_ref.mean_clean_raw}{0.1228}
\factdef{C4.audit_9b.by_eta.eta1p0.flat.suite_a.modes.cm_ref.mean_defect_raw}{0.0581}
\factdef{C4.audit_9b.by_eta.eta1p0.flat.suite_a.modes.cm_ref.neg_credit_hit_rate}{0.5836}
\factdef{C4.audit_9b.by_eta.eta1p0.flat.suite_a.modes.cm_ref.r_syntax_false_pen}{0.4294}
\factdef{C4.audit_9b.by_eta.eta1p0.flat.suite_a.modes.cm_ref.tok_ap}{0.0664}
\factdef{C4.audit_9b.by_eta.eta1p0.flat.suite_a.modes.cm_ref.tok_auroc}{0.5792}
\factdef{C4.audit_9b.by_eta.eta1p0.flat.suite_a.modes.txt_opsd.el_ap}{0.6979}
\factdef{C4.audit_9b.by_eta.eta1p0.flat.suite_a.modes.txt_opsd.el_auroc}{0.8836}
\factdef{C4.audit_9b.by_eta.eta1p0.flat.suite_a.modes.txt_opsd.el_auroc_debiased}{0.8199}
\factdef{C4.audit_9b.by_eta.eta1p0.flat.suite_a.modes.txt_opsd.el_auroc_perm_null}{0.5637}
\factdef{C4.audit_9b.by_eta.eta1p0.flat.suite_a.modes.txt_opsd.mean_clean_raw}{0.4942}
\factdef{C4.audit_9b.by_eta.eta1p0.flat.suite_a.modes.txt_opsd.mean_defect_raw}{0.1437}
\factdef{C4.audit_9b.by_eta.eta1p0.flat.suite_a.modes.txt_opsd.neg_credit_hit_rate}{0.6328}
\factdef{C4.audit_9b.by_eta.eta1p0.flat.suite_a.modes.txt_opsd.r_syntax_false_pen}{0.2417}
\factdef{C4.audit_9b.by_eta.eta1p0.flat.suite_a.modes.txt_opsd.tok_ap}{0.2822}
\factdef{C4.audit_9b.by_eta.eta1p0.flat.suite_a.modes.txt_opsd.tok_auroc}{0.6602}
\factdef{C4.audit_9b.by_eta.eta1p0.flat.suite_a.n_unique_diagrams}{12}
\factdef{C4.audit_9b.by_eta.eta1p0.flat.suite_a.pointing.attn_all8_control_img2.area_enrichment}{1.254}
\factdef{C4.audit_9b.by_eta.eta1p0.flat.suite_a.pointing.attn_all8_control_img2.patch_auroc}{0.6010}
\factdef{C4.audit_9b.by_eta.eta1p0.flat.suite_a.pointing.attn_all8_control_img2.top10_hit}{0.2333}
\factdef{C4.audit_9b.by_eta.eta1p0.flat.suite_a.pointing.attn_all8_control_img2.top5_hit}{0.2667}
\factdef{C4.audit_9b.by_eta.eta1p0.flat.suite_a.pointing.attn_all8_defect_img2.area_enrichment}{3.688}
\factdef{C4.audit_9b.by_eta.eta1p0.flat.suite_a.pointing.attn_all8_defect_img2.patch_auroc}{0.7412}
\factdef{C4.audit_9b.by_eta.eta1p0.flat.suite_a.pointing.attn_all8_defect_img2.top10_hit}{0.6000}
\factdef{C4.audit_9b.by_eta.eta1p0.flat.suite_a.pointing.attn_all8_defect_img2.top5_hit}{0.6333}
\factdef{C4.audit_9b.by_eta.eta1p0.flat.suite_a.pointing.attn_all8_topk_neg_img2.area_enrichment}{1.842}
\factdef{C4.audit_9b.by_eta.eta1p0.flat.suite_a.pointing.attn_all8_topk_neg_img2.patch_auroc}{0.6542}
\factdef{C4.audit_9b.by_eta.eta1p0.flat.suite_a.pointing.attn_all8_topk_neg_img2.top10_hit}{0.3667}
\factdef{C4.audit_9b.by_eta.eta1p0.flat.suite_a.pointing.attn_all8_topk_neg_img2.top5_hit}{0.3667}
\factdef{C4.audit_9b.by_eta.eta1p0.flat.suite_a.pointing.attn_img2_share_mean}{0.3463}
\factdef{C4.audit_9b.by_eta.eta1p0.flat.suite_a.pointing.attn_vs_grad_img2_cosine_mean}{0.4735}
\factdef{C4.audit_9b.by_eta.eta1p0.flat.suite_a.pointing.attn_vs_grad_img2_spearman_mean}{0.4511}
\factdef{C4.audit_9b.by_eta.eta1p0.flat.suite_a.pointing.element_specific_patch_auroc_mean}{0.8322}
\factdef{C4.audit_9b.by_eta.eta1p0.flat.suite_a.pointing.grad_control_img2.area_enrichment}{1.037}
\factdef{C4.audit_9b.by_eta.eta1p0.flat.suite_a.pointing.grad_control_img2.patch_auroc}{0.5757}
\factdef{C4.audit_9b.by_eta.eta1p0.flat.suite_a.pointing.grad_control_img2.top10_hit}{0.1000}
\factdef{C4.audit_9b.by_eta.eta1p0.flat.suite_a.pointing.grad_control_img2.top5_hit}{0.0667}
\factdef{C4.audit_9b.by_eta.eta1p0.flat.suite_a.pointing.grad_defect_img2.area_enrichment}{1.898}
\factdef{C4.audit_9b.by_eta.eta1p0.flat.suite_a.pointing.grad_defect_img2.patch_auroc}{0.6958}
\factdef{C4.audit_9b.by_eta.eta1p0.flat.suite_a.pointing.grad_defect_img2.top10_hit}{0.5333}
\factdef{C4.audit_9b.by_eta.eta1p0.flat.suite_a.pointing.grad_defect_img2.top5_hit}{0.5333}
\factdef{C4.audit_9b.by_eta.eta1p0.flat.suite_a.pointing.grad_img2_share_mean}{0.4442}
\factdef{C4.audit_9b.by_eta.eta1p0.flat.suite_b.copy_gap_clean}{0.0896}
\factdef{C4.audit_9b.by_eta.eta1p0.flat.suite_b.copy_gap_defect}{0.1535}
\factdef{C4.audit_9b.by_eta.eta1p0.flat.suite_b.modes.cm_contrast.el_ap}{0.3069}
\factdef{C4.audit_9b.by_eta.eta1p0.flat.suite_b.modes.cm_contrast.el_auroc}{0.6033}
\factdef{C4.audit_9b.by_eta.eta1p0.flat.suite_b.modes.cm_contrast.el_auroc_debiased}{0.5688}
\factdef{C4.audit_9b.by_eta.eta1p0.flat.suite_b.modes.cm_contrast.el_auroc_perm_null}{0.5345}
\factdef{C4.audit_9b.by_eta.eta1p0.flat.suite_b.modes.cm_contrast.mean_clean_raw}{-0.0329}
\factdef{C4.audit_9b.by_eta.eta1p0.flat.suite_b.modes.cm_contrast.mean_defect_raw}{-0.0603}
\factdef{C4.audit_9b.by_eta.eta1p0.flat.suite_b.modes.cm_contrast.neg_credit_hit_rate}{0.3395}
\factdef{C4.audit_9b.by_eta.eta1p0.flat.suite_b.modes.cm_contrast.r_syntax_false_pen}{0.0000}
\factdef{C4.audit_9b.by_eta.eta1p0.flat.suite_b.modes.cm_contrast.tok_ap}{0.2817}
\factdef{C4.audit_9b.by_eta.eta1p0.flat.suite_b.modes.cm_contrast.tok_auroc}{0.5038}
\factdef{C4.audit_9b.by_eta.eta1p0.flat.suite_b.modes.cm_contrast_dz.el_ap}{0.3072}
\factdef{C4.audit_9b.by_eta.eta1p0.flat.suite_b.modes.cm_contrast_dz.el_auroc}{0.6023}
\factdef{C4.audit_9b.by_eta.eta1p0.flat.suite_b.modes.cm_contrast_dz.el_auroc_debiased}{0.5681}
\factdef{C4.audit_9b.by_eta.eta1p0.flat.suite_b.modes.cm_contrast_dz.el_auroc_perm_null}{0.5342}
\factdef{C4.audit_9b.by_eta.eta1p0.flat.suite_b.modes.cm_contrast_dz.mean_clean_raw}{-0.0317}
\factdef{C4.audit_9b.by_eta.eta1p0.flat.suite_b.modes.cm_contrast_dz.mean_defect_raw}{-0.0589}
\factdef{C4.audit_9b.by_eta.eta1p0.flat.suite_b.modes.cm_contrast_dz.neg_credit_hit_rate}{0.3263}
\factdef{C4.audit_9b.by_eta.eta1p0.flat.suite_b.modes.cm_contrast_dz.r_syntax_false_pen}{0.0000}
\factdef{C4.audit_9b.by_eta.eta1p0.flat.suite_b.modes.cm_contrast_dz.tok_ap}{0.2801}
\factdef{C4.audit_9b.by_eta.eta1p0.flat.suite_b.modes.cm_contrast_dz.tok_auroc}{0.5002}
\factdef{C4.audit_9b.by_eta.eta1p0.flat.suite_b.modes.cm_dual.el_ap}{0.1930}
\factdef{C4.audit_9b.by_eta.eta1p0.flat.suite_b.modes.cm_dual.el_auroc}{0.3850}
\factdef{C4.audit_9b.by_eta.eta1p0.flat.suite_b.modes.cm_dual.el_auroc_debiased}{0.4269}
\factdef{C4.audit_9b.by_eta.eta1p0.flat.suite_b.modes.cm_dual.el_auroc_perm_null}{0.4581}
\factdef{C4.audit_9b.by_eta.eta1p0.flat.suite_b.modes.cm_dual.mean_clean_raw}{0.0680}
\factdef{C4.audit_9b.by_eta.eta1p0.flat.suite_b.modes.cm_dual.mean_defect_raw}{0.1226}
\factdef{C4.audit_9b.by_eta.eta1p0.flat.suite_b.modes.cm_dual.neg_credit_hit_rate}{0.6234}
\factdef{C4.audit_9b.by_eta.eta1p0.flat.suite_b.modes.cm_dual.r_syntax_false_pen}{0.0000}
\factdef{C4.audit_9b.by_eta.eta1p0.flat.suite_b.modes.cm_dual.tok_ap}{0.2703}
\factdef{C4.audit_9b.by_eta.eta1p0.flat.suite_b.modes.cm_dual.tok_auroc}{0.4912}
\factdef{C4.audit_9b.by_eta.eta1p0.flat.suite_b.modes.cm_ref.el_ap}{0.2623}
\factdef{C4.audit_9b.by_eta.eta1p0.flat.suite_b.modes.cm_ref.el_auroc}{0.5638}
\factdef{C4.audit_9b.by_eta.eta1p0.flat.suite_b.modes.cm_ref.el_auroc_debiased}{0.5464}
\factdef{C4.audit_9b.by_eta.eta1p0.flat.suite_b.modes.cm_ref.el_auroc_perm_null}{0.5174}
\factdef{C4.audit_9b.by_eta.eta1p0.flat.suite_b.modes.cm_ref.mean_clean_raw}{-0.0216}
\factdef{C4.audit_9b.by_eta.eta1p0.flat.suite_b.modes.cm_ref.mean_defect_raw}{-0.0308}
\factdef{C4.audit_9b.by_eta.eta1p0.flat.suite_b.modes.cm_ref.neg_credit_hit_rate}{0.3177}
\factdef{C4.audit_9b.by_eta.eta1p0.flat.suite_b.modes.cm_ref.r_syntax_false_pen}{0.0000}
\factdef{C4.audit_9b.by_eta.eta1p0.flat.suite_b.modes.cm_ref.tok_ap}{0.2717}
\factdef{C4.audit_9b.by_eta.eta1p0.flat.suite_b.modes.cm_ref.tok_auroc}{0.4954}
\factdef{C4.audit_9b.by_eta.eta1p0.flat.suite_b.modes.txt_opsd.el_ap}{0.2474}
\factdef{C4.audit_9b.by_eta.eta1p0.flat.suite_b.modes.txt_opsd.el_auroc}{0.5572}
\factdef{C4.audit_9b.by_eta.eta1p0.flat.suite_b.modes.txt_opsd.el_auroc_debiased}{0.5447}
\factdef{C4.audit_9b.by_eta.eta1p0.flat.suite_b.modes.txt_opsd.el_auroc_perm_null}{0.5125}
\factdef{C4.audit_9b.by_eta.eta1p0.flat.suite_b.modes.txt_opsd.mean_clean_raw}{-0.0288}
\factdef{C4.audit_9b.by_eta.eta1p0.flat.suite_b.modes.txt_opsd.mean_defect_raw}{-0.0303}
\factdef{C4.audit_9b.by_eta.eta1p0.flat.suite_b.modes.txt_opsd.neg_credit_hit_rate}{0.3055}
\factdef{C4.audit_9b.by_eta.eta1p0.flat.suite_b.modes.txt_opsd.r_syntax_false_pen}{0.0000}
\factdef{C4.audit_9b.by_eta.eta1p0.flat.suite_b.modes.txt_opsd.tok_ap}{0.2616}
\factdef{C4.audit_9b.by_eta.eta1p0.flat.suite_b.modes.txt_opsd.tok_auroc}{0.4839}
\factdef{C4.audit_9b.by_eta.eta1p0.flat.suite_b.n_unique_diagrams}{25}
\factdef{C4.audit_9b.by_eta.eta1p0.flat.suite_b.pointing.attn_all8_control_img2.area_enrichment}{0.762}
\factdef{C4.audit_9b.by_eta.eta1p0.flat.suite_b.pointing.attn_all8_control_img2.patch_auroc}{0.4739}
\factdef{C4.audit_9b.by_eta.eta1p0.flat.suite_b.pointing.attn_all8_control_img2.top10_hit}{0.1833}
\factdef{C4.audit_9b.by_eta.eta1p0.flat.suite_b.pointing.attn_all8_control_img2.top5_hit}{0.2000}
\factdef{C4.audit_9b.by_eta.eta1p0.flat.suite_b.pointing.attn_all8_defect_img2.area_enrichment}{1.649}
\factdef{C4.audit_9b.by_eta.eta1p0.flat.suite_b.pointing.attn_all8_defect_img2.patch_auroc}{0.6412}
\factdef{C4.audit_9b.by_eta.eta1p0.flat.suite_b.pointing.attn_all8_defect_img2.top10_hit}{0.4833}
\factdef{C4.audit_9b.by_eta.eta1p0.flat.suite_b.pointing.attn_all8_defect_img2.top5_hit}{0.5333}
\factdef{C4.audit_9b.by_eta.eta1p0.flat.suite_b.pointing.attn_all8_topk_neg_img2.area_enrichment}{1.762}
\factdef{C4.audit_9b.by_eta.eta1p0.flat.suite_b.pointing.attn_all8_topk_neg_img2.patch_auroc}{0.7026}
\factdef{C4.audit_9b.by_eta.eta1p0.flat.suite_b.pointing.attn_all8_topk_neg_img2.top10_hit}{0.5333}
\factdef{C4.audit_9b.by_eta.eta1p0.flat.suite_b.pointing.attn_all8_topk_neg_img2.top5_hit}{0.4667}
\factdef{C4.audit_9b.by_eta.eta1p0.flat.suite_b.pointing.attn_img2_share_mean}{0.3569}
\factdef{C4.audit_9b.by_eta.eta1p0.flat.suite_b.pointing.attn_vs_grad_img2_cosine_mean}{0.4128}
\factdef{C4.audit_9b.by_eta.eta1p0.flat.suite_b.pointing.attn_vs_grad_img2_spearman_mean}{0.4091}
\factdef{C4.audit_9b.by_eta.eta1p0.flat.suite_b.pointing.element_specific_patch_auroc_mean}{0.6813}
\factdef{C4.audit_9b.by_eta.eta1p0.flat.suite_b.pointing.grad_control_img2.area_enrichment}{0.827}
\factdef{C4.audit_9b.by_eta.eta1p0.flat.suite_b.pointing.grad_control_img2.patch_auroc}{0.4950}
\factdef{C4.audit_9b.by_eta.eta1p0.flat.suite_b.pointing.grad_control_img2.top10_hit}{0.1667}
\factdef{C4.audit_9b.by_eta.eta1p0.flat.suite_b.pointing.grad_control_img2.top5_hit}{0.1000}
\factdef{C4.audit_9b.by_eta.eta1p0.flat.suite_b.pointing.grad_defect_img2.area_enrichment}{1.172}
\factdef{C4.audit_9b.by_eta.eta1p0.flat.suite_b.pointing.grad_defect_img2.patch_auroc}{0.5722}
\factdef{C4.audit_9b.by_eta.eta1p0.flat.suite_b.pointing.grad_defect_img2.top10_hit}{0.4000}
\factdef{C4.audit_9b.by_eta.eta1p0.flat.suite_b.pointing.grad_defect_img2.top5_hit}{0.5000}
\factdef{C4.audit_9b.by_eta.eta1p0.flat.suite_b.pointing.grad_img2_share_mean}{0.4598}
\factdef{C4.audit_9b.by_eta.eta1p0.flat.vis_mass_all8}{0.1114}
\factdef{C4.audit_9b.eta_winner}{0.50}
\factdef{C4.audit_9b.j_w0b_txt}{0.7261}
\factdef{C4.audit_9b.j_w0b_winner}{0.6646}
\factdef{C5.rows.ct_cm_opsd_4b.b500.avg_tokens}{2416.2}
\factdef{C5.rows.ct_cm_opsd_4b.b500.latency_sec}{116.19}
\factdef{C5.rows.ct_cm_opsd_4b.b500.loop_count}{108}
\factdef{C5.rows.ct_cm_opsd_4b.b500.no_ovl}{99.16}
\factdef{C5.rows.ct_cm_opsd_4b.b500.no_tcoll}{95.66}
\factdef{C5.rows.ct_cm_opsd_4b.b500.no_tiny}{100.00}
\factdef{C5.rows.ct_cm_opsd_4b.b500.p_no_ovl}{81.80}
\factdef{C5.rows.ct_cm_opsd_4b.b500.p_no_tcoll}{81.80}
\factdef{C5.rows.ct_cm_opsd_4b.b500.p_port}{89.60}
\factdef{C5.rows.ct_cm_opsd_4b.b500.p_tbox4}{82.20}
\factdef{C5.rows.ct_cm_opsd_4b.b500.port}{100.00}
\factdef{C5.rows.ct_cm_opsd_4b.b500.qwen27b_aesth}{42.99}
\factdef{C5.rows.ct_cm_opsd_4b.b500.qwen27b_conc}{42.84}
\factdef{C5.rows.ct_cm_opsd_4b.b500.qwen27b_faith}{27.25}
\factdef{C5.rows.ct_cm_opsd_4b.b500.qwen27b_overall}{26.33}
\factdef{C5.rows.ct_cm_opsd_4b.b500.qwen27b_read}{44.37}
\factdef{C5.rows.ct_cm_opsd_4b.b500.role3a_aesth}{23.01}
\factdef{C5.rows.ct_cm_opsd_4b.b500.role3a_conc}{21.44}
\factdef{C5.rows.ct_cm_opsd_4b.b500.role3a_faith}{12.47}
\factdef{C5.rows.ct_cm_opsd_4b.b500.role3a_overall}{12.10}
\factdef{C5.rows.ct_cm_opsd_4b.b500.role3a_read}{30.80}
\factdef{C5.rows.ct_cm_opsd_4b.b500.rsr}{90.80}
\factdef{C5.rows.ct_cm_opsd_4b.b500.s_det}{0.7680}
\factdef{C5.rows.ct_cm_opsd_4b.b500.sem_f1}{0.0441}
\factdef{C5.rows.ct_cm_opsd_4b.b500.tbox12}{99.04}
\factdef{C5.rows.ct_cm_opsd_4b.b500.tbox4}{97.97}
\factdef{C5.rows.ct_cm_opsd_4b.b500.truncated}{27}
\factdef{C5.rows.ct_cm_opsd_4b.flat_sidecar.b500.no_ovl}{99.59}
\factdef{C5.rows.ct_cm_opsd_4b.flat_sidecar.b500.no_tcoll}{95.52}
\factdef{C5.rows.ct_cm_opsd_4b.flat_sidecar.b500.port}{49.54}
\factdef{C5.rows.ct_cm_opsd_4b.flat_sidecar.b500.rsr}{90.80}
\factdef{C5.rows.ct_cm_opsd_4b.flat_sidecar.b500.s_det}{0.6552}
\factdef{C5.rows.ct_cm_opsd_4b.flat_sidecar.b500.sem_f1}{0.0433}
\factdef{C5.rows.ct_cm_opsd_4b.flat_sidecar.b500.tbox4}{95.51}
\factdef{C5.rows.ct_cm_opsd_4b.flat_sidecar.pbb.no_ovl}{99.46}
\factdef{C5.rows.ct_cm_opsd_4b.flat_sidecar.pbb.no_tcoll}{96.46}
\factdef{C5.rows.ct_cm_opsd_4b.flat_sidecar.pbb.port}{56.34}
\factdef{C5.rows.ct_cm_opsd_4b.flat_sidecar.pbb.rsr}{93.84}
\factdef{C5.rows.ct_cm_opsd_4b.flat_sidecar.pbb.s_det}{0.7860}
\factdef{C5.rows.ct_cm_opsd_4b.flat_sidecar.pbb.tbox4}{97.04}
\factdef{C5.rows.ct_cm_opsd_4b.pbb.avg_tokens}{2745.7}
\factdef{C5.rows.ct_cm_opsd_4b.pbb.loop_count}{68}
\factdef{C5.rows.ct_cm_opsd_4b.pbb.no_ovl}{99.33}
\factdef{C5.rows.ct_cm_opsd_4b.pbb.no_tcoll}{97.14}
\factdef{C5.rows.ct_cm_opsd_4b.pbb.no_tiny}{100.00}
\factdef{C5.rows.ct_cm_opsd_4b.pbb.p_no_ovl}{86.30}
\factdef{C5.rows.ct_cm_opsd_4b.pbb.p_port}{93.84}
\factdef{C5.rows.ct_cm_opsd_4b.pbb.port}{100.00}
\factdef{C5.rows.ct_cm_opsd_4b.pbb.qwen27b_all292}{1.88}
\factdef{C5.rows.ct_cm_opsd_4b.pbb.qwen27b_c288}{1.91}
\factdef{C5.rows.ct_cm_opsd_4b.pbb.qwen27b_c288_flip}{1.11}
\factdef{C5.rows.ct_cm_opsd_4b.pbb.role3a_all292}{0.00}
\factdef{C5.rows.ct_cm_opsd_4b.pbb.role3a_c288}{0.00}
\factdef{C5.rows.ct_cm_opsd_4b.pbb.role3a_c288_flip}{0.00}
\factdef{C5.rows.ct_cm_opsd_4b.pbb.role3a_c288_strict}{0.00}
\factdef{C5.rows.ct_cm_opsd_4b.pbb.rsr}{93.84}
\factdef{C5.rows.ct_cm_opsd_4b.pbb.s_det}{0.8839}
\factdef{C5.rows.ct_cm_opsd_4b.pbb.tbox4}{98.68}
\factdef{C5.rows.ct_cm_opsd_4b.pbb.truncated}{17}
\factdef{C5.rows.ct_cm_opsd_4b.selected_step}{150}
\factdef{C5.rows.ct_cm_opsd_4b.steps_run}{150}
\factdef{C5.rows.ct_cm_opsd_9b.b500.avg_tokens}{3333.1}
\factdef{C5.rows.ct_cm_opsd_9b.b500.latency_sec}{246.13}
\factdef{C5.rows.ct_cm_opsd_9b.b500.loop_count}{130}
\factdef{C5.rows.ct_cm_opsd_9b.b500.no_ovl}{99.70}
\factdef{C5.rows.ct_cm_opsd_9b.b500.no_tcoll}{88.45}
\factdef{C5.rows.ct_cm_opsd_9b.b500.no_tiny}{100.00}
\factdef{C5.rows.ct_cm_opsd_9b.b500.p_no_ovl}{77.00}
\factdef{C5.rows.ct_cm_opsd_9b.b500.p_no_tcoll}{62.80}
\factdef{C5.rows.ct_cm_opsd_9b.b500.p_port}{78.20}
\factdef{C5.rows.ct_cm_opsd_9b.b500.p_tbox4}{47.40}
\factdef{C5.rows.ct_cm_opsd_9b.b500.port}{100.00}
\factdef{C5.rows.ct_cm_opsd_9b.b500.qwen27b_aesth}{46.29}
\factdef{C5.rows.ct_cm_opsd_9b.b500.qwen27b_conc}{42.62}
\factdef{C5.rows.ct_cm_opsd_9b.b500.qwen27b_faith}{32.94}
\factdef{C5.rows.ct_cm_opsd_9b.b500.qwen27b_overall}{30.35}
\factdef{C5.rows.ct_cm_opsd_9b.b500.qwen27b_read}{45.94}
\factdef{C5.rows.ct_cm_opsd_9b.b500.role3a_aesth}{21.80}
\factdef{C5.rows.ct_cm_opsd_9b.b500.role3a_conc}{21.08}
\factdef{C5.rows.ct_cm_opsd_9b.b500.role3a_faith}{15.30}
\factdef{C5.rows.ct_cm_opsd_9b.b500.role3a_overall}{13.35}
\factdef{C5.rows.ct_cm_opsd_9b.b500.role3a_read}{26.78}
\factdef{C5.rows.ct_cm_opsd_9b.b500.rsr}{81.80}
\factdef{C5.rows.ct_cm_opsd_9b.b500.s_det}{0.6442}
\factdef{C5.rows.ct_cm_opsd_9b.b500.sem_f1}{0.0476}
\factdef{C5.rows.ct_cm_opsd_9b.b500.tbox12}{91.88}
\factdef{C5.rows.ct_cm_opsd_9b.b500.tbox4}{84.59}
\factdef{C5.rows.ct_cm_opsd_9b.b500.truncated}{66}
\factdef{C5.rows.ct_cm_opsd_9b.flat_sidecar.b500.no_ovl}{99.32}
\factdef{C5.rows.ct_cm_opsd_9b.flat_sidecar.b500.no_tcoll}{88.46}
\factdef{C5.rows.ct_cm_opsd_9b.flat_sidecar.b500.port}{83.14}
\factdef{C5.rows.ct_cm_opsd_9b.flat_sidecar.b500.rsr}{81.80}
\factdef{C5.rows.ct_cm_opsd_9b.flat_sidecar.b500.s_det}{0.5857}
\factdef{C5.rows.ct_cm_opsd_9b.flat_sidecar.b500.sem_f1}{0.0465}
\factdef{C5.rows.ct_cm_opsd_9b.flat_sidecar.b500.tbox4}{81.68}
\factdef{C5.rows.ct_cm_opsd_9b.flat_sidecar.pbb.no_ovl}{99.24}
\factdef{C5.rows.ct_cm_opsd_9b.flat_sidecar.pbb.no_tcoll}{90.57}
\factdef{C5.rows.ct_cm_opsd_9b.flat_sidecar.pbb.port}{90.24}
\factdef{C5.rows.ct_cm_opsd_9b.flat_sidecar.pbb.rsr}{85.96}
\factdef{C5.rows.ct_cm_opsd_9b.flat_sidecar.pbb.s_det}{0.6882}
\factdef{C5.rows.ct_cm_opsd_9b.flat_sidecar.pbb.tbox4}{84.01}
\factdef{C5.rows.ct_cm_opsd_9b.pbb.avg_tokens}{3292.3}
\factdef{C5.rows.ct_cm_opsd_9b.pbb.loop_count}{70}
\factdef{C5.rows.ct_cm_opsd_9b.pbb.no_ovl}{99.91}
\factdef{C5.rows.ct_cm_opsd_9b.pbb.no_tcoll}{90.55}
\factdef{C5.rows.ct_cm_opsd_9b.pbb.no_tiny}{100.00}
\factdef{C5.rows.ct_cm_opsd_9b.pbb.p_no_ovl}{80.14}
\factdef{C5.rows.ct_cm_opsd_9b.pbb.p_port}{84.93}
\factdef{C5.rows.ct_cm_opsd_9b.pbb.port}{100.00}
\factdef{C5.rows.ct_cm_opsd_9b.pbb.qwen27b_all292}{5.14}
\factdef{C5.rows.ct_cm_opsd_9b.pbb.qwen27b_c288}{5.21}
\factdef{C5.rows.ct_cm_opsd_9b.pbb.qwen27b_c288_flip}{4.82}
\factdef{C5.rows.ct_cm_opsd_9b.pbb.role3a_all292}{0.00}
\factdef{C5.rows.ct_cm_opsd_9b.pbb.role3a_c288}{0.00}
\factdef{C5.rows.ct_cm_opsd_9b.pbb.role3a_c288_flip}{0.00}
\factdef{C5.rows.ct_cm_opsd_9b.pbb.role3a_c288_strict}{0.00}
\factdef{C5.rows.ct_cm_opsd_9b.pbb.rsr}{85.96}
\factdef{C5.rows.ct_cm_opsd_9b.pbb.s_det}{0.7405}
\factdef{C5.rows.ct_cm_opsd_9b.pbb.tbox4}{86.44}
\factdef{C5.rows.ct_cm_opsd_9b.pbb.truncated}{26}
\factdef{C5.rows.ct_cm_opsd_9b.selected_step}{30}
\factdef{C5.rows.ct_cm_opsd_9b.steps_run}{150}
\factdef{C5.rows.ct_cm_ref_9b.b500.avg_tokens}{4053.6}
\factdef{C5.rows.ct_cm_ref_9b.b500.latency_sec}{279.52}
\factdef{C5.rows.ct_cm_ref_9b.b500.loop_count}{178}
\factdef{C5.rows.ct_cm_ref_9b.b500.no_ovl}{99.93}
\factdef{C5.rows.ct_cm_ref_9b.b500.no_tcoll}{96.02}
\factdef{C5.rows.ct_cm_ref_9b.b500.no_tiny}{100.00}
\factdef{C5.rows.ct_cm_ref_9b.b500.p_no_ovl}{81.80}
\factdef{C5.rows.ct_cm_ref_9b.b500.p_no_tcoll}{75.60}
\factdef{C5.rows.ct_cm_ref_9b.b500.p_port}{83.40}
\factdef{C5.rows.ct_cm_ref_9b.b500.p_tbox4}{57.40}
\factdef{C5.rows.ct_cm_ref_9b.b500.port}{100.00}
\factdef{C5.rows.ct_cm_ref_9b.b500.qwen27b_aesth}{46.07}
\factdef{C5.rows.ct_cm_ref_9b.b500.qwen27b_conc}{38.54}
\factdef{C5.rows.ct_cm_ref_9b.b500.qwen27b_faith}{32.00}
\factdef{C5.rows.ct_cm_ref_9b.b500.qwen27b_overall}{30.43}
\factdef{C5.rows.ct_cm_ref_9b.b500.qwen27b_read}{46.38}
\factdef{C5.rows.ct_cm_ref_9b.b500.role3a_aesth}{23.30}
\factdef{C5.rows.ct_cm_ref_9b.b500.role3a_conc}{18.97}
\factdef{C5.rows.ct_cm_ref_9b.b500.role3a_faith}{14.56}
\factdef{C5.rows.ct_cm_ref_9b.b500.role3a_overall}{13.04}
\factdef{C5.rows.ct_cm_ref_9b.b500.role3a_read}{27.92}
\factdef{C5.rows.ct_cm_ref_9b.b500.rsr}{85.00}
\factdef{C5.rows.ct_cm_ref_9b.b500.s_det}{0.6874}
\factdef{C5.rows.ct_cm_ref_9b.b500.sem_f1}{0.0578}
\factdef{C5.rows.ct_cm_ref_9b.b500.tbox12}{96.00}
\factdef{C5.rows.ct_cm_ref_9b.b500.tbox4}{90.88}
\factdef{C5.rows.ct_cm_ref_9b.b500.truncated}{63}
\factdef{C5.rows.ct_cm_ref_9b.flat_sidecar.b500.no_ovl}{99.07}
\factdef{C5.rows.ct_cm_ref_9b.flat_sidecar.b500.no_tcoll}{96.00}
\factdef{C5.rows.ct_cm_ref_9b.flat_sidecar.b500.port}{71.78}
\factdef{C5.rows.ct_cm_ref_9b.flat_sidecar.b500.rsr}{85.00}
\factdef{C5.rows.ct_cm_ref_9b.flat_sidecar.b500.s_det}{0.5977}
\factdef{C5.rows.ct_cm_ref_9b.flat_sidecar.b500.sem_f1}{0.0568}
\factdef{C5.rows.ct_cm_ref_9b.flat_sidecar.b500.tbox4}{89.83}
\factdef{C5.rows.ct_cm_ref_9b.flat_sidecar.pbb.no_ovl}{98.86}
\factdef{C5.rows.ct_cm_ref_9b.flat_sidecar.pbb.no_tcoll}{95.62}
\factdef{C5.rows.ct_cm_ref_9b.flat_sidecar.pbb.port}{79.78}
\factdef{C5.rows.ct_cm_ref_9b.flat_sidecar.pbb.rsr}{83.56}
\factdef{C5.rows.ct_cm_ref_9b.flat_sidecar.pbb.s_det}{0.6469}
\factdef{C5.rows.ct_cm_ref_9b.flat_sidecar.pbb.tbox4}{88.39}
\factdef{C5.rows.ct_cm_ref_9b.pbb.avg_tokens}{4312.4}
\factdef{C5.rows.ct_cm_ref_9b.pbb.loop_count}{109}
\factdef{C5.rows.ct_cm_ref_9b.pbb.no_ovl}{99.92}
\factdef{C5.rows.ct_cm_ref_9b.pbb.no_tcoll}{95.71}
\factdef{C5.rows.ct_cm_ref_9b.pbb.no_tiny}{100.00}
\factdef{C5.rows.ct_cm_ref_9b.pbb.p_no_ovl}{79.79}
\factdef{C5.rows.ct_cm_ref_9b.pbb.p_port}{82.88}
\factdef{C5.rows.ct_cm_ref_9b.pbb.port}{100.00}
\factdef{C5.rows.ct_cm_ref_9b.pbb.qwen27b_all292}{6.42}
\factdef{C5.rows.ct_cm_ref_9b.pbb.qwen27b_c288}{6.51}
\factdef{C5.rows.ct_cm_ref_9b.pbb.qwen27b_c288_flip}{5.81}
\factdef{C5.rows.ct_cm_ref_9b.pbb.role3a_all292}{0.09}
\factdef{C5.rows.ct_cm_ref_9b.pbb.role3a_c288}{0.09}
\factdef{C5.rows.ct_cm_ref_9b.pbb.role3a_c288_flip}{0.00}
\factdef{C5.rows.ct_cm_ref_9b.pbb.role3a_c288_strict}{0.17}
\factdef{C5.rows.ct_cm_ref_9b.pbb.rsr}{83.56}
\factdef{C5.rows.ct_cm_ref_9b.pbb.s_det}{0.7485}
\factdef{C5.rows.ct_cm_ref_9b.pbb.tbox4}{92.93}
\factdef{C5.rows.ct_cm_ref_9b.pbb.truncated}{41}
\factdef{C5.rows.ct_cm_ref_9b.selected_step}{150}
\factdef{C5.rows.ct_cm_ref_9b.steps_run}{150}
\factdef{C5.rows.ct_stepopsd_mult_9b.b500.avg_tokens}{3321.9}
\factdef{C5.rows.ct_stepopsd_mult_9b.b500.latency_sec}{241.63}
\factdef{C5.rows.ct_stepopsd_mult_9b.b500.loop_count}{132}
\factdef{C5.rows.ct_stepopsd_mult_9b.b500.no_ovl}{99.77}
\factdef{C5.rows.ct_stepopsd_mult_9b.b500.no_tcoll}{91.16}
\factdef{C5.rows.ct_stepopsd_mult_9b.b500.no_tiny}{100.00}
\factdef{C5.rows.ct_stepopsd_mult_9b.b500.p_no_ovl}{75.20}
\factdef{C5.rows.ct_stepopsd_mult_9b.b500.p_no_tcoll}{65.00}
\factdef{C5.rows.ct_stepopsd_mult_9b.b500.p_port}{78.00}
\factdef{C5.rows.ct_stepopsd_mult_9b.b500.p_tbox4}{51.40}
\factdef{C5.rows.ct_stepopsd_mult_9b.b500.port}{100.00}
\factdef{C5.rows.ct_stepopsd_mult_9b.b500.qwen27b_aesth}{41.93}
\factdef{C5.rows.ct_stepopsd_mult_9b.b500.qwen27b_conc}{41.18}
\factdef{C5.rows.ct_stepopsd_mult_9b.b500.qwen27b_faith}{30.41}
\factdef{C5.rows.ct_stepopsd_mult_9b.b500.qwen27b_overall}{28.18}
\factdef{C5.rows.ct_stepopsd_mult_9b.b500.qwen27b_read}{42.77}
\factdef{C5.rows.ct_stepopsd_mult_9b.b500.role3a_aesth}{19.59}
\factdef{C5.rows.ct_stepopsd_mult_9b.b500.role3a_conc}{20.25}
\factdef{C5.rows.ct_stepopsd_mult_9b.b500.role3a_faith}{14.24}
\factdef{C5.rows.ct_stepopsd_mult_9b.b500.role3a_overall}{12.44}
\factdef{C5.rows.ct_stepopsd_mult_9b.b500.role3a_read}{24.84}
\factdef{C5.rows.ct_stepopsd_mult_9b.b500.rsr}{81.60}
\factdef{C5.rows.ct_stepopsd_mult_9b.b500.s_det}{0.6477}
\factdef{C5.rows.ct_stepopsd_mult_9b.b500.sem_f1}{0.0519}
\factdef{C5.rows.ct_stepopsd_mult_9b.b500.tbox12}{94.12}
\factdef{C5.rows.ct_stepopsd_mult_9b.b500.tbox4}{87.71}
\factdef{C5.rows.ct_stepopsd_mult_9b.b500.truncated}{62}
\factdef{C5.rows.ct_stepopsd_mult_9b.flat_sidecar.b500.no_ovl}{98.48}
\factdef{C5.rows.ct_stepopsd_mult_9b.flat_sidecar.b500.no_tcoll}{90.73}
\factdef{C5.rows.ct_stepopsd_mult_9b.flat_sidecar.b500.port}{57.96}
\factdef{C5.rows.ct_stepopsd_mult_9b.flat_sidecar.b500.rsr}{81.60}
\factdef{C5.rows.ct_stepopsd_mult_9b.flat_sidecar.b500.s_det}{0.5404}
\factdef{C5.rows.ct_stepopsd_mult_9b.flat_sidecar.b500.sem_f1}{0.0494}
\factdef{C5.rows.ct_stepopsd_mult_9b.flat_sidecar.b500.tbox4}{81.65}
\factdef{C5.rows.ct_stepopsd_mult_9b.flat_sidecar.pbb.no_ovl}{98.63}
\factdef{C5.rows.ct_stepopsd_mult_9b.flat_sidecar.pbb.no_tcoll}{95.07}
\factdef{C5.rows.ct_stepopsd_mult_9b.flat_sidecar.pbb.port}{77.75}
\factdef{C5.rows.ct_stepopsd_mult_9b.flat_sidecar.pbb.rsr}{86.30}
\factdef{C5.rows.ct_stepopsd_mult_9b.flat_sidecar.pbb.s_det}{0.6640}
\factdef{C5.rows.ct_stepopsd_mult_9b.flat_sidecar.pbb.tbox4}{81.75}
\factdef{C5.rows.ct_stepopsd_mult_9b.pbb.avg_tokens}{3354.0}
\factdef{C5.rows.ct_stepopsd_mult_9b.pbb.loop_count}{78}
\factdef{C5.rows.ct_stepopsd_mult_9b.pbb.no_ovl}{99.85}
\factdef{C5.rows.ct_stepopsd_mult_9b.pbb.no_tcoll}{95.01}
\factdef{C5.rows.ct_stepopsd_mult_9b.pbb.no_tiny}{100.00}
\factdef{C5.rows.ct_stepopsd_mult_9b.pbb.p_no_ovl}{81.16}
\factdef{C5.rows.ct_stepopsd_mult_9b.pbb.p_port}{84.93}
\factdef{C5.rows.ct_stepopsd_mult_9b.pbb.port}{100.00}
\factdef{C5.rows.ct_stepopsd_mult_9b.pbb.qwen27b_all292}{6.34}
\factdef{C5.rows.ct_stepopsd_mult_9b.pbb.qwen27b_c288}{6.42}
\factdef{C5.rows.ct_stepopsd_mult_9b.pbb.qwen27b_c288_flip}{6.40}
\factdef{C5.rows.ct_stepopsd_mult_9b.pbb.role3a_all292}{0.17}
\factdef{C5.rows.ct_stepopsd_mult_9b.pbb.role3a_c288}{0.17}
\factdef{C5.rows.ct_stepopsd_mult_9b.pbb.role3a_c288_flip}{0.00}
\factdef{C5.rows.ct_stepopsd_mult_9b.pbb.role3a_c288_strict}{0.35}
\factdef{C5.rows.ct_stepopsd_mult_9b.pbb.rsr}{86.30}
\factdef{C5.rows.ct_stepopsd_mult_9b.pbb.s_det}{0.7650}
\factdef{C5.rows.ct_stepopsd_mult_9b.pbb.tbox4}{90.95}
\factdef{C5.rows.ct_stepopsd_mult_9b.pbb.truncated}{30}
\factdef{C5.rows.ct_stepopsd_mult_9b.selected_step}{30}
\factdef{C5.rows.ct_stepopsd_mult_9b.steps_run}{150}
\factdef{C5.rows.ct_txt_opsd_9b.b500.avg_tokens}{3772.1}
\factdef{C5.rows.ct_txt_opsd_9b.b500.latency_sec}{298.15}
\factdef{C5.rows.ct_txt_opsd_9b.b500.loop_count}{150}
\factdef{C5.rows.ct_txt_opsd_9b.b500.no_ovl}{99.95}
\factdef{C5.rows.ct_txt_opsd_9b.b500.no_tcoll}{92.80}
\factdef{C5.rows.ct_txt_opsd_9b.b500.no_tiny}{100.00}
\factdef{C5.rows.ct_txt_opsd_9b.b500.p_no_ovl}{86.80}
\factdef{C5.rows.ct_txt_opsd_9b.b500.p_no_tcoll}{77.40}
\factdef{C5.rows.ct_txt_opsd_9b.b500.p_port}{89.00}
\factdef{C5.rows.ct_txt_opsd_9b.b500.p_tbox4}{60.60}
\factdef{C5.rows.ct_txt_opsd_9b.b500.port}{100.00}
\factdef{C5.rows.ct_txt_opsd_9b.b500.qwen27b_aesth}{34.79}
\factdef{C5.rows.ct_txt_opsd_9b.b500.qwen27b_conc}{36.17}
\factdef{C5.rows.ct_txt_opsd_9b.b500.qwen27b_faith}{29.71}
\factdef{C5.rows.ct_txt_opsd_9b.b500.qwen27b_overall}{26.17}
\factdef{C5.rows.ct_txt_opsd_9b.b500.qwen27b_read}{37.96}
\factdef{C5.rows.ct_txt_opsd_9b.b500.role3a_aesth}{15.20}
\factdef{C5.rows.ct_txt_opsd_9b.b500.role3a_conc}{15.59}
\factdef{C5.rows.ct_txt_opsd_9b.b500.role3a_faith}{12.69}
\factdef{C5.rows.ct_txt_opsd_9b.b500.role3a_overall}{10.41}
\factdef{C5.rows.ct_txt_opsd_9b.b500.role3a_read}{19.42}
\factdef{C5.rows.ct_txt_opsd_9b.b500.rsr}{89.60}
\factdef{C5.rows.ct_txt_opsd_9b.b500.s_det}{0.7263}
\factdef{C5.rows.ct_txt_opsd_9b.b500.sem_f1}{0.0585}
\factdef{C5.rows.ct_txt_opsd_9b.b500.tbox12}{93.73}
\factdef{C5.rows.ct_txt_opsd_9b.b500.tbox4}{88.64}
\factdef{C5.rows.ct_txt_opsd_9b.b500.truncated}{44}
\factdef{C5.rows.ct_txt_opsd_9b.flat_sidecar.b500.no_ovl}{97.43}
\factdef{C5.rows.ct_txt_opsd_9b.flat_sidecar.b500.no_tcoll}{92.82}
\factdef{C5.rows.ct_txt_opsd_9b.flat_sidecar.b500.port}{18.15}
\factdef{C5.rows.ct_txt_opsd_9b.flat_sidecar.b500.rsr}{89.60}
\factdef{C5.rows.ct_txt_opsd_9b.flat_sidecar.b500.s_det}{0.5126}
\factdef{C5.rows.ct_txt_opsd_9b.flat_sidecar.b500.sem_f1}{0.0559}
\factdef{C5.rows.ct_txt_opsd_9b.flat_sidecar.b500.tbox4}{43.97}
\factdef{C5.rows.ct_txt_opsd_9b.flat_sidecar.pbb.no_ovl}{97.71}
\factdef{C5.rows.ct_txt_opsd_9b.flat_sidecar.pbb.no_tcoll}{93.26}
\factdef{C5.rows.ct_txt_opsd_9b.flat_sidecar.pbb.port}{17.21}
\factdef{C5.rows.ct_txt_opsd_9b.flat_sidecar.pbb.rsr}{95.21}
\factdef{C5.rows.ct_txt_opsd_9b.flat_sidecar.pbb.s_det}{0.5582}
\factdef{C5.rows.ct_txt_opsd_9b.flat_sidecar.pbb.tbox4}{31.00}
\factdef{C5.rows.ct_txt_opsd_9b.pbb.avg_tokens}{4213.8}
\factdef{C5.rows.ct_txt_opsd_9b.pbb.loop_count}{108}
\factdef{C5.rows.ct_txt_opsd_9b.pbb.no_ovl}{99.97}
\factdef{C5.rows.ct_txt_opsd_9b.pbb.no_tcoll}{93.29}
\factdef{C5.rows.ct_txt_opsd_9b.pbb.no_tiny}{100.00}
\factdef{C5.rows.ct_txt_opsd_9b.pbb.p_no_ovl}{92.81}
\factdef{C5.rows.ct_txt_opsd_9b.pbb.p_port}{95.21}
\factdef{C5.rows.ct_txt_opsd_9b.pbb.port}{100.00}
\factdef{C5.rows.ct_txt_opsd_9b.pbb.qwen27b_all292}{2.83}
\factdef{C5.rows.ct_txt_opsd_9b.pbb.qwen27b_c288}{2.86}
\factdef{C5.rows.ct_txt_opsd_9b.pbb.qwen27b_c288_flip}{2.92}
\factdef{C5.rows.ct_txt_opsd_9b.pbb.role3a_all292}{0.00}
\factdef{C5.rows.ct_txt_opsd_9b.pbb.role3a_c288}{0.00}
\factdef{C5.rows.ct_txt_opsd_9b.pbb.role3a_c288_flip}{0.00}
\factdef{C5.rows.ct_txt_opsd_9b.pbb.role3a_c288_strict}{0.00}
\factdef{C5.rows.ct_txt_opsd_9b.pbb.rsr}{95.21}
\factdef{C5.rows.ct_txt_opsd_9b.pbb.s_det}{0.8272}
\factdef{C5.rows.ct_txt_opsd_9b.pbb.tbox4}{89.53}
\factdef{C5.rows.ct_txt_opsd_9b.pbb.truncated}{12}
\factdef{C5.rows.ct_txt_opsd_9b.selected_step}{150}
\factdef{C5.rows.ct_txt_opsd_9b.steps_run}{150}
\factdef{C5.rows.flat_cm_opsd_9b.b500.avg_tokens}{3812.7}
\factdef{C5.rows.flat_cm_opsd_9b.b500.latency_sec}{299.97}
\factdef{C5.rows.flat_cm_opsd_9b.b500.loop_count}{76}
\factdef{C5.rows.flat_cm_opsd_9b.b500.no_ovl}{99.71}
\factdef{C5.rows.flat_cm_opsd_9b.b500.no_tcoll}{84.01}
\factdef{C5.rows.flat_cm_opsd_9b.b500.no_tiny}{100.00}
\factdef{C5.rows.flat_cm_opsd_9b.b500.p_no_ovl}{76.80}
\factdef{C5.rows.flat_cm_opsd_9b.b500.p_no_tcoll}{62.00}
\factdef{C5.rows.flat_cm_opsd_9b.b500.p_port}{78.40}
\factdef{C5.rows.flat_cm_opsd_9b.b500.p_tbox4}{49.60}
\factdef{C5.rows.flat_cm_opsd_9b.b500.port}{82.92}
\factdef{C5.rows.flat_cm_opsd_9b.b500.qwen27b_aesth}{49.36}
\factdef{C5.rows.flat_cm_opsd_9b.b500.qwen27b_conc}{44.85}
\factdef{C5.rows.flat_cm_opsd_9b.b500.qwen27b_faith}{28.84}
\factdef{C5.rows.flat_cm_opsd_9b.b500.qwen27b_overall}{28.38}
\factdef{C5.rows.flat_cm_opsd_9b.b500.qwen27b_read}{48.88}
\factdef{C5.rows.flat_cm_opsd_9b.b500.role3a_aesth}{27.08}
\factdef{C5.rows.flat_cm_opsd_9b.b500.role3a_conc}{26.42}
\factdef{C5.rows.flat_cm_opsd_9b.b500.role3a_faith}{14.30}
\factdef{C5.rows.flat_cm_opsd_9b.b500.role3a_overall}{13.96}
\factdef{C5.rows.flat_cm_opsd_9b.b500.role3a_read}{29.91}
\factdef{C5.rows.flat_cm_opsd_9b.b500.rsr}{86.40}
\factdef{C5.rows.flat_cm_opsd_9b.b500.s_det}{0.6719}
\factdef{C5.rows.flat_cm_opsd_9b.b500.sem_f1}{0.0488}
\factdef{C5.rows.flat_cm_opsd_9b.b500.tbox12}{92.51}
\factdef{C5.rows.flat_cm_opsd_9b.b500.tbox4}{87.11}
\factdef{C5.rows.flat_cm_opsd_9b.b500.truncated}{68}
\factdef{C5.rows.flat_cm_opsd_9b.pbb.avg_tokens}{4282.6}
\factdef{C5.rows.flat_cm_opsd_9b.pbb.loop_count}{44}
\factdef{C5.rows.flat_cm_opsd_9b.pbb.no_ovl}{99.85}
\factdef{C5.rows.flat_cm_opsd_9b.pbb.no_tcoll}{85.68}
\factdef{C5.rows.flat_cm_opsd_9b.pbb.no_tiny}{100.00}
\factdef{C5.rows.flat_cm_opsd_9b.pbb.p_no_ovl}{75.34}
\factdef{C5.rows.flat_cm_opsd_9b.pbb.p_port}{76.37}
\factdef{C5.rows.flat_cm_opsd_9b.pbb.port}{99.63}
\factdef{C5.rows.flat_cm_opsd_9b.pbb.qwen27b_all292}{5.22}
\factdef{C5.rows.flat_cm_opsd_9b.pbb.qwen27b_c288}{5.30}
\factdef{C5.rows.flat_cm_opsd_9b.pbb.qwen27b_c288_flip}{7.42}
\factdef{C5.rows.flat_cm_opsd_9b.pbb.role3a_all292}{0.26}
\factdef{C5.rows.flat_cm_opsd_9b.pbb.role3a_c288}{0.26}
\factdef{C5.rows.flat_cm_opsd_9b.pbb.role3a_c288_flip}{0.44}
\factdef{C5.rows.flat_cm_opsd_9b.pbb.role3a_c288_strict}{0.35}
\factdef{C5.rows.flat_cm_opsd_9b.pbb.rsr}{79.11}
\factdef{C5.rows.flat_cm_opsd_9b.pbb.s_det}{0.6880}
\factdef{C5.rows.flat_cm_opsd_9b.pbb.tbox4}{88.38}
\factdef{C5.rows.flat_cm_opsd_9b.pbb.truncated}{61}
\factdef{C5.rows.flat_cm_opsd_9b.selected_step}{105}
\factdef{C5.rows.flat_cm_opsd_9b.steps_run}{150}
\factdef{C6.complexity.counts.b2k_4k}{120}
\factdef{C6.complexity.counts.model_arch}{168}
\factdef{C6.complexity.counts.over_4k}{275}
\factdef{C6.complexity.counts.system}{28}
\factdef{C6.complexity.counts.taxonomy}{104}
\factdef{C6.complexity.counts.under_2k}{105}
\factdef{C6.complexity.counts.workflow}{200}
\factdef{C6.complexity.ct_grpo_vtfm_9b.bucket.b2k_4k.no_ovl}{99.97}
\factdef{C6.complexity.ct_grpo_vtfm_9b.bucket.b2k_4k.overall}{51.08}
\factdef{C6.complexity.ct_grpo_vtfm_9b.bucket.over_4k.no_ovl}{99.85}
\factdef{C6.complexity.ct_grpo_vtfm_9b.bucket.over_4k.overall}{48.20}
\factdef{C6.complexity.ct_grpo_vtfm_9b.bucket.under_2k.no_ovl}{99.89}
\factdef{C6.complexity.ct_grpo_vtfm_9b.bucket.under_2k.overall}{46.72}
\factdef{C6.complexity.ct_grpo_vtfm_9b.category.model_arch.overall}{50.12}
\factdef{C6.complexity.ct_grpo_vtfm_9b.category.system.overall}{49.71}
\factdef{C6.complexity.ct_grpo_vtfm_9b.category.taxonomy.overall}{35.95}
\factdef{C6.complexity.ct_grpo_vtfm_9b.category.workflow.overall}{53.70}
\factdef{C6.complexity.ct_vtfm_pure_9b.bucket.b2k_4k.no_ovl}{99.51}
\factdef{C6.complexity.ct_vtfm_pure_9b.bucket.b2k_4k.overall}{58.38}
\factdef{C6.complexity.ct_vtfm_pure_9b.bucket.over_4k.no_ovl}{99.72}
\factdef{C6.complexity.ct_vtfm_pure_9b.bucket.over_4k.overall}{56.75}
\factdef{C6.complexity.ct_vtfm_pure_9b.bucket.under_2k.no_ovl}{99.81}
\factdef{C6.complexity.ct_vtfm_pure_9b.bucket.under_2k.overall}{44.48}
\factdef{C6.complexity.ct_vtfm_pure_9b.category.model_arch.overall}{59.56}
\factdef{C6.complexity.ct_vtfm_pure_9b.category.system.overall}{47.43}
\factdef{C6.complexity.ct_vtfm_pure_9b.category.taxonomy.overall}{40.73}
\factdef{C6.complexity.ct_vtfm_pure_9b.category.workflow.overall}{58.55}
\factdef{C6.complexity.flat_sft_9b_w3.bucket.b2k_4k.no_ovl}{100.00}
\factdef{C6.complexity.flat_sft_9b_w3.bucket.b2k_4k.overall}{19.08}
\factdef{C6.complexity.flat_sft_9b_w3.bucket.over_4k.no_ovl}{99.10}
\factdef{C6.complexity.flat_sft_9b_w3.bucket.over_4k.overall}{18.41}
\factdef{C6.complexity.flat_sft_9b_w3.bucket.under_2k.overall}{12.41}
\factdef{C6.complexity.flat_sft_9b_w3.category.model_arch.overall}{12.45}
\factdef{C6.complexity.flat_sft_9b_w3.category.system.overall}{15.25}
\factdef{C6.complexity.flat_sft_9b_w3.category.taxonomy.overall}{15.44}
\factdef{C6.complexity.flat_sft_9b_w3.category.workflow.overall}{22.65}
\factdef{C6.dev_eager.ct_cm_opsd_9b_step105.avg_tokens}{4443.6}
\factdef{C6.dev_eager.ct_cm_opsd_9b_step105.rsr}{72.88}
\factdef{C6.dev_eager.ct_cm_opsd_9b_step105.s_det}{0.5892}
\factdef{C6.dev_eager.ct_cm_opsd_9b_step120.avg_tokens}{4531.1}
\factdef{C6.dev_eager.ct_cm_opsd_9b_step120.rsr}{74.01}
\factdef{C6.dev_eager.ct_cm_opsd_9b_step120.s_det}{0.5981}
\factdef{C6.dev_eager.ct_cm_opsd_9b_step135.avg_tokens}{4692.2}
\factdef{C6.dev_eager.ct_cm_opsd_9b_step135.rsr}{73.45}
\factdef{C6.dev_eager.ct_cm_opsd_9b_step135.s_det}{0.5799}
\factdef{C6.dev_eager.ct_cm_opsd_9b_step15.avg_tokens}{2836.4}
\factdef{C6.dev_eager.ct_cm_opsd_9b_step15.rsr}{83.05}
\factdef{C6.dev_eager.ct_cm_opsd_9b_step15.s_det}{0.6440}
\factdef{C6.dev_eager.ct_cm_opsd_9b_step150.avg_tokens}{4687.2}
\factdef{C6.dev_eager.ct_cm_opsd_9b_step150.rsr}{75.71}
\factdef{C6.dev_eager.ct_cm_opsd_9b_step150.s_det}{0.6131}
\factdef{C6.dev_eager.ct_cm_opsd_9b_step30.avg_tokens}{3033.3}
\factdef{C6.dev_eager.ct_cm_opsd_9b_step30.rsr}{84.75}
\factdef{C6.dev_eager.ct_cm_opsd_9b_step30.s_det}{0.6858}
\factdef{C6.dev_eager.ct_cm_opsd_9b_step45.avg_tokens}{3231.9}
\factdef{C6.dev_eager.ct_cm_opsd_9b_step45.rsr}{83.05}
\factdef{C6.dev_eager.ct_cm_opsd_9b_step45.s_det}{0.6657}
\factdef{C6.dev_eager.ct_cm_opsd_9b_step60.avg_tokens}{3790.8}
\factdef{C6.dev_eager.ct_cm_opsd_9b_step60.rsr}{79.66}
\factdef{C6.dev_eager.ct_cm_opsd_9b_step60.s_det}{0.6374}
\factdef{C6.dev_eager.ct_cm_opsd_9b_step75.avg_tokens}{4568.2}
\factdef{C6.dev_eager.ct_cm_opsd_9b_step75.rsr}{74.58}
\factdef{C6.dev_eager.ct_cm_opsd_9b_step75.s_det}{0.5844}
\factdef{C6.dev_eager.ct_cm_opsd_9b_step90.avg_tokens}{4486.8}
\factdef{C6.dev_eager.ct_cm_opsd_9b_step90.rsr}{74.01}
\factdef{C6.dev_eager.ct_cm_opsd_9b_step90.s_det}{0.5963}
\factdef{C6.dev_eager.ct_cm_ref_9b_step105.avg_tokens}{4141.2}
\factdef{C6.dev_eager.ct_cm_ref_9b_step105.rsr}{79.10}
\factdef{C6.dev_eager.ct_cm_ref_9b_step105.s_det}{0.6485}
\factdef{C6.dev_eager.ct_cm_ref_9b_step120.avg_tokens}{3877.7}
\factdef{C6.dev_eager.ct_cm_ref_9b_step120.rsr}{86.44}
\factdef{C6.dev_eager.ct_cm_ref_9b_step120.s_det}{0.7012}
\factdef{C6.dev_eager.ct_cm_ref_9b_step135.avg_tokens}{3677.2}
\factdef{C6.dev_eager.ct_cm_ref_9b_step135.rsr}{85.31}
\factdef{C6.dev_eager.ct_cm_ref_9b_step135.s_det}{0.6997}
\factdef{C6.dev_eager.ct_cm_ref_9b_step15.avg_tokens}{2466.0}
\factdef{C6.dev_eager.ct_cm_ref_9b_step15.rsr}{88.70}
\factdef{C6.dev_eager.ct_cm_ref_9b_step15.s_det}{0.6999}
\factdef{C6.dev_eager.ct_cm_ref_9b_step150.avg_tokens}{3792.3}
\factdef{C6.dev_eager.ct_cm_ref_9b_step150.rsr}{86.44}
\factdef{C6.dev_eager.ct_cm_ref_9b_step150.s_det}{0.7061}
\factdef{C6.dev_eager.ct_cm_ref_9b_step30.avg_tokens}{2781.1}
\factdef{C6.dev_eager.ct_cm_ref_9b_step30.rsr}{87.57}
\factdef{C6.dev_eager.ct_cm_ref_9b_step30.s_det}{0.6965}
\factdef{C6.dev_eager.ct_cm_ref_9b_step45.avg_tokens}{3256.6}
\factdef{C6.dev_eager.ct_cm_ref_9b_step45.rsr}{88.14}
\factdef{C6.dev_eager.ct_cm_ref_9b_step45.s_det}{0.7085}
\factdef{C6.dev_eager.ct_cm_ref_9b_step60.avg_tokens}{3273.0}
\factdef{C6.dev_eager.ct_cm_ref_9b_step60.rsr}{87.57}
\factdef{C6.dev_eager.ct_cm_ref_9b_step60.s_det}{0.7157}
\factdef{C6.dev_eager.ct_cm_ref_9b_step75.avg_tokens}{3404.2}
\factdef{C6.dev_eager.ct_cm_ref_9b_step75.rsr}{85.88}
\factdef{C6.dev_eager.ct_cm_ref_9b_step75.s_det}{0.7023}
\factdef{C6.dev_eager.ct_cm_ref_9b_step90.avg_tokens}{3915.2}
\factdef{C6.dev_eager.ct_cm_ref_9b_step90.rsr}{83.05}
\factdef{C6.dev_eager.ct_cm_ref_9b_step90.s_det}{0.6876}
\factdef{C6.dev_eager.ct_grpo_geom_sem_9b_step105.avg_tokens}{4414.5}
\factdef{C6.dev_eager.ct_grpo_geom_sem_9b_step105.rsr}{77.40}
\factdef{C6.dev_eager.ct_grpo_geom_sem_9b_step105.s_det}{0.6315}
\factdef{C6.dev_eager.ct_grpo_geom_sem_9b_step120.avg_tokens}{4373.4}
\factdef{C6.dev_eager.ct_grpo_geom_sem_9b_step120.rsr}{79.10}
\factdef{C6.dev_eager.ct_grpo_geom_sem_9b_step120.s_det}{0.6440}
\factdef{C6.dev_eager.ct_grpo_geom_sem_9b_step135.avg_tokens}{4476.9}
\factdef{C6.dev_eager.ct_grpo_geom_sem_9b_step135.rsr}{75.71}
\factdef{C6.dev_eager.ct_grpo_geom_sem_9b_step135.s_det}{0.6216}
\factdef{C6.dev_eager.ct_grpo_geom_sem_9b_step15.avg_tokens}{2948.2}
\factdef{C6.dev_eager.ct_grpo_geom_sem_9b_step15.rsr}{83.05}
\factdef{C6.dev_eager.ct_grpo_geom_sem_9b_step15.s_det}{0.6530}
\factdef{C6.dev_eager.ct_grpo_geom_sem_9b_step150.avg_tokens}{4024.2}
\factdef{C6.dev_eager.ct_grpo_geom_sem_9b_step150.rsr}{80.23}
\factdef{C6.dev_eager.ct_grpo_geom_sem_9b_step150.s_det}{0.6598}
\factdef{C6.dev_eager.ct_grpo_geom_sem_9b_step30.avg_tokens}{3016.5}
\factdef{C6.dev_eager.ct_grpo_geom_sem_9b_step30.rsr}{85.88}
\factdef{C6.dev_eager.ct_grpo_geom_sem_9b_step30.s_det}{0.6944}
\factdef{C6.dev_eager.ct_grpo_geom_sem_9b_step45.avg_tokens}{3417.4}
\factdef{C6.dev_eager.ct_grpo_geom_sem_9b_step45.rsr}{85.88}
\factdef{C6.dev_eager.ct_grpo_geom_sem_9b_step45.s_det}{0.7003}
\factdef{C6.dev_eager.ct_grpo_geom_sem_9b_step60.avg_tokens}{4001.2}
\factdef{C6.dev_eager.ct_grpo_geom_sem_9b_step60.rsr}{79.66}
\factdef{C6.dev_eager.ct_grpo_geom_sem_9b_step60.s_det}{0.6509}
\factdef{C6.dev_eager.ct_grpo_geom_sem_9b_step75.avg_tokens}{4016.2}
\factdef{C6.dev_eager.ct_grpo_geom_sem_9b_step75.rsr}{81.36}
\factdef{C6.dev_eager.ct_grpo_geom_sem_9b_step75.s_det}{0.6669}
\factdef{C6.dev_eager.ct_grpo_geom_sem_9b_step90.avg_tokens}{4256.0}
\factdef{C6.dev_eager.ct_grpo_geom_sem_9b_step90.rsr}{78.53}
\factdef{C6.dev_eager.ct_grpo_geom_sem_9b_step90.s_det}{0.6420}
\factdef{C6.dev_eager.ct_grpo_vtfm_9b_step105.avg_tokens}{2952.6}
\factdef{C6.dev_eager.ct_grpo_vtfm_9b_step105.rsr}{96.61}
\factdef{C6.dev_eager.ct_grpo_vtfm_9b_step105.s_det}{0.8044}
\factdef{C6.dev_eager.ct_grpo_vtfm_9b_step120.avg_tokens}{2933.7}
\factdef{C6.dev_eager.ct_grpo_vtfm_9b_step120.rsr}{96.61}
\factdef{C6.dev_eager.ct_grpo_vtfm_9b_step120.s_det}{0.8120}
\factdef{C6.dev_eager.ct_grpo_vtfm_9b_step135.avg_tokens}{2750.4}
\factdef{C6.dev_eager.ct_grpo_vtfm_9b_step135.rsr}{95.48}
\factdef{C6.dev_eager.ct_grpo_vtfm_9b_step135.s_det}{0.8113}
\factdef{C6.dev_eager.ct_grpo_vtfm_9b_step15.avg_tokens}{2652.9}
\factdef{C6.dev_eager.ct_grpo_vtfm_9b_step15.rsr}{88.14}
\factdef{C6.dev_eager.ct_grpo_vtfm_9b_step15.s_det}{0.6930}
\factdef{C6.dev_eager.ct_grpo_vtfm_9b_step150.avg_tokens}{2827.7}
\factdef{C6.dev_eager.ct_grpo_vtfm_9b_step150.rsr}{94.92}
\factdef{C6.dev_eager.ct_grpo_vtfm_9b_step150.s_det}{0.7904}
\factdef{C6.dev_eager.ct_grpo_vtfm_9b_step30.avg_tokens}{3096.7}
\factdef{C6.dev_eager.ct_grpo_vtfm_9b_step30.rsr}{85.88}
\factdef{C6.dev_eager.ct_grpo_vtfm_9b_step30.s_det}{0.6891}
\factdef{C6.dev_eager.ct_grpo_vtfm_9b_step45.avg_tokens}{3024.8}
\factdef{C6.dev_eager.ct_grpo_vtfm_9b_step45.rsr}{89.83}
\factdef{C6.dev_eager.ct_grpo_vtfm_9b_step45.s_det}{0.7361}
\factdef{C6.dev_eager.ct_grpo_vtfm_9b_step60.avg_tokens}{3007.0}
\factdef{C6.dev_eager.ct_grpo_vtfm_9b_step60.rsr}{91.53}
\factdef{C6.dev_eager.ct_grpo_vtfm_9b_step60.s_det}{0.7591}
\factdef{C6.dev_eager.ct_grpo_vtfm_9b_step75.avg_tokens}{3090.1}
\factdef{C6.dev_eager.ct_grpo_vtfm_9b_step75.rsr}{94.35}
\factdef{C6.dev_eager.ct_grpo_vtfm_9b_step75.s_det}{0.7826}
\factdef{C6.dev_eager.ct_grpo_vtfm_9b_step90.avg_tokens}{2960.2}
\factdef{C6.dev_eager.ct_grpo_vtfm_9b_step90.rsr}{94.92}
\factdef{C6.dev_eager.ct_grpo_vtfm_9b_step90.s_det}{0.7818}
\factdef{C6.protocol.bench500_items}{500}
\factdef{C6.protocol.bench500_native}{250}
\factdef{C6.protocol.bench500_redraw}{250}
\factdef{C6.protocol.med_tokens_dsl_sft}{1565}
\factdef{C6.protocol.med_tokens_flat_sft}{2715}
\factdef{C6.protocol.n_dev_eager}{40}
\factdef{C6.protocol.n_rows}{30}
\factdef{C6.protocol.n_test_sens}{7}
\factdef{C6.protocol.pbb_clean_items}{288}
\factdef{C6.protocol.pbb_items}{292}
\factdef{C6.protocol.raw_corpus_total}{11511}
\factdef{C6.protocol.seed}{20261118}
\factdef{C6.protocol.spearman_b500}{0.9634}
\factdef{C6.protocol.spearman_pbb}{0.3367}
\factdef{C6.protocol.split_calib_v5}{72}
\factdef{C6.protocol.split_dev_v5}{177}
\factdef{C6.protocol.split_rl_pdf}{90}
\factdef{C6.protocol.split_rl_redraw}{901}
\factdef{C6.protocol.split_rl_train_v5}{991}
\factdef{C6.protocol.split_train_flat_raw_redraw_v5}{1865}
\factdef{C6.protocol.split_train_sft_mix_v5}{3734}
\factdef{C6.protocol.split_train_sft_mix_v5_pdf}{708}
\factdef{C6.protocol.split_train_sft_mix_v5_redraw}{3026}
\factdef{C6.protocol.split_train_sft_unique_v5}{3203}
\factdef{C6.test_sens.sens_ct_cm_opsd_9b_s30.b500_avg_tokens}{3333.1}
\factdef{C6.test_sens.sens_ct_cm_opsd_9b_s30.b500_loop_count}{130}
\factdef{C6.test_sens.sens_ct_cm_opsd_9b_s30.b500_no_ovl}{99.70}
\factdef{C6.test_sens.sens_ct_cm_opsd_9b_s30.b500_rsr}{81.80}
\factdef{C6.test_sens.sens_ct_cm_opsd_9b_s30.b500_s_det}{0.6442}
\factdef{C6.test_sens.sens_ct_cm_opsd_9b_s30.b500_tbox4}{84.59}
\factdef{C6.test_sens.sens_ct_cm_opsd_9b_s30.pbb_avg_tokens}{3292.3}
\factdef{C6.test_sens.sens_ct_cm_opsd_9b_s30.pbb_loop_count}{70}
\factdef{C6.test_sens.sens_ct_cm_opsd_9b_s30.pbb_rsr}{85.96}
\factdef{C6.test_sens.sens_ct_cm_opsd_9b_s30.pbb_s_det}{0.7405}
\factdef{C6.test_sens.sens_ct_cm_opsd_9b_s60.b500_avg_tokens}{4152.3}
\factdef{C6.test_sens.sens_ct_cm_opsd_9b_s60.b500_loop_count}{167}
\factdef{C6.test_sens.sens_ct_cm_opsd_9b_s60.b500_no_ovl}{99.93}
\factdef{C6.test_sens.sens_ct_cm_opsd_9b_s60.b500_rsr}{76.40}
\factdef{C6.test_sens.sens_ct_cm_opsd_9b_s60.b500_s_det}{0.6070}
\factdef{C6.test_sens.sens_ct_cm_opsd_9b_s60.b500_tbox4}{87.00}
\factdef{C6.test_sens.sens_ct_cm_opsd_9b_s60.pbb_avg_tokens}{4014.3}
\factdef{C6.test_sens.sens_ct_cm_opsd_9b_s60.pbb_loop_count}{95}
\factdef{C6.test_sens.sens_ct_cm_opsd_9b_s60.pbb_rsr}{81.16}
\factdef{C6.test_sens.sens_ct_cm_opsd_9b_s60.pbb_s_det}{0.7188}
\factdef{C6.test_sens.sens_ct_cm_ref_9b_s30.b500_avg_tokens}{2940.2}
\factdef{C6.test_sens.sens_ct_cm_ref_9b_s30.b500_loop_count}{122}
\factdef{C6.test_sens.sens_ct_cm_ref_9b_s30.b500_no_ovl}{99.66}
\factdef{C6.test_sens.sens_ct_cm_ref_9b_s30.b500_rsr}{86.20}
\factdef{C6.test_sens.sens_ct_cm_ref_9b_s30.b500_s_det}{0.6779}
\factdef{C6.test_sens.sens_ct_cm_ref_9b_s30.b500_tbox4}{83.81}
\factdef{C6.test_sens.sens_ct_cm_ref_9b_s30.pbb_avg_tokens}{3106.3}
\factdef{C6.test_sens.sens_ct_cm_ref_9b_s30.pbb_loop_count}{65}
\factdef{C6.test_sens.sens_ct_cm_ref_9b_s30.pbb_rsr}{89.04}
\factdef{C6.test_sens.sens_ct_cm_ref_9b_s30.pbb_s_det}{0.7675}
\factdef{C6.test_sens.sens_ct_geom_sem_9b_s30.b500_avg_tokens}{3065.2}
\factdef{C6.test_sens.sens_ct_geom_sem_9b_s30.b500_loop_count}{143}
\factdef{C6.test_sens.sens_ct_geom_sem_9b_s30.b500_no_ovl}{99.93}
\factdef{C6.test_sens.sens_ct_geom_sem_9b_s30.b500_rsr}{85.80}
\factdef{C6.test_sens.sens_ct_geom_sem_9b_s30.b500_s_det}{0.6947}
\factdef{C6.test_sens.sens_ct_geom_sem_9b_s30.b500_tbox4}{92.12}
\factdef{C6.test_sens.sens_ct_geom_sem_9b_s30.pbb_avg_tokens}{3324.9}
\factdef{C6.test_sens.sens_ct_geom_sem_9b_s30.pbb_loop_count}{82}
\factdef{C6.test_sens.sens_ct_geom_sem_9b_s30.pbb_rsr}{89.73}
\factdef{C6.test_sens.sens_ct_geom_sem_9b_s30.pbb_s_det}{0.8122}
\factdef{C6.test_sens.sens_ct_geom_sem_9b_s75.b500_avg_tokens}{4272.6}
\factdef{C6.test_sens.sens_ct_geom_sem_9b_s75.b500_loop_count}{196}
\factdef{C6.test_sens.sens_ct_geom_sem_9b_s75.b500_no_ovl}{99.99}
\factdef{C6.test_sens.sens_ct_geom_sem_9b_s75.b500_rsr}{78.60}
\factdef{C6.test_sens.sens_ct_geom_sem_9b_s75.b500_s_det}{0.6521}
\factdef{C6.test_sens.sens_ct_geom_sem_9b_s75.b500_tbox4}{96.28}
\factdef{C6.test_sens.sens_ct_geom_sem_9b_s75.pbb_avg_tokens}{4946.1}
\factdef{C6.test_sens.sens_ct_geom_sem_9b_s75.pbb_loop_count}{127}
\factdef{C6.test_sens.sens_ct_geom_sem_9b_s75.pbb_rsr}{73.29}
\factdef{C6.test_sens.sens_ct_geom_sem_9b_s75.pbb_s_det}{0.6709}
\factdef{C6.test_sens.sens_ct_vtfm_9b_s120.b500_avg_tokens}{2713.9}
\factdef{C6.test_sens.sens_ct_vtfm_9b_s120.b500_loop_count}{75}
\factdef{C6.test_sens.sens_ct_vtfm_9b_s120.b500_no_ovl}{99.85}
\factdef{C6.test_sens.sens_ct_vtfm_9b_s120.b500_rsr}{96.20}
\factdef{C6.test_sens.sens_ct_vtfm_9b_s120.b500_s_det}{0.7961}
\factdef{C6.test_sens.sens_ct_vtfm_9b_s120.b500_tbox4}{91.78}
\factdef{C6.test_sens.sens_ct_vtfm_9b_s120.pbb_avg_tokens}{3018.2}
\factdef{C6.test_sens.sens_ct_vtfm_9b_s120.pbb_loop_count}{43}
\factdef{C6.test_sens.sens_ct_vtfm_9b_s120.pbb_rsr}{95.21}
\factdef{C6.test_sens.sens_ct_vtfm_9b_s120.pbb_s_det}{0.8818}
\factdef{C6.test_sens.sens_ct_vtfm_9b_s30.b500_avg_tokens}{3027.3}
\factdef{C6.test_sens.sens_ct_vtfm_9b_s30.b500_loop_count}{118}
\factdef{C6.test_sens.sens_ct_vtfm_9b_s30.b500_no_ovl}{99.94}
\factdef{C6.test_sens.sens_ct_vtfm_9b_s30.b500_rsr}{84.20}
\factdef{C6.test_sens.sens_ct_vtfm_9b_s30.b500_s_det}{0.6736}
\factdef{C6.test_sens.sens_ct_vtfm_9b_s30.b500_tbox4}{87.59}
\factdef{C6.test_sens.sens_ct_vtfm_9b_s30.pbb_avg_tokens}{3358.4}
\factdef{C6.test_sens.sens_ct_vtfm_9b_s30.pbb_loop_count}{78}
\factdef{C6.test_sens.sens_ct_vtfm_9b_s30.pbb_rsr}{85.27}
\factdef{C6.test_sens.sens_ct_vtfm_9b_s30.pbb_s_det}{0.7582}
\factdef{X.curriculum.general.non_overlap_pct}{72.40}
\factdef{X.curriculum.general.overall}{34.12}
\factdef{X.curriculum.general.pbb_overall}{32.64}
\factdef{X.curriculum.general.port_attachment_pct}{56.20}
\factdef{X.curriculum.native.non_overlap_pct}{86.40}
\factdef{X.curriculum.native.overall}{49.86}
\factdef{X.curriculum.native.pbb_overall}{48.74}
\factdef{X.curriculum.native.port_attachment_pct}{78.20}
\factdef{X.curriculum.single_stage.non_overlap_pct}{90.40}
\factdef{X.curriculum.single_stage.overall}{55.64}
\factdef{X.curriculum.single_stage.pbb_overall}{54.42}
\factdef{X.curriculum.single_stage.port_attachment_pct}{84.60}
\factdef{X.curriculum.synthetic.non_overlap_pct}{87.20}
\factdef{X.curriculum.synthetic.overall}{51.42}
\factdef{X.curriculum.synthetic.pbb_overall}{50.18}
\factdef{X.curriculum.synthetic.port_attachment_pct}{79.40}
\factdef{X.curriculum.two_stage.non_overlap_pct}{93.20}
\factdef{X.curriculum.two_stage.overall}{59.18}
\factdef{X.curriculum.two_stage.pbb_overall}{58.12}
\factdef{X.curriculum.two_stage.port_attachment_pct}{88.80}
\factdef{X.dataset.native}{1072}
\factdef{X.dataset.papers}{6621}
\factdef{X.dataset.synthetic}{10439}
\factdef{X.pbb.few_shot_nano_banana_pro.aesthetic}{60.5}
\factdef{X.pbb.few_shot_nano_banana_pro.conciseness}{49.6}
\factdef{X.pbb.few_shot_nano_banana_pro.faithfulness}{41.6}
\factdef{X.pbb.few_shot_nano_banana_pro.overall}{41.8}
\factdef{X.pbb.few_shot_nano_banana_pro.readability}{37.6}
\factdef{X.pbb.human.aesthetic}{50.0}
\factdef{X.pbb.human.conciseness}{50.0}
\factdef{X.pbb.human.faithfulness}{50.0}
\factdef{X.pbb.human.overall}{50.0}
\factdef{X.pbb.human.readability}{50.0}
\factdef{X.pbb.ours.aesthetic}{74.6}
\factdef{X.pbb.ours.conciseness}{81.8}
\factdef{X.pbb.ours.faithfulness}{56.4}
\factdef{X.pbb.ours.overall}{65.8}
\factdef{X.pbb.ours.readability}{61.3}
\factdef{X.pbb.paper2any_nano_banana_pro.aesthetic}{40.0}
\factdef{X.pbb.paper2any_nano_banana_pro.conciseness}{44.0}
\factdef{X.pbb.paper2any_nano_banana_pro.faithfulness}{6.5}
\factdef{X.pbb.paper2any_nano_banana_pro.overall}{8.5}
\factdef{X.pbb.paper2any_nano_banana_pro.readability}{20.5}
\factdef{X.pbb.paperbanana.aesthetic}{72.1}
\factdef{X.pbb.paperbanana.conciseness}{80.7}
\factdef{X.pbb.paperbanana.faithfulness}{45.8}
\factdef{X.pbb.paperbanana.overall}{60.2}
\factdef{X.pbb.paperbanana.readability}{51.4}
\factdef{X.pbb.paperbanana_gpt_image_1_5.aesthetic}{56.0}
\factdef{X.pbb.paperbanana_gpt_image_1_5.conciseness}{65.0}
\factdef{X.pbb.paperbanana_gpt_image_1_5.faithfulness}{16.0}
\factdef{X.pbb.paperbanana_gpt_image_1_5.overall}{19.0}
\factdef{X.pbb.paperbanana_gpt_image_1_5.readability}{33.0}
\factdef{X.pbb.vanilla_gpt_image_1_5.aesthetic}{37.0}
\factdef{X.pbb.vanilla_gpt_image_1_5.conciseness}{37.5}
\factdef{X.pbb.vanilla_gpt_image_1_5.faithfulness}{4.5}
\factdef{X.pbb.vanilla_gpt_image_1_5.overall}{11.5}
\factdef{X.pbb.vanilla_gpt_image_1_5.readability}{30.0}
\factdef{X.pbb.vanilla_nano_banana_pro.aesthetic}{65.5}
\factdef{X.pbb.vanilla_nano_banana_pro.conciseness}{43.5}
\factdef{X.pbb.vanilla_nano_banana_pro.faithfulness}{43.0}
\factdef{X.pbb.vanilla_nano_banana_pro.overall}{43.2}
\factdef{X.pbb.vanilla_nano_banana_pro.readability}{38.5}
\factdef{X.reasoning.ours.average_accuracy}{58.71}
\factdef{X.reasoning.ours.mathvision}{55.42}
\factdef{X.reasoning.ours.mathvista}{80.15}
\factdef{X.reasoning.ours.mmmu}{69.48}
\factdef{X.reasoning.ours.wemath}{60.85}
\factdef{X.reasoning.ours.zerobench}{27.64}
\factdef{X.reasoning.qwen3_vl_8b_base.average_accuracy}{51.49}
\factdef{X.reasoning.qwen3_vl_8b_base.mathvision}{47.37}
\factdef{X.reasoning.qwen3_vl_8b_base.mathvista}{73.80}
\factdef{X.reasoning.qwen3_vl_8b_base.mmmu}{62.44}
\factdef{X.reasoning.qwen3_vl_8b_base.wemath}{54.10}
\factdef{X.reasoning.qwen3_vl_8b_base.zerobench}{19.76}
\factdef{X.reasoning.qwen3_vl_8b_grpo.average_accuracy}{53.86}
\factdef{X.reasoning.qwen3_vl_8b_grpo.mathvision}{48.82}
\factdef{X.reasoning.qwen3_vl_8b_grpo.mathvista}{76.20}
\factdef{X.reasoning.qwen3_vl_8b_grpo.mmmu}{65.11}
\factdef{X.reasoning.qwen3_vl_8b_grpo.wemath}{56.57}
\factdef{X.reasoning.qwen3_vl_8b_grpo.zerobench}{22.60}
\factdef{X.reasoning.qwen3_vl_8b_grpo_opsd.average_accuracy}{52.91}
\factdef{X.reasoning.qwen3_vl_8b_grpo_opsd.mathvision}{48.52}
\factdef{X.reasoning.qwen3_vl_8b_grpo_opsd.mathvista}{75.90}
\factdef{X.reasoning.qwen3_vl_8b_grpo_opsd.mmmu}{63.22}
\factdef{X.reasoning.qwen3_vl_8b_grpo_opsd.wemath}{54.76}
\factdef{X.reasoning.qwen3_vl_8b_grpo_opsd.zerobench}{22.16}
\factdef{X.reasoning.qwen3_vl_8b_opsd.average_accuracy}{52.49}
\factdef{X.reasoning.qwen3_vl_8b_opsd.mathvision}{47.53}
\factdef{X.reasoning.qwen3_vl_8b_opsd.mathvista}{75.10}
\factdef{X.reasoning.qwen3_vl_8b_opsd.mmmu}{63.82}
\factdef{X.reasoning.qwen3_vl_8b_opsd.wemath}{54.95}
\factdef{X.reasoning.qwen3_vl_8b_opsd.zerobench}{21.06}
\factdef{X.reasoning.qwen3_vl_8b_sdpo.average_accuracy}{52.74}
\factdef{X.reasoning.qwen3_vl_8b_sdpo.mathvision}{47.27}
\factdef{X.reasoning.qwen3_vl_8b_sdpo.mathvista}{74.00}
\factdef{X.reasoning.qwen3_vl_8b_sdpo.mmmu}{65.11}
\factdef{X.reasoning.qwen3_vl_8b_sdpo.wemath}{52.19}
\factdef{X.reasoning.qwen3_vl_8b_sdpo.zerobench}{25.15}
\factdef{X.reasoning.rlsd.average_accuracy}{56.18}
\factdef{X.reasoning.rlsd.mathvision}{52.73}
\factdef{X.reasoning.rlsd.mathvista}{78.10}
\factdef{X.reasoning.rlsd.mmmu}{67.22}
\factdef{X.reasoning.rlsd.wemath}{58.00}
\factdef{X.reasoning.rlsd.zerobench}{24.85}
\factdef{X.svgenius.claude_4_5_sonnet.aesthetic}{4.5724}
\factdef{X.svgenius.claude_4_5_sonnet.avg_token}{439.42}
\factdef{X.svgenius.claude_4_5_sonnet.clip_t2i}{0.2853}
\factdef{X.svgenius.claude_4_5_sonnet.fid}{39.67}
\factdef{X.svgenius.claude_4_5_sonnet.hps}{0.1998}
\factdef{X.svgenius.claude_4_5_sonnet.rsr}{100.00}
\factdef{X.svgenius.deepseek_r1.aesthetic}{4.5232}
\factdef{X.svgenius.deepseek_r1.avg_token}{314.45}
\factdef{X.svgenius.deepseek_r1.clip_t2i}{0.2734}
\factdef{X.svgenius.deepseek_r1.fid}{33.98}
\factdef{X.svgenius.deepseek_r1.hps}{0.1962}
\factdef{X.svgenius.deepseek_r1.rsr}{99.92}
\factdef{X.svgenius.deepseek_v3_1.aesthetic}{4.5539}
\factdef{X.svgenius.deepseek_v3_1.avg_token}{367.58}
\factdef{X.svgenius.deepseek_v3_1.clip_t2i}{0.2736}
\factdef{X.svgenius.deepseek_v3_1.fid}{36.18}
\factdef{X.svgenius.deepseek_v3_1.hps}{0.1965}
\factdef{X.svgenius.deepseek_v3_1.rsr}{100.00}
\factdef{X.svgenius.gemini_2_5_pro.aesthetic}{4.5854}
\factdef{X.svgenius.gemini_2_5_pro.avg_token}{356.00}
\factdef{X.svgenius.gemini_2_5_pro.clip_t2i}{0.2754}
\factdef{X.svgenius.gemini_2_5_pro.fid}{30.52}
\factdef{X.svgenius.gemini_2_5_pro.hps}{0.1981}
\factdef{X.svgenius.gemini_2_5_pro.rsr}{100.00}
\factdef{X.svgenius.gpt_4o.aesthetic}{4.4103}
\factdef{X.svgenius.gpt_4o.avg_token}{273.73}
\factdef{X.svgenius.gpt_4o.clip_t2i}{0.2748}
\factdef{X.svgenius.gpt_4o.fid}{37.00}
\factdef{X.svgenius.gpt_4o.hps}{0.1941}
\factdef{X.svgenius.gpt_4o.rsr}{100.00}
\factdef{X.svgenius.gpt_5.aesthetic}{4.5232}
\factdef{X.svgenius.gpt_5.avg_token}{452.34}
\factdef{X.svgenius.gpt_5.clip_t2i}{0.2779}
\factdef{X.svgenius.gpt_5.fid}{34.07}
\factdef{X.svgenius.gpt_5.hps}{0.1962}
\factdef{X.svgenius.gpt_5.rsr}{100.00}
\factdef{X.svgenius.grok_4.aesthetic}{4.4546}
\factdef{X.svgenius.grok_4.avg_token}{360.68}
\factdef{X.svgenius.grok_4.clip_t2i}{0.2717}
\factdef{X.svgenius.grok_4.fid}{33.07}
\factdef{X.svgenius.grok_4.hps}{0.1944}
\factdef{X.svgenius.grok_4.rsr}{100.00}
\factdef{X.svgenius.internvl3_5_38b.aesthetic}{4.5157}
\factdef{X.svgenius.internvl3_5_38b.avg_token}{529.21}
\factdef{X.svgenius.internvl3_5_38b.clip_t2i}{0.2486}
\factdef{X.svgenius.internvl3_5_38b.fid}{57.49}
\factdef{X.svgenius.internvl3_5_38b.hps}{0.1936}
\factdef{X.svgenius.internvl3_5_38b.rsr}{91.07}
\factdef{X.svgenius.introsvg.aesthetic}{4.8894}
\factdef{X.svgenius.introsvg.avg_token}{1707.77}
\factdef{X.svgenius.introsvg.clip_t2i}{0.2529}
\factdef{X.svgenius.introsvg.fid}{26.18}
\factdef{X.svgenius.introsvg.hps}{0.1969}
\factdef{X.svgenius.introsvg.rsr}{99.26}
\factdef{X.svgenius.omnisvg_qwen2_5_3b.aesthetic}{4.7232}
\factdef{X.svgenius.omnisvg_qwen2_5_3b.avg_token}{2260.54}
\factdef{X.svgenius.omnisvg_qwen2_5_3b.clip_t2i}{0.2297}
\factdef{X.svgenius.omnisvg_qwen2_5_3b.fid}{142.38}
\factdef{X.svgenius.omnisvg_qwen2_5_3b.hps}{0.1877}
\factdef{X.svgenius.omnisvg_qwen2_5_3b.rsr}{75.36}
\factdef{X.svgenius.ours.aesthetic}{4.9612}
\factdef{X.svgenius.ours.avg_token}{1482.40}
\factdef{X.svgenius.ours.clip_t2i}{0.2894}
\factdef{X.svgenius.ours.fid}{21.84}
\factdef{X.svgenius.ours.hps}{0.2046}
\factdef{X.svgenius.ours.rsr}{100.00}
\factdef{X.svgenius.qwen2_5_vl_72b.aesthetic}{4.4168}
\factdef{X.svgenius.qwen2_5_vl_72b.avg_token}{300.69}
\factdef{X.svgenius.qwen2_5_vl_72b.clip_t2i}{0.2533}
\factdef{X.svgenius.qwen2_5_vl_72b.fid}{42.68}
\factdef{X.svgenius.qwen2_5_vl_72b.hps}{0.1906}
\factdef{X.svgenius.qwen2_5_vl_72b.rsr}{94.86}

\usepackage{xr-hyper}

\usepackage{booktabs}
\usepackage{graphicx}

\definecolor{cvprblue}{rgb}{0.21,0.49,0.74}
\usepackage[pagebackref,breaklinks,colorlinks,allcolors=cvprblue]{hyperref}

\def\confName{CVPR}
\def\confYear{2027}

\title{\raisebox{-0.20em}[0pt][0pt]{\includegraphics[height=1.16em]{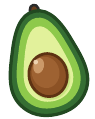}}\,PaperAvocado: Text-to-SVG Generation for Academic Illustrations}

\author{
MarkX Qian$^{1,*}$,
Biao Wu$^{2,*}$,
Yiran Wang$^{1,*}$,
Junfeng Yan$^{1}$,
Jin Jiang$^{1}$,\\
Meng Fang$^{3}$,
Wenhao Wang$^{1,\dagger}$\\
$^{1}$Vast Intelligence Lab,
$^{2}$University of Technology Sydney,
$^{3}$University of Liverpool\\
$^{*}$Equal contribution.
$^{\dagger}$Corresponding author.
}

\begin{document}
\maketitle

\begin{abstract}
Academic methodology diagrams are widely used to illustrate model architectures and algorithmic workflows, yet most existing generation pipelines return raster images that cannot be edited and pay for quality with repeated visual refinement. Autoregressive models can emit SVG code directly, but predicting graphical elements in a flat coordinate space couples module positions globally, so one mismeasured width overflows a label and leaves an arrow ending in empty canvas. In this paper, we introduce \textbf{PaperAvocado}, a framework for single-pass generation of editable academic diagrams from methodology descriptions. PaperAvocado builds on a Port-Contracted Container-Tree representation, which gives every module its own viewport and hands connector endpoints to a deterministic compiler. What then decides whether the figure is usable is visual, and it has no closed form: a browser can confirm that nothing overlaps and every arrow attaches, but not that the drawing reads as a figure. We make that property optimizable instead of approximating it with a checker. Each rollout is rendered and set beside the figure the paper's own authors published, and a frozen vision-language judge is asked which is better; the Centered Visual True-False Margin converts that judgement into a reward by reading the Yes-minus-No logit gap and subtracting the group-trimmed mean, so the judge's prompt-specific affirmation bias cancels within each sampled group. Browser-verified geometric and semantic rewards are kept only as a validity gate and an ablation, the compiler having already settled attachment and containment. We construct \textit{Text2SVG-11K}, containing 11,511 methodology-to-SVG pairs, and \textit{Text2SVG-Bench}, a held-out benchmark of 500 academic diagrams. On Text2SVG-Bench PaperAvocado-9B reaches 54.56 Overall against 42.58 for the strongest closed-source zero-shot baseline, and every port-contracted policy attaches 100.0\% of its ports where flat supervised fine-tuning attaches 2.24\%. The gains hold out of distribution: on PaperBananaBench it scores 65.8 Overall against 60.2 for multi-agent PaperBanana under that benchmark's own rubric, at 0.8750 structural compliance and 97.95\% render success. Two controls, a shuffled-reference placebo and an uncentered judge, show that the gain comes from centering a real visual preference rather than from adding a judge.
\end{abstract}

\section{Introduction}

\begin{figure*}[t!]
\centering
\includegraphics[width=\linewidth]{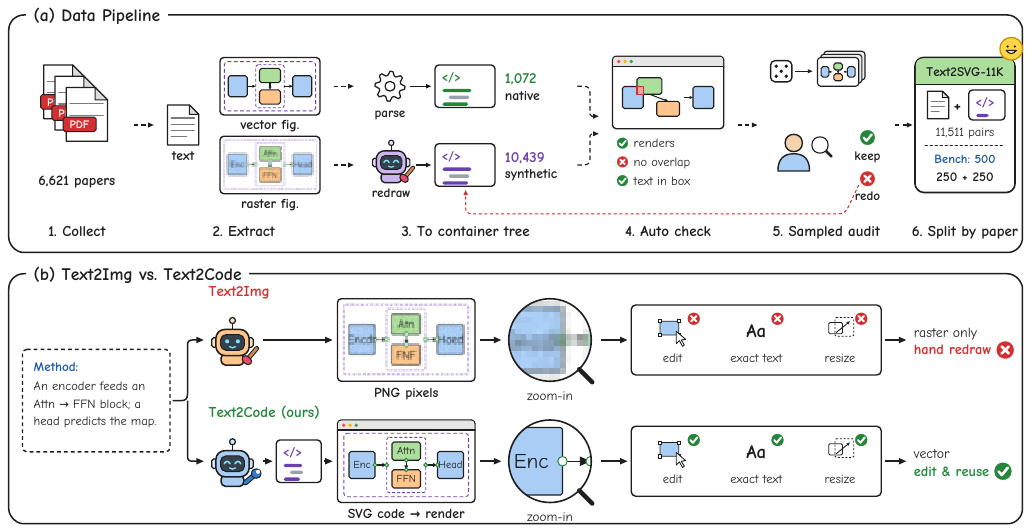}
\vspace{-4mm}
\caption{Overview of dataset construction and academic diagram generation. (a) The Text2SVG-11K construction pipeline extracts methodology descriptions and figures from academic papers, converts them into hierarchical representations, and applies automated verification and manual auditing. (b) Comparison of raster image generation (Text2Img) and SVG code generation (Text2Code). Unlike raster images, SVG outputs preserve editable text and vector elements and support resolution-independent resizing.}
\label{fig:teaser}
\vspace{-5mm}
\end{figure*}

Scientific methodology diagrams are essential for communicating model
architectures, algorithmic workflows, and system designs
\citep{zhu2026paperbanana,chen2025svgenius}.
Despite their importance, producing publication-quality diagrams
remains a labor-intensive process that often requires expertise in
professional illustration tools. Recent advances in diffusion-based
image generation have opened new possibilities for automating
academic illustration, as demonstrated by systems such as PaperBanana
\citep{zhu2026paperbanana}. However, these approaches typically produce
raster images, whose graphical elements cannot be independently edited,
reorganized, or restyled. Meanwhile, the growing code generation
capabilities of large language models (LLMs) have revealed an emerging
ability to create visual content through graphics code
\citep{belouadi2024automatikz,wu2025chat2svg}.
In particular, Scalable Vector Graphics (SVG) provides a code-based
representation that preserves individual graphical elements, textual
content, and spatial relationships in an editable format.
This emerging capability raises a fundamental question:
can academic methodology diagram generation be reformulated as a
code generation task, achieving high visual quality while preserving
the native editability of vector graphics?

Realizing this paradigm presents two fundamental challenges.
First, generating syntactically valid graphics code does not
necessarily produce structurally coherent diagrams.
Unlike icons or simple illustrations, academic methodology diagrams
contain densely interconnected modules, hierarchical containers,
technical labels, and directed information flows
\citep{liang2025diagrameval,sun2025pixels2paths}.
Existing vector generation approaches predominantly rely on flat
coordinate sequences or raw graphics code
\citep{rodriguez2025starvector,yang2025omnisvg,belouadi2024automatikz,wu2025chat2svg},
making it difficult to maintain consistent spatial relationships
among graphical elements.
Second, structural validity does not necessarily translate into
perceptual quality. Although geometric verification can detect
overlapping modules, overflowing labels, and detached connectors,
it cannot adequately assess information hierarchy, visual coherence,
or aesthetic quality. This creates a gap between optimizing graphics
code and optimizing its rendered visual appearance.
Existing multi-agent frameworks address visual quality through
iterative generation, rendering, and visual critique
\citep{zhu2026paperbanana,liu2026figtree,shinn2023reflexion}.
However, such test-time refinement introduces substantial inference
overhead and, for vector generation, requires translating visual
feedback back into precise graphical code.
These limitations motivate a framework that internalizes both
structural and perceptual requirements during training rather than
relying on iterative refinement at inference time.

To address these challenges, we introduce \textbf{PaperAvocado},
a single-pass text-to-SVG framework that leverages the code generation
capabilities of LLMs to produce editable academic methodology diagrams.
For structural modeling, we propose a Port-Contracted Container-Tree
representation that organizes graphical elements into hierarchical
containers with parent-relative viewports and symbolic connection
ports. A deterministic compiler resolves port references and
enforces containment constraints, reducing the burden of explicit
coordinate prediction. The policy is initialized through text-weighted
supervised fine-tuning with weight-space ensembling
\citep{wortsman2022wiseft}.
For perceptual optimization, we introduce the Centered Visual
True-False Margin, a visual preference reward that bridges code
generation and rendered visual quality.
Specifically, a frozen vision-language model evaluates each rendered
diagram against its corresponding published reference, and the
difference between its Yes and No logits provides a continuous
preference signal. To mitigate prompt-dependent affirmation bias
\citep{sachdeva2024askllm}, we center this margin by subtracting the
trimmed mean of rollouts generated from the same prompt.
The resulting reward guides Group Relative Policy Optimization
(GRPO) \citep{shao2024deepseekmath} toward perceptually superior
diagrams. By separating structural correctness from visual preference
optimization, PaperAvocado generates editable and visually coherent
academic diagrams in a single generation pass, without requiring
test-time visual refinement.

We conduct experiments with Qwen3.5-9B on two academic diagram benchmarks, our 500-instance \textit{Text2SVG-Bench} and the out-of-distribution 292-instance PaperBananaBench \citep{zhu2026paperbanana}, and we build \textit{Text2SVG-11K}, a corpus of 11,511 methodology-to-SVG pairs from which the benchmark is held out at the paper level. On Text2SVG-Bench PaperAvocado-9B reaches 54.56 Overall, above the 42.58 of the strongest closed-source zero-shot baseline, and every port-contracted policy attaches 100.0\% of its ports where Flat-SVG supervised fine-tuning attaches 2.24\%. On out-of-distribution PaperBananaBench it scores 65.8 Overall against 60.2 for multi-agent PaperBanana, at 0.8750 structural compliance and 97.95\% render success, in a single forward pass rather than several rounds of visual critique. We further perform ablation studies that separate the contribution of the representation from that of the reward, including a shuffled-reference placebo and an uncentered judge control.

Our main contributions are summarized as follows. First, we develop PaperAvocado, a single-pass text-to-SVG framework that produces editable academic methodology diagrams directly from text, with no test-time visual refinement. Second, we introduce the Port-Contracted Container-Tree representation and Centered Visual True-False Margin reinforcement learning, we show that once the representation secures geometry the visual margin alone is the more effective reward, and we show through a placebo control and an uncentered control that the gain comes from centering a real visual preference rather than from adding a judge. Third, we construct \textit{Text2SVG-11K} and \textit{Text2SVG-Bench}, and our experiments demonstrate improvements in structural validity and visual quality on both benchmarks, together with an audit of why sequence-level credit outperforms token-level credit on a symbolic layout tree.

\section{Related Work}

\subsection{Academic Diagram Generation}

Automated academic diagram generation has attracted increasing
attention with advances in language models and VLMs. Early approaches generate
scientific illustrations through programmatic representations,
such as TikZ and SVG
\citep{rodriguez2023figgen,belouadi2024automatikz,
belouadi2024detikzify,belouadi2025tikzero}.
Recent studies have extended automated visualization to
statistical plots, presentations, and academic posters
\citep{dibia2023lida,goswami2025plotgen,
zheng2025pptagent,pang2025paper2poster}.
More recently, frameworks such as PaperBanana
\citep{zhu2026paperbanana} and FigTree
\citep{liu2026figtree} have demonstrated the potential
of generating academic diagrams directly from textual
descriptions using VLMs and iterative visual refinement
\citep{wu2026paperbananainteract,zhu2026autofigure,
lin2026autofigureedit,zhao2026crafter,huang2026scifig}.
These methods reach high visual quality, but each figure
costs several refinement rounds, and those that return
raster images, PaperBanana among them, cannot be edited
afterwards. SVG instead provides an editable vector representation
for academic diagrams. Previous studies have explored SVG
generation through latent representations, autoregressive
models, and differentiable vector rendering
\citep{lopes2019svgvae,carlier2020deepsvg,
chen2024svgbuilder,reddy2021im2vec,li2020diffvg,
frans2022clipdraw,vinker2022clipasso,jain2023vectorfusion}.
Recent VLM-based approaches further improve text-to-SVG
generation through supervised training, visual feedback,
and reasoning
\citep{rodriguez2025starvector,yang2025omnisvg,
li2025unisvg,nishina2024svgeditbench,
nishina2025svgeditbench2,wu2025chat2svg,
chen2025svgenius,chen2025svgthinker,
xing2025reasonsvg,wang2026ctrls,wang2026introsvg}.
Predicting SVG elements directly in a flat coordinate
space nevertheless remains hard for complex academic
diagrams, where hierarchical modules, text annotations,
and directional connections must be arranged consistently.
To address this limitation, we adopt a hierarchical
representation that separates module layouts from
connector routing, so that connector endpoints are no
longer predicted as coordinates.
Parallel work asks how such figures should be scored,
grading rendered vectors on perceptual quality, comparing
diagrams as graphs, and benchmarking scientific
illustration \citep{wang2026svgeval,liang2025diagrameval,
chang2025sridbench,sun2025pixels2paths};
\textit{Text2SVG-Bench} pairs those rubric scores with
geometric measurements read back from the compiled SVG.

\subsection{Post-Training for Structured Generation}

Reinforcement learning has been widely used to improve
the generation capabilities of language models.
Methods such as Proximal Policy Optimization (PPO),
Direct Preference Optimization (DPO), and Group
Relative Policy Optimization (GRPO) optimize model
behavior through preference or reward signals
\citep{schulman2017ppo,rafailov2023dpo,
shao2024deepseekmath}.
Related studies have also explored iterative reflection
and test-time scaling to improve generation quality
\citep{shinn2023reflexion,snell2024scaling}.
A verifiable reward is cheap and exact on geometry,
yet it says nothing about whether a finished diagram
reads well, and a learned judge that could say so
carries its own bias. Recent self-distillation
approaches address the first half of this by moving
credit to the token level with a privileged teacher
\citep{gu2024minillm,agarwal2024onpolicy,
zhao2026opsd,hubotter2026sdpo,yang2026rlsd}, which
assumes the teacher's preference can be attributed to
individual tokens. We compare against that family
directly and take the opposite route: we read a frozen
judge's preference as a sequence-level Yes-minus-No
margin \citep{sachdeva2024askllm} and center it within
each sampled group, so the judge's prompt-specific
affirmation bias cancels instead of being attributed.
Appendix~\ref{app:grounding} reports why token-level
attribution does not survive the move to a symbolic
layout tree.
\section{Method}

Given methodology text and its figure caption as input $x$, our goal is to generate an editable academic diagram in SVG format. Academic methodology diagrams differ from icons and isolated vector objects in two ways. They place many modules on one canvas, each carrying dense technical labels inside its own border, and they connect those modules with directed arrows whose endpoints must meet module perimeters exactly. Predicting every primitive in a global coordinate space couples these components, so a local positioning error does not stay local.

Consider what this costs on a three-stage architecture diagram. A decoder that emits absolute coordinates writes the encoder block, then the fusion block, then the decoder block, and finally the arrows between them. If the fusion block is measured 12 pixels too wide, every module after it shifts right, the label inside the third block overflows its border, and the arrow that was written to end at the third block's left edge now terminates in empty canvas. The error is one number, but the reader sees three defects, and none of them is where the mistake was made. An agent that works in pixels can see the damage in a rendered image, yet it cannot tell which of the thousands of emitted coordinates to change.

\begin{figure*}[t!]
\centering
\includegraphics[width=\linewidth]{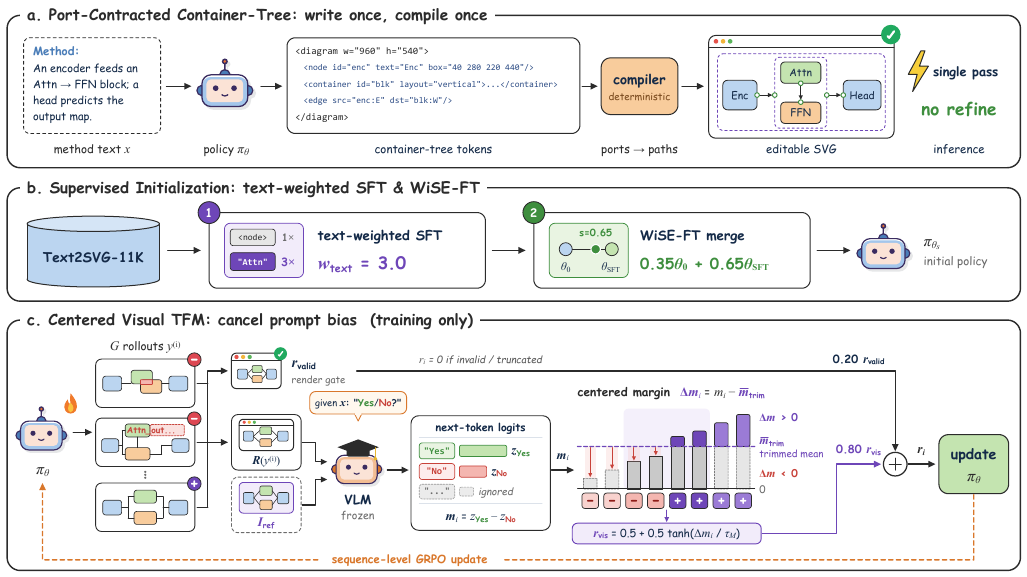}
\vspace{-7mm}
\caption{Overview of PaperAvocado for single-pass academic SVG generation. (a) The Port-Contracted Container-Tree encodes a diagram as nested containers with symbolic ports, lowered by a deterministic compiler into editable SVG in a single pass. (b) Supervised initialization on \textit{Text2SVG-11K} combines text-weighted SFT ($w_{\text{text}}{=}3.0$) with WiSE-FT weight merging ($s{=}0.65$) to form the initial policy $\pi_{\theta_s}$. (c) Centered Visual True-False Margin (TFM) GRPO scores each rollout with a render-validity gate $r_{\text{valid}}$ and a frozen VLM judge's next-token Yes/No logit margin $m_i{=}z_{\text{Yes}}{-}z_{\text{No}}$, centered by the group-trimmed mean $\bar{m}_{\text{trim}}$ and squashed into $r_{\text{vis}}$; the two combine at $0.20$ and $0.80$ into the total reward $r_i$, which is zero for an invalid or truncated rollout. Centering cancels prompt-specific affirmation bias within each group. The reference diagram $I_{\text{ref}}$ and the judge are used during training only.}
\label{fig:main}
\vspace{-5mm}
\end{figure*}

We address this in the representation and again in the reward. Section~\ref{sec:method-rep} introduces the Port-Contracted Container-Tree (Fig.~\ref{fig:main}(a)), which gives every module its own viewport and hands connector endpoints to a deterministic compiler. Section~\ref{sec:method-sft} describes the supervised initialization (Fig.~\ref{fig:main}(b)), which weights the tokens that carry prompt semantics and interpolates back toward the pretrained weights. Section~\ref{sec:method-rlsd} introduces the Centered Visual True-False Margin (TFM; Fig.~\ref{fig:main}(c)), a reinforcement learning signal that reads a frozen judge's preference as a margin and removes that judge's affirmation bias within each sampled group. Section~\ref{sec:method-compare} discusses how this differs from prior approaches.

\subsection{Hierarchical SVG Representation}
\label{sec:method-rep}

Most autoregressive SVG generators represent graphical elements with absolute coordinates \citep{rodriguez2025starvector,yang2025omnisvg}. This works well for relatively simple graphics, but becomes difficult for academic diagrams because the positions of modules, labels, and connectors must remain consistent across a large canvas. We therefore introduce a Port-Contracted Container-Tree representation that separates local module layout from cross-module connectivity.

\paragraph{Local Viewport Coordinates}
Each diagram is organized into nested \textit{<container>} elements. A container specifies a layout mode, such as \textit{horizontal}, \textit{vertical}, or \textit{grid}, and contains either child containers or graphical elements. Instead of assigning every element a position in the global canvas, we express its location relative to its parent container. Given a parent container with position $(x_p,y_p)$ and size $(w_p,h_p)$, a child box is mapped into a normalized integer viewport by
\begin{equation}
D_{\mathrm{rel}} =
\left\lfloor
1000 \cdot
\left(
\frac{x_{\mathrm{abs}}-x_p}{w_p},
\frac{y_{\mathrm{abs}}-y_p}{h_p},
\frac{w_{\mathrm{abs}}}{w_p},
\frac{h_{\mathrm{abs}}}{h_p}
\right)
\right\rfloor .
\label{eq:drel}
\end{equation}
A compiler pass then decodes each child's local viewport top-down within its parent, resolves symbolic ports onto the finished module boxes, and emits z-ordered shapes, orthogonal paths, and labels. Adjusting one module inside its parent leaves its siblings' local coordinate frames untouched.

\paragraph{Symbolic Port Contracts}
Connections are represented separately from local geometry. Rather than predicting the exact coordinates of an arrow endpoint, the model predicts symbolic ports of the form \textit{node\_id:N|S|E|W|C}, corresponding to the midpoints of a module's north, south, east, and west edges and to its center. A deterministic compiler then resolves the selected source and target ports into SVG paths, including endpoint placement, orthogonal routing, and arrowhead orientation. The model therefore commits to \emph{which} modules an arrow joins and leaves \emph{where} to the compiler, which reads the anchor off the box it just laid out.

This also limits how a local error reaches the canvas. Under a fixed container hierarchy, a perturbation inside one container does not change the local coordinate system of its siblings, and a resolved port reference keeps its endpoint on the named anchor of the module wherever that module ends up. Appendix~\ref{app:proofs} explains each of these mechanisms: flat decoding admits an endpoint deviation that grows with sequence length, a perturbation inside a container reaches the canvas attenuated by its ancestors' viewport scales, and a resolved port reference carries no attachment error at all.

\subsection{Training Data and Supervised Initialization}
\label{sec:method-sft}

\paragraph{Text2SVG-11K}
Learning this representation requires training data that capture both structural diversity and accurate academic layouts. Existing SVG datasets mainly contain icons or relatively simple illustrations, which provide limited supervision for diagrams with nested modules, dense text, and directional connections. We therefore construct \textit{Text2SVG-11K}, containing 11,511 methodology-to-SVG pairs collected from 6,621 papers. The corpus combines 10,439 verified synthetically redrawn diagrams with 1,072 author-native vector diagrams extracted from academic PDFs. For evaluation, we hold out 500 of these pairs as \textit{Text2SVG-Bench}, consisting of 250 author-native vector diagrams and 250 verified synthetic redraws, separated from training at the paper level.

\paragraph{Balanced Source Supervision}
We train on a balanced mix combining synthetic redraws with upsampled author-native vectors in a unified split (Table~\ref{tab:settings}). Synthetic diagrams provide broad coverage of the container grammar and a wide range of layouts, while author-native vectors anchor text placement, spacing, and visual balance. Combining both matters because the two sources teach different things: a synthetic redraw is clean enough to teach grammar, and an author-native vector is irregular enough to teach typography.

\paragraph{Text-Weighted Objective}
In Container-Tree programs, the technical labels that carry the prompt's meaning occupy a small fraction of the emitted tokens, while structural and styling tokens occupy the rest. Treating all tokens alike spends most of the supervised gradient on syntax the compiler would accept anyway. During supervised fine-tuning with LoRA \citep{hu2022lora}, we
therefore minimize a token-weighted cross-entropy, normalized by the
total weight, that scores semantic label tokens at
$w_{\text{text}} = 3.0$ against $1.0$ for structural tokens.

\paragraph{Weight-Space Ensembling}
Fitting a strict domain-specific syntax tends to cost the planning priors the pretrained model already has, which the policy still needs on prompts unlike anything in the corpus. We apply WiSE-FT \citep{wortsman2022wiseft}, interpolating the merged supervised weights $\theta_{\text{SFT}}$ with the pretrained weights $\theta_0$ as $\theta_s = (1 - s)\theta_0 + s\theta_{\text{SFT}}$ at $s = 0.65$, and initialize reinforcement learning from $\theta_s$.

\subsection{Centered Visual TFM}
\label{sec:method-rlsd}

Supervised learning does not penalize a collision that appears only on an unseen prompt. Following GRPO \citep{shao2024deepseekmath}, we sample $G = 8$ rollouts $\{y^{(i)}\}_{i=1}^{G} \sim \pi_{\theta_{\text{old}}}(\cdot \mid x)$ per prompt and score each compiled diagram.

\paragraph{Browser-Verified Signals}
Headless Chromium renders the compiled SVG $\mathcal{C}(y)$ and reports Document Object Model bounding boxes, which gives three deterministic scores. Render validity checks that the program compiles to non-empty, non-truncated SVG. Geometric compliance multiplies mean sibling non-overlap, 4-pixel text containment, and port attachment by font legibility and text non-collision, damped if the rollout omits every edge the reference had. Semantic alignment averages bipartite label F1 against the prompt with connected-pair relational F1. Validity is the one we keep: a rollout that does not compile scores
zero, whatever a judge might think of it. The other two can be read off
a rendered page without asking anyone's opinion, but on the
Container-Tree they are close to their ceiling before reinforcement
learning begins, because the compiler fixes attachment and containment
rather than the policy. Weighting validity at $0.20$, geometry at
$0.55$ and semantics at $0.25$ gives the Scalar GRPO baseline against
which we measure that claim. What none of the three reports is how the
diagram is arranged. Every layout whose boxes do not collide and whose
labels fit scores alike, and that set holds both the figure the paper
needs and a great many diagrams that are only legal; grouping, reading
order and use of the canvas separate them, and none of those is
recoverable from a list of bounding boxes.

\paragraph{Centered Visual True-False Margin}
Those properties are visible in the drawing, so we read them off the drawing. The difficulty is that visual quality admits no formula to optimize, and the obvious substitute, asking a model to rate a diagram, trades one unmeasurable quantity for another. Training gives us something better than a rating scale: every prompt in \textit{Text2SVG-11K} carries the figure its authors published. We therefore render the rollout $R(y^{(i)})$, show a frozen vision-language model that figure $I_{\text{ref}}$ beside it, and ask which of the two is the better diagram. The judgement is comparative and its standard is a figure that was good enough to print. Converting the answer into a reward is the remaining problem, and it is where a naive reading fails. Taken as a full-vocabulary Yes probability \citep{sachdeva2024askllm} the signal is unreliable, because probability mass leaks outside $\{\text{Yes},\text{No}\}$ and because the judge's willingness to say Yes shifts with the prompt rather than with the image. On untouched base weights we instead take the Yes-minus-No logit margin
$m_i = z_{\text{Yes}}(x, I_{\text{ref}}, R(y^{(i)})) - z_{\text{No}}(x, I_{\text{ref}}, R(y^{(i)}))$
over the valid rollouts $\mathcal{V} \subseteq \{1,\dots,G\}$, and subtract the group's own trimmed mean. Sorting $\{m_i\}_{i \in \mathcal{V}}$ and trimming $k$ extremes per side ($k{=}2$ for $|\mathcal{V}|{=}8$, $k{=}1$ for $3 \le |\mathcal{V}| \le 7$, $k{=}0$ for $|\mathcal{V}|{=}2$) gives $\bar{m}_{\text{trim}}$ and
\begin{equation}\label{eq:tfm}
\Delta m_i = m_i - \bar{m}_{\text{trim}}, \;\; r_{\text{vis}} = \tfrac{1}{2} + \tfrac{1}{2}\tanh\bigl(\Delta m_i / \tau_M\bigr),
\end{equation}
at $\tau_M = 2.0$. The two steps do separate jobs. Reading a logit gap rather than a sampled answer keeps the signal continuous and confined to the two tokens we asked about, so a diagram that is slightly better registers as slightly better. Centering is what turns it into a reward: all eight rollouts of a group are scored under the same prompt against the same reference, so whatever the judge brings to that prompt is constant across the group and vanishes on subtraction. A prompt on which it says Yes to everything then contributes no gradient, and a prompt on which it says Yes to nothing still ranks its eight rollouts against each other. The trimmed mean rather than the plain mean keeps one degenerate rollout from moving the group's baseline.

\paragraph{Advantage and Optimization}
PaperAvocado's reward is validity and the centered margin alone,
$(w_v,\allowbreak w_g,\allowbreak w_s,\allowbreak w_{\text{vis}}) = (0.20, 0, 0, 0.80)$.
The geometric and semantic terms are left out, not because they are
wrong but because the representation has already settled what they
measure, and reward spent on a saturated term is reward taken from the
one that still discriminates. Adding them back at
$(0.20, 0.35, 0.15, 0.30)$ gives the ablation we report as
\mbox{Scalar GRPO + Centered Visual TFM}. We normalize each reward within its group, filter groups whose
rewards are effectively tied \citep{yu2025dapo}, normalize the policy
gradient to a constant length \citep{liu2025drgrpo}, and regularize
with a Huberized $k_3$ KL term toward the frozen reference policy. A
repetition loop damps the reward and long rollouts carry a length
penalty; the appendix lists every threshold. Both $I_{\text{ref}}$ and
the judge are used only during training, so test-time generation stays
a single forward pass.

\setcounter{table}{1}
\begin{table*}[t]
    \centering
    \caption{Main results on Text2SVG-Bench (500 instances).
    RSR: render success rate; No-Ovl: non-overlap;
    T-Box: text containment; Port: port attachment;
    Faith.: faithfulness; Conc.: conciseness; Read.: readability;
    Aesth.: aesthetics; All: independently assessed overall score;
    Tok.: average output tokens; Lat.: inference latency (s).
    \textbf{Bold} indicates the best value in each block.
    Centered Visual TFM denotes PaperAvocado-9B.
    Closed-source API latency is not directly comparable
    with local inference latency.}
    \label{tab:main_results}

    \small
    \setlength{\tabcolsep}{3pt}
    \renewcommand{\arraystretch}{0.9}

    \resizebox{\textwidth}{!}{%
    \begin{tabular}{lllccccccccccc}
    \toprule
    \multirow{2}{*}{Backbone}
    & \multirow{2}{*}{Representation}
    & \multirow{2}{*}{Strategy}
    & \multicolumn{4}{c}{Geometry}
    & \multicolumn{5}{c}{Diagram Quality}
    & \multicolumn{2}{c}{Efficiency} \\
    \cmidrule(lr){4-7}
    \cmidrule(lr){8-12}
    \cmidrule(lr){13-14}
    & & &
    RSR $\uparrow$ &
    No-Ovl $\uparrow$ &
    T-Box $\uparrow$ &
    Port $\uparrow$ &
    Faith. $\uparrow$ &
    Conc. $\uparrow$ &
    Read. $\uparrow$ &
    Aesth. $\uparrow$ &
    All $\uparrow$ &
    Tok. $\downarrow$ &
    Lat. $\downarrow$ \\
    \midrule

    DeepSeek-V4.1-Flash
    & Flat SVG & Zero-shot
    & 91.7 & 71.4 & 68.8 & 58.6
    & 39.46 & 46.82 & 34.18 & 41.64
    & 37.42 & \textbf{1611.2} & \textbf{5.69} \\

    Gemini-4-Argon
    & Flat SVG & Zero-shot
    & 94.6 & 73.8 & 71.2 & 62.4
    & 41.28 & 48.64 & 36.42 & 44.18
    & 39.84 & 1890.0 & 11.40 \\

    Claude-Sonnet-5.5
    & Flat SVG & Zero-shot
    & 95.4 & 75.2 & 72.6 & 63.8
    & 42.84 & 50.12 & 38.24 & 45.86
    & 41.16 & 2014.6 & 12.84 \\

    GPT-5.6-Terra
    & Flat SVG & Zero-shot
    & \textbf{96.2} & \textbf{76.4} & \textbf{74.1} & \textbf{65.2}
    & \textbf{43.62} & \textbf{51.48} & \textbf{39.64} & \textbf{47.12}
    & \textbf{42.58} & 1899.3 & 13.98 \\

    \midrule

    \multirow{6}{*}{Qwen3.5-9B}
    & Flat SVG & SFT
    & 92.20 & 99.38 & 67.07 & 2.24
    & 19.10 & 31.27 & 39.19 & 34.71
    & 17.31 & 3967.3 & 309.47 \\

    & Flat SVG & Scalar GRPO
    & 92.40 & 99.86 & \textbf{92.48} & 83.80
    & 30.73 & 49.51 & 59.22 & 59.70
    & 31.56 & 3880.3 & 340.31 \\

    & Container-Tree & SFT
    & 78.00 & 99.86 & 78.82 & \textbf{100.00}
    & 29.80 & 38.12 & 39.96 & 40.33
    & 27.18 & 3003.6 & 189.37 \\

    & Container-Tree & Scalar GRPO
    & 85.80 & \textbf{99.93} & 92.12 & \textbf{100.00}
    & 29.44 & 39.33 & 40.79 & 38.60
    & 26.83 & 3065.2 & 243.27 \\

    & Container-Tree
    & Scalar GRPO + Centered Visual TFM
    & 97.00 & 99.89
    & 91.49 & \textbf{100.00}
    & 50.26 & 59.81
    & 61.99 & 62.11
    & 48.58 & 2616.6 & 166.02 \\

    \cmidrule(lr){2-14}

    & Container-Tree
    & \textbf{Centered Visual TFM}
    & \textbf{97.20} & 99.69
    & 86.89 & \textbf{100.00}
    & \textbf{56.17} & \textbf{67.30}
    & \textbf{68.06} & \textbf{69.10}
    & \textbf{54.56} & \textbf{2040.4} & \textbf{164.65} \\

    \bottomrule
    \end{tabular}%
    }
    \end{table*}

\setcounter{table}{0}
\begin{table}[t]
\centering
\caption{Comparison with PaperBanana and other baselines on the
292-instance PaperBananaBench, scored by the benchmark's own VLM
rubric. Harness names the generation pipeline wrapped around each
backbone; PaperAvocado-9B optimizes validity and the centered margin alone. A single forward
pass over a compiled vector tree scores above a multi-agent raster
pipeline on every rubric, including the two that reward visual
polish.}
\label{tab:paperbanana_comparison}
\vspace{-2mm}
\renewcommand{\arraystretch}{0.9}
\resizebox{\columnwidth}{!}{%
\begin{tabular}{llccccc}
\toprule
Model & Harness & Faith. & Conc. & Read. & Aesth. & All \\
\midrule
Human & Reference & 50.0 & 50.0 & 50.0 & 50.0 & 50.0 \\
GPT-Img-1.5 & Vanilla & 4.5 & 37.5 & 30.0 & 37.0 & 11.5 \\
Nano-Banana-Pro & Vanilla & 43.0 & 43.5 & 38.5 & 65.5 & 43.2 \\
Nano-Banana-Pro & Few-shot & 41.6 & 49.6 & 37.6 & 60.5 & 41.8 \\
Nano-Banana-Pro & Paper2Any & 6.5 & 44.0 & 20.5 & 40.0 & 8.5 \\
GPT-Img-1.5 & PaperBanana & 16.0 & 65.0 & 33.0 & 56.0 & 19.0 \\
Nano-Banana-Pro & PaperBanana & \underline{45.8} & \underline{80.7} & \underline{51.4} & \underline{72.1} & \underline{60.2} \\
\midrule
\textbf{PaperAvocado-9B} & Single-pass & \textbf{56.4} & \textbf{81.8} & \textbf{61.3} & \textbf{74.6} & \textbf{65.8} \\
\bottomrule
\end{tabular}%
}
\vspace{-3mm}
\end{table}
\setcounter{table}{2}

\begin{figure*}[t!]
\centering
\includegraphics[width=\linewidth]{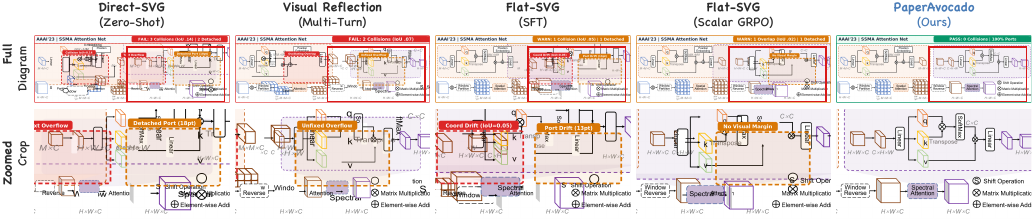}
\vspace{-7mm}
\caption{Qualitative comparison on Text2SVG-Bench across
Direct-SVG, multi-turn Visual Reflection ($k=3$), Flat-SVG SFT,
Flat-SVG Scalar GRPO, and our method. The top row shows complete
diagrams, and the bottom row provides enlarged regions. Highlighted
areas indicate module overlap, text overflow, and detached
connectors.  }
\label{fig:qualitative_main}
\vspace{-3mm}
\end{figure*}

\section{Experiments}

\begin{figure*}[t]
\centering
\includegraphics[width=\linewidth]{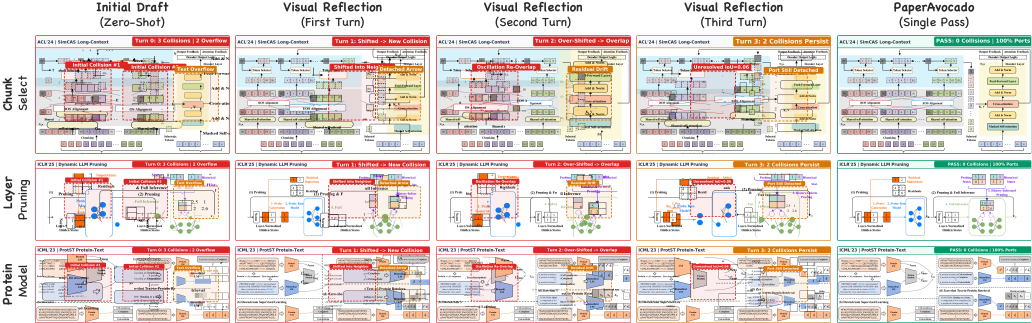}
\vspace{-4mm}
\caption{Multi-turn Visual Reflection against single-pass generation
on three academic methodology diagrams. Reflection corrects some
first-draft layout errors but opens new overlaps and leaves
connectors detached in later rounds, because a critique written about
pixels has to be mapped back onto vector coordinates. A resolved port
reference cannot detach in the first place.}
\label{fig:reflection_progression}
\vspace{-3mm}
\end{figure*}

\begin{figure*}[t]
\centering
\includegraphics[width=\linewidth]{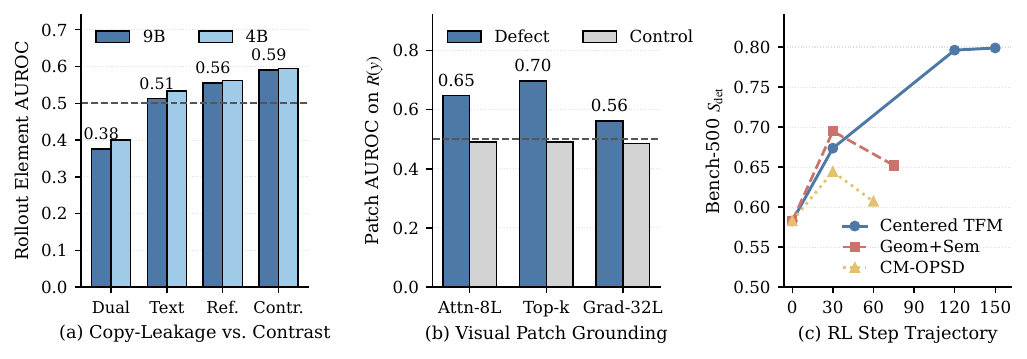}
\vspace{-6mm}
\caption{Credit grounding and RL dynamics. (a) Rollout element AUROC of each teacher, on Qwen3.5-9B and on a 4B backbone we train only for this audit; below 0.5, credit lands on defective elements more than on clean ones. (b) Patch AUROC of attention and gradient saliency on the rendered Flat-SVG rollout, 9B. (c) Text2SVG-Bench $S_{\text{det}}$ across RL steps from the same Container-Tree SFT initialization.}\label{fig:grounding}
\vspace{-3mm}
\end{figure*}

\subsection{Experimental Setup}\label{sec:experiments}

\paragraph{Benchmarks}
We evaluate on two academic diagram suites, both with Qwen3.5-9B. The
first is our 500-instance \textit{Text2SVG-Bench}, held out from
training at the paper level. The second is the 292-instance
PaperBananaBench \citep{zhu2026paperbanana}, which is out of
distribution for our corpus: its diagrams come from a different
collection and carry no ground-truth container labels, so we score it
with the benchmark's own rubric and with structural compliance, without
the semantic-alignment term.

\paragraph{Implementation Details}
Supervised fine-tuning uses LoRA with semantic label tokens weighted
at $w_{\text{text}}=3.0$, followed by WiSE-FT interpolation at
$s=0.65$. Reinforcement learning samples $G=8$ rollouts per prompt
with reward weights $(w_v, w_g, w_s, w_{\text{vis}}) =
(0.20, 0, 0, 0.80)$; the Scalar GRPO + Centered Visual TFM ablation uses
$(0.20, 0.35, 0.15, 0.30)$. The margin temperature is $\tau_M=2.0$, the
advantage floor is $0.05$, and KL regularization uses
$\beta=0.05$ with $c=2.5$. A length penalty applies above $6{,}144$
tokens and generation stops at $8{,}192$. The frozen Qwen3.5-9B judge that
supplies the margin during training is never the judge that scores the
tables.
Table~\ref{tab:settings} lists every hyperparameter and corpus split;
Appendix~\ref{app:protocol} gives the measurement protocol.

\paragraph{Evaluation}
Every generated SVG is compiled in headless Chromium and queried
through DOM \texttt{getBBox()}, giving Render Success Rate (RSR) and
the geometric measurements Non-Overlap, Text Containment, and Port
Attachment. Diagram quality is scored by an untouched Qwen3.8-27B
judge, and on PaperBananaBench by that benchmark's own rubric against
the human reference figure. We also report the aggregate structural compliance
$S_{\text{det}}$, a fixed weighting of render success, the
per-diagram geometric checks, and the loop-free render rate, with
semantic F1 added on Text2SVG-Bench; PaperBananaBench carries no
ground-truth labels, so the term is dropped and the remaining weights
are rescaled (Appendix~\ref{app:protocol}). We first report the main comparison, then isolate the representation,
then the post-training objective, and finally audit credit assignment
itself.

\paragraph{Baselines}
We consider seven baselines; all receive the same methodology text and
caption. (1) Closed-source Direct-SVG: DeepSeek-V4.1-Flash,
Gemini-4-Argon, Claude-Sonnet-5.5, and GPT-5.6-Terra prompted
zero-shot, bounding what a strong general model does without our
representation. (2) Visual Reflection ($k{=}3$): render,
critique the image, rewrite, for three rounds
\citep{shinn2023reflexion}; compared qualitatively in
Figs.~\ref{fig:qualitative_main} and~\ref{fig:reflection_progression}.
(3) Flat-SVG SFT: the same corpus with absolute coordinates, 
separating the representation from the data. 
(4) Flat-SVG Scalar GRPO: verifiable rewards on
the flat representation \citep{shao2024deepseekmath}. 
(5) Container-Tree SFT: our representation, and the
initialization for every post-training run. 
(6) Container-Tree Scalar GRPO: the verifiable-only reward on our
representation, isolating the visual margin. 
(7) Multi-agent PaperBanana \citep{zhu2026paperbanana}: a raster pipeline with
iterative visual critique, compared on its own benchmark and rubric.

\subsection{Main Results}

Table~\ref{tab:main_results} reports Text2SVG-Bench across
representations and training strategies. We observe the following key
findings.

First, the representation fixes connector geometry. Flat-SVG SFT
attaches 2.24\% of its ports, and reinforcement learning on the flat
representation raises this to 83.80\% without closing the gap. Every
Container-Tree row attaches 100.00\%, already at the supervised stage,
because a resolved port reference has no endpoint to get wrong.

Second, the visual margin is what fixes diagram quality, and it works
best with the verifiable terms removed. On the Container-Tree, Scalar
GRPO moves Overall from 27.18 to 26.83, which is no movement at all,
and the same row shows why: Non-Overlap is already 99.86\% and every
port is already attached, so the verifiable reward returns almost the
same number for all eight rollouts of a group and expresses no
preference among them. What they differ in is how they look, which is
the one thing it does not measure. Adding the centered
visual margin on top of those terms reaches 48.58; dropping them and
keeping validity and the margin alone reaches 54.56, with the shortest
outputs of any trained policy at 2{,}040.4 tokens. Once the compiler
guarantees attachment and containment, reward spent on measuring them
again is reward taken from the only term that still separates one
rollout from another.

Third, the gains survive a change of distribution, and they survive it
under someone else's rubric. On PaperBananaBench
(Table~\ref{tab:paperbanana_comparison}) a single pass scores 65.8
Overall against 60.2 for multi-agent PaperBanana, leading all four
component rubrics including Aesthetics, where a raster generator should
have the advantage. On the same benchmark it reaches
$S_{\text{det}} = 0.8750$ at 97.95\% render success, against $0.4760$
and 89.38\% for Flat-SVG SFT and $0.7106$ and 84.93\% for
Container-Tree SFT, and produces the fewest repetition loops of any
Container-Tree policy there, 17 against 82 under the verifiable reward
alone. The Scalar GRPO + Centered Visual TFM ablation trades some of
that quality for geometry it does not need, and records the highest
compliance we measure, $0.9011$ at 98.63\% render success.

Finally, the two mechanisms do different jobs. Flat-SVG Scalar GRPO
optimizes the same verifiable reward without the representation and
reaches 31.56 Overall with 83.80\% Port Attachment; Container-Tree SFT
has the representation without the visual margin and reaches 27.18
with 100.00\% attachment. The Container-Tree trained on the centered
margin reaches 54.56, which also clears the 42.58 of the strongest closed-source zero-shot baseline while attaching
every port against its 65.2\%. Fig.~\ref{fig:qualitative_main} shows
where the difference is visible: the flat baselines fail inside the
enlarged regions, in overlaps and detached arrowheads, rather than in
the silhouette of the diagram.

\subsection{Ablation Studies}

\paragraph{Hierarchical Representation}
Table~\ref{tab:abl_rep_sft} in the supplementary material first holds
the corpus fixed at 1,865 diagrams and varies only the coordinate
representation on Qwen3.5-9B. Flat SVG with global coordinates reaches
84.00\% RSR and 9.00 Overall and attaches none of its ports.
Quantizing to a global integer grid raises Port Attachment to
78.35\% and Overall to 18.30 but drops RSR to 60.00\%, because a
quantized canvas makes more programs compile to something degenerate.
Nested containers without ports bring RSR back to 76.00\% and lift
Overall to 25.42, with Port Attachment still at 39.61\%. On the full
corpus, adding symbolic ports takes Port Attachment from the 2.24\% of
Flat-SVG SFT to 100.00\% at the supervised stage, and Overall from
17.31 to 27.18. The two mechanisms are complementary: containers
protect module interiors, and ports remove connector endpoints from
the prediction problem altogether. Table~\ref{tab:abl_rep_sft} also
reports the text-weighting and WiSE-FT terms of the supervised
initialization.

\paragraph{Complexity Scaling}
Fig.~\ref{fig:complexity_scaling} in the supplementary material
stratifies the benchmark by reference token length. Flat-SVG SFT scores 12.41, 19.08, and 18.41
Overall on the under-2K, 2K--4K, and over-4K buckets, and its
Non-Overlap falls to 99.10\% on the longest diagrams.
PaperAvocado-9B raises Overall to 44.48, 58.38, and 56.75 across the
same buckets, and Scalar GRPO + Centered Visual TFM to 46.72, 51.08, and 48.20;
both hold Non-Overlap above 99.5\% throughout, where flat decoding
loses it on the longest diagrams. The same figure breaks this down by
category: both policies lead Flat-SVG SFT on Model Architecture
(59.56 and 50.12 against 12.45), Workflow (58.55 and 53.70 against
22.65), System (47.43 and 49.71 against 15.25), and Taxonomy (40.73
and 35.95 against 15.44). Taxonomy remains the weakest category for
both, which is where a diagram's meaning depends least on its
geometry. Table~\ref{tab:complexity_breakdown} has the full numbers.

\begin{table}[t]
\centering
\caption{Ablation of post-training objectives on Text2SVG-Bench, all
from the same Container-Tree SFT initialization with Qwen3.5-9B. The
two controls show that an uncentered judge and a mismatched reference
are both worth approximately nothing; centering the margin within the
sampled group is what carries the gain.}
\label{tab:rlsd_ablation}
\small
\setlength{\tabcolsep}{10pt}
\resizebox{\columnwidth}{!}{%
\begin{tabular}{lccc}
\toprule
Post-Training Objective & No-Ovl $\uparrow$ & Port $\uparrow$ & All $\uparrow$ \\
\midrule
Container-Tree SFT only & 99.86 & 100.00 & 27.18 \\
\quad + Scalar GRPO & 99.93 & 100.00 & 26.83 \\
\quad + Uncentered Ask-LLM & \textbf{99.99} & 100.00 & 29.20 \\
\quad + Shuffled-Ref placebo & 99.98 & 100.00 & 27.06 \\
\quad + Privileged-Text OPSD & 99.95 & 100.00 & 26.17 \\
\quad + Mult.\ Step-OPSD & 99.77 & 100.00 & 28.18 \\
\quad + Ref-Only visual OPSD & 99.93 & 100.00 & 30.43 \\
\quad + Anti-Copy OPSD & 99.70 & 100.00 & 30.35 \\
\quad + Scalar GRPO + Centered Visual TFM & 99.89 & 100.00 & \underline{48.58} \\
\midrule
\textbf{Centered Visual TFM} & 99.69 & 100.00 & \textbf{54.56} \\
\bottomrule
\end{tabular}%
}
\vspace{-3mm}
\end{table}

\paragraph{Post-Training Objectives}
Table~\ref{tab:rlsd_ablation} compares objectives from the same
Container-Tree SFT initialization at 27.18 Overall. Two controls
bound what a judge can contribute by itself. Scoring with an
uncentered Ask-LLM Yes probability \citep{sachdeva2024askllm} gives
29.20, and a shuffled-reference placebo, where the judge compares each
rollout against a diagram from a different prompt, gives 27.06 --
indistinguishable from the verifiable-only run. A judge is therefore
worth nothing here unless it sees the right reference and unless its
affirmation bias is removed. Token-level self-distillation does
better than either control but not better than centering:
Privileged-Text OPSD reaches 26.17, Multiplicative Step-OPSD 28.18,
Reference-Only visual OPSD 30.43, and Anti-Copy Contrastive OPSD
30.35. Subtracting the within-group trimmed mean takes the same
initialization to 48.58, 18 points above the strongest token-level
alternative, and to 54.56 once the geometric and semantic terms are dropped. An independent blind cross-family judge places both of
our policies above every OPSD variant, at 19.63 and 22.90 against a
best of 13.35. Table~\ref{tab:abl_vis} adds both judges and the full compliance score, and
Fig.~\ref{fig:grounding}(c) and Table~\ref{tab:sens_w1b} the optimization horizon.

\paragraph{Why token-level credit fails}
\label{sec:analysis}
Token-level self-distillation has strictly more information than a
sequence margin, so its 18-point loss needs explaining. We audited
credit localization offline on 25 rollout-defect diagrams and 12 Flat-SVG
and 11 Container-Tree counterfactuals. On explicit-coordinate rollouts a naive
dual-image teacher inverts below chance at 0.3755 element-level
AUROC (Fig.~\ref{fig:grounding}(a)), assigning 0.1573 raw credit to defective elements against
0.0837 to clean ones: it rewards the tokens that drew the defect it
was asked to score. The truncation in Eq.~(\ref{eq:anticopy}) removes
the inversion and restores AUROC to 0.5904. That repair is real and
it is not enough. Moving to the Container-Tree, attention and
gradient saliency (Fig.~\ref{fig:grounding}(b)) agree at only 0.2289 Spearman, down from 0.4521,
and token-level AUROC reaches 0.5031, which is chance. The token sits
in a symbolic tree; the defect sits in a rasterization many
deterministic compiler steps away. A sequence margin asks instead
whether one diagram is better than another, which the judge can
answer, and spends no accuracy locating the answer.
Table~\ref{tab:grounding_full} gives the full audit, including a
sweep that rules out under-adaptation of the teacher.

\section{Conclusion}

In this study, we propose PaperAvocado, which generates editable
academic methodology diagrams from text in a single pass. A
Port-Contracted Container-Tree keeps each module's geometry in its own
viewport and hands connector endpoints to a deterministic compiler, so
a resolved port cannot detach and a local mismeasurement leaves its
siblings in place, reaching the canvas only through its ancestors'
viewport scales.
With geometry settled by construction, post-training is aimed at what
a browser cannot report: the Centered Visual True-False Margin reads a
frozen judge's Yes-minus-No margin and subtracts the sampled group's
trimmed mean, removing the judge's affirmation bias without any
test-time refinement. Our experiments show that the representation
resolves connector attachment, that the centered margin moves diagram
quality, and that the margin works best once the verifiable terms it
would otherwise compete with are removed.

\paragraph{Limitation}
We adopted a sequence-level signal because token-level credit does not
survive the move to a symbolic layout tree, where attention and
gradient saliency agree at only 0.2289 Spearman. Our reward can say
that one diagram reads better than another, but not which container
caused the difference; closing that calls for patch-to-DSL alignment
pretraining rather than a better reward. The compiler also lays modules
on axis-aligned tracks, so a radial arrangement is outside what the
representation expresses.

{
    \small
\bibliographystyle{ieeenat_fullname}
    \bibliography{main}

@article{zhu2026paperbanana,
  author = {Dawei Zhu and Rui Meng and Yale Song and Xiyu Wei and Sujian Li and Tomas Pfister and Jinsung Yoon},
  title = {{PaperBanana}: Automating Academic Illustration for {AI} Scientists},
  journal = {arXiv preprint arXiv:2601.23265},
  year = {2026},
  eprint = {2601.23265},
  archivePrefix = {arXiv}
}

@article{liu2026figtree,
  author = {Yepeng Liu and Dasen Dai and Chengzhi Liu and Yiren Song and Hai Ci and Yu Zhang and Qi Zhang and Mike Zheng Shou and Xin Eric Wang and Yuheng Bu},
  title = {Figures as Programs: Recursive Generation of Editable Scientific Figures},
  journal = {arXiv preprint arXiv:2609.01006},
  year = {2026}
}

@article{wang2026introsvg,
  author = {Feiyu Wang and Jiayuan Yang and Zhiyuan Zhao and {Da} Zhang and Bingyu Li and Peng Liu and Junyu Gao},
  title = {{IntroSVG}: Learning from Rendering Feedback for Text-to-{SVG} Generation via an Introspective Generator--Critic Framework},
  journal = {arXiv preprint arXiv:2603.09312},
  year = {2026},
  eprint = {2603.09312},
  archivePrefix = {arXiv}
}

@article{yang2026rlsd,
  author = {Chenxu Yang and Chuanyu Qin and Qingyi Si and Minghui Chen and Naibin Gu and Dingyu Yao and Zheng Lin and Weiping Wang and Jiaqi Wang and Nan Duan},
  title = {Self-Distilled {RLVR}},
  journal = {arXiv preprint arXiv:2604.03128},
  year = {2026},
  eprint = {2604.03128},
  archivePrefix = {arXiv}
}

@article{zhao2026opsd,
  author = {Siyan Zhao and Zhihui Xie and Mengchen Liu and Jing Huang and Guan Pang and Feiyu Chen and Aditya Grover},
  title = {Self-Distilled Reasoner: On-Policy Self-Distillation for Large Language Models},
  journal = {arXiv preprint arXiv:2601.18734},
  year = {2026}
}

@article{hubotter2026sdpo,
  author = {Jonas H{\"u}botter and Frederike L{\"u}beck and Lejs Behric and Anton Baumann and Marco Bagatella and Daniel Marta and Ido Hakimi and Idan Shenfeld and Thomas {Kleine Buening} and Carlos Guestrin and Andreas Krause},
  title = {Reinforcement Learning via Self-Distillation},
  journal = {arXiv preprint arXiv:2601.20802},
  year = {2026},
  eprint = {2601.20802},
  archivePrefix = {arXiv}
}

@article{lin2026autofigureedit,
  author = {Zhen Lin and Qiujie Xie and Minjun Zhu and Shichen Li and Qiyao Sun and Enhao Gu and Yiran Ding and Ke Sun and Fang Guo and Panzhong Lu and Zhiyuan Ning and Yixuan Weng and Yue Zhang},
  title = {{AutoFigure-Edit}: Generating Editable Scientific Illustration},
  journal = {arXiv preprint arXiv:2603.06674},
  year = {2026},
  eprint = {2603.06674},
  archivePrefix = {arXiv}
}

@article{zhao2026crafter,
  author = {Haozhe Zhao and Shuzheng Si and Zhenhailong Wang and Zheng Wang and Liang Chen and Xiaotong Li and Zhixiang Liang and Maosong Sun and Minjia Zhang},
  title = {{CRAFTER}: A Multi-Agent Harness for Editable Scientific Figure Generation from Diverse Inputs},
  journal = {arXiv preprint arXiv:2605.30611},
  year = {2026},
  eprint = {2605.30611},
  archivePrefix = {arXiv}
}

@inproceedings{yang2025omnisvg,
  author = {Yiying Yang and Wei Cheng and Sijin Chen and Xianfang Zeng and Fukun Yin and Jiaxu Zhang and Liao Wang and Gang Yu and Xingjun Ma and Yu-Gang Jiang},
  title = {{OmniSVG}: A Unified Scalable Vector Graphics Generation Model},
  booktitle = {Advances in Neural Information Processing Systems (NeurIPS)},
  year = {2025}
}

@article{wu2026paperbananainteract,
  author = {Xueqing Wu and Ashwin Balasubramanian and Bingxuan Li and Dawei Zhu and Kai-Wei Chang and Yale Song and Yiwen Song and Rui Meng and Tomas Pfister and Nanyun Peng},
  title = {{PaperBanana-Interact}: Scientific Diagram Refinement with Multi-Turn Human Feedback},
  journal = {arXiv preprint arXiv:2608.30241},
  year = {2026}
}

@article{xing2025reasonsvg,
  author = {Ximing Xing and Ziteng Xue and Yandong Guan and Jing Zhang and Dong Xu and Qian Yu},
  title = {{Reason-SVG}: Enhancing Structured Reasoning for Vector Graphics Generation with Reinforcement Learning},
  journal = {arXiv preprint arXiv:2505.24499},
  year = {2025}
}

@article{wang2026ctrls,
  author = {Haomin Wang and Qi Wei and Qianli Ma and Shengyuan Ding and Jinhui Yin and Kai Chen and Hongjie Zhang},
  title = {Reliable Reasoning in {SVG-LLMs} via Multi-Task Multi-Reward Reinforcement Learning},
  journal = {arXiv preprint arXiv:2603.16189},
  year = {2026},
  eprint = {2603.16189},
  archivePrefix = {arXiv}
}

@article{huang2026scifig,
  author = {Siyuan Huang and Yifan Zhou and Yutong Gao and Zi Yin and Juyang Bai and Xinxin Liu and Rama Chellappa and Chun Pong Lau and Cheng Peng and Sayan Nag and Shraman Pramanick},
  title = {{SciFig}: Towards Automating Editable Figure Generation for Scientific Papers},
  journal = {arXiv preprint arXiv:2601.04390},
  year = {2026},
  eprint = {2601.04390},
  archivePrefix = {arXiv}
}

@inproceedings{rodriguez2025starvector,
  author = {Juan A. Rodriguez and Abhay Puri and Shubham Agarwal and Issam H. Laradji and Pau Rodriguez and Sai Rajeswar and David Vazquez and Christopher Pal and Marco Pedersoli},
  title = {{StarVector}: Generating Scalable Vector Graphics Code from Images and Text},
  booktitle = {Proceedings of the IEEE/CVF Conference on Computer Vision and Pattern Recognition (CVPR)},
  pages = {16175--16186},
  year = {2025}
}

@inproceedings{chen2025svgenius,
  author = {Siqi Chen and Xinyu Dong and Haolei Xu and Xingyu Wu and Fei Tang and Hang Zhang and Yuchen Yan and Linjuan Wu and Wenqi Zhang and Guiyang Hou and Yongliang Shen and Weiming Lu and Yueting Zhuang},
  title = {{SVGenius}: Benchmarking {LLMs} in {SVG} Understanding, Editing and Generation},
  booktitle = {Proceedings of the 33rd ACM International Conference on Multimedia},
  pages = {13289--13296},
  year = {2025}
}

@article{wang2026svgeval,
  author = {Yiming Wang and Ye Chen and Hanqi Chen and Bingbing Ni},
  title = {{SVGEval}: A Vision-Grounded Framework for Perceptual-Quality Benchmarking and Evaluation in Text-to-{SVG} Generation},
  journal = {arXiv preprint arXiv:2608.01977},
  year = {2026},
  eprint = {2608.01977},
  archivePrefix = {arXiv}
}

@inproceedings{belouadi2024automatikz,
  author = {Jonas Belouadi and Anne Lauscher and Steffen Eger},
  title = {{AutomaTikZ}: Text-Guided Synthesis of Scientific Vector Graphics with {TikZ}},
  booktitle = {International Conference on Learning Representations (ICLR)},
  year = {2024}
}

@inproceedings{belouadi2024detikzify,
  author = {Jonas Belouadi and Simone Paolo Ponzetto and Steffen Eger},
  title = {{DeTikZify}: Synthesizing Graphics Programs for Scientific Figures and Sketches with {TikZ}},
  booktitle = {Advances in Neural Information Processing Systems (NeurIPS)},
  year = {2024}
}

@inproceedings{belouadi2025tikzero,
  author = {Jonas Belouadi and Eddy Ilg and Margret Keuper and Hideki Tanaka and Masao Utiyama and Raj Dabre and Steffen Eger and Simone Paolo Ponzetto},
  title = {{TikZero}: Zero-Shot Text-Guided Graphics Program Synthesis},
  booktitle = {Proceedings of the IEEE/CVF International Conference on Computer Vision (ICCV)},
  pages = {17793--17806},
  year = {2025}
}

@inproceedings{wu2025chat2svg,
  author = {Ronghuan Wu and Wanchao Su and Jing Liao},
  title = {{Chat2SVG}: Vector Graphics Generation with Large Language Models and Image Diffusion Models},
  booktitle = {Proceedings of the IEEE/CVF Conference on Computer Vision and Pattern Recognition (CVPR)},
  pages = {23690--23700},
  year = {2025}
}

@inproceedings{jain2023vectorfusion,
  author = {Ajay Jain and Amber Xie and Pieter Abbeel},
  title = {{VectorFusion}: Text-to-{SVG} by Abstracting Pixel-Based Diffusion Models},
  booktitle = {Proceedings of the IEEE/CVF Conference on Computer Vision and Pattern Recognition (CVPR)},
  pages = {1911--1920},
  year = {2023}
}

@inproceedings{frans2022clipdraw,
  author = {Kevin Frans and Lisa Soros and Olaf Witkowski},
  title = {{CLIPDraw}: Exploring Text-to-Drawing Synthesis through Language-Image Encoders},
  booktitle = {Advances in Neural Information Processing Systems (NeurIPS)},
  volume = {35},
  pages = {5207--5218},
  year = {2022}
}

@article{vinker2022clipasso,
  author = {Yael Vinker and Ehsan Pajouheshgar and Jessica Y. Bo and Roman Christian Bachmann and Amit Haim Bermano and Daniel Cohen-Or and Amir Zamir and Ariel Shamir},
  title = {{CLIPasso}: Semantically-Aware Object Sketching},
  journal = {ACM Transactions on Graphics (TOG)},
  volume = {41},
  number = {4},
  pages = {1--11},
  year = {2022}
}

@article{li2020diffvg,
  author = {Tzu-Mao Li and Michal Luk{\'a}{\v{c}} and Micha{\"e}l Gharbi and Jonathan Ragan-Kelley},
  title = {Differentiable Vector Graphics Rasterization for Editing and Learning},
  journal = {ACM Transactions on Graphics (TOG)},
  volume = {39},
  number = {6},
  pages = {1--15},
  year = {2020}
}

@inproceedings{carlier2020deepsvg,
  author = {Alexandre Carlier and Martin Danelljan and Alexandre Alahi and Radu Timofte},
  title = {{DeepSVG}: A Hierarchical Generative Network for Vector Graphics Animation},
  booktitle = {Advances in Neural Information Processing Systems (NeurIPS)},
  volume = {33},
  pages = {16351--16361},
  year = {2020}
}

@inproceedings{lopes2019svgvae,
  author = {Raphael Gontijo Lopes and David Ha and Douglas Eck and Jonathon Shlens},
  title = {A Learned Representation for Scalable Vector Graphics},
  booktitle = {Proceedings of the IEEE/CVF International Conference on Computer Vision (ICCV)},
  pages = {7930--7939},
  year = {2019}
}

@inproceedings{reddy2021im2vec,
  author = {Pradyumna Reddy and Michael Gharbi and Michal Lukac and Niloy J. Mitra},
  title = {{Im2Vec}: Synthesizing Vector Graphics without Vector Supervision},
  booktitle = {Proceedings of the IEEE/CVF Conference on Computer Vision and Pattern Recognition (CVPR)},
  pages = {7342--7351},
  year = {2021}
}

@inproceedings{chen2025svgthinker,
  author = {Hanqi Chen and Zhongyin Zhao and Ye Chen and Zhujin Liang and Bingbing Ni},
  title = {{SVGThinker}: Instruction-Aligned and Reasoning-Driven Text-to-{SVG} Generation},
  booktitle = {Proceedings of the 33rd ACM International Conference on Multimedia},
  pages = {11004--11012},
  year = {2025}
}

@article{chen2024svgbuilder,
  author = {Zehao Chen and Rong Pan},
  title = {{SVGBuilder}: Component-Based Colored {SVG} Generation with Text-Guided Autoregressive Transformers},
  journal = {arXiv preprint arXiv:2412.10488},
  year = {2024},
  eprint = {2412.10488},
  archivePrefix = {arXiv}
}

@inproceedings{li2025unisvg,
  author = {Jinke Li and Jiarui Yu and Chenxing Wei and Hande Dong and Qiang Lin and Liangjing Yang and Zhicai Wang and Yanbin Hao},
  title = {{UniSVG}: A Unified Dataset for Vector Graphic Understanding and Generation with Multimodal Large Language Models},
  booktitle = {Proceedings of the 33rd ACM International Conference on Multimedia},
  pages = {13156--13163},
  year = {2025}
}

@inproceedings{nishina2024svgeditbench,
  author = {Kunato Nishina and Yusuke Matsui},
  title = {{SVGEditBench}: A Benchmark Dataset for Quantitative Assessment of {LLM}'s {SVG} Editing Capabilities},
  booktitle = {Proceedings of the IEEE/CVF Conference on Computer Vision and Pattern Recognition (CVPR)},
  pages = {8142--8147},
  year = {2024}
}

@article{nishina2025svgeditbench2,
  author = {Kunato Nishina and Yusuke Matsui},
  title = {{SVGEditBench} {V2}: A Benchmark for Instruction-Based {SVG} Editing},
  journal = {arXiv preprint arXiv:2502.19453},
  year = {2025},
  eprint = {2502.19453},
  archivePrefix = {arXiv}
}

@article{zhu2026autofigure,
  author = {Minjun Zhu and Zhen Lin and Yixuan Weng and Panzhong Lu and Qiujie Xie and Yifan Wei and Sifan Liu and Qiyao Sun and Yue Zhang},
  title = {{AutoFigure}: Generating and Refining Publication-Ready Scientific Illustrations},
  journal = {arXiv preprint arXiv:2602.03828},
  year = {2026},
  eprint = {2602.03828},
  archivePrefix = {arXiv}
}

@article{sun2025pixels2paths,
  author = {Jing Sun and Fang Zhang and Yuxuan Feng and Chen Li and Zhaoyang Li and Jun Ai and Yichen Chang and Yutong Dai and Kai Zhang},
  title = {From Pixels to Paths: A Multi-Agent Framework for Editable Scientific Illustration},
  journal = {arXiv preprint arXiv:2510.27452},
  year = {2025},
  eprint = {2510.27452},
  archivePrefix = {arXiv}
}

@article{chang2025sridbench,
  author = {Yichen Chang and Yuxuan Feng and Jing Sun and Jun Ai and Chen Li and S. Kevin Zhou and Kai Zhang},
  title = {{SRIDBench}: Benchmark of Scientific Research Illustration Drawing of Image Generation Model},
  journal = {arXiv preprint arXiv:2505.22126},
  year = {2025},
  eprint = {2505.22126},
  archivePrefix = {arXiv}
}

@article{liang2025diagrameval,
  author = {Chen Liang and Jiaxuan You},
  title = {{DiagramEval}: Evaluating {LLM}-Generated Diagrams via Graphs},
  journal = {arXiv preprint arXiv:2510.25761},
  year = {2025},
  eprint = {2510.25761},
  archivePrefix = {arXiv}
}

@article{rodriguez2023figgen,
  author = {Juan A. Rodriguez and David Vazquez and Issam Laradji and Marco Pedersoli and Pau Rodriguez},
  title = {{FigGen}: Text to Scientific Figure Generation},
  journal = {arXiv preprint arXiv:2306.00800},
  year = {2023},
  eprint = {2306.00800},
  archivePrefix = {arXiv}
}

@inproceedings{zheng2025pptagent,
  author = {Hao Zheng and Xinyan Guan and Hao Kong and Wenkai Zhang and Jia Zheng and Weixiang Zhou and Hongyu Lin and Yaojie Lu and Xianpei Han and {Le} Sun},
  title = {{PPTAgent}: Generating and Evaluating Presentations Beyond Text-to-Slides},
  booktitle = {Proceedings of the Conference on Empirical Methods in Natural Language Processing (EMNLP)},
  pages = {14402--14418},
  year = {2025}
}

@article{pang2025paper2poster,
  author = {Wei Pang and Kevin Qinghong Lin and Xiangru Jian and Xi He and Philip Torr},
  title = {{Paper2Poster}: Towards Multimodal Poster Automation from Scientific Papers},
  journal = {arXiv preprint arXiv:2505.21497},
  year = {2025},
  eprint = {2505.21497},
  archivePrefix = {arXiv}
}

@article{goswami2025plotgen,
  author = {Kanika Goswami and Puneet Mathur and Ryan Rossi and Franck Dernoncourt},
  title = {{PlotGen}: Multi-Agent {LLM}-Based Scientific Data Visualization via Multimodal Feedback},
  journal = {arXiv preprint arXiv:2502.00988},
  year = {2025},
  eprint = {2502.00988},
  archivePrefix = {arXiv}
}

@inproceedings{dibia2023lida,
  author = {Victor Dibia},
  title = {{LIDA}: A Tool for Automatic Generation of Grammar-Agnostic Visualizations and Infographics Using Large Language Models},
  booktitle = {Proceedings of the 61st Annual Meeting of the Association for Computational Linguistics (Volume 3: System Demonstrations)},
  pages = {113--126},
  year = {2023}
}

@inproceedings{agarwal2024onpolicy,
  author = {Rishabh Agarwal and Nino Vieillard and Yongchao Zhou and Piotr Stanczyk and Sabela Ramos Garea and Matthieu Geist and Olivier Bachem},
  title = {On-Policy Distillation of Language Models: Learning from Self-Generated Mistakes},
  booktitle = {International Conference on Learning Representations (ICLR)},
  year = {2024}
}

@article{shao2024deepseekmath,
  author = {Zhihong Shao and Peiyi Wang and Qihao Zhu and Runxin Xu and Junxiao Song and Xiao Bi and Haowei Zhang and Mingchuan Zhang and Y. K. Li and Y. Wu and Daya Guo},
  title = {{DeepSeekMath}: Pushing the Limits of Mathematical Reasoning in Open Language Models},
  journal = {arXiv preprint arXiv:2402.03300},
  year = {2024},
  eprint = {2402.03300},
  archivePrefix = {arXiv}
}

@inproceedings{rafailov2023dpo,
  author = {Rafael Rafailov and Archit Sharma and Eric Mitchell and Stefano Ermon and Christopher D. Manning and Chelsea Finn},
  title = {Direct Preference Optimization: Your Language Model is Secretly a Reward Model},
  booktitle = {Advances in Neural Information Processing Systems (NeurIPS)},
  volume = {36},
  pages = {53728--53741},
  year = {2023}
}

@inproceedings{shinn2023reflexion,
  author = {Noah Shinn and Federico Cassano and Edward Berman and Ashwin Gopinath and Karthik Narasimhan and Shunyu Yao},
  title = {Reflexion: Language Agents with Verbal Reinforcement Learning},
  booktitle = {Advances in Neural Information Processing Systems (NeurIPS)},
  volume = {36},
  pages = {8634--8652},
  year = {2023}
}

@article{snell2024scaling,
  author = {Charlie Snell and Jaehoon Lee and Kelvin Xu and Aviral Kumar},
  title = {Scaling {LLM} Test-Time Compute Optimally Can Be More Effective than Scaling Model Parameters},
  journal = {arXiv preprint arXiv:2408.03314},
  year = {2024},
  eprint = {2408.03314},
  archivePrefix = {arXiv}
}

@inproceedings{gu2024minillm,
  author = {Yuxian Gu and Li Dong and Furu Wei and Minlie Huang},
  title = {{MiniLLM}: Knowledge Distillation of Large Language Models},
  booktitle = {International Conference on Learning Representations (ICLR)},
  year = {2024}
}

@article{schulman2017ppo,
  author = {John Schulman and Filip Wolski and Prafulla Dhariwal and Alec Radford and Oleg Klimov},
  title = {Proximal Policy Optimization Algorithms},
  journal = {arXiv preprint arXiv:1707.06347},
  year = {2017},
  eprint = {1707.06347},
  archivePrefix = {arXiv}
}

@inproceedings{hu2022lora,
  author = {Edward J. Hu and Yelong Shen and Phillip Wallis and Zeyuan Allen-Zhu and Yuanzhi Li and Shean Wang and Lu Wang and Weizhu Chen},
  title = {{LoRA}: Low-Rank Adaptation of Large Language Models},
  booktitle = {International Conference on Learning Representations},
  year = {2022}
}

@article{liu2025drgrpo,
  author = {Zichen Liu and Changyu Chen and Wenjun Li and Penghui Qi and Tianyu Pang and Chao Du and Wee Sun Lee and Min Lin},
  title = {Understanding {R1-Zero}-Like Training: A Critical Perspective},
  journal = {arXiv preprint arXiv:2503.20783},
  year = {2025},
  eprint = {2503.20783},
  archivePrefix = {arXiv}
}

@article{sachdeva2024askllm,
  author = {Noveen Sachdeva and Benjamin Coleman and Wang-Cheng Kang and Jianmo Ni and Lichan Hong and Ed H. Chi and James Caverlee and Julian McAuley and Derek Zhiyuan Cheng},
  title = {How to Train Data-Efficient {LLMs}},
  journal = {arXiv preprint arXiv:2402.09668},
  year = {2024},
  eprint = {2402.09668},
  archivePrefix = {arXiv}
}

@inproceedings{wortsman2022wiseft,
  author = {Mitchell Wortsman and Gabriel Ilharco and Jong Wook Kim and Mike Li and Simon Kornblith and Rebecca Roelofs and Raphael {Gontijo Lopes} and Hannaneh Hajishirzi and Ali Farhadi and Hongseok Namkoong and Ludwig Schmidt},
  title = {Robust Fine-Tuning of Zero-Shot Models},
  booktitle = {Proceedings of the IEEE/CVF Conference on Computer Vision and Pattern Recognition (CVPR)},
  pages = {7949--7961},
  year = {2022},
  doi = {10.1109/CVPR52688.2022.00780}
}

@inproceedings{yu2025dapo,
  author = {Qiying Yu and Zheng Zhang and Ruofei Zhu and Yufeng Yuan and Xiaochen Zuo and Yu Yue and Weinan Dai and Tiantian Fan and Gaohong Liu and Juncai Liu and Lingjun Liu and Xin Liu and Haibin Lin and Zhiqi Lin and Bole Ma and Guangming Sheng and Yuxuan Tong and Chi Zhang and Mofan Zhang and Ru Zhang and Wang Zhang and Hang Zhu and Jinhua Zhu and Jiaze Chen and Jiangjie Chen and Chengyi Wang and Hongli Yu and Yuxuan Song and Xiangpeng Wei and Hao Zhou and Jingjing Liu and Wei-Ying Ma and Ya-Qin Zhang and Lin Yan and Yonghui Wu and Mingxuan Wang},
  title = {{DAPO}: An Open-Source {LLM} Reinforcement Learning System at Scale},
  booktitle = {Advances in Neural Information Processing Systems},
  volume = {38},
  pages = {125532--125554},
  year = {2025},
  doi = {10.52202/085713-3775}
}

@inproceedings{zhang2026stepopsd,
  author = {Yanfei Zhang and Xu Lin and Chenglin Wu},
  title = {{StepOPSD}: Step-Aware Online Preference Self-Distillation for Agent Reinforcement Learning},
  booktitle = {Findings of the Association for Computational Linguistics: EMNLP 2026},
  pages = {4380--4390},
  year = {2026},
  doi = {10.18653/2026.findings-emnlp.209}
}
    \section*{LLM Usage Statement}
ChatGPT and Codex were used during this work for language editing, restructuring and drafting the manuscript, and generating and debugging code. We did not use generative AI tools to produce experimental data (outside the documented synthetic diagram redraws and VLM judge evaluations) or to make final scientific decisions; disclosure categories not relevant to this work are not applicable. AI-assisted code was reviewed, tested, and validated against its intended computations and the experimental outputs, and AI-assisted text was reviewed and revised by the authors, who checked all reported numbers against the underlying experimental outputs. We take responsibility for the final content of this work, including the text, claims, code, and other artifacts produced with the help of generative AI.

}

\newpage
\appendix
\section{Mechanisms}
\label{ts:appendix-start}
\label{app:proofs}

This section explains, in words, the three mechanisms the main text
relies on. All three follow from how the representation and the reward
are built, so we argue them rather than measure them.

\paragraph{Drift truncation}
When a decoder emits absolute canvas positions, each position is
written conditioned on everything written before it, so a small error
at one step is carried into every step that follows. The deviation at
the end of the sequence therefore grows roughly in proportion to how
many coordinates were emitted. For a connector that has to land within
a few pixels of a module boundary, a long enough diagram will always
admit a detached arrow; once the accumulated error exceeds the gap
between two modules, their boxes collide. Both failures get worse as
diagrams get bigger, which is the trend the complexity buckets in
Table~\ref{tab:complexity_breakdown} show for the flat baseline.

The Container-Tree changes two things about this. A container holds its
children in its own viewport, and the children of a different container
are placed in a different viewport, so the two sets of coordinates never
enter the same arithmetic: an error inside one container cannot move its
siblings at all. An error that does travel upward travels by being
rescaled into each ancestor's viewport in turn, and each of those
rescalings shrinks it, because a child always occupies less than the
whole of its parent. Deviation thus decays with tree depth instead of
accumulating with sequence length.

Connector attachment is better than attenuated; it is exact. A port
reference names a module and one of its five anchors, and the compiler
looks up where that anchor ended up \emph{after} laying the module
out. The endpoint is
read off the finished geometry rather than predicted next to it, so
there is no error left to bound. This is why every Container-Tree row
in Table~\ref{tab:main_results} attaches all of its ports already at
the supervised stage, before any reinforcement learning.

\paragraph{Group centering}
The margin we read from the frozen judge mixes two things that we want
to keep apart: how willing the judge is to answer Yes on this
particular prompt, and how good this particular diagram is. The first
part depends on the prompt, the reference image, and the judge's own
pretrained habits. The important property is that it is identical for
every rollout in a group, because all eight rollouts are scored under
the same prompt against the same reference. Subtracting any statistic
computed within the group therefore removes it completely, and what
remains is only the comparison between the rollouts. An uncentered
score keeps that term, which is why it behaves like prompt noise in
Table~\ref{tab:abl_vis}: a prompt the judge likes contributes a
large reward to every rollout equally, and a prompt it dislikes
contributes a small one, in neither case telling the policy anything.

Centering also keeps the reward in its sensitive range. A saturated
margin sits far out on the tail of the squashing function, where large
differences between rollouts are compressed into almost nothing;
after subtraction, typical rollouts sit near the middle of that
function, where the same differences are resolved. We subtract a
trimmed mean rather than a plain mean because one degenerate rollout
can take an extreme margin, and under a plain mean it would shift the
baseline for the whole group and flip the sign of the advantage for
rollouts it has nothing to do with. Trimming two values from each side
of a group of eight bounds how far any single rollout can move that
baseline, at the price of discarding those comparisons.

\paragraph{Reverse-reading the render}
The token-level alternative scores each student token with a teacher
that is shown more than the student was. When that teacher is shown
the rendered rollout along with the reference, the quantity that drives
its credit is how much its confidence in a token rises once the render
is visible. That rise is the whole problem. The render rasterizes the
finished rollout, so every defect in the picture is already visible
when the teacher reaches the token that caused it. On a token that
disagrees with the reference, a teacher given only the reference
assigns low probability, as it should; a teacher that can also see the
defect drawn on the canvas recognizes the token as consistent with the
picture and raises its probability instead. Credit then flows toward
exactly the tokens that produced the defect, which is the inversion the
audit measures. Truncating the rise at zero keeps the case where seeing
the render lowers the teacher's confidence, which is genuine visual
disagreement, and discards the case where it raises it. That repairs
the sign of the credit but not its location, and the pointing
diagnostics in Appendix~\ref{app:grounding} are where the
remaining problem shows up.

\section{Implementation Details}

\label{app:grammar}

\paragraph{The language}
A Container-Tree program (\texttt{<diagram>}) describes a diagram as a typed tree rather
than as a flat list of global coordinates. At the root, attributes fix the canvas
dimensions ($w, h$), while nested \texttt{<container>} groups organize space
into local viewports. Each container carries a unique
identifier, a parent-relative integer viewport \texttt{box} in $\{0,\dots,1000\}^4$, optional border and fill styling,
and a layout mode chosen from \texttt{horizontal},
\texttt{vertical}, or \texttt{grid} (with a declared column count).
Nesting containers splits a multi-stage pipeline,
a set of parallel branches, or a loss block into separate local coordinate frames.

Inside a group, leaf \texttt{<node>} elements each declare an identifier, a shape primitive
(\texttt{rect}, \texttt{ellipse}, \texttt{diamond}, \texttt{cylinder}, or \texttt{parallelogram}), a parent-relative
integer \texttt{box} in $\{0,\dots,1000\}^4$, styling keys, and label text. Connectors live in a
single top-level \texttt{<edge>} list and carry no polyline coordinates at all:
an edge names its source and target (\texttt{src}, \texttt{dst}) with symbolic ports (\texttt{N|S|E|W|C}), its connector kind
(\texttt{arrow}, \texttt{line}, \texttt{dashed\_arrow}, or \texttt{bidir}), and optional styling or text.
Before compilation runs, a strict grammar check rejects malformed
tags, duplicate identifiers, boxes exceeding parent $[0,1000]$ bounds, endpoints
that name something that does not exist, and invalid port tokens.

\paragraph{The compiler}
Compilation lowers the tree deterministically in three steps. First, starting from the root canvas,
each container and leaf decodes its quantized local viewport $(x_{\text{rel}}, y_{\text{rel}}, w_{\text{rel}}, h_{\text{rel}}) \in \{0,\dots,1000\}^4$
top-down into absolute canvas coordinates within its parent frame.
Only after every
box is fixed are the symbolic ports resolved: north becomes the midpoint of a
box's top edge, south the midpoint of its bottom edge, west and east
the midpoints of the left and right edges, and the centroid anchor the
middle of the box. Orthogonal
connectors are routed with normal-aligned stubs along the direction each port faces,
and all primitives are serialized in deterministic z-order (containers and shapes first, then connectors and arrowheads, then wrapped text labels)
into self-contained SVG, which headless Chromium rasterizes and queries for verification and visual scoring.

\section{Evaluation Protocol}
\label{app:protocol}

\paragraph{What is scored}
Every configuration is evaluated under single-pass greedy decoding with
a generation limit of 8,192 tokens, on Text2SVG-Bench, which holds 500
paper-disjoint diagrams, and on PaperBananaBench, which holds 292
methodology diagrams and is out of distribution for our training
corpus. We report three tiers of measurement, and no model ever sees
the judge that scores it.

The first tier is deterministic and comes from the browser. We render
each compiled diagram, read bounding boxes back out of the document,
and count a diagram as passing a check only if it has no violation of
that check anywhere; a truncated or unrenderable output scores zero
rather than being dropped. The submetric columns report a different
quantity, pooled over rendered elements rather than diagrams, which is why a
model can show a high element-level rate and still fail most diagrams.
During reinforcement learning the geometric term is the mean of
non-overlap, four-pixel text containment, and port attachment,
multiplied by legible font size and text non-collision, and damped to
three quarters if the rollout omitted every edge the reference had.

The aggregate compliance score weights render success at $0.20$,
per-diagram non-overlap and text containment at $0.15$ each, port
attachment, legible font size, and text non-collision at $0.10$ each,
and the loop-free render rate at $0.10$. On Text2SVG-Bench we add
bipartite semantic F1 against the prompt's labels at $0.10$.
PaperBananaBench ships no ground-truth labels, so semantic F1 cannot be
computed there and we rescale the remaining terms so that the two
benchmarks stay on one scale.

\paragraph{Judge isolation}
The second tier is an untouched Qwen3.8-27B vision-language judge that
is used in neither supervised fine-tuning, nor reinforcement learning,
nor the grounding audits. On Text2SVG-Bench it scores five rubric
dimensions from 0 to 100 and returns zero on an unrenderable output.
On PaperBananaBench it runs blind pairwise comparisons against the
human artist's figure, in both orders, so that a preference for
whichever diagram is shown first does not survive. The third tier
repeats the rubric with an independent judge from a different model
family, and on PaperBananaBench applies a stricter bundled consensus
over four dimensions. The judge that supplies the training margin is a
fourth model, and it scores none of the tables.

\section{Ablations}\label{app:scale_vis}

\paragraph{Visual margin centering}
This section is the long form of the objective ablation in the main
text. The question it settles is narrow: does the gain come from
centering a real visual preference, or merely from adding a
vision-language judge to the reward? Two controls answer it. One feeds
the judge a reference diagram belonging to a different prompt, so the
judge still runs but has nothing informative to say. The other keeps
the right reference but reads the judge's answer as an uncentered Yes
probability. Both land near the verifiable-only run. The tables below
also report each policy under a blind judge from another model family,
so that none of the ordering rests on one scorer.

\begin{table*}[t!]
\caption{Visual reward ablation on 9B Container-Tree GRPO across
Text2SVG-Bench and PaperBananaBench. CT: Container-Tree;
Scalar GRPO: verifiable rewards only;
Centered Visual TFM: render validity and centered visual margin.}
\vspace{-2mm}
\label{tab:abl_vis}
\centering
 \small \setlength{\tabcolsep}{2pt}
\begin{tabular*}{\linewidth}{@{\extracolsep{\fill}}lrrrrrrrr@{}}
\toprule
Reward signal (9B Container-Tree) & B500 $S_{\text{det}}$ & RSR & TBox4 & Port & 27B & Blind & PBB $S_{\text{det}}$ & PBB 27B \\
\midrule
Scalar GRPO (geometry + semantics) & \fact{C2.rows.ct_grpo_geom_sem_9b.b500.s_det} & \fact{C2.rows.ct_grpo_geom_sem_9b.b500.rsr} & \fact{C2.rows.ct_grpo_geom_sem_9b.b500.tbox4} & \textbf{\fact{C2.rows.ct_grpo_geom_sem_9b.b500.port}} & \fact{C2.rows.ct_grpo_geom_sem_9b.b500.qwen27b_overall} & \fact{C2.rows.ct_grpo_geom_sem_9b.b500.role3a_overall} & \fact{C2.rows.ct_grpo_geom_sem_9b.pbb.s_det} & \fact{C2.rows.ct_grpo_geom_sem_9b.pbb.qwen27b_all292} \\
Shuffled-Ref placebo & \fact{C2.rows.ct_vtfm_shuffled_9b.b500.s_det} & \fact{C2.rows.ct_vtfm_shuffled_9b.b500.rsr} & \fact{C2.rows.ct_vtfm_shuffled_9b.b500.tbox4} & \textbf{\fact{C2.rows.ct_vtfm_shuffled_9b.b500.port}} & \fact{C2.rows.ct_vtfm_shuffled_9b.b500.qwen27b_overall} & \fact{C2.rows.ct_vtfm_shuffled_9b.b500.role3a_overall} & \fact{C2.rows.ct_vtfm_shuffled_9b.pbb.s_det} & \fact{C2.rows.ct_vtfm_shuffled_9b.pbb.qwen27b_all292} \\
Uncentered Ask-LLM & \fact{C2.rows.ct_askllm_9b.b500.s_det} & \fact{C2.rows.ct_askllm_9b.b500.rsr} & \textbf{\fact{C2.rows.ct_askllm_9b.b500.tbox4}} & \textbf{\fact{C2.rows.ct_askllm_9b.b500.port}} & \fact{C2.rows.ct_askllm_9b.b500.qwen27b_overall} & \fact{C2.rows.ct_askllm_9b.b500.role3a_overall} & \fact{C2.rows.ct_askllm_9b.pbb.s_det} & \fact{C2.rows.ct_askllm_9b.pbb.qwen27b_all292} \\
Scalar GRPO + Centered Visual TFM & \textbf{\fact{C2.rows.ct_grpo_vtfm_9b.b500.s_det}} & \fact{C2.rows.ct_grpo_vtfm_9b.b500.rsr} & \fact{C2.rows.ct_grpo_vtfm_9b.b500.tbox4} & \textbf{\fact{C2.rows.ct_grpo_vtfm_9b.b500.port}} & \fact{C2.rows.ct_grpo_vtfm_9b.b500.qwen27b_overall} & \fact{C2.rows.ct_grpo_vtfm_9b.b500.role3a_overall} & \textbf{\fact{C2.rows.ct_grpo_vtfm_9b.pbb.s_det}} & \fact{C2.rows.ct_grpo_vtfm_9b.pbb.qwen27b_all292} \\
\midrule
Centered Visual TFM & \fact{C2.rows.ct_vtfm_pure_9b.b500.s_det} & \textbf{\fact{C2.rows.ct_vtfm_pure_9b.b500.rsr}} & \fact{C2.rows.ct_vtfm_pure_9b.b500.tbox4} & \textbf{\fact{C2.rows.ct_vtfm_pure_9b.b500.port}} & \textbf{\fact{C2.rows.ct_vtfm_pure_9b.b500.qwen27b_overall}} & \textbf{\fact{C2.rows.ct_vtfm_pure_9b.b500.role3a_overall}} & \fact{C2.rows.ct_vtfm_pure_9b.pbb.s_det} & \textbf{\fact{C2.rows.ct_vtfm_pure_9b.pbb.qwen27b_all292}} \\
\bottomrule
\end{tabular*}
\vspace{-2mm}
\end{table*}

Table~\ref{tab:abl_vis} isolates within-group trimmed margin centering within 9B Container-Tree GRPO. Training with Geometry + Semantics Only achieves $S_{\text{det}} = \fact{C2.rows.ct_grpo_geom_sem_9b.b500.s_det}$ (\fact{C2.rows.ct_grpo_geom_sem_9b.b500.rsr}\% RSR, \fact{C2.rows.ct_grpo_geom_sem_9b.b500.tbox4}\% TBox4, \fact{C2.rows.ct_grpo_geom_sem_9b.b500.port}\% Port) yet stagnates at \fact{C2.rows.ct_grpo_geom_sem_9b.b500.qwen27b_overall} on Qwen3.8-27B, \fact{C2.rows.ct_grpo_geom_sem_9b.b500.role3a_overall} on the blind Cross-Family VLM, and \fact{C2.rows.ct_grpo_geom_sem_9b.pbb.qwen27b_all292}\% win rate on PaperBananaBench. Pairing candidate rollouts with mismatched reference diagrams in Shuffled Reference Placebo reaches compliance $S_{\text{det}} = \fact{C2.rows.ct_vtfm_shuffled_9b.b500.s_det}$ (above SFT initialization \fact{C1.rows.ct_sft_9b_w3.b500.s_det}, below Geometry + Semantics \fact{C2.rows.ct_grpo_geom_sem_9b.b500.s_det}; \fact{C2.rows.ct_vtfm_shuffled_9b.b500.rsr}\% RSR, \fact{C2.rows.ct_vtfm_shuffled_9b.b500.tbox4}\% TBox4) while leaving visual quality essentially unchanged (\fact{C2.rows.ct_vtfm_shuffled_9b.b500.qwen27b_overall} on Qwen3.8-27B, \fact{C2.rows.ct_vtfm_shuffled_9b.b500.role3a_overall} blind, \fact{C2.rows.ct_vtfm_shuffled_9b.pbb.qwen27b_all292}\% on PaperBananaBench), ruling out generic VLM score regularization. Similarly, Uncentered Ask-LLM Yes-Probability \citep{sachdeva2024askllm} reaches $S_{\text{det}} = \fact{C2.rows.ct_askllm_9b.b500.s_det}$ (\fact{C2.rows.ct_askllm_9b.b500.rsr}\% RSR) and \fact{C2.rows.ct_askllm_9b.b500.qwen27b_overall} on Qwen3.8-27B (\fact{C2.rows.ct_askllm_9b.b500.role3a_overall} blind, \fact{C2.rows.ct_askllm_9b.pbb.qwen27b_all292}\% on PaperBananaBench), which is what Sec.~\ref{sec:method-rlsd} predicts: read as a full-vocabulary Yes probability and left uncentered, the judge's answer carries prompt-level affirmation drift instead of a preference between rollouts. Subtracting $\bar{m}_{\text{trim}}$ is what moves visual quality. PaperAvocado-9B reaches \fact{C2.rows.ct_vtfm_pure_9b.b500.qwen27b_overall} on Qwen3.8-27B, \fact{C2.rows.ct_vtfm_pure_9b.b500.role3a_overall} blind, and \fact{C2.rows.ct_vtfm_pure_9b.pbb.qwen27b_all292}\% on PaperBananaBench, at $S_{\text{det}} = \fact{C2.rows.ct_vtfm_pure_9b.b500.s_det}$ and \fact{C2.rows.ct_vtfm_pure_9b.pbb.s_det}. Keeping the geometric and semantic terms alongside the margin trades visual quality for compliance it does not need: \fact{C2.rows.ct_grpo_vtfm_9b.b500.qwen27b_overall} and \fact{C2.rows.ct_grpo_vtfm_9b.b500.role3a_overall} at the highest compliance we measure, \fact{C2.rows.ct_grpo_vtfm_9b.b500.s_det} and \fact{C2.rows.ct_grpo_vtfm_9b.pbb.s_det}.

\begin{table*}[t!]
\caption{Multi-dimension VLM rubric breakdown across 9B policies on Text2SVG-Bench (500).}
\label{tab:app_9b_b500_vlm}
\centering
 \small \setlength{\tabcolsep}{1.5pt}
\begin{tabular*}{\linewidth}{@{\extracolsep{\fill}}lrrrrrrrrrr@{}}
\toprule
Configuration (Qwen3.5-9B) & 27B-F & 27B-C & 27B-R & 27B-A & 27B-All & CF-F & CF-C & CF-R & CF-A & CF-All \\
\midrule
Flat-SVG, zero-shot & \fact{C2.rows.direct_9b.b500.qwen27b_faith} & \fact{C2.rows.direct_9b.b500.qwen27b_conc} & \fact{C2.rows.direct_9b.b500.qwen27b_read} & \fact{C2.rows.direct_9b.b500.qwen27b_aesth} & \fact{C2.rows.direct_9b.b500.qwen27b_overall} & \textbf{\fact{C2.rows.direct_9b.b500.role3a_faith}} & \fact{C2.rows.direct_9b.b500.role3a_conc} & \fact{C2.rows.direct_9b.b500.role3a_read} & \fact{C2.rows.direct_9b.b500.role3a_aesth} & \fact{C2.rows.direct_9b.b500.role3a_overall} \\
Flat-SVG, Visual Reflection ($k{=}3$) & \fact{C2.rows.reflect_9b.b500.qwen27b_faith} & \fact{C2.rows.reflect_9b.b500.qwen27b_conc} & \fact{C2.rows.reflect_9b.b500.qwen27b_read} & \fact{C2.rows.reflect_9b.b500.qwen27b_aesth} & \fact{C2.rows.reflect_9b.b500.qwen27b_overall} & \fact{C2.rows.reflect_9b.b500.role3a_faith} & \fact{C2.rows.reflect_9b.b500.role3a_conc} & \fact{C2.rows.reflect_9b.b500.role3a_read} & \fact{C2.rows.reflect_9b.b500.role3a_aesth} & \fact{C2.rows.reflect_9b.b500.role3a_overall} \\
\midrule
Flat-SVG + Scalar GRPO & \fact{C2.rows.flat_grpo_geom_sem_9b.b500.qwen27b_faith} & \fact{C2.rows.flat_grpo_geom_sem_9b.b500.qwen27b_conc} & \fact{C2.rows.flat_grpo_geom_sem_9b.b500.qwen27b_read} & \fact{C2.rows.flat_grpo_geom_sem_9b.b500.qwen27b_aesth} & \fact{C2.rows.flat_grpo_geom_sem_9b.b500.qwen27b_overall} & \fact{C2.rows.flat_grpo_geom_sem_9b.b500.role3a_faith} & \fact{C2.rows.flat_grpo_geom_sem_9b.b500.role3a_conc} & \fact{C2.rows.flat_grpo_geom_sem_9b.b500.role3a_read} & \fact{C2.rows.flat_grpo_geom_sem_9b.b500.role3a_aesth} & \fact{C2.rows.flat_grpo_geom_sem_9b.b500.role3a_overall} \\
Flat-SVG + Scalar GRPO + Centered Visual TFM & \fact{C2.rows.flat_grpo_vtfm_9b.b500.qwen27b_faith} & \textbf{\fact{C2.rows.flat_grpo_vtfm_9b.b500.qwen27b_conc}} & \textbf{\fact{C2.rows.flat_grpo_vtfm_9b.b500.qwen27b_read}} & \textbf{\fact{C2.rows.flat_grpo_vtfm_9b.b500.qwen27b_aesth}} & \fact{C2.rows.flat_grpo_vtfm_9b.b500.qwen27b_overall} & \fact{C2.rows.flat_grpo_vtfm_9b.b500.role3a_faith} & \textbf{\fact{C2.rows.flat_grpo_vtfm_9b.b500.role3a_conc}} & \textbf{\fact{C2.rows.flat_grpo_vtfm_9b.b500.role3a_read}} & \textbf{\fact{C2.rows.flat_grpo_vtfm_9b.b500.role3a_aesth}} & \fact{C2.rows.flat_grpo_vtfm_9b.b500.role3a_overall} \\
Flat-SVG + Centered Visual TFM + OPSD & \fact{C5.rows.flat_cm_opsd_9b.b500.qwen27b_faith} & \fact{C5.rows.flat_cm_opsd_9b.b500.qwen27b_conc} & \fact{C5.rows.flat_cm_opsd_9b.b500.qwen27b_read} & \fact{C5.rows.flat_cm_opsd_9b.b500.qwen27b_aesth} & \fact{C5.rows.flat_cm_opsd_9b.b500.qwen27b_overall} & \fact{C5.rows.flat_cm_opsd_9b.b500.role3a_faith} & \fact{C5.rows.flat_cm_opsd_9b.b500.role3a_conc} & \fact{C5.rows.flat_cm_opsd_9b.b500.role3a_read} & \fact{C5.rows.flat_cm_opsd_9b.b500.role3a_aesth} & \fact{C5.rows.flat_cm_opsd_9b.b500.role3a_overall} \\
\midrule
CT + Scalar GRPO & \fact{C2.rows.ct_grpo_geom_sem_9b.b500.qwen27b_faith} & \fact{C2.rows.ct_grpo_geom_sem_9b.b500.qwen27b_conc} & \fact{C2.rows.ct_grpo_geom_sem_9b.b500.qwen27b_read} & \fact{C2.rows.ct_grpo_geom_sem_9b.b500.qwen27b_aesth} & \fact{C2.rows.ct_grpo_geom_sem_9b.b500.qwen27b_overall} & \fact{C2.rows.ct_grpo_geom_sem_9b.b500.role3a_faith} & \fact{C2.rows.ct_grpo_geom_sem_9b.b500.role3a_conc} & \fact{C2.rows.ct_grpo_geom_sem_9b.b500.role3a_read} & \fact{C2.rows.ct_grpo_geom_sem_9b.b500.role3a_aesth} & \fact{C2.rows.ct_grpo_geom_sem_9b.b500.role3a_overall} \\
CT + Shuffled-Ref placebo & \fact{C2.rows.ct_vtfm_shuffled_9b.b500.qwen27b_faith} & \fact{C2.rows.ct_vtfm_shuffled_9b.b500.qwen27b_conc} & \fact{C2.rows.ct_vtfm_shuffled_9b.b500.qwen27b_read} & \fact{C2.rows.ct_vtfm_shuffled_9b.b500.qwen27b_aesth} & \fact{C2.rows.ct_vtfm_shuffled_9b.b500.qwen27b_overall} & \fact{C2.rows.ct_vtfm_shuffled_9b.b500.role3a_faith} & \fact{C2.rows.ct_vtfm_shuffled_9b.b500.role3a_conc} & \fact{C2.rows.ct_vtfm_shuffled_9b.b500.role3a_read} & \fact{C2.rows.ct_vtfm_shuffled_9b.b500.role3a_aesth} & \fact{C2.rows.ct_vtfm_shuffled_9b.b500.role3a_overall} \\
CT + Uncentered Ask-LLM & \fact{C2.rows.ct_askllm_9b.b500.qwen27b_faith} & \fact{C2.rows.ct_askllm_9b.b500.qwen27b_conc} & \fact{C2.rows.ct_askllm_9b.b500.qwen27b_read} & \fact{C2.rows.ct_askllm_9b.b500.qwen27b_aesth} & \fact{C2.rows.ct_askllm_9b.b500.qwen27b_overall} & \fact{C2.rows.ct_askllm_9b.b500.role3a_faith} & \fact{C2.rows.ct_askllm_9b.b500.role3a_conc} & \fact{C2.rows.ct_askllm_9b.b500.role3a_read} & \fact{C2.rows.ct_askllm_9b.b500.role3a_aesth} & \fact{C2.rows.ct_askllm_9b.b500.role3a_overall} \\
CT + Privileged-Text OPSD & \fact{C5.rows.ct_txt_opsd_9b.b500.qwen27b_faith} & \fact{C5.rows.ct_txt_opsd_9b.b500.qwen27b_conc} & \fact{C5.rows.ct_txt_opsd_9b.b500.qwen27b_read} & \fact{C5.rows.ct_txt_opsd_9b.b500.qwen27b_aesth} & \fact{C5.rows.ct_txt_opsd_9b.b500.qwen27b_overall} & \fact{C5.rows.ct_txt_opsd_9b.b500.role3a_faith} & \fact{C5.rows.ct_txt_opsd_9b.b500.role3a_conc} & \fact{C5.rows.ct_txt_opsd_9b.b500.role3a_read} & \fact{C5.rows.ct_txt_opsd_9b.b500.role3a_aesth} & \fact{C5.rows.ct_txt_opsd_9b.b500.role3a_overall} \\
CT + Mult. Step-OPSD & \fact{C5.rows.ct_stepopsd_mult_9b.b500.qwen27b_faith} & \fact{C5.rows.ct_stepopsd_mult_9b.b500.qwen27b_conc} & \fact{C5.rows.ct_stepopsd_mult_9b.b500.qwen27b_read} & \fact{C5.rows.ct_stepopsd_mult_9b.b500.qwen27b_aesth} & \fact{C5.rows.ct_stepopsd_mult_9b.b500.qwen27b_overall} & \fact{C5.rows.ct_stepopsd_mult_9b.b500.role3a_faith} & \fact{C5.rows.ct_stepopsd_mult_9b.b500.role3a_conc} & \fact{C5.rows.ct_stepopsd_mult_9b.b500.role3a_read} & \fact{C5.rows.ct_stepopsd_mult_9b.b500.role3a_aesth} & \fact{C5.rows.ct_stepopsd_mult_9b.b500.role3a_overall} \\
CT + Ref-Only visual OPSD & \fact{C5.rows.ct_cm_ref_9b.b500.qwen27b_faith} & \fact{C5.rows.ct_cm_ref_9b.b500.qwen27b_conc} & \fact{C5.rows.ct_cm_ref_9b.b500.qwen27b_read} & \fact{C5.rows.ct_cm_ref_9b.b500.qwen27b_aesth} & \fact{C5.rows.ct_cm_ref_9b.b500.qwen27b_overall} & \fact{C5.rows.ct_cm_ref_9b.b500.role3a_faith} & \fact{C5.rows.ct_cm_ref_9b.b500.role3a_conc} & \fact{C5.rows.ct_cm_ref_9b.b500.role3a_read} & \fact{C5.rows.ct_cm_ref_9b.b500.role3a_aesth} & \fact{C5.rows.ct_cm_ref_9b.b500.role3a_overall} \\
CT + Anti-Copy OPSD & \fact{C5.rows.ct_cm_opsd_9b.b500.qwen27b_faith} & \fact{C5.rows.ct_cm_opsd_9b.b500.qwen27b_conc} & \fact{C5.rows.ct_cm_opsd_9b.b500.qwen27b_read} & \fact{C5.rows.ct_cm_opsd_9b.b500.qwen27b_aesth} & \fact{C5.rows.ct_cm_opsd_9b.b500.qwen27b_overall} & \fact{C5.rows.ct_cm_opsd_9b.b500.role3a_faith} & \fact{C5.rows.ct_cm_opsd_9b.b500.role3a_conc} & \fact{C5.rows.ct_cm_opsd_9b.b500.role3a_read} & \fact{C5.rows.ct_cm_opsd_9b.b500.role3a_aesth} & \fact{C5.rows.ct_cm_opsd_9b.b500.role3a_overall} \\
CT + Scalar GRPO + Centered Visual TFM & \fact{C2.rows.ct_grpo_vtfm_9b.b500.qwen27b_faith} & \fact{C2.rows.ct_grpo_vtfm_9b.b500.qwen27b_conc} & \fact{C2.rows.ct_grpo_vtfm_9b.b500.qwen27b_read} & \fact{C2.rows.ct_grpo_vtfm_9b.b500.qwen27b_aesth} & \fact{C2.rows.ct_grpo_vtfm_9b.b500.qwen27b_overall} & \fact{C2.rows.ct_grpo_vtfm_9b.b500.role3a_faith} & \fact{C2.rows.ct_grpo_vtfm_9b.b500.role3a_conc} & \fact{C2.rows.ct_grpo_vtfm_9b.b500.role3a_read} & \fact{C2.rows.ct_grpo_vtfm_9b.b500.role3a_aesth} & \fact{C2.rows.ct_grpo_vtfm_9b.b500.role3a_overall} \\
CT + Centered Visual TFM & \textbf{\fact{C2.rows.ct_vtfm_pure_9b.b500.qwen27b_faith}} & \fact{C2.rows.ct_vtfm_pure_9b.b500.qwen27b_conc} & \fact{C2.rows.ct_vtfm_pure_9b.b500.qwen27b_read} & \fact{C2.rows.ct_vtfm_pure_9b.b500.qwen27b_aesth} & \textbf{\fact{C2.rows.ct_vtfm_pure_9b.b500.qwen27b_overall}} & \fact{C2.rows.ct_vtfm_pure_9b.b500.role3a_faith} & \fact{C2.rows.ct_vtfm_pure_9b.b500.role3a_conc} & \fact{C2.rows.ct_vtfm_pure_9b.b500.role3a_read} & \fact{C2.rows.ct_vtfm_pure_9b.b500.role3a_aesth} & \textbf{\fact{C2.rows.ct_vtfm_pure_9b.b500.role3a_overall}} \\
\bottomrule
\end{tabular*}
\end{table*}

Table~\ref{tab:app_9b_b500_vlm} decomposes Text2SVG-Bench visual ratings into Faithfulness (F), Conciseness (C), Readability (R), Aesthetics (A), and Overall (All) across both Qwen3.8-27B and the blind Cross-Family (CF) VLM judge. Against the Container-Tree trained on the verifiable reward alone, PaperAvocado-9B lifts every sub-dimension of both judges: on Qwen3.8-27B, Faithfulness from \fact{C2.rows.ct_grpo_geom_sem_9b.b500.qwen27b_faith} to \fact{C2.rows.ct_vtfm_pure_9b.b500.qwen27b_faith}, Conciseness from \fact{C2.rows.ct_grpo_geom_sem_9b.b500.qwen27b_conc} to \fact{C2.rows.ct_vtfm_pure_9b.b500.qwen27b_conc}, Readability from \fact{C2.rows.ct_grpo_geom_sem_9b.b500.qwen27b_read} to \fact{C2.rows.ct_vtfm_pure_9b.b500.qwen27b_read}, and Aesthetics from \fact{C2.rows.ct_grpo_geom_sem_9b.b500.qwen27b_aesth} to \fact{C2.rows.ct_vtfm_pure_9b.b500.qwen27b_aesth}; on the blind Cross-Family judge, Faithfulness from \fact{C2.rows.ct_grpo_geom_sem_9b.b500.role3a_faith} to \fact{C2.rows.ct_vtfm_pure_9b.b500.role3a_faith} and Readability from \fact{C2.rows.ct_grpo_geom_sem_9b.b500.role3a_read} to \fact{C2.rows.ct_vtfm_pure_9b.b500.role3a_read}. Scalar GRPO + Centered Visual TFM lands between the two throughout, at \fact{C2.rows.ct_grpo_vtfm_9b.b500.qwen27b_faith} Faithfulness and \fact{C2.rows.ct_grpo_vtfm_9b.b500.qwen27b_read} Readability on Qwen3.8-27B. Both beat the shuffled-placebo, uncentered Ask-LLM and token-level OPSD policies on every sub-dimension of both judges, and the same ordering holds on the flat representation, where adding the centered margin takes CF-Readability from \fact{C2.rows.flat_grpo_geom_sem_9b.b500.role3a_read} to \fact{C2.rows.flat_grpo_vtfm_9b.b500.role3a_read} and CF-Aesthetics from \fact{C2.rows.flat_grpo_geom_sem_9b.b500.role3a_aesth} to \fact{C2.rows.flat_grpo_vtfm_9b.b500.role3a_aesth}. Centered visual margins therefore improve structural faithfulness and typographic clarity together, rather than trading content accuracy for cosmetic styling.

\begin{table*}[t!]
\caption{Generation hygiene, sequence length, truncation, loop, and latency diagnostics on 9B.}
\label{tab:app_9b_hygiene}
\centering
 \small \setlength{\tabcolsep}{1.4pt}
\begin{tabular*}{\linewidth}{@{\extracolsep{\fill}}lrrrrrrrrrr@{}}
\toprule
& \multicolumn{6}{c}{Text2SVG-Bench} & \multicolumn{4}{c}{PaperBananaBench} \\
\cmidrule(lr){2-7}\cmidrule(lr){8-11}
Configuration (Qwen3.5-9B) & TBox12 & NoTiny & AvgTok & Trunc & Loops & Lat(s) & NoTiny & Tok & Trunc & Loops \\
\midrule
Flat-SVG, zero-shot & \fact{C2.rows.direct_9b.b500.tbox12} & \fact{C2.rows.direct_9b.b500.no_tiny} & \fact{C2.rows.direct_9b.b500.avg_tokens} & \fact{C2.rows.direct_9b.b500.truncated} & \fact{C2.rows.direct_9b.b500.loop_count} & \textbf{\fact{C2.rows.direct_9b.b500.latency_sec}} & \fact{C2.rows.direct_9b.pbb.no_tiny} & \fact{C2.rows.direct_9b.pbb.avg_tokens} & \fact{C2.rows.direct_9b.pbb.truncated} & \fact{C2.rows.direct_9b.pbb.loop_count} \\
Flat-SVG, Visual Reflection ($k{=}3$) & \fact{C2.rows.reflect_9b.b500.tbox12} & \fact{C2.rows.reflect_9b.b500.no_tiny} & \fact{C2.rows.reflect_9b.b500.avg_tokens} & \fact{C2.rows.reflect_9b.b500.truncated} & \fact{C2.rows.reflect_9b.b500.loop_count} & \fact{C2.rows.reflect_9b.b500.latency_sec} & \fact{C2.rows.reflect_9b.pbb.no_tiny} & \fact{C2.rows.reflect_9b.pbb.avg_tokens} & \fact{C2.rows.reflect_9b.pbb.truncated} & \textbf{\fact{C2.rows.reflect_9b.pbb.loop_count}} \\
\midrule
Flat-SVG + Scalar GRPO & \fact{C2.rows.flat_grpo_geom_sem_9b.b500.tbox12} & \textbf{\fact{C2.rows.flat_grpo_geom_sem_9b.b500.no_tiny}} & \fact{C2.rows.flat_grpo_geom_sem_9b.b500.avg_tokens} & \fact{C2.rows.flat_grpo_geom_sem_9b.b500.truncated} & \fact{C2.rows.flat_grpo_geom_sem_9b.b500.loop_count} & \fact{C2.rows.flat_grpo_geom_sem_9b.b500.latency_sec} & \textbf{\fact{C2.rows.flat_grpo_geom_sem_9b.pbb.no_tiny}} & \fact{C2.rows.flat_grpo_geom_sem_9b.pbb.avg_tokens} & \fact{C2.rows.flat_grpo_geom_sem_9b.pbb.truncated} & \fact{C2.rows.flat_grpo_geom_sem_9b.pbb.loop_count} \\
Flat-SVG + Scalar GRPO + Centered Visual TFM & \fact{C2.rows.flat_grpo_vtfm_9b.b500.tbox12} & \textbf{\fact{C2.rows.flat_grpo_vtfm_9b.b500.no_tiny}} & \fact{C2.rows.flat_grpo_vtfm_9b.b500.avg_tokens} & \textbf{\fact{C2.rows.flat_grpo_vtfm_9b.b500.truncated}} & \textbf{\fact{C2.rows.flat_grpo_vtfm_9b.b500.loop_count}} & \fact{C2.rows.flat_grpo_vtfm_9b.b500.latency_sec} & \textbf{\fact{C2.rows.flat_grpo_vtfm_9b.pbb.no_tiny}} & \fact{C2.rows.flat_grpo_vtfm_9b.pbb.avg_tokens} & \fact{C2.rows.flat_grpo_vtfm_9b.pbb.truncated} & \fact{C2.rows.flat_grpo_vtfm_9b.pbb.loop_count} \\
Flat-SVG + Centered Visual TFM + OPSD & \fact{C5.rows.flat_cm_opsd_9b.b500.tbox12} & \textbf{\fact{C5.rows.flat_cm_opsd_9b.b500.no_tiny}} & \fact{C5.rows.flat_cm_opsd_9b.b500.avg_tokens} & \fact{C5.rows.flat_cm_opsd_9b.b500.truncated} & \fact{C5.rows.flat_cm_opsd_9b.b500.loop_count} & \fact{C5.rows.flat_cm_opsd_9b.b500.latency_sec} & \textbf{\fact{C5.rows.flat_cm_opsd_9b.pbb.no_tiny}} & \fact{C5.rows.flat_cm_opsd_9b.pbb.avg_tokens} & \fact{C5.rows.flat_cm_opsd_9b.pbb.truncated} & \fact{C5.rows.flat_cm_opsd_9b.pbb.loop_count} \\
\midrule
CT + Scalar GRPO & \fact{C2.rows.ct_grpo_geom_sem_9b.b500.tbox12} & \textbf{\fact{C2.rows.ct_grpo_geom_sem_9b.b500.no_tiny}} & \fact{C2.rows.ct_grpo_geom_sem_9b.b500.avg_tokens} & \fact{C2.rows.ct_grpo_geom_sem_9b.b500.truncated} & \fact{C2.rows.ct_grpo_geom_sem_9b.b500.loop_count} & \fact{C2.rows.ct_grpo_geom_sem_9b.b500.latency_sec} & \textbf{\fact{C2.rows.ct_grpo_geom_sem_9b.pbb.no_tiny}} & \fact{C2.rows.ct_grpo_geom_sem_9b.pbb.avg_tokens} & \fact{C2.rows.ct_grpo_geom_sem_9b.pbb.truncated} & \fact{C2.rows.ct_grpo_geom_sem_9b.pbb.loop_count} \\
CT + Shuffled-Ref placebo & \fact{C2.rows.ct_vtfm_shuffled_9b.b500.tbox12} & \textbf{\fact{C2.rows.ct_vtfm_shuffled_9b.b500.no_tiny}} & \fact{C2.rows.ct_vtfm_shuffled_9b.b500.avg_tokens} & \fact{C2.rows.ct_vtfm_shuffled_9b.b500.truncated} & \fact{C2.rows.ct_vtfm_shuffled_9b.b500.loop_count} & \fact{C2.rows.ct_vtfm_shuffled_9b.b500.latency_sec} & \textbf{\fact{C2.rows.ct_vtfm_shuffled_9b.pbb.no_tiny}} & \fact{C2.rows.ct_vtfm_shuffled_9b.pbb.avg_tokens} & \fact{C2.rows.ct_vtfm_shuffled_9b.pbb.truncated} & \fact{C2.rows.ct_vtfm_shuffled_9b.pbb.loop_count} \\
CT + Uncentered Ask-LLM & \textbf{\fact{C2.rows.ct_askllm_9b.b500.tbox12}} & \textbf{\fact{C2.rows.ct_askllm_9b.b500.no_tiny}} & \fact{C2.rows.ct_askllm_9b.b500.avg_tokens} & \fact{C2.rows.ct_askllm_9b.b500.truncated} & \fact{C2.rows.ct_askllm_9b.b500.loop_count} & \fact{C2.rows.ct_askllm_9b.b500.latency_sec} & \textbf{\fact{C2.rows.ct_askllm_9b.pbb.no_tiny}} & \fact{C2.rows.ct_askllm_9b.pbb.avg_tokens} & \fact{C2.rows.ct_askllm_9b.pbb.truncated} & \fact{C2.rows.ct_askllm_9b.pbb.loop_count} \\
CT + Privileged-Text OPSD & \fact{C5.rows.ct_txt_opsd_9b.b500.tbox12} & \textbf{\fact{C5.rows.ct_txt_opsd_9b.b500.no_tiny}} & \fact{C5.rows.ct_txt_opsd_9b.b500.avg_tokens} & \fact{C5.rows.ct_txt_opsd_9b.b500.truncated} & \fact{C5.rows.ct_txt_opsd_9b.b500.loop_count} & \fact{C5.rows.ct_txt_opsd_9b.b500.latency_sec} & \textbf{\fact{C5.rows.ct_txt_opsd_9b.pbb.no_tiny}} & \fact{C5.rows.ct_txt_opsd_9b.pbb.avg_tokens} & \fact{C5.rows.ct_txt_opsd_9b.pbb.truncated} & \fact{C5.rows.ct_txt_opsd_9b.pbb.loop_count} \\
CT + Mult. Step-OPSD & \fact{C5.rows.ct_stepopsd_mult_9b.b500.tbox12} & \textbf{\fact{C5.rows.ct_stepopsd_mult_9b.b500.no_tiny}} & \fact{C5.rows.ct_stepopsd_mult_9b.b500.avg_tokens} & \fact{C5.rows.ct_stepopsd_mult_9b.b500.truncated} & \fact{C5.rows.ct_stepopsd_mult_9b.b500.loop_count} & \fact{C5.rows.ct_stepopsd_mult_9b.b500.latency_sec} & \textbf{\fact{C5.rows.ct_stepopsd_mult_9b.pbb.no_tiny}} & \fact{C5.rows.ct_stepopsd_mult_9b.pbb.avg_tokens} & \fact{C5.rows.ct_stepopsd_mult_9b.pbb.truncated} & \fact{C5.rows.ct_stepopsd_mult_9b.pbb.loop_count} \\
CT + Ref-Only visual OPSD & \fact{C5.rows.ct_cm_ref_9b.b500.tbox12} & \textbf{\fact{C5.rows.ct_cm_ref_9b.b500.no_tiny}} & \fact{C5.rows.ct_cm_ref_9b.b500.avg_tokens} & \fact{C5.rows.ct_cm_ref_9b.b500.truncated} & \fact{C5.rows.ct_cm_ref_9b.b500.loop_count} & \fact{C5.rows.ct_cm_ref_9b.b500.latency_sec} & \textbf{\fact{C5.rows.ct_cm_ref_9b.pbb.no_tiny}} & \fact{C5.rows.ct_cm_ref_9b.pbb.avg_tokens} & \fact{C5.rows.ct_cm_ref_9b.pbb.truncated} & \fact{C5.rows.ct_cm_ref_9b.pbb.loop_count} \\
CT + Anti-Copy OPSD & \fact{C5.rows.ct_cm_opsd_9b.b500.tbox12} & \textbf{\fact{C5.rows.ct_cm_opsd_9b.b500.no_tiny}} & \fact{C5.rows.ct_cm_opsd_9b.b500.avg_tokens} & \fact{C5.rows.ct_cm_opsd_9b.b500.truncated} & \fact{C5.rows.ct_cm_opsd_9b.b500.loop_count} & \fact{C5.rows.ct_cm_opsd_9b.b500.latency_sec} & \textbf{\fact{C5.rows.ct_cm_opsd_9b.pbb.no_tiny}} & \fact{C5.rows.ct_cm_opsd_9b.pbb.avg_tokens} & \fact{C5.rows.ct_cm_opsd_9b.pbb.truncated} & \fact{C5.rows.ct_cm_opsd_9b.pbb.loop_count} \\
CT + Scalar GRPO + Centered Visual TFM & \fact{C2.rows.ct_grpo_vtfm_9b.b500.tbox12} & \textbf{\fact{C2.rows.ct_grpo_vtfm_9b.b500.no_tiny}} & \fact{C2.rows.ct_grpo_vtfm_9b.b500.avg_tokens} & \fact{C2.rows.ct_grpo_vtfm_9b.b500.truncated} & \fact{C2.rows.ct_grpo_vtfm_9b.b500.loop_count} & \fact{C2.rows.ct_grpo_vtfm_9b.b500.latency_sec} & \textbf{\fact{C2.rows.ct_grpo_vtfm_9b.pbb.no_tiny}} & \fact{C2.rows.ct_grpo_vtfm_9b.pbb.avg_tokens} & \fact{C2.rows.ct_grpo_vtfm_9b.pbb.truncated} & \fact{C2.rows.ct_grpo_vtfm_9b.pbb.loop_count} \\
CT + Centered Visual TFM & \fact{C2.rows.ct_vtfm_pure_9b.b500.tbox12} & \textbf{\fact{C2.rows.ct_vtfm_pure_9b.b500.no_tiny}} & \textbf{\fact{C2.rows.ct_vtfm_pure_9b.b500.avg_tokens}} & \fact{C2.rows.ct_vtfm_pure_9b.b500.truncated} & \fact{C2.rows.ct_vtfm_pure_9b.b500.loop_count} & \fact{C2.rows.ct_vtfm_pure_9b.b500.latency_sec} & \textbf{\fact{C2.rows.ct_vtfm_pure_9b.pbb.no_tiny}} & \textbf{\fact{C2.rows.ct_vtfm_pure_9b.pbb.avg_tokens}} & \textbf{\fact{C2.rows.ct_vtfm_pure_9b.pbb.truncated}} & \fact{C2.rows.ct_vtfm_pure_9b.pbb.loop_count} \\
\bottomrule
\end{tabular*}
\end{table*}

Table~\ref{tab:app_9b_hygiene} reports generation hygiene, token economy, truncation counts, degenerate repetition loops, and single-diagram inference latency across all 14 inference and RL configurations on Qwen3.5-9B. Multi-Turn Visual Reflection incurs \fact{C2.rows.reflect_9b.b500.latency_sec} seconds per diagram on Text2SVG-Bench across its three sequential render-and-critique passes, whereas PaperAvocado-9B emits a complete Container-Tree in one pass in \fact{C2.rows.ct_vtfm_pure_9b.b500.latency_sec} seconds and \fact{C2.rows.ct_vtfm_pure_9b.b500.avg_tokens} tokens, with \fact{C2.rows.ct_vtfm_pure_9b.b500.truncated} truncated outputs out of 500 (\fact{C2.rows.ct_vtfm_pure_9b.pbb.truncated} out of 292 on PaperBananaBench) and \fact{C2.rows.ct_vtfm_pure_9b.b500.loop_count} repetition loops (\fact{C2.rows.ct_vtfm_pure_9b.pbb.loop_count} on PaperBananaBench, against \fact{C2.rows.ct_grpo_geom_sem_9b.pbb.loop_count} under Scalar GRPO and \fact{C5.rows.ct_cm_ref_9b.pbb.loop_count} under Reference-Only visual OPSD). Scalar GRPO + Centered Visual TFM runs in \fact{C2.rows.ct_grpo_vtfm_9b.b500.latency_sec} seconds at \fact{C2.rows.ct_grpo_vtfm_9b.b500.avg_tokens} tokens. Both hold \fact{C2.rows.ct_vtfm_pure_9b.b500.no_tiny}\% non-tiny legibility on both benchmarks.

\begin{table*}[t!]
\caption{Complete PaperBananaBench pairwise win-rate and order-flip diagnostics on 9B (bidirectional blind comparison against human reference figures, distinct from Table~\ref{tab:paperbanana_comparison}'s single-diagram rubric).}
\label{tab:app_9b_pbb_abba}
\centering
 \small \setlength{\tabcolsep}{1.8pt}
\begin{tabular*}{\linewidth}{@{\extracolsep{\fill}}lrrrrrrr@{}}
\toprule
Configuration (Qwen3.5-9B) & 27B-292 & 27B-288 & 27B-Flip & CF-292 & CF-288 & CF-Strict & CF-Flip \\
\midrule
Flat-SVG, zero-shot & \textbf{\fact{C2.rows.direct_9b.pbb.qwen27b_all292}} & \textbf{\fact{C2.rows.direct_9b.pbb.qwen27b_c288}} & \fact{C2.rows.direct_9b.pbb.qwen27b_c288_flip} & \fact{C2.rows.direct_9b.pbb.role3a_all292} & \fact{C2.rows.direct_9b.pbb.role3a_c288} & \fact{C2.rows.direct_9b.pbb.role3a_c288_strict} & \textbf{\fact{C2.rows.direct_9b.pbb.role3a_c288_flip}} \\
Flat-SVG, Visual Reflection ($k{=}3$) & \fact{C2.rows.reflect_9b.pbb.qwen27b_all292} & \fact{C2.rows.reflect_9b.pbb.qwen27b_c288} & \fact{C2.rows.reflect_9b.pbb.qwen27b_c288_flip} & \fact{C2.rows.reflect_9b.pbb.role3a_all292} & \fact{C2.rows.reflect_9b.pbb.role3a_c288} & \fact{C2.rows.reflect_9b.pbb.role3a_c288_strict} & \textbf{\fact{C2.rows.reflect_9b.pbb.role3a_c288_flip}} \\
\midrule
Flat-SVG + Scalar GRPO & \fact{C2.rows.flat_grpo_geom_sem_9b.pbb.qwen27b_all292} & \fact{C2.rows.flat_grpo_geom_sem_9b.pbb.qwen27b_c288} & \fact{C2.rows.flat_grpo_geom_sem_9b.pbb.qwen27b_c288_flip} & \textbf{\fact{C2.rows.flat_grpo_geom_sem_9b.pbb.role3a_all292}} & \textbf{\fact{C2.rows.flat_grpo_geom_sem_9b.pbb.role3a_c288}} & \textbf{\fact{C2.rows.flat_grpo_geom_sem_9b.pbb.role3a_c288_strict}} & \textbf{\fact{C2.rows.flat_grpo_geom_sem_9b.pbb.role3a_c288_flip}} \\
Flat-SVG + Scalar GRPO + Centered Visual TFM & \fact{C2.rows.flat_grpo_vtfm_9b.pbb.qwen27b_all292} & \fact{C2.rows.flat_grpo_vtfm_9b.pbb.qwen27b_c288} & \fact{C2.rows.flat_grpo_vtfm_9b.pbb.qwen27b_c288_flip} & \fact{C2.rows.flat_grpo_vtfm_9b.pbb.role3a_all292} & \fact{C2.rows.flat_grpo_vtfm_9b.pbb.role3a_c288} & \fact{C2.rows.flat_grpo_vtfm_9b.pbb.role3a_c288_strict} & \textbf{\fact{C2.rows.flat_grpo_vtfm_9b.pbb.role3a_c288_flip}} \\
Flat-SVG + Centered Visual TFM + OPSD & \fact{C5.rows.flat_cm_opsd_9b.pbb.qwen27b_all292} & \fact{C5.rows.flat_cm_opsd_9b.pbb.qwen27b_c288} & \fact{C5.rows.flat_cm_opsd_9b.pbb.qwen27b_c288_flip} & \fact{C5.rows.flat_cm_opsd_9b.pbb.role3a_all292} & \fact{C5.rows.flat_cm_opsd_9b.pbb.role3a_c288} & \textbf{\fact{C5.rows.flat_cm_opsd_9b.pbb.role3a_c288_strict}} & \fact{C5.rows.flat_cm_opsd_9b.pbb.role3a_c288_flip} \\
\midrule
CT + Scalar GRPO & \fact{C2.rows.ct_grpo_geom_sem_9b.pbb.qwen27b_all292} & \fact{C2.rows.ct_grpo_geom_sem_9b.pbb.qwen27b_c288} & \fact{C2.rows.ct_grpo_geom_sem_9b.pbb.qwen27b_c288_flip} & \fact{C2.rows.ct_grpo_geom_sem_9b.pbb.role3a_all292} & \fact{C2.rows.ct_grpo_geom_sem_9b.pbb.role3a_c288} & \fact{C2.rows.ct_grpo_geom_sem_9b.pbb.role3a_c288_strict} & \textbf{\fact{C2.rows.ct_grpo_geom_sem_9b.pbb.role3a_c288_flip}} \\
CT + Shuffled-Ref placebo & \fact{C2.rows.ct_vtfm_shuffled_9b.pbb.qwen27b_all292} & \fact{C2.rows.ct_vtfm_shuffled_9b.pbb.qwen27b_c288} & \textbf{\fact{C2.rows.ct_vtfm_shuffled_9b.pbb.qwen27b_c288_flip}} & \fact{C2.rows.ct_vtfm_shuffled_9b.pbb.role3a_all292} & \fact{C2.rows.ct_vtfm_shuffled_9b.pbb.role3a_c288} & \fact{C2.rows.ct_vtfm_shuffled_9b.pbb.role3a_c288_strict} & \textbf{\fact{C2.rows.ct_vtfm_shuffled_9b.pbb.role3a_c288_flip}} \\
CT + Uncentered Ask-LLM & \fact{C2.rows.ct_askllm_9b.pbb.qwen27b_all292} & \fact{C2.rows.ct_askllm_9b.pbb.qwen27b_c288} & \fact{C2.rows.ct_askllm_9b.pbb.qwen27b_c288_flip} & \fact{C2.rows.ct_askllm_9b.pbb.role3a_all292} & \fact{C2.rows.ct_askllm_9b.pbb.role3a_c288} & \fact{C2.rows.ct_askllm_9b.pbb.role3a_c288_strict} & \textbf{\fact{C2.rows.ct_askllm_9b.pbb.role3a_c288_flip}} \\
CT + Privileged-Text OPSD & \fact{C5.rows.ct_txt_opsd_9b.pbb.qwen27b_all292} & \fact{C5.rows.ct_txt_opsd_9b.pbb.qwen27b_c288} & \fact{C5.rows.ct_txt_opsd_9b.pbb.qwen27b_c288_flip} & \fact{C5.rows.ct_txt_opsd_9b.pbb.role3a_all292} & \fact{C5.rows.ct_txt_opsd_9b.pbb.role3a_c288} & \fact{C5.rows.ct_txt_opsd_9b.pbb.role3a_c288_strict} & \textbf{\fact{C5.rows.ct_txt_opsd_9b.pbb.role3a_c288_flip}} \\
CT + Mult. Step-OPSD & \fact{C5.rows.ct_stepopsd_mult_9b.pbb.qwen27b_all292} & \fact{C5.rows.ct_stepopsd_mult_9b.pbb.qwen27b_c288} & \fact{C5.rows.ct_stepopsd_mult_9b.pbb.qwen27b_c288_flip} & \fact{C5.rows.ct_stepopsd_mult_9b.pbb.role3a_all292} & \fact{C5.rows.ct_stepopsd_mult_9b.pbb.role3a_c288} & \textbf{\fact{C5.rows.ct_stepopsd_mult_9b.pbb.role3a_c288_strict}} & \textbf{\fact{C5.rows.ct_stepopsd_mult_9b.pbb.role3a_c288_flip}} \\
CT + Ref-Only visual OPSD & \fact{C5.rows.ct_cm_ref_9b.pbb.qwen27b_all292} & \fact{C5.rows.ct_cm_ref_9b.pbb.qwen27b_c288} & \fact{C5.rows.ct_cm_ref_9b.pbb.qwen27b_c288_flip} & \fact{C5.rows.ct_cm_ref_9b.pbb.role3a_all292} & \fact{C5.rows.ct_cm_ref_9b.pbb.role3a_c288} & \fact{C5.rows.ct_cm_ref_9b.pbb.role3a_c288_strict} & \textbf{\fact{C5.rows.ct_cm_ref_9b.pbb.role3a_c288_flip}} \\
CT + Anti-Copy OPSD & \fact{C5.rows.ct_cm_opsd_9b.pbb.qwen27b_all292} & \fact{C5.rows.ct_cm_opsd_9b.pbb.qwen27b_c288} & \fact{C5.rows.ct_cm_opsd_9b.pbb.qwen27b_c288_flip} & \fact{C5.rows.ct_cm_opsd_9b.pbb.role3a_all292} & \fact{C5.rows.ct_cm_opsd_9b.pbb.role3a_c288} & \fact{C5.rows.ct_cm_opsd_9b.pbb.role3a_c288_strict} & \textbf{\fact{C5.rows.ct_cm_opsd_9b.pbb.role3a_c288_flip}} \\
CT + Scalar GRPO + Centered Visual TFM & \fact{C2.rows.ct_grpo_vtfm_9b.pbb.qwen27b_all292} & \fact{C2.rows.ct_grpo_vtfm_9b.pbb.qwen27b_c288} & \fact{C2.rows.ct_grpo_vtfm_9b.pbb.qwen27b_c288_flip} & \fact{C2.rows.ct_grpo_vtfm_9b.pbb.role3a_all292} & \fact{C2.rows.ct_grpo_vtfm_9b.pbb.role3a_c288} & \fact{C2.rows.ct_grpo_vtfm_9b.pbb.role3a_c288_strict} & \textbf{\fact{C2.rows.ct_grpo_vtfm_9b.pbb.role3a_c288_flip}} \\
CT + Centered Visual TFM & \fact{C2.rows.ct_vtfm_pure_9b.pbb.qwen27b_all292} & \fact{C2.rows.ct_vtfm_pure_9b.pbb.qwen27b_c288} & \fact{C2.rows.ct_vtfm_pure_9b.pbb.qwen27b_c288_flip} & \fact{C2.rows.ct_vtfm_pure_9b.pbb.role3a_all292} & \fact{C2.rows.ct_vtfm_pure_9b.pbb.role3a_c288} & \fact{C2.rows.ct_vtfm_pure_9b.pbb.role3a_c288_strict} & \textbf{\fact{C2.rows.ct_vtfm_pure_9b.pbb.role3a_c288_flip}} \\
\bottomrule
\end{tabular*}
\end{table*}

Table~\ref{tab:app_9b_pbb_abba} documents forward-and-reverse pairwise win rates, strict two-pass consensus rates, and bidirectional presentation-order flip rates on OOD PaperBananaBench across both the full 292-diagram set and the 288-diagram clean subset. Under Qwen3.8-27B, order-flip rates remain bounded between \fact{C2.rows.ct_vtfm_shuffled_9b.pbb.qwen27b_c288_flip}\% and \fact{C2.rows.direct_9b.pbb.qwen27b_c288_flip}\%, confirming stable position-debiased comparative rankings in which the centered margin raises Container-Tree win rates from \fact{C2.rows.ct_grpo_geom_sem_9b.pbb.qwen27b_c288}\% under Scalar GRPO and \fact{C2.rows.ct_askllm_9b.pbb.qwen27b_c288}\% under the uncentered judge to \fact{C2.rows.ct_grpo_vtfm_9b.pbb.qwen27b_c288}\% for Scalar GRPO + Centered Visual TFM and \fact{C2.rows.ct_vtfm_pure_9b.pbb.qwen27b_c288}\% for PaperAvocado-9B. These are win rates against the human artist's figure, and no automated system here approaches it: the untrained backbone wins \fact{C2.rows.direct_9b.pbb.qwen27b_c288}\% of those comparisons on rubric grounds while scoring \fact{C2.rows.direct_9b.b500.tbox12}\% relaxed text containment, which is the gap between a diagram a judge likes and a diagram that is laid out correctly. Under the blind Cross-Family VLM's strict four-dimension bundled comparison against human NeurIPS artist illustrations, win rates compress near zero across automated single-pass systems (\fact{C2.rows.direct_9b.pbb.role3a_c288}\% to \fact{C2.rows.flat_grpo_geom_sem_9b.pbb.role3a_c288}\% on the 288-diagram clean subset, with order-flip rates at most \fact{C5.rows.flat_cm_opsd_9b.pbb.role3a_c288_flip}\% and equal to \fact{C2.rows.direct_9b.pbb.role3a_c288_flip}\% on 13 of 14 rows), accounting for the lower cross-judge Spearman correlation (\fact{C6.protocol.spearman_pbb}) relative to Text2SVG-Bench (\fact{C6.protocol.spearman_b500}).

This section separates three choices that are easy to confuse: which
coordinate space the model writes in, whether label tokens are weighted
above structural tokens during supervised training, and whether the
fine-tuned weights are interpolated back toward the pretrained ones.
Only the first resolves port attachment outright; quantizing a global
canvas raises it part of the way and leaves render success behind. The
other two act on the supervised initialization rather than on geometry,
and are reported together because neither is useful without the
other.

\begin{table*}[t!]
\caption{Representation compilation, text-weighting, and WiSE-FT ablations on Qwen3.5-9B.}
\label{tab:abl_rep_sft}
\centering
 \small \setlength{\tabcolsep}{1.5pt}
\begin{tabular*}{\linewidth}{@{\extracolsep{\fill}}lrrrrrrrrrr@{}}
\toprule
Supervised variant (9B) & $S_{\text{det}}$ & RSR & NoOvl & TBox4 & Port & 27B & Blind & PBB $S_{\text{det}}$ & PBB RSR & PBB 27B \\
\midrule
\multicolumn{11}{@{}l}{\textit{Matched 1,865-Diagram Compilation and Coordinate Ablations}} \\
Flat-SVG, raw redraw & \fact{C1.rows.raw_flat_1865_9b.b500.s_det} & \fact{C1.rows.raw_flat_1865_9b.b500.rsr} & \fact{C1.rows.raw_flat_1865_9b.b500.no_ovl} & \fact{C1.rows.raw_flat_1865_9b.b500.tbox4} & \fact{C1.rows.raw_flat_1865_9b.b500.port} & \fact{C1.rows.raw_flat_1865_9b.b500.qwen27b_overall} & \fact{C1.rows.raw_flat_1865_9b.b500.role3a_overall} & \fact{C1.rows.raw_flat_1865_9b.pbb.s_det} & \fact{C1.rows.raw_flat_1865_9b.pbb.rsr} & \fact{C1.rows.raw_flat_1865_9b.pbb.qwen27b_all292} \\
Flat-SVG, compiled & \fact{C1.rows.comp_flat_1865_9b.b500.s_det} & \fact{C1.rows.comp_flat_1865_9b.b500.rsr} & \fact{C1.rows.comp_flat_1865_9b.b500.no_ovl} & \fact{C1.rows.comp_flat_1865_9b.b500.tbox4} & \fact{C1.rows.comp_flat_1865_9b.b500.port} & \fact{C1.rows.comp_flat_1865_9b.b500.qwen27b_overall} & \fact{C1.rows.comp_flat_1865_9b.b500.role3a_overall} & \fact{C1.rows.comp_flat_1865_9b.pbb.s_det} & \textbf{\fact{C1.rows.comp_flat_1865_9b.pbb.rsr}} & \fact{C1.rows.comp_flat_1865_9b.pbb.qwen27b_all292} \\
Global quantized coordinates & \fact{C1.rows.global_int_9b.b500.s_det} & \fact{C1.rows.global_int_9b.b500.rsr} & \fact{C1.rows.global_int_9b.b500.no_ovl} & \fact{C1.rows.global_int_9b.b500.tbox4} & \fact{C1.rows.global_int_9b.b500.port} & \fact{C1.rows.global_int_9b.b500.qwen27b_overall} & \fact{C1.rows.global_int_9b.b500.role3a_overall} & \fact{C1.rows.global_int_9b.pbb.s_det} & \fact{C1.rows.global_int_9b.pbb.rsr} & \fact{C1.rows.global_int_9b.pbb.qwen27b_all292} \\
CT without symbolic ports & \fact{C1.rows.ct_noport_9b.b500.s_det} & \fact{C1.rows.ct_noport_9b.b500.rsr} & \textbf{\fact{C1.rows.ct_noport_9b.b500.no_ovl}} & \fact{C1.rows.ct_noport_9b.b500.tbox4} & \fact{C1.rows.ct_noport_9b.b500.port} & \fact{C1.rows.ct_noport_9b.b500.qwen27b_overall} & \fact{C1.rows.ct_noport_9b.b500.role3a_overall} & \fact{C1.rows.ct_noport_9b.pbb.s_det} & \fact{C1.rows.ct_noport_9b.pbb.rsr} & \fact{C1.rows.ct_noport_9b.pbb.qwen27b_all292} \\
\midrule
\multicolumn{11}{@{}l}{\textit{Full-Corpus Representation, Text-Weighting, and WiSE-FT Ablations}} \\
Flat-SVG SFT & \fact{C1.rows.flat_sft_9b_w3.b500.s_det} & \textbf{\fact{C1.rows.flat_sft_9b_w3.b500.rsr}} & \fact{C1.rows.flat_sft_9b_w3.b500.no_ovl} & \fact{C1.rows.flat_sft_9b_w3.b500.tbox4} & \fact{C1.rows.flat_sft_9b_w3.b500.port} & \fact{C1.rows.flat_sft_9b_w3.b500.qwen27b_overall} & \fact{C1.rows.flat_sft_9b_w3.b500.role3a_overall} & \fact{C1.rows.flat_sft_9b_w3.pbb.s_det} & \fact{C1.rows.flat_sft_9b_w3.pbb.rsr} & \fact{C1.rows.flat_sft_9b_w3.pbb.qwen27b_all292} \\
CT SFT, no WiSE-FT ($s{=}1.00$) & \fact{C1.rows.ct_sft_9b_w3_s1p00.b500.s_det} & \fact{C1.rows.ct_sft_9b_w3_s1p00.b500.rsr} & \fact{C1.rows.ct_sft_9b_w3_s1p00.b500.no_ovl} & \fact{C1.rows.ct_sft_9b_w3_s1p00.b500.tbox4} & \textbf{\fact{C1.rows.ct_sft_9b_w3_s1p00.b500.port}} & \fact{C1.rows.ct_sft_9b_w3_s1p00.b500.qwen27b_overall} & \fact{C1.rows.ct_sft_9b_w3_s1p00.b500.role3a_overall} & \fact{C1.rows.ct_sft_9b_w3_s1p00.pbb.s_det} & \fact{C1.rows.ct_sft_9b_w3_s1p00.pbb.rsr} & \fact{C1.rows.ct_sft_9b_w3_s1p00.pbb.qwen27b_all292} \\
CT SFT, unweighted text ($w_{\text{text}}{=}1.0$) & \fact{C1.rows.ct_sft_9b_w1.b500.s_det} & \fact{C1.rows.ct_sft_9b_w1.b500.rsr} & \fact{C1.rows.ct_sft_9b_w1.b500.no_ovl} & \textbf{\fact{C1.rows.ct_sft_9b_w1.b500.tbox4}} & \textbf{\fact{C1.rows.ct_sft_9b_w1.b500.port}} & \fact{C1.rows.ct_sft_9b_w1.b500.qwen27b_overall} & \fact{C1.rows.ct_sft_9b_w1.b500.role3a_overall} & \fact{C1.rows.ct_sft_9b_w1.pbb.s_det} & \fact{C1.rows.ct_sft_9b_w1.pbb.rsr} & \fact{C1.rows.ct_sft_9b_w1.pbb.qwen27b_all292} \\
CT SFT (Ours) & \textbf{\fact{C1.rows.ct_sft_9b_w3.b500.s_det}} & \fact{C1.rows.ct_sft_9b_w3.b500.rsr} & \fact{C1.rows.ct_sft_9b_w3.b500.no_ovl} & \fact{C1.rows.ct_sft_9b_w3.b500.tbox4} & \textbf{\fact{C1.rows.ct_sft_9b_w3.b500.port}} & \textbf{\fact{C1.rows.ct_sft_9b_w3.b500.qwen27b_overall}} & \textbf{\fact{C1.rows.ct_sft_9b_w3.b500.role3a_overall}} & \textbf{\fact{C1.rows.ct_sft_9b_w3.pbb.s_det}} & \fact{C1.rows.ct_sft_9b_w3.pbb.rsr} & \textbf{\fact{C1.rows.ct_sft_9b_w3.pbb.qwen27b_all292}} \\
\bottomrule
\end{tabular*}
\end{table*}

Table~\ref{tab:abl_rep_sft} holds the corpus fixed at 1,865 diagrams
and varies only the representation.

\paragraph{Coordinate space}\label{app:rep_sft}
Raw-Redraw Flat-SVG collapses to $S_{\text{det}} = \fact{C1.rows.raw_flat_1865_9b.b500.s_det}$ at
\fact{C1.rows.raw_flat_1865_9b.b500.rsr}\% render success. The cause is
length. Verbose XML paths average
\fact{C1.rows.raw_flat_1865_9b.b500.avg_tokens} tokens, and
\fact{C1.rows.raw_flat_1865_9b.b500.truncated} of 500 outputs hit the
token cap, along with \fact{C1.rows.raw_flat_1865_9b.pbb.truncated} of
292 on PaperBananaBench. Compiling the same 1,865 trees into canonical
SVG shortens sequences to
\fact{C1.rows.comp_flat_1865_9b.b500.avg_tokens} tokens and lifts
$S_{\text{det}}$ to \fact{C1.rows.comp_flat_1865_9b.b500.s_det}.

That version renders well and still cannot be measured properly. It
reaches \fact{C1.rows.comp_flat_1865_9b.pbb.rsr}\% render success on
PaperBananaBench, yet emits no closed shape container anywhere, which
leaves container-conditioned overlap and containment undefined. The
judge scores it \fact{C1.rows.comp_flat_1865_9b.pbb.qwen27b_all292}\%.
Quantizing coordinates onto a global grid reaches
$S_{\text{det}} = \fact{C1.rows.global_int_9b.b500.s_det}$. Nesting
containers without ports restores hierarchical sizing, to
$S_{\text{det}} = \fact{C1.rows.ct_noport_9b.b500.s_det}$ and
\fact{C1.rows.ct_noport_9b.b500.no_ovl}\% non-overlap, but pixel
endpoints still cap port attachment at
\fact{C1.rows.ct_noport_9b.b500.port}\%.

\begin{table*}[t!]
\caption{Multi-dimension VLM rubric and token-length breakdown across 9B SFT ablations.}
\label{tab:app_c1_vlm_hyg}
\centering
 \small \setlength{\tabcolsep}{1.5pt}
\begin{tabular*}{\linewidth}{@{\extracolsep{\fill}}lrrrrrrrrrr@{}}
\toprule
Supervised variant (9B) & 27B-F & 27B-C & 27B-R & 27B-A & CF-F & CF-R & SemF1 & AvgTok & Trunc & Lat(s) \\
\midrule
Flat-SVG, raw redraw & \fact{C1.rows.raw_flat_1865_9b.b500.qwen27b_faith} & \fact{C1.rows.raw_flat_1865_9b.b500.qwen27b_conc} & \fact{C1.rows.raw_flat_1865_9b.b500.qwen27b_read} & \fact{C1.rows.raw_flat_1865_9b.b500.qwen27b_aesth} & \fact{C1.rows.raw_flat_1865_9b.b500.role3a_faith} & \fact{C1.rows.raw_flat_1865_9b.b500.role3a_read} & \fact{C1.rows.raw_flat_1865_9b.b500.sem_f1} & \fact{C1.rows.raw_flat_1865_9b.b500.avg_tokens} & \fact{C1.rows.raw_flat_1865_9b.b500.truncated} & \fact{C1.rows.raw_flat_1865_9b.b500.latency_sec} \\
Flat-SVG, compiled & \fact{C1.rows.comp_flat_1865_9b.b500.qwen27b_faith} & \fact{C1.rows.comp_flat_1865_9b.b500.qwen27b_conc} & \fact{C1.rows.comp_flat_1865_9b.b500.qwen27b_read} & \fact{C1.rows.comp_flat_1865_9b.b500.qwen27b_aesth} & \fact{C1.rows.comp_flat_1865_9b.b500.role3a_faith} & \fact{C1.rows.comp_flat_1865_9b.b500.role3a_read} & \fact{C1.rows.comp_flat_1865_9b.b500.sem_f1} & \textbf{\fact{C1.rows.comp_flat_1865_9b.b500.avg_tokens}} & \fact{C1.rows.comp_flat_1865_9b.b500.truncated} & \textbf{\fact{C1.rows.comp_flat_1865_9b.b500.latency_sec}} \\
Global quantized coordinates & \fact{C1.rows.global_int_9b.b500.qwen27b_faith} & \fact{C1.rows.global_int_9b.b500.qwen27b_conc} & \fact{C1.rows.global_int_9b.b500.qwen27b_read} & \fact{C1.rows.global_int_9b.b500.qwen27b_aesth} & \fact{C1.rows.global_int_9b.b500.role3a_faith} & \fact{C1.rows.global_int_9b.b500.role3a_read} & \fact{C1.rows.global_int_9b.b500.sem_f1} & \fact{C1.rows.global_int_9b.b500.avg_tokens} & \fact{C1.rows.global_int_9b.b500.truncated} & \fact{C1.rows.global_int_9b.b500.latency_sec} \\
CT without symbolic ports & \fact{C1.rows.ct_noport_9b.b500.qwen27b_faith} & \fact{C1.rows.ct_noport_9b.b500.qwen27b_conc} & \fact{C1.rows.ct_noport_9b.b500.qwen27b_read} & \fact{C1.rows.ct_noport_9b.b500.qwen27b_aesth} & \fact{C1.rows.ct_noport_9b.b500.role3a_faith} & \fact{C1.rows.ct_noport_9b.b500.role3a_read} & \fact{C1.rows.ct_noport_9b.b500.sem_f1} & \fact{C1.rows.ct_noport_9b.b500.avg_tokens} & \fact{C1.rows.ct_noport_9b.b500.truncated} & \fact{C1.rows.ct_noport_9b.b500.latency_sec} \\
Flat-SVG SFT & \fact{C1.rows.flat_sft_9b_w3.b500.qwen27b_faith} & \fact{C1.rows.flat_sft_9b_w3.b500.qwen27b_conc} & \fact{C1.rows.flat_sft_9b_w3.b500.qwen27b_read} & \fact{C1.rows.flat_sft_9b_w3.b500.qwen27b_aesth} & \fact{C1.rows.flat_sft_9b_w3.b500.role3a_faith} & \textbf{\fact{C1.rows.flat_sft_9b_w3.b500.role3a_read}} & \textbf{\fact{C1.rows.flat_sft_9b_w3.b500.sem_f1}} & \fact{C1.rows.flat_sft_9b_w3.b500.avg_tokens} & \textbf{\fact{C1.rows.flat_sft_9b_w3.b500.truncated}} & \fact{C1.rows.flat_sft_9b_w3.b500.latency_sec} \\
CT SFT, no WiSE-FT ($s{=}1.00$) & \fact{C1.rows.ct_sft_9b_w3_s1p00.b500.qwen27b_faith} & \fact{C1.rows.ct_sft_9b_w3_s1p00.b500.qwen27b_conc} & \fact{C1.rows.ct_sft_9b_w3_s1p00.b500.qwen27b_read} & \fact{C1.rows.ct_sft_9b_w3_s1p00.b500.qwen27b_aesth} & \fact{C1.rows.ct_sft_9b_w3_s1p00.b500.role3a_faith} & \fact{C1.rows.ct_sft_9b_w3_s1p00.b500.role3a_read} & \fact{C1.rows.ct_sft_9b_w3_s1p00.b500.sem_f1} & \fact{C1.rows.ct_sft_9b_w3_s1p00.b500.avg_tokens} & \fact{C1.rows.ct_sft_9b_w3_s1p00.b500.truncated} & \fact{C1.rows.ct_sft_9b_w3_s1p00.b500.latency_sec} \\
CT SFT, unweighted text ($w_{\text{text}}{=}1.0$) & \fact{C1.rows.ct_sft_9b_w1.b500.qwen27b_faith} & \fact{C1.rows.ct_sft_9b_w1.b500.qwen27b_conc} & \fact{C1.rows.ct_sft_9b_w1.b500.qwen27b_read} & \fact{C1.rows.ct_sft_9b_w1.b500.qwen27b_aesth} & \fact{C1.rows.ct_sft_9b_w1.b500.role3a_faith} & \fact{C1.rows.ct_sft_9b_w1.b500.role3a_read} & \fact{C1.rows.ct_sft_9b_w1.b500.sem_f1} & \fact{C1.rows.ct_sft_9b_w1.b500.avg_tokens} & \fact{C1.rows.ct_sft_9b_w1.b500.truncated} & \fact{C1.rows.ct_sft_9b_w1.b500.latency_sec} \\
CT SFT (Ours) & \textbf{\fact{C1.rows.ct_sft_9b_w3.b500.qwen27b_faith}} & \textbf{\fact{C1.rows.ct_sft_9b_w3.b500.qwen27b_conc}} & \textbf{\fact{C1.rows.ct_sft_9b_w3.b500.qwen27b_read}} & \textbf{\fact{C1.rows.ct_sft_9b_w3.b500.qwen27b_aesth}} & \textbf{\fact{C1.rows.ct_sft_9b_w3.b500.role3a_faith}} & \fact{C1.rows.ct_sft_9b_w3.b500.role3a_read} & \fact{C1.rows.ct_sft_9b_w3.b500.sem_f1} & \fact{C1.rows.ct_sft_9b_w3.b500.avg_tokens} & \fact{C1.rows.ct_sft_9b_w3.b500.truncated} & \fact{C1.rows.ct_sft_9b_w3.b500.latency_sec} \\
\bottomrule
\end{tabular*}
\end{table*}

\paragraph{The render-rate artifact}
Table~\ref{tab:app_c1_vlm_hyg} shows Flat-SVG SFT above Container-Tree
SFT on raw render success: \fact{C1.rows.flat_sft_9b_w3.b500.rsr}\%
against \fact{C1.rows.ct_sft_9b_w3.b500.rsr}\% on Text2SVG-Bench, and
\fact{C1.rows.flat_sft_9b_w3.pbb.rsr}\% against
\fact{C1.rows.ct_sft_9b_w3.pbb.rsr}\% on PaperBananaBench. This is a
measurement artifact, not a quality difference. A browser renders any
well-formed flat SVG leniently, while the Container-Tree schema
rejects a malformed tree outright. Truncation is scored zero in both
cases and is comparable:
\fact{C1.rows.flat_sft_9b_w3.b500.truncated} of 500 for Flat-SVG SFT
against \fact{C1.rows.ct_sft_9b_w3.b500.truncated} for Container-Tree
SFT. On every measurement that is not render success, the
Container-Tree wins: text containment
\fact{C1.rows.ct_sft_9b_w3.b500.tbox4}\% against
\fact{C1.rows.flat_sft_9b_w3.b500.tbox4}\%, port attachment
\fact{C1.rows.ct_sft_9b_w3.b500.port}\% against
\fact{C1.rows.flat_sft_9b_w3.b500.port}\%, and faithfulness
\fact{C1.rows.ct_sft_9b_w3.b500.qwen27b_faith} against
\fact{C1.rows.flat_sft_9b_w3.b500.qwen27b_faith}. It trails slightly on
semantic F1, \fact{C1.rows.ct_sft_9b_w3.b500.sem_f1} against
\fact{C1.rows.flat_sft_9b_w3.b500.sem_f1}.

\paragraph{Supervised initialization}
We weight semantic label tokens at three times the structural tokens.
This costs a little semantic F1, which moves from
\fact{C1.rows.ct_sft_9b_w1.b500.sem_f1} to
\fact{C1.rows.ct_sft_9b_w3.b500.sem_f1}, and buys compliance, which
moves from \fact{C1.rows.ct_sft_9b_w1.b500.s_det} to
\fact{C1.rows.ct_sft_9b_w3.b500.s_det}, and faithfulness, from
\fact{C1.rows.ct_sft_9b_w1.b500.qwen27b_faith} to
\fact{C1.rows.ct_sft_9b_w3.b500.qwen27b_faith}. We then interpolate the
fine-tuned weights back toward the pretrained ones at $s = 0.65$
\citep{wortsman2022wiseft}. Against no interpolation, truncated outputs
fall from \fact{C1.rows.ct_sft_9b_w3_s1p00.b500.truncated} to
\fact{C1.rows.ct_sft_9b_w3.b500.truncated} and faithfulness rises from
\fact{C1.rows.ct_sft_9b_w3_s1p00.b500.qwen27b_faith} to
\fact{C1.rows.ct_sft_9b_w3.b500.qwen27b_faith}. The two terms address
different failures and compose.

\paragraph{Scoring both representations alike}\label{app:flat_probe}
A sceptical reading of our geometric numbers is that the Container-Tree
is scored by a measurement that it defines. This section removes that
objection. We strip the group hierarchy and the port attributes out of
every compiled diagram and re-measure both representations with the
same raw-primitive heuristic, the one that is natural for flat SVG.
The ordering does not change.

\begin{table*}[t!]
\caption{Cross-representation comparison of native and flat-primitive geometric scoring.}
\label{tab:flat_sidecar}
\centering
 \small \setlength{\tabcolsep}{1.6pt}
\begin{tabular*}{\linewidth}{@{\extracolsep{\fill}}lrrrrrrrr@{}}
\toprule
Configuration & Nat. B500 & Flat B500 & NoOvl & TBox4 & Port & Nat. PBB & Flat PBB & PBB Port \\
\midrule
Flat-SVG SFT & \fact{C1.rows.flat_sft_9b_w3.b500.s_det} & \fact{C1.rows.flat_sft_9b_w3.b500.s_det} & \fact{C1.rows.flat_sft_9b_w3.b500.no_ovl} & \fact{C1.rows.flat_sft_9b_w3.b500.tbox4} & \fact{C1.rows.flat_sft_9b_w3.b500.port} & \fact{C1.rows.flat_sft_9b_w3.pbb.s_det} & \fact{C1.rows.flat_sft_9b_w3.pbb.s_det} & \fact{C1.rows.flat_sft_9b_w3.pbb.port} \\
CT SFT & \fact{C1.rows.ct_sft_9b_w3.b500.s_det} & \fact{C1.rows.ct_sft_9b_w3.flat_sidecar.b500.s_det} & \fact{C1.rows.ct_sft_9b_w3.flat_sidecar.b500.no_ovl} & \fact{C1.rows.ct_sft_9b_w3.flat_sidecar.b500.tbox4} & \fact{C1.rows.ct_sft_9b_w3.flat_sidecar.b500.port} & \fact{C1.rows.ct_sft_9b_w3.pbb.s_det} & \fact{C1.rows.ct_sft_9b_w3.flat_sidecar.pbb.s_det} & \fact{C1.rows.ct_sft_9b_w3.flat_sidecar.pbb.port} \\
Flat-SVG + Scalar GRPO + Centered Visual TFM & \fact{C2.rows.flat_grpo_vtfm_9b.b500.s_det} & \fact{C2.rows.flat_grpo_vtfm_9b.b500.s_det} & \fact{C2.rows.flat_grpo_vtfm_9b.b500.no_ovl} & \fact{C2.rows.flat_grpo_vtfm_9b.b500.tbox4} & \fact{C2.rows.flat_grpo_vtfm_9b.b500.port} & \fact{C2.rows.flat_grpo_vtfm_9b.pbb.s_det} & \fact{C2.rows.flat_grpo_vtfm_9b.pbb.s_det} & \fact{C2.rows.flat_grpo_vtfm_9b.pbb.port} \\
CT + Scalar GRPO + Centered Visual TFM & \fact{C2.rows.ct_grpo_vtfm_9b.b500.s_det} & \fact{C2.rows.ct_grpo_vtfm_9b.flat_sidecar.b500.s_det} & \fact{C2.rows.ct_grpo_vtfm_9b.flat_sidecar.b500.no_ovl} & \fact{C2.rows.ct_grpo_vtfm_9b.flat_sidecar.b500.tbox4} & \fact{C2.rows.ct_grpo_vtfm_9b.flat_sidecar.b500.port} & \fact{C2.rows.ct_grpo_vtfm_9b.pbb.s_det} & \fact{C2.rows.ct_grpo_vtfm_9b.flat_sidecar.pbb.s_det} & \fact{C2.rows.ct_grpo_vtfm_9b.flat_sidecar.pbb.port} \\
CT + Centered Visual TFM & \fact{C2.rows.ct_vtfm_pure_9b.b500.s_det} & \fact{C2.rows.ct_vtfm_pure_9b.flat_sidecar.b500.s_det} & \fact{C2.rows.ct_vtfm_pure_9b.flat_sidecar.b500.no_ovl} & \fact{C2.rows.ct_vtfm_pure_9b.flat_sidecar.b500.tbox4} & \fact{C2.rows.ct_vtfm_pure_9b.flat_sidecar.b500.port} & \fact{C2.rows.ct_vtfm_pure_9b.pbb.s_det} & \fact{C2.rows.ct_vtfm_pure_9b.flat_sidecar.pbb.s_det} & \fact{C2.rows.ct_vtfm_pure_9b.flat_sidecar.pbb.port} \\
\bottomrule
\end{tabular*}
\end{table*}

Table~\ref{tab:flat_sidecar} re-scores every Container-Tree policy with
the group hierarchy and the port attributes stripped out of the
compiled SVG, so both representations face the raw-primitive perimeter
heuristic that is natural for flat output.

Our policies survive the change. PaperAvocado-9B records
\fact{C2.rows.ct_vtfm_pure_9b.flat_sidecar.b500.no_ovl}\% stripped
non-overlap, \fact{C2.rows.ct_vtfm_pure_9b.flat_sidecar.b500.tbox4}\%
containment and
\fact{C2.rows.ct_vtfm_pure_9b.flat_sidecar.b500.port}\% port
attachment, the highest stripped compliance of any 9B model at
\fact{C2.rows.ct_vtfm_pure_9b.flat_sidecar.b500.s_det} on
Text2SVG-Bench and
\fact{C2.rows.ct_vtfm_pure_9b.flat_sidecar.pbb.s_det} out of
distribution; Scalar GRPO + Centered Visual TFM records
\fact{C2.rows.ct_grpo_vtfm_9b.flat_sidecar.b500.no_ovl}\% non-overlap,
\fact{C2.rows.ct_grpo_vtfm_9b.flat_sidecar.b500.tbox4}\% containment,
and \fact{C2.rows.ct_grpo_vtfm_9b.flat_sidecar.b500.no_tcoll}\% text
non-collision. The token-level baselines do not survive it. Privileged
Text OPSD falls to
\fact{C5.rows.ct_txt_opsd_9b.flat_sidecar.b500.tbox4}\% containment on
Text2SVG-Bench and
\fact{C5.rows.ct_txt_opsd_9b.flat_sidecar.pbb.tbox4}\% on
PaperBananaBench.

One number does move, and it is worth explaining. The verifiable port
reward credits all five named ports equally, including the centroid.
Scalar GRPO + Centered Visual TFM therefore keeps some endpoints at box interiors,
which a perimeter heuristic cannot see as attached: stripped port
attachment reads
\fact{C2.rows.ct_grpo_vtfm_9b.flat_sidecar.b500.port}\%, for a stripped $S_{\text{det}}$ of
\fact{C2.rows.ct_grpo_vtfm_9b.flat_sidecar.b500.s_det} against
\fact{C2.rows.flat_grpo_vtfm_9b.b500.s_det} for flat SVG under the same
objective. PaperAvocado-9B has no port-agnostic bonus to collect, so it is
penalized visually for interior line crossings and routes to perimeters
instead, which is why its stripped attachment reaches
\fact{C2.rows.ct_vtfm_pure_9b.flat_sidecar.pbb.port}\% out of
distribution. Dropping the verifiable terms removes the incentive that
produced the artifact.

\section{Training Dynamics}\label{app:horizon}
Reward hacking usually shows up late, as compliance that keeps climbing
while the diagrams get worse, or as outputs that grow without bound.
This section tracks both across the optimization horizon, for the
Scalar GRPO + Centered Visual TFM configuration, the one whose reward
contains every term and therefore has the most to hack. Compliance
rises across the horizon on both benchmarks and peaks at Step 120 on
the held-out split, output length contracts rather than inflates, and
repetition loops become rarer, which is the opposite of what a hacked
reward produces.

\begin{table*}[t!]
\caption{Deterministic RL training-horizon trajectories on Text2SVG-Bench and PaperBananaBench.}
\label{tab:sens_w1b}
\centering
 \small \setlength{\tabcolsep}{1.8pt}
\begin{tabular*}{\linewidth}{@{\extracolsep{\fill}}lrrrrrr@{}}
\toprule
Configuration and step (9B CT) & B500 $S_{\text{det}}$ & B500 RSR & AvgTok & PBB $S_{\text{det}}$ & PBB RSR & Loops \\
\midrule
\multicolumn{7}{@{}l}{\textit{Scalar GRPO + Centered Visual TFM trajectory}} \\
Scalar GRPO + Centered Visual TFM (Step 30) & \fact{C6.test_sens.sens_ct_vtfm_9b_s30.b500_s_det} & \fact{C6.test_sens.sens_ct_vtfm_9b_s30.b500_rsr} & \fact{C6.test_sens.sens_ct_vtfm_9b_s30.b500_avg_tokens} & \fact{C6.test_sens.sens_ct_vtfm_9b_s30.pbb_s_det} & \fact{C6.test_sens.sens_ct_vtfm_9b_s30.pbb_rsr} & \fact{C6.test_sens.sens_ct_vtfm_9b_s30.pbb_loop_count} \\
Scalar GRPO + Centered Visual TFM (Step 120) & \fact{C6.test_sens.sens_ct_vtfm_9b_s120.b500_s_det} & \fact{C6.test_sens.sens_ct_vtfm_9b_s120.b500_rsr} & \fact{C6.test_sens.sens_ct_vtfm_9b_s120.b500_avg_tokens} & \fact{C6.test_sens.sens_ct_vtfm_9b_s120.pbb_s_det} & \fact{C6.test_sens.sens_ct_vtfm_9b_s120.pbb_rsr} & \fact{C6.test_sens.sens_ct_vtfm_9b_s120.pbb_loop_count} \\
Scalar GRPO + Centered Visual TFM (Step 150) & \textbf{\fact{C2.rows.ct_grpo_vtfm_9b.b500.s_det}} & \textbf{\fact{C2.rows.ct_grpo_vtfm_9b.b500.rsr}} & \textbf{\fact{C2.rows.ct_grpo_vtfm_9b.b500.avg_tokens}} & \textbf{\fact{C2.rows.ct_grpo_vtfm_9b.pbb.s_det}} & \textbf{\fact{C2.rows.ct_grpo_vtfm_9b.pbb.rsr}} & \textbf{\fact{C2.rows.ct_grpo_vtfm_9b.pbb.loop_count}} \\
\midrule
\multicolumn{7}{@{}l}{\textit{Scalar GRPO and OPSD trajectories}} \\
Scalar GRPO (Step 30) & \fact{C6.test_sens.sens_ct_geom_sem_9b_s30.b500_s_det} & \fact{C6.test_sens.sens_ct_geom_sem_9b_s30.b500_rsr} & \fact{C6.test_sens.sens_ct_geom_sem_9b_s30.b500_avg_tokens} & \fact{C6.test_sens.sens_ct_geom_sem_9b_s30.pbb_s_det} & \fact{C6.test_sens.sens_ct_geom_sem_9b_s30.pbb_rsr} & \fact{C6.test_sens.sens_ct_geom_sem_9b_s30.pbb_loop_count} \\
Scalar GRPO (Step 75) & \fact{C6.test_sens.sens_ct_geom_sem_9b_s75.b500_s_det} & \fact{C6.test_sens.sens_ct_geom_sem_9b_s75.b500_rsr} & \fact{C6.test_sens.sens_ct_geom_sem_9b_s75.b500_avg_tokens} & \fact{C6.test_sens.sens_ct_geom_sem_9b_s75.pbb_s_det} & \fact{C6.test_sens.sens_ct_geom_sem_9b_s75.pbb_rsr} & \fact{C6.test_sens.sens_ct_geom_sem_9b_s75.pbb_loop_count} \\
Anti-Copy OPSD (Step 30) & \fact{C6.test_sens.sens_ct_cm_opsd_9b_s30.b500_s_det} & \fact{C6.test_sens.sens_ct_cm_opsd_9b_s30.b500_rsr} & \fact{C6.test_sens.sens_ct_cm_opsd_9b_s30.b500_avg_tokens} & \fact{C6.test_sens.sens_ct_cm_opsd_9b_s30.pbb_s_det} & \fact{C6.test_sens.sens_ct_cm_opsd_9b_s30.pbb_rsr} & \fact{C6.test_sens.sens_ct_cm_opsd_9b_s30.pbb_loop_count} \\
Anti-Copy OPSD (Step 60) & \fact{C6.test_sens.sens_ct_cm_opsd_9b_s60.b500_s_det} & \fact{C6.test_sens.sens_ct_cm_opsd_9b_s60.b500_rsr} & \fact{C6.test_sens.sens_ct_cm_opsd_9b_s60.b500_avg_tokens} & \fact{C6.test_sens.sens_ct_cm_opsd_9b_s60.pbb_s_det} & \fact{C6.test_sens.sens_ct_cm_opsd_9b_s60.pbb_rsr} & \fact{C6.test_sens.sens_ct_cm_opsd_9b_s60.pbb_loop_count} \\
Ref-Only OPSD (Step 30) & \fact{C6.test_sens.sens_ct_cm_ref_9b_s30.b500_s_det} & \fact{C6.test_sens.sens_ct_cm_ref_9b_s30.b500_rsr} & \fact{C6.test_sens.sens_ct_cm_ref_9b_s30.b500_avg_tokens} & \fact{C6.test_sens.sens_ct_cm_ref_9b_s30.pbb_s_det} & \fact{C6.test_sens.sens_ct_cm_ref_9b_s30.pbb_rsr} & \fact{C6.test_sens.sens_ct_cm_ref_9b_s30.pbb_loop_count} \\
Ref-Only OPSD (Step 150) & \fact{C5.rows.ct_cm_ref_9b.b500.s_det} & \fact{C5.rows.ct_cm_ref_9b.b500.rsr} & \fact{C5.rows.ct_cm_ref_9b.b500.avg_tokens} & \fact{C5.rows.ct_cm_ref_9b.pbb.s_det} & \fact{C5.rows.ct_cm_ref_9b.pbb.rsr} & \fact{C5.rows.ct_cm_ref_9b.pbb.loop_count} \\
\bottomrule
\end{tabular*}
\end{table*}

\begin{table*}[t!]
\caption{30-step 9B RL dynamics on the \fact{C6.protocol.split_dev_v5}-diagram held-out split.}
\label{tab:app_step_dynamics}
\centering
 \small \setlength{\tabcolsep}{1.8pt}
\begin{tabular*}{\linewidth}{@{\extracolsep{\fill}}lrrrrrrr@{}}
\toprule
RL objective (9B) & Step 30 & Step 60 & Step 90 & Step 120 & Step 150 & Tok@30 & Tok@150 \\
\midrule
CT + Anti-Copy OPSD & \fact{C6.dev_eager.ct_cm_opsd_9b_step30.s_det} & \fact{C6.dev_eager.ct_cm_opsd_9b_step60.s_det} & \fact{C6.dev_eager.ct_cm_opsd_9b_step90.s_det} & \fact{C6.dev_eager.ct_cm_opsd_9b_step120.s_det} & \fact{C6.dev_eager.ct_cm_opsd_9b_step150.s_det} & \fact{C6.dev_eager.ct_cm_opsd_9b_step30.avg_tokens} & \fact{C6.dev_eager.ct_cm_opsd_9b_step150.avg_tokens} \\
CT + Ref-Only visual OPSD & \textbf{\fact{C6.dev_eager.ct_cm_ref_9b_step30.s_det}} & \fact{C6.dev_eager.ct_cm_ref_9b_step60.s_det} & \fact{C6.dev_eager.ct_cm_ref_9b_step90.s_det} & \fact{C6.dev_eager.ct_cm_ref_9b_step120.s_det} & \fact{C6.dev_eager.ct_cm_ref_9b_step150.s_det} & \textbf{\fact{C6.dev_eager.ct_cm_ref_9b_step30.avg_tokens}} & \fact{C6.dev_eager.ct_cm_ref_9b_step150.avg_tokens} \\
CT + Scalar GRPO & \fact{C6.dev_eager.ct_grpo_geom_sem_9b_step30.s_det} & \fact{C6.dev_eager.ct_grpo_geom_sem_9b_step60.s_det} & \fact{C6.dev_eager.ct_grpo_geom_sem_9b_step90.s_det} & \fact{C6.dev_eager.ct_grpo_geom_sem_9b_step120.s_det} & \fact{C6.dev_eager.ct_grpo_geom_sem_9b_step150.s_det} & \fact{C6.dev_eager.ct_grpo_geom_sem_9b_step30.avg_tokens} & \fact{C6.dev_eager.ct_grpo_geom_sem_9b_step150.avg_tokens} \\
CT + Scalar GRPO + Centered Visual TFM & \fact{C6.dev_eager.ct_grpo_vtfm_9b_step30.s_det} & \textbf{\fact{C6.dev_eager.ct_grpo_vtfm_9b_step60.s_det}} & \textbf{\fact{C6.dev_eager.ct_grpo_vtfm_9b_step90.s_det}} & \textbf{\fact{C6.dev_eager.ct_grpo_vtfm_9b_step120.s_det}} & \textbf{\fact{C6.dev_eager.ct_grpo_vtfm_9b_step150.s_det}} & \fact{C6.dev_eager.ct_grpo_vtfm_9b_step30.avg_tokens} & \textbf{\fact{C6.dev_eager.ct_grpo_vtfm_9b_step150.avg_tokens}} \\
\bottomrule
\end{tabular*}
\end{table*}

Table~\ref{tab:sens_w1b} traces the optimization horizon on both
benchmarks, and Table~\ref{tab:app_step_dynamics} every 30 steps on the
disjoint \fact{C6.protocol.split_dev_v5}-diagram held-out split.

Everything moves the right way at once. Compliance climbs from \fact{C6.test_sens.sens_ct_vtfm_9b_s30.b500_s_det}
at Step 30 to \fact{C6.test_sens.sens_ct_vtfm_9b_s120.b500_s_det} at
Step 120 and \fact{C2.rows.ct_grpo_vtfm_9b.b500.s_det} at Step 150, at
\fact{C2.rows.ct_grpo_vtfm_9b.b500.rsr}\% render success. Output length
contracts over the same window, from
\fact{C6.test_sens.sens_ct_vtfm_9b_s30.b500_avg_tokens} to
\fact{C2.rows.ct_grpo_vtfm_9b.b500.avg_tokens} tokens. Out of
distribution the picture is the same: PaperBananaBench compliance rises
from \fact{C6.test_sens.sens_ct_vtfm_9b_s30.pbb_s_det} to
\fact{C6.test_sens.sens_ct_vtfm_9b_s120.pbb_s_det} to
\fact{C2.rows.ct_grpo_vtfm_9b.pbb.s_det} while repetition loops fall
from \fact{C6.test_sens.sens_ct_vtfm_9b_s30.pbb_loop_count} to
\fact{C2.rows.ct_grpo_vtfm_9b.pbb.loop_count}.

The verifiable-only reward does the opposite, and it does it early. It
peaks at $S_{\text{det}} = \fact{C6.test_sens.sens_ct_geom_sem_9b_s30.b500_s_det}$
by Step 30 and then starts over-generating repeated nodes to farm
lexical recall. By Step 75 its length has swollen from
\fact{C6.test_sens.sens_ct_geom_sem_9b_s30.b500_avg_tokens} to
\fact{C6.test_sens.sens_ct_geom_sem_9b_s75.b500_avg_tokens} tokens and
its out-of-distribution loops from
\fact{C6.test_sens.sens_ct_geom_sem_9b_s30.pbb_loop_count} to
\fact{C6.test_sens.sens_ct_geom_sem_9b_s75.pbb_loop_count}. Token-level
self-distillation drifts the same way under unaligned KL pressure
\citep{zhao2026opsd}. Contrastive OPSD grows from
\fact{C6.test_sens.sens_ct_cm_opsd_9b_s30.b500_avg_tokens} tokens at
Step 30 to \fact{C6.test_sens.sens_ct_cm_opsd_9b_s60.b500_avg_tokens} at
Step 60 while its compliance falls from
\fact{C6.test_sens.sens_ct_cm_opsd_9b_s30.b500_s_det} to
\fact{C6.test_sens.sens_ct_cm_opsd_9b_s60.b500_s_det}. Reference-Only
OPSD grows from \fact{C6.test_sens.sens_ct_cm_ref_9b_s30.b500_avg_tokens}
to \fact{C5.rows.ct_cm_ref_9b.b500.avg_tokens} tokens by Step 150 as its
loops rise from \fact{C6.test_sens.sens_ct_cm_ref_9b_s30.pbb_loop_count}
to \fact{C5.rows.ct_cm_ref_9b.pbb.loop_count}. Length growth with
falling compliance is what a hacked reward looks like, and the centered
margin is the only objective here that does not show it.

\section{Credit Grounding}\label{app:grounding}
This section is the audit behind the main text's claim that token-level
credit does not survive the move to a symbolic layout tree. We work
offline on diagrams with known defects, so we know which elements are
wrong and can ask whether a credit signal lands on them. Throughout,
$\eta_T$ is the scale at which the teacher's adapter is applied: zero
means the teacher is the untouched base model, and one means it is
fully adapted. Sweeping it rules out the explanation that the teacher
simply needed more or less adaptation.

\paragraph{Copy-leakage and horizon stability} Fig.~\ref{fig:grounding}(a,b) and the diagnostics below explain why holistic centered visual margins outperform token-level OPSD on structured layout DSLs. On explicit-coordinate Flat-SVG rollout defects, naive dual-image scoring inverts element localization AUROC below chance (\fact{C4.audit_9b.by_eta.eta0p5.flat.suite_b.modes.cm_dual.el_auroc} at $\eta_T{=}1/2$ and \fact{C4.audit_9b.by_eta.eta1p0.flat.suite_b.modes.cm_dual.el_auroc} at $\eta_T{=}1$ on 9B) due to reverse-rendering copy-leakage. Anti-copy contrastive $\tilde{c}_t^{\text{cm}}$ eliminates this inversion and restores positive element localization (\fact{C4.audit_9b.by_eta.eta0p5.flat.suite_b.modes.cm_contrast.el_auroc}, length-debiased \fact{C4.audit_9b.by_eta.eta0p5.flat.suite_b.modes.cm_contrast.el_auroc_debiased} on 9B at $\eta_T{=}1/2$; \fact{C4.audit_9b.by_eta.eta1p0.flat.suite_b.modes.cm_contrast.el_auroc} / \fact{C4.audit_9b.by_eta.eta1p0.flat.suite_b.modes.cm_contrast.el_auroc_debiased} at $\eta_T{=}1$). On 9B Flat-SVG (Fig.~\ref{fig:grounding}(b)), patch-pointing AUROC on $R(y)$ reaches \fact{C4.audit_9b.by_eta.eta0p5.flat.suite_b.pointing.attn_all8_defect_img2.patch_auroc} for 8-layer attention and \fact{C4.audit_9b.by_eta.eta0p5.flat.suite_b.pointing.attn_all8_topk_neg_img2.patch_auroc} for top-$k$ negative-credit tokens (vs.\ \fact{C4.audit_9b.by_eta.eta0p5.flat.suite_b.pointing.attn_all8_control_img2.patch_auroc} clean control) alongside \fact{C4.audit_9b.by_eta.eta0p5.flat.suite_b.pointing.grad_defect_img2.patch_auroc} (vs.\ \fact{C4.audit_9b.by_eta.eta0p5.flat.suite_b.pointing.grad_control_img2.patch_auroc}) for 32-layer gradient saliency, while attention-versus-gradient Spearman correlation drops from \fact{C4.audit_9b.by_eta.eta0p5.flat.suite_b.pointing.attn_vs_grad_img2_spearman_mean} (9B) on Flat-SVG to \fact{C4.audit_9b.by_eta.eta0p5.ct.suite_b.pointing.attn_vs_grad_img2_spearman_mean} on Container-Tree. Without vision-to-DSL projector alignment, unpooled token-level rollout AUROC on Container-Tree remains near chance (\fact{C4.audit_9b.by_eta.eta0p5.ct.suite_b.modes.cm_contrast.tok_auroc} on 9B), whereas holistic sequence margins score the rendered diagram directly. Across RL steps (Fig.~\ref{fig:grounding}(c), Appendix~\ref{app:horizon}), the centered margin rises from Step 30 to Step 150 (\fact{C6.test_sens.sens_ct_vtfm_9b_s30.b500_s_det} $\to$ \fact{C2.rows.ct_grpo_vtfm_9b.b500.s_det} on Text2SVG-Bench; \fact{C6.test_sens.sens_ct_vtfm_9b_s30.pbb_s_det} $\to$ \fact{C2.rows.ct_grpo_vtfm_9b.pbb.s_det} on PaperBananaBench), whereas Geometry + Semantics regresses (\fact{C6.test_sens.sens_ct_geom_sem_9b_s30.b500_s_det} $\to$ \fact{C6.test_sens.sens_ct_geom_sem_9b_s75.b500_s_det} as OOD loops grow from \fact{C6.test_sens.sens_ct_geom_sem_9b_s30.pbb_loop_count} to \fact{C6.test_sens.sens_ct_geom_sem_9b_s75.pbb_loop_count}) and Contrastive OPSD drifts (\fact{C6.test_sens.sens_ct_cm_opsd_9b_s30.b500_s_det} $\to$ \fact{C6.test_sens.sens_ct_cm_opsd_9b_s60.b500_s_det}).

\begin{table*}[t!]
\caption{Offline cross-modal credit localization across rollout and counterfactual defects.}
\label{tab:grounding_full}
\centering
 \small \setlength{\tabcolsep}{1.6pt}
\begin{tabular*}{\linewidth}{@{\extracolsep{\fill}}lrrrrrrrr@{}}
\toprule
Teacher Formulation & Tok & Rollout & Deb. & NegHit & Def. & Clean & CF & CF Deb. \\
\midrule
\multicolumn{9}{@{}l}{\textit{Qwen3.5-9B Explicit-Coordinate Flat-SVG ($\eta_T = 0.50$)}} \\
Naive Dual-Image ($I_{\text{ref}}, R(y)$) & \fact{C4.audit_9b.by_eta.eta0p5.flat.suite_b.modes.cm_dual.tok_auroc} & \fact{C4.audit_9b.by_eta.eta0p5.flat.suite_b.modes.cm_dual.el_auroc} & \fact{C4.audit_9b.by_eta.eta0p5.flat.suite_b.modes.cm_dual.el_auroc_debiased} & \fact{C4.audit_9b.by_eta.eta0p5.flat.suite_b.modes.cm_dual.neg_credit_hit_rate} & \fact{C4.audit_9b.by_eta.eta0p5.flat.suite_b.modes.cm_dual.mean_defect_raw} & \fact{C4.audit_9b.by_eta.eta0p5.flat.suite_b.modes.cm_dual.mean_clean_raw} & \fact{C4.audit_9b.by_eta.eta0p5.flat.suite_a.modes.cm_dual.el_auroc} & \fact{C4.audit_9b.by_eta.eta0p5.flat.suite_a.modes.cm_dual.el_auroc_debiased} \\
Reference-Only ($I_{\text{ref}}$) & \fact{C4.audit_9b.by_eta.eta0p5.flat.suite_b.modes.cm_ref.tok_auroc} & \fact{C4.audit_9b.by_eta.eta0p5.flat.suite_b.modes.cm_ref.el_auroc} & \fact{C4.audit_9b.by_eta.eta0p5.flat.suite_b.modes.cm_ref.el_auroc_debiased} & \fact{C4.audit_9b.by_eta.eta0p5.flat.suite_b.modes.cm_ref.neg_credit_hit_rate} & \fact{C4.audit_9b.by_eta.eta0p5.flat.suite_b.modes.cm_ref.mean_defect_raw} & \fact{C4.audit_9b.by_eta.eta0p5.flat.suite_b.modes.cm_ref.mean_clean_raw} & \fact{C4.audit_9b.by_eta.eta0p5.flat.suite_a.modes.cm_ref.el_auroc} & \fact{C4.audit_9b.by_eta.eta0p5.flat.suite_a.modes.cm_ref.el_auroc_debiased} \\
Privileged Text Teacher & \fact{C4.audit_9b.by_eta.eta0p5.flat.suite_b.modes.txt_opsd.tok_auroc} & \fact{C4.audit_9b.by_eta.eta0p5.flat.suite_b.modes.txt_opsd.el_auroc} & \fact{C4.audit_9b.by_eta.eta0p5.flat.suite_b.modes.txt_opsd.el_auroc_debiased} & \fact{C4.audit_9b.by_eta.eta0p5.flat.suite_b.modes.txt_opsd.neg_credit_hit_rate} & \fact{C4.audit_9b.by_eta.eta0p5.flat.suite_b.modes.txt_opsd.mean_defect_raw} & \fact{C4.audit_9b.by_eta.eta0p5.flat.suite_b.modes.txt_opsd.mean_clean_raw} & \textbf{\fact{C4.audit_9b.by_eta.eta0p5.flat.suite_a.modes.txt_opsd.el_auroc}} & \textbf{\fact{C4.audit_9b.by_eta.eta0p5.flat.suite_a.modes.txt_opsd.el_auroc_debiased}} \\
Anti-Copy Contrastive ($\tilde{c}_t^{\text{cm}}$) & \fact{C4.audit_9b.by_eta.eta0p5.flat.suite_b.modes.cm_contrast.tok_auroc} & \fact{C4.audit_9b.by_eta.eta0p5.flat.suite_b.modes.cm_contrast.el_auroc} & \fact{C4.audit_9b.by_eta.eta0p5.flat.suite_b.modes.cm_contrast.el_auroc_debiased} & \fact{C4.audit_9b.by_eta.eta0p5.flat.suite_b.modes.cm_contrast.neg_credit_hit_rate} & \fact{C4.audit_9b.by_eta.eta0p5.flat.suite_b.modes.cm_contrast.mean_defect_raw} & \fact{C4.audit_9b.by_eta.eta0p5.flat.suite_b.modes.cm_contrast.mean_clean_raw} & \fact{C4.audit_9b.by_eta.eta0p5.flat.suite_a.modes.cm_contrast.el_auroc} & \fact{C4.audit_9b.by_eta.eta0p5.flat.suite_a.modes.cm_contrast.el_auroc_debiased} \\
Deadzone Contrastive & \fact{C4.audit_9b.by_eta.eta0p5.flat.suite_b.modes.cm_contrast_dz.tok_auroc} & \textbf{\fact{C4.audit_9b.by_eta.eta0p5.flat.suite_b.modes.cm_contrast_dz.el_auroc}} & \textbf{\fact{C4.audit_9b.by_eta.eta0p5.flat.suite_b.modes.cm_contrast_dz.el_auroc_debiased}} & \fact{C4.audit_9b.by_eta.eta0p5.flat.suite_b.modes.cm_contrast_dz.neg_credit_hit_rate} & \fact{C4.audit_9b.by_eta.eta0p5.flat.suite_b.modes.cm_contrast_dz.mean_defect_raw} & \fact{C4.audit_9b.by_eta.eta0p5.flat.suite_b.modes.cm_contrast_dz.mean_clean_raw} & \fact{C4.audit_9b.by_eta.eta0p5.flat.suite_a.modes.cm_contrast_dz.el_auroc} & \fact{C4.audit_9b.by_eta.eta0p5.flat.suite_a.modes.cm_contrast_dz.el_auroc_debiased} \\
\midrule
\multicolumn{9}{@{}l}{\textit{Qwen3.5-9B Local-Coordinate Container-Tree ($\eta_T = 0.50$)}} \\
9B CT Naive Dual-Image & \fact{C4.audit_9b.by_eta.eta0p5.ct.suite_b.modes.cm_dual.tok_auroc} & \fact{C4.audit_9b.by_eta.eta0p5.ct.suite_b.modes.cm_dual.el_auroc} & \fact{C4.audit_9b.by_eta.eta0p5.ct.suite_b.modes.cm_dual.el_auroc_debiased} & \fact{C4.audit_9b.by_eta.eta0p5.ct.suite_b.modes.cm_dual.neg_credit_hit_rate} & \fact{C4.audit_9b.by_eta.eta0p5.ct.suite_b.modes.cm_dual.mean_defect_raw} & \fact{C4.audit_9b.by_eta.eta0p5.ct.suite_b.modes.cm_dual.mean_clean_raw} & \fact{C4.audit_9b.by_eta.eta0p5.ct.suite_a.modes.cm_dual.el_auroc} & \fact{C4.audit_9b.by_eta.eta0p5.ct.suite_a.modes.cm_dual.el_auroc_debiased} \\
9B CT Anti-Copy Contrastive & \textbf{\fact{C4.audit_9b.by_eta.eta0p5.ct.suite_b.modes.cm_contrast.tok_auroc}} & \fact{C4.audit_9b.by_eta.eta0p5.ct.suite_b.modes.cm_contrast.el_auroc} & \fact{C4.audit_9b.by_eta.eta0p5.ct.suite_b.modes.cm_contrast.el_auroc_debiased} & \fact{C4.audit_9b.by_eta.eta0p5.ct.suite_b.modes.cm_contrast.neg_credit_hit_rate} & \fact{C4.audit_9b.by_eta.eta0p5.ct.suite_b.modes.cm_contrast.mean_defect_raw} & \fact{C4.audit_9b.by_eta.eta0p5.ct.suite_b.modes.cm_contrast.mean_clean_raw} & \fact{C4.audit_9b.by_eta.eta0p5.ct.suite_a.modes.cm_contrast.el_auroc} & \fact{C4.audit_9b.by_eta.eta0p5.ct.suite_a.modes.cm_contrast.el_auroc_debiased} \\
\bottomrule
\end{tabular*}
\end{table*}

Table~\ref{tab:grounding_full} summarizes cross-modal defect localization across on-policy rollout defects (\fact{C4.audit_9b.by_eta.eta0p5.flat.suite_b.n_unique_diagrams} unique diagrams per setting) and controlled counterfactual perturbations (\fact{C4.audit_9b.by_eta.eta0p5.flat.suite_a.n_unique_diagrams} Flat-SVG and \fact{C4.audit_9b.by_eta.eta0p5.ct.suite_a.n_unique_diagrams} Container-Tree diagrams). Alongside AUROC columns (bolding the highest localization score across Token, Rollout element, length-Debiased element, Counterfactual CF, and CF Deb.), Table~\ref{tab:grounding_full} reports unbolded rollout credit diagnostics: NegHit (fraction of defective decision tokens assigned negative credit after subtracting the rollout's one-fifth trimmed-mean decision credit), alongside uncentered mean raw credit on defective elements (Def.) and clean elements (Clean). Because element log-probability shifts covary with span length and sequence index (permutation-null AUROC reaches \fact{C4.audit_9b.by_eta.eta0p5.flat.suite_a.modes.cm_contrast.el_auroc_perm_null} on Flat-SVG and \fact{C4.audit_9b.by_eta.eta0p5.ct.suite_a.modes.cm_contrast.el_auroc_perm_null} on Container-Tree counterfactuals), Debiased residualizes element credit against token length and normalized position. Across both representations, Naive Dual-Image $(I_{\text{ref}}, R(y))$ inverts rollout localization below chance (\fact{C4.audit_9b.by_eta.eta0p5.flat.suite_b.modes.cm_dual.el_auroc} on 9B Flat-SVG, \fact{C4.audit_9b.by_eta.eta0p5.ct.suite_b.modes.cm_dual.el_auroc} on 9B Container-Tree) because reverse-reading rendered defects from $R(y)$ inflates Def. (\fact{C4.audit_9b.by_eta.eta0p5.flat.suite_b.modes.cm_dual.mean_defect_raw}) above Clean (\fact{C4.audit_9b.by_eta.eta0p5.flat.suite_b.modes.cm_dual.mean_clean_raw}), empirically validating the decomposition in Appendix~\ref{app:proofs}.

We swept the scale at which the teacher's adapter is applied, from the
untouched base model up to full adaptation, to rule out the
explanation that the teacher was simply under- or over-adapted. On the
flat representation the sweep behaves as that explanation would
predict: teacher-student divergence narrows from
\fact{C4.audit_9b.by_eta.eta0p0.flat.lp_diff_nats} to
\fact{C4.audit_9b.by_eta.eta1p0.flat.lp_diff_nats} nats, the gap by
which a defective token is over-credited shrinks from
\fact{C4.audit_9b.by_eta.eta0p0.flat.suite_b.copy_gap_defect} to
\fact{C4.audit_9b.by_eta.eta1p0.flat.suite_b.copy_gap_defect}, and the
truncated credit locates defects better and better, from
\fact{C4.audit_9b.by_eta.eta0p0.flat.suite_b.modes.cm_contrast.el_auroc}
to
\fact{C4.audit_9b.by_eta.eta1p0.flat.suite_b.modes.cm_contrast.el_auroc}.
The untruncated teacher stays inverted at every setting, from
\fact{C4.audit_9b.by_eta.eta0p0.flat.suite_b.modes.cm_dual.el_auroc} to
\fact{C4.audit_9b.by_eta.eta1p0.flat.suite_b.modes.cm_dual.el_auroc}, so
the inversion is not an adaptation artifact.

On the Container-Tree the sweep stops helping. Adaptation still reduces
over-crediting, from
\fact{C4.audit_9b.by_eta.eta0p0.ct.suite_b.copy_gap_defect} to
\fact{C4.audit_9b.by_eta.eta1p0.ct.suite_b.copy_gap_defect}, and the
teacher still tells a repaired diagram from a broken one. What it
cannot do is say which token broke it: per-token localization stays
between
\fact{C4.audit_9b.by_eta.eta1p0.ct.suite_b.modes.cm_contrast.tok_auroc}
and
\fact{C4.audit_9b.by_eta.eta0p0.ct.suite_b.modes.cm_contrast.tok_auroc}
across the whole sweep, which is chance.

Two independent diagnostics confirm where this breaks. Both the
teacher's attention and its input gradients do find the altered pixels
on the render: on Container-Tree rollouts, defective spans reach
\fact{C4.audit_9b.by_eta.eta0p5.ct.suite_b.pointing.attn_all8_defect_img2.patch_auroc}
by attention and
\fact{C4.audit_9b.by_eta.eta0p5.ct.suite_b.pointing.grad_defect_img2.patch_auroc}
by gradient, against
\fact{C4.audit_9b.by_eta.eta0p5.ct.suite_b.pointing.attn_all8_control_img2.patch_auroc}
and
\fact{C4.audit_9b.by_eta.eta0p5.ct.suite_b.pointing.grad_control_img2.patch_auroc}
on clean controls. But the two diagnostics stop agreeing with each
other. Their rank correlation falls from
\fact{C4.audit_9b.by_eta.eta0p5.flat.suite_b.pointing.attn_vs_grad_img2_spearman_mean}
on Flat-SVG to
\fact{C4.audit_9b.by_eta.eta0p5.ct.suite_b.pointing.attn_vs_grad_img2_spearman_mean}
on the Container-Tree. Explicit pixel coordinates give the model
something to attach its sensitivity to; a symbolic tree token reaches
the canvas only through the compiler, and nothing in the pretrained
model knows that route.


\section{Comparison to Prior Approaches}
\label{sec:method-compare}

We now discuss more explicitly how this differs from the approaches
closest to ours.


Flat vector generators such as StarVector \citep{rodriguez2025starvector}
and OmniSVG \citep{yang2025omnisvg} decode into one global coordinate
space. That is the right choice for an icon, where every stroke
belongs to a single shape and no module's interior needs protecting
from a neighbour's error. On a methodology diagram the same choice
propagates one mismeasurement across the canvas, and no post-training
removes a coupling the representation imposes. Multi-agent pipelines
such as PaperBanana \citep{zhu2026paperbanana} and FigTree
\citep{liu2026figtree} instead repair layout at test time by
critiquing a render; the critique is accurate about what is wrong and
vague about which coordinate caused it, so a round can fix one overlap
and open another while paying full generation cost again. Our compiler
resolves that class of error before rendering, which is why we can ask
a judge about visual quality rather than about geometry.

The approach most related to ours in optimization is on-policy
self-distillation \citep{zhao2026opsd,hubotter2026sdpo,zhang2026stepopsd},
which assigns token-level credit from a privileged teacher. We studied
this with a teacher conditioned on the reference and on the rendered
rollout. Because such a teacher can read a defect off the render it is
scoring, its log-ratio $\ell_{\text{dual},t}$ rises on exactly the
tokens that produced the defect, and we truncate that boost against
the reference-only ratio $\ell_{\text{ref},t}$,
\begin{equation}\label{eq:anticopy}
\tilde{c}_t^{\,\text{cm}}(y) = \ell_{\text{ref},t}(y) + \min\bigl(0,\; \ell_{\text{dual},t}(y) - \ell_{\text{ref},t}(y)\bigr),
\end{equation}
which restores the sign of the credit but not the alignment between a
rendered patch and the container token that drew it;
Appendix~\ref{app:grounding} reports how far that alignment reaches. We
keep the sequence-level centered margin for this reason rather than on
grounds of simplicity. We introduce no hand-written layout rules, no
per-category templates, and no human hints in the judge prompt. The
reference diagram is shown to the judge during training only, and
never to the policy.

\begin{table*}[t!]
\caption{Stratified complexity-bucket and diagram-category breakdown on Text2SVG-Bench with Qwen3.5-9B (\texttt{n/a}: zero container sibling pairs emitted).}
\label{tab:complexity_breakdown}
\centering

\small \setlength{\tabcolsep}{0pt}
\begin{tabular*}{\linewidth}{@{\extracolsep{\fill}}lrrrrrrrrrr@{}}
\toprule
& \multicolumn{2}{c}{Under 2K} & \multicolumn{2}{c}{2K--4K} & \multicolumn{2}{c}{Over 4K} & \multicolumn{4}{c}{Category Overall} \\
\cmidrule(lr){2-3}\cmidrule(lr){4-5}\cmidrule(lr){6-7}\cmidrule(lr){8-11}
Configuration (Qwen3.5-9B) & No-Ovl & All & No-Ovl & All & No-Ovl & All & Arch. & Flow. & Sys. & Taxon. \\
\midrule
Benchmark Slice Count ($n$) & \fact{C6.complexity.counts.under_2k} & \fact{C6.complexity.counts.under_2k} & \fact{C6.complexity.counts.b2k_4k} & \fact{C6.complexity.counts.b2k_4k} & \fact{C6.complexity.counts.over_4k} & \fact{C6.complexity.counts.over_4k} & \fact{C6.complexity.counts.model_arch} & \fact{C6.complexity.counts.workflow} & \fact{C6.complexity.counts.system} & \fact{C6.complexity.counts.taxonomy} \\
\midrule
Flat-SVG SFT & n/a & \fact{C6.complexity.flat_sft_9b_w3.bucket.under_2k.overall} & \textbf{\fact{C6.complexity.flat_sft_9b_w3.bucket.b2k_4k.no_ovl}} & \fact{C6.complexity.flat_sft_9b_w3.bucket.b2k_4k.overall} & \fact{C6.complexity.flat_sft_9b_w3.bucket.over_4k.no_ovl} & \fact{C6.complexity.flat_sft_9b_w3.bucket.over_4k.overall} & \fact{C6.complexity.flat_sft_9b_w3.category.model_arch.overall} & \fact{C6.complexity.flat_sft_9b_w3.category.workflow.overall} & \fact{C6.complexity.flat_sft_9b_w3.category.system.overall} & \fact{C6.complexity.flat_sft_9b_w3.category.taxonomy.overall} \\
Scalar GRPO + Centered Visual TFM & \textbf{\fact{C6.complexity.ct_grpo_vtfm_9b.bucket.under_2k.no_ovl}} & \textbf{\fact{C6.complexity.ct_grpo_vtfm_9b.bucket.under_2k.overall}} & \underline{\fact{C6.complexity.ct_grpo_vtfm_9b.bucket.b2k_4k.no_ovl}} & \underline{\fact{C6.complexity.ct_grpo_vtfm_9b.bucket.b2k_4k.overall}} & \textbf{\fact{C6.complexity.ct_grpo_vtfm_9b.bucket.over_4k.no_ovl}} & \underline{\fact{C6.complexity.ct_grpo_vtfm_9b.bucket.over_4k.overall}} & \underline{\fact{C6.complexity.ct_grpo_vtfm_9b.category.model_arch.overall}} & \underline{\fact{C6.complexity.ct_grpo_vtfm_9b.category.workflow.overall}} & \textbf{\fact{C6.complexity.ct_grpo_vtfm_9b.category.system.overall}} & \underline{\fact{C6.complexity.ct_grpo_vtfm_9b.category.taxonomy.overall}} \\
\textbf{PaperAvocado-9B} & \underline{\fact{C6.complexity.ct_vtfm_pure_9b.bucket.under_2k.no_ovl}} & \underline{\fact{C6.complexity.ct_vtfm_pure_9b.bucket.under_2k.overall}} & \fact{C6.complexity.ct_vtfm_pure_9b.bucket.b2k_4k.no_ovl} & \textbf{\fact{C6.complexity.ct_vtfm_pure_9b.bucket.b2k_4k.overall}} & \underline{\fact{C6.complexity.ct_vtfm_pure_9b.bucket.over_4k.no_ovl}} & \textbf{\fact{C6.complexity.ct_vtfm_pure_9b.bucket.over_4k.overall}} & \textbf{\fact{C6.complexity.ct_vtfm_pure_9b.category.model_arch.overall}} & \textbf{\fact{C6.complexity.ct_vtfm_pure_9b.category.workflow.overall}} & \underline{\fact{C6.complexity.ct_vtfm_pure_9b.category.system.overall}} & \textbf{\fact{C6.complexity.ct_vtfm_pure_9b.category.taxonomy.overall}} \\
\bottomrule
\end{tabular*}
\end{table*}

\begin{table*}[t!]
\caption{Corpus splits (after paper-disjoint deduplication and strict compiler filtering) and hyperparameters.}
\label{tab:settings}
\centering

\small \setlength{\tabcolsep}{0pt}
\begin{tabular*}{\linewidth}{@{\extracolsep{\fill}}ll@{}}
\toprule
Setting & Value \\
\midrule
Primary backbones & Qwen3.5-9B \\
Source papers / total pairs & \fact{X.dataset.papers} / \fact{C6.protocol.raw_corpus_total} \\
Synthetic / author-native pairs & \fact{X.dataset.synthetic} / \fact{X.dataset.native} \\
SFT split (redraw / PDF) & \fact{C6.protocol.split_train_sft_mix_v5} (\fact{C6.protocol.split_train_sft_mix_v5_redraw} / \fact{C6.protocol.split_train_sft_mix_v5_pdf}) \\
RL / dev / calib. prompts & \fact{C6.protocol.split_rl_train_v5} / \fact{C6.protocol.split_dev_v5} / \fact{C6.protocol.split_calib_v5} \\
Text2SVG-Bench (PDF / redraw) & \fact{C6.protocol.bench500_items} (\fact{C6.protocol.bench500_native} / \fact{C6.protocol.bench500_redraw}) \\
PaperBananaBench (all / clean) & \fact{C6.protocol.pbb_items} / \fact{C6.protocol.pbb_clean_items} \\
Evaluated configurations / RNG & \fact{C6.protocol.n_rows} configs / \fact{C6.protocol.seed} \\
\midrule
Text-label weight $w_{\text{text}}$ / WiSE-FT $s$ & $3.0$ / $0.65$ \\
Port vocabulary / max tokens & \texttt{N|S|E|W|C} / 8,192 \\
GRPO group size $G$ / $\tau_M$ & $8$ / $2.0$ \\
Verif. weights $(w_v,w_g,w_s)$ & $(0.20,\,0.55,\,0.25)$ \\
PaperAvocado weights $(w_v,w_g,w_s,w_{\text{vis}})$ & $(0.20,\,0,\,0,\,0.80)$ \\
Scalar GRPO {+} TFM weights & $(0.20,\,0.35,\,0.15,\,0.30)$ \\
Huberized $k_3$ KL $(\beta, c)$ & $(0.05,\,2.5)$ \\
Advantage floor / $L_{\text{norm}}$ & $0.05$ / $2{,}048$ \\
Zero-variance filter $\sigma_R$ & $<10^{-3}$ \\
Geometry damping (all edges omitted) & $0.75$ \\
Repetition-loop damping & $0.25$ \\
Length-penalty threshold & $6{,}144$ tokens \\
\bottomrule
\end{tabular*}
\end{table*}

\begin{figure}[t!]
\centering
\includegraphics[width=0.92\linewidth]{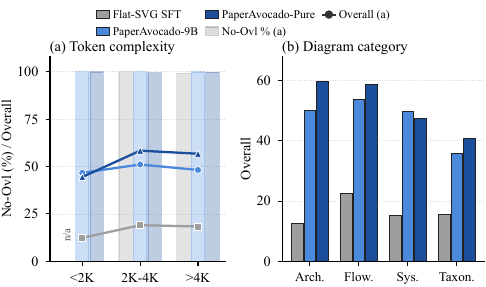}
\vspace{-3mm}
\caption{Complexity scaling and category generalization on
Text2SVG-Bench, comparing Flat-SVG SFT with our policies: (a)
Non-Overlap (\%) and Overall across three reference-length buckets;
(b) Overall across the four diagram categories. Flat decoding stays
below 20 Overall and loses Non-Overlap on the longest bucket; the container hierarchy holds above 99.8\%.}
\label{fig:complexity_scaling}
\vspace{-5mm}
\end{figure}

\section{Qualitative Examples}
\label{app:qualitative}

\begin{figure*}[t!]
\centering
\includegraphics[width=\linewidth]{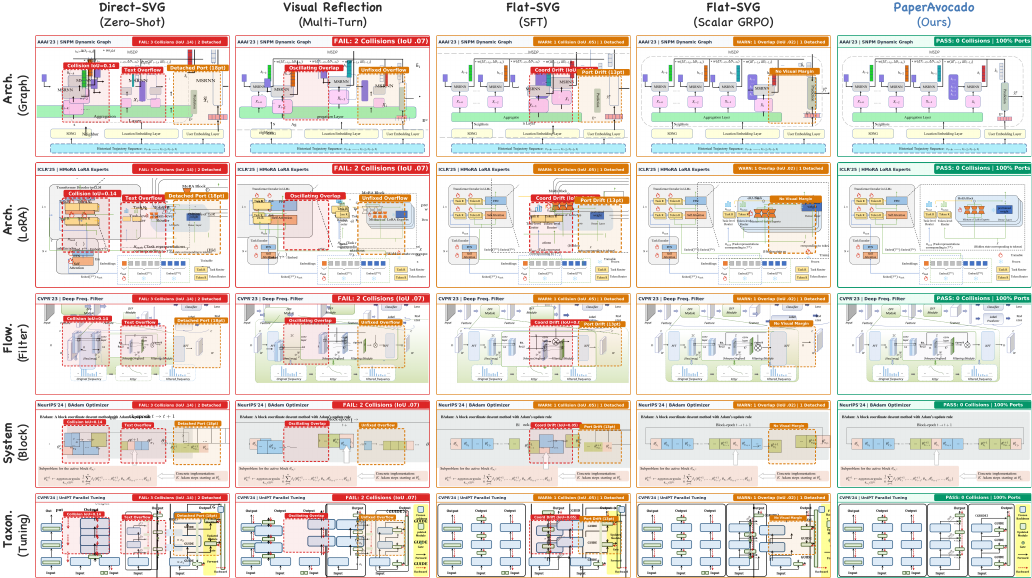}
\caption{Cross-category qualitative comparison on Text2SVG-Bench. Rows show two model architectures, a workflow, a system diagram, and a taxonomy. Columns compare Direct-SVG, multi-turn Visual Reflection, Flat-SVG SFT, Flat-SVG Scalar GRPO, and our Centered Visual TFM policy. Highlighted regions indicate module collisions, text overflow, or detached connectors in the corresponding outputs.}\label{fig:qualitative_taxonomy_grid}
\end{figure*}

\begin{figure*}[t!]
\centering
\includegraphics[width=\linewidth]{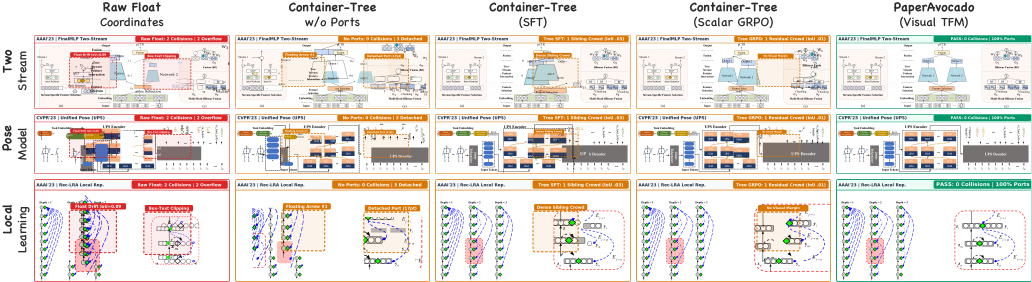}
\caption{Qualitative comparison of coordinate representations and optimization strategies on three methodology diagrams. The columns show raw floating-point coordinates, Container-Tree without symbolic ports, Container-Tree SFT, Container-Tree Scalar GRPO, and the full Centered Visual TFM policy. The examples illustrate differences in module spacing, text placement, and connector routing.}\label{fig:ablation_visual_compare}
\end{figure*}

Figures~\ref{fig:qualitative_taxonomy_grid} and~\ref{fig:ablation_visual_compare} provide qualitative comparisons across representative academic diagram structures. The category-wise examples include architectures with long-range connections, sequential workflows with dense labels, system diagrams with feedback links, and branching taxonomies. Direct-SVG and Flat-SVG baselines leave overlapping modules, text overflow, and connectors that do not meet the intended module boundaries. Multi-turn Visual Reflection corrects some of these errors but introduces new layout inconsistencies in later rounds.

Figure~\ref{fig:qualitative_taxonomy_grid} compares the visual results of these approaches across diagram categories. Figure~\ref{fig:ablation_visual_compare} separately illustrates the effect of hierarchical coordinates, symbolic ports, and post-training on three methodology diagrams. Together, the examples complement the quantitative ablations in the main paper by showing how module placement, label containment, and connector routing differ across the generated SVGs.

\paragraph{Gallery}
\label{app:gallery}

\begin{figure*}[t!]
\centering
\includegraphics[width=\linewidth]{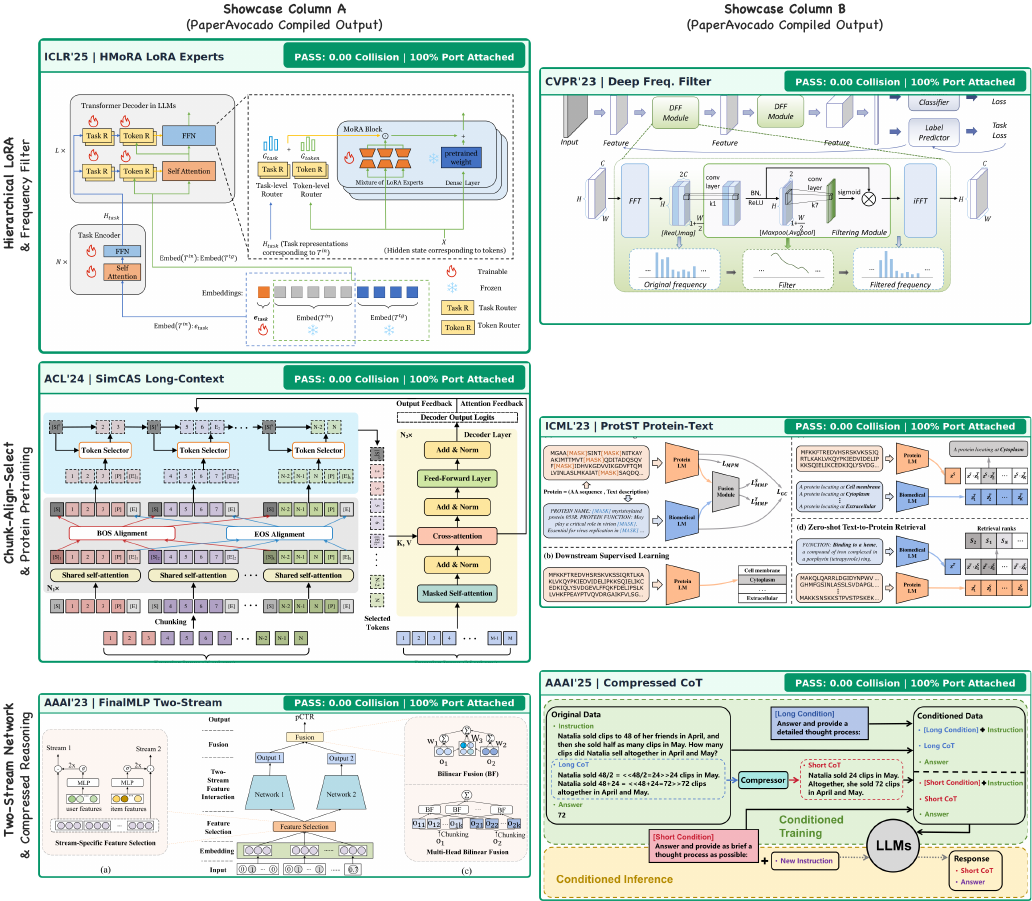}
\caption{Additional single-pass SVG examples (Part I): neural architectures and algorithmic workflows. Top: Hierarchical Mixture of Low-Rank Experts and Deep Frequency Filtering for Domain Generalization. Middle: Chunk-Align-Select Long-Sequence Processing and Multi-Modal Protein-Text Pretraining. Bottom: Enhanced Two-Stream Feature Interaction and Compressed Chain-of-Thought Distillation.}\label{fig:appendix_gallery_arch}
\end{figure*}

\begin{figure*}[t!]
\centering
\includegraphics[width=\linewidth]{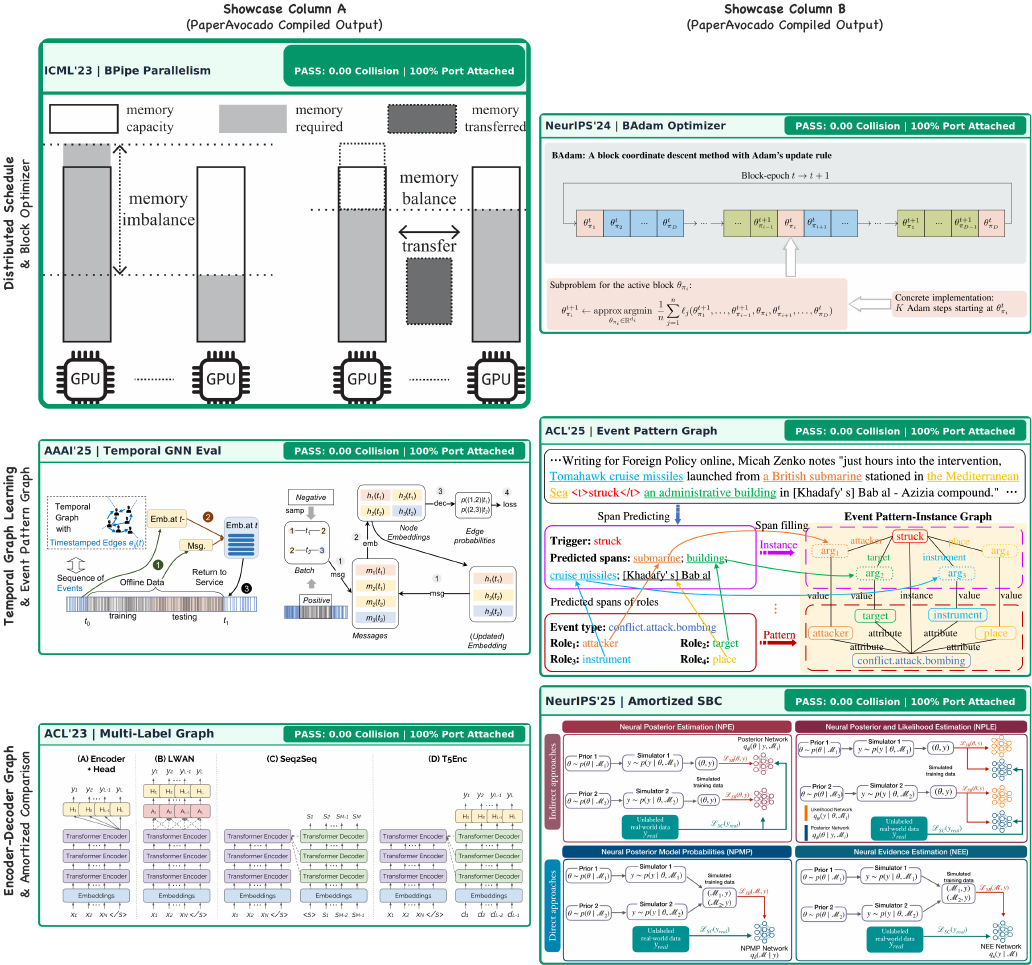}
\caption{Additional single-pass SVG examples (Part II): distributed systems, graph workflows, and taxonomies. Top: Memory-Balanced Distributed Parallelism and Memory-Efficient Block Optimizer. Middle: Temporal-Aware Graph Neural Network and Event Pattern-Instance Graph. Bottom: Encoder-Decoder Multi-Label Classification and Self-Consistent Amortized Model Comparison.}\label{fig:appendix_gallery_sys}
\end{figure*}

Figures~\ref{fig:appendix_gallery_arch} and~\ref{fig:appendix_gallery_sys} present 12 additional academic diagrams generated by PaperAvocado in a single pass. The examples cover neural network architectures, algorithmic workflows, distributed systems, graph-based protocols, and conceptual taxonomies, including parallel branches, nested modules, and dense text annotations.

Figure~\ref{fig:appendix_gallery_arch} focuses on architectures and workflows, from mixtures of low-rank experts and frequency filtering to multimodal pretraining and reasoning pipelines. Figure~\ref{fig:appendix_gallery_sys} covers distributed memory scheduling, graph-based information flow, and branching model taxonomies. These examples illustrate the range of visual structures represented by the generated, editable SVG diagrams without iterative visual refinement.

\end{document}